\makeatletter
\def\input@path{{styles/}}
\makeatother
\documentclass[11pt]{article}
\usepackage{noisetilt_arxiv}
\usepackage[numbers,sort&compress]{natbib}
\renewcommand{\bibfont}{\small}%
\usepackage{amsmath,amsfonts,bm}

\def\eqref#1{equation~\ref{#1}}

\def\1{\bm{1}}

\def\ry{{\textnormal{y}}}

\def\rvg{{\mathbf{g}}}

\def\rvx{{\mathbf{x}}}
\def\rvy{{\mathbf{y}}}

\def\rmG{{\mathbf{G}}}

\def\rmX{{\mathbf{X}}}

\def\vzero{{\bm{0}}}

\def\va{{\bm{a}}}
\def\vb{{\bm{b}}}
\def\vc{{\bm{c}}}

\def\ve{{\bm{e}}}

\def\vm{{\bm{m}}}

\def\vu{{\bm{u}}}
\def\vv{{\bm{v}}}
\def\vw{{\bm{w}}}
\def\vx{{\bm{x}}}

\def\vz{{\bm{z}}}

\def\mB{{\bm{B}}}
\def\mC{{\bm{C}}}
\def\mD{{\bm{D}}}

\def\mG{{\bm{G}}}

\def\mI{{\bm{I}}}

\def\mM{{\bm{M}}}

\def\mP{{\bm{P}}}
\def\mQ{{\bm{Q}}}

\def\mT{{\bm{T}}}
\def\mU{{\bm{U}}}
\def\mV{{\bm{V}}}
\def\mW{{\bm{W}}}
\def\mX{{\bm{X}}}

\def\mZ{{\bm{Z}}}

\DeclareMathAlphabet{\mathsfit}{\encodingdefault}{\sfdefault}{m}{sl}
\SetMathAlphabet{\mathsfit}{bold}{\encodingdefault}{\sfdefault}{bx}{n}

\usepackage{amsmath,amssymb,amsthm,bm}
\usepackage{booktabs,multirow,array}
\usepackage{longtable}
\usepackage{xltabular}
\usepackage{makecell}
\usepackage{graphicx}
\usepackage{wrapfig}
\usepackage{needspace}
\usepackage{subcaption}
\usepackage{microtype}
\usepackage{placeins}
\usepackage{url}
\usepackage{hyperref}
\usepackage{xcolor}
\usepackage{colortbl}
\hypersetup{hidelinks}

\newsavebox{\ntfullwidthbox}
\newsavebox{\ntfittedwidthbox}
\newcommand{\ntrowbackground}[1]{\rlap{\color{#1}%
 \rule[-\dp\strutbox]{\linewidth}{\dimexpr\ht\strutbox+\dp\strutbox\relax}}}
\newenvironment{ntfullwidth}[2][\maxdimen]{%
 \def\ntwidthid{#2}%
 \def\ntwidthmaxheight{#1}%
 \begin{lrbox}{\ntfullwidthbox}%
}{%
 \end{lrbox}%
 \sbox{\ntfittedwidthbox}{\resizebox{\linewidth}{!}{\usebox{\ntfullwidthbox}}}%
 \ifdim\dimexpr\ht\ntfittedwidthbox+\dp\ntfittedwidthbox\relax>\ntwidthmaxheight\relax
  \sbox{\ntfittedwidthbox}{\resizebox*{!}{\ntwidthmaxheight}{\usebox{\ntfullwidthbox}}}%
 \fi
 \typeout{NTWIDTH \ntwidthid: native=\the\wd\ntfullwidthbox; target=\the\linewidth; output=\the\wd\ntfittedwidthbox}%
 \usebox{\ntfittedwidthbox}%
}

\graphicspath{{./}}

\newsavebox{\fitTableBox}
\DeclareMathOperator{\polar}{polar}
\DeclareMathOperator{\rank}{rank}

\newcounter{algorithm}

\newtheorem{theorem}{Theorem}
\newtheorem{proposition}{Proposition}

\theoremstyle{definition}
\newtheorem{definition}{Definition}

\title{Rather Than Enforcing Gaussianity, Optimize Noise with Muon}

\author{Jisung Hwang\qquad Heeyeon Hwang\qquad Minhyuk Sung}
\ntaffiliations{KAIST\\[2pt]
  \texttt{\{4011hjs,kirbyherty,mhsung\}@kaist.ac.kr}}

\makeatletter
\patchcmd{\ntmaketitle}{\fontsize{23}{27}}{\fontsize{20}{23}}{}{\errmessage{Title font patch failed}}
\patchcmd{\ntmaketitle}{\vspace{0.55em} {\large #2\par}}{\vspace{1.0em} {\large #2\par}}{}{\errmessage{Title-author spacing patch failed}}
\renewcommand{\maketitle}{\ntmaketitle{Rather Than Enforcing Gaussianity,\\Optimize Noise with Muon}{\@author}{}}
\hypersetup{pdftitle={\@title},pdfauthor={Jisung Hwang, Heeyeon Hwang, Minhyuk Sung}}
\makeatother

\newcommand{\ntlastline}{\parfillskip=0pt plus 0.36\hsize\relax}

\newcommand{\ntbeforedisplay}{\parfillskip=0pt plus 0.8\hsize\relax}
\AtBeginEnvironment{equation}{\ntbeforedisplay}
\AtBeginEnvironment{equation*}{\ntbeforedisplay}
\AtBeginEnvironment{align}{\ntbeforedisplay}
\AtBeginEnvironment{align*}{\ntbeforedisplay}
\DeclareCaptionJustification{ntlastline}{\tolerance=200 \emergencystretch=3em \ntlastline}
\AtBeginDocument{\ntlastline}
\newcommand{\ntprose}{\tolerance=200 \emergencystretch=3em \ntlastline}
\newif\ifntlistrule \ntlistruletrue
\makeatletter
\patchcmd{\@trivlist}{\parfillskip \@flushglue}%
  {\ifntlistrule\ntlastline\else\parfillskip\@flushglue\fi}{}%
  {\PackageWarningNoLine{ntlastline}{could not patch \string\@trivlist}}
\patchcmd{\list}{\parshape \@ne \@totalleftmargin \linewidth}%
  {\parshape \@ne \@totalleftmargin \linewidth
   \ifntlistrule\parfillskip=0pt plus 0.36\linewidth\relax\fi}{}%
  {\PackageWarningNoLine{ntlastline}{could not patch \string\list}}
\makeatother
\AtBeginEnvironment{thebibliography}{\ntlistrulefalse}
\newcommand{\ntlastlinewidth}[1]{\parfillskip=0pt plus 0.36\dimexpr#1\relax\relax}

\begin{document}
\addtocontents{toc}{\protect\setcounter{tocdepth}{-1}}
\maketitle

\begingroup
\newsavebox{\openingabstractbox}
\newsavebox{\openingfigurebox}
\newdimen\openingremaining
\newdimen\teasermaxheight
\openingremaining=\dimexpr\textheight-\pagetotal\relax
\setbox\openingabstractbox=\vbox{%
  \hsize=\textwidth\linewidth=\textwidth\columnwidth=\textwidth
  \begin{abstract}
We show that pretrained generators do not need Gaussian noise, and that what does break them leads noise optimization to Muon. Optimizing the initial latent of a diffusion or flow model can raise a reward while degrading the sample, and existing methods counter this by enforcing Gaussianity. Yet across four generators, two-valued noise can work as well as Gaussian noise, while merely rearranging the same token vectors into a coherent pattern can ruin a sample. No known statistic reliably certifies that a latent is free of such patterns. Optimization, however, starts from Gaussian noise, so they can only enter through the updates. There, even an incomplete statistic is useful, because patterns are hard to remove once accumulated but can be weakened one update at a time. We therefore filter each update, not the latent. The simplest such filter, equalizing the update's singular values, turns out to be exactly Muon's orthogonalization, from an entirely different context yet effective here for a new reason. In our experiments across generators and rewards, this drop-in optimizer, named NoiseMuon, improves on prior methods without a Gaussianity penalty or projection.
\end{abstract}
}
\teasermaxheight=\dimexpr\openingremaining
  -\ht\openingabstractbox-\dp\openingabstractbox-10pt\relax
\setbox\openingfigurebox=\vbox{%
  \hsize=\textwidth\linewidth=\textwidth\columnwidth=\textwidth
  \begingroup
\newcommand{\openingteasercaption}{\textbf{Filter the update, not the latent.}
Three ways to optimize the initial latent for aesthetic score from the same start.
Top: with momentum SGD, coherent patterns in the momentum build up in the latent and break the image.
Middle: clipping the latent's singular values (SVs) into Gaussian intervals after each step
keeps its spectrum Gaussian, yet the image still shows an artifact.
Bottom: NoiseMuon makes the momentum's SVs equal before adding it, so the patterns do not build up
and the image stays realistic, although the final latent leaves the Gaussian intervals.
Each intermediate image is generated from the latent directly below it.
Gray bands mark 99.99\% Gaussian SV intervals; $\Delta$Score is the aesthetic-score gain from the start.}

\newsavebox{\teasercaptionbox}
\newdimen\teaserimagebudget
\setbox\teasercaptionbox=\vbox{%
  \hsize=\linewidth
  \captionsetup{hypcap=false,skip=0pt}
  \captionof{figure}[NoiseMuon for noise optimization]{\openingteasercaption}%
  \label{fig:opening-teaser}%
}
\teaserimagebudget=\maxdimen
\ifdefined\teasermaxheight
  \teaserimagebudget=\dimexpr\teasermaxheight
    -\ht\teasercaptionbox-\dp\teasercaptionbox-8pt\relax
\fi
\noindent\hbox to \linewidth{\hfil
  \begin{ntfullwidth}[\teaserimagebudget]{F32}%
    \begingroup%
\setlength{\tabcolsep}{0pt}%
\setlength{\aboverulesep}{3pt}%
\setlength{\belowrulesep}{3pt}%
\renewcommand{\arraystretch}{1}%
\newlength{\teaserlabelwidth}\setlength{\teaserlabelwidth}{22pt}%
\newlength{\teaserpanelwidth}%
\setlength{\teaserpanelwidth}{\dimexpr\linewidth-\teaserlabelwidth-3pt\relax}%
\typeout{F32 columns: label=\the\teaserlabelwidth; gap=3pt; panel=\the\teaserpanelwidth; label-font=8.5pt}%
\newcommand{\teaserrowlabel}[1]{%
  \makebox[\teaserlabelwidth][c]{\raisebox{-.5\height}{%
    \rotatebox{90}{\fontsize{8.5}{9.5}\selectfont\bfseries\shortstack[c]{#1}}}}}%
\newcommand{\teaserpanel}[1]{\raisebox{-.5\height}{%
  \includegraphics[width=\teaserpanelwidth]{#1}}}%
\begin{tabular}{@{}c@{\hspace{3pt}}c@{}}
\teaserrowlabel{Naive\\Momentum SGD} &
\teaserpanel{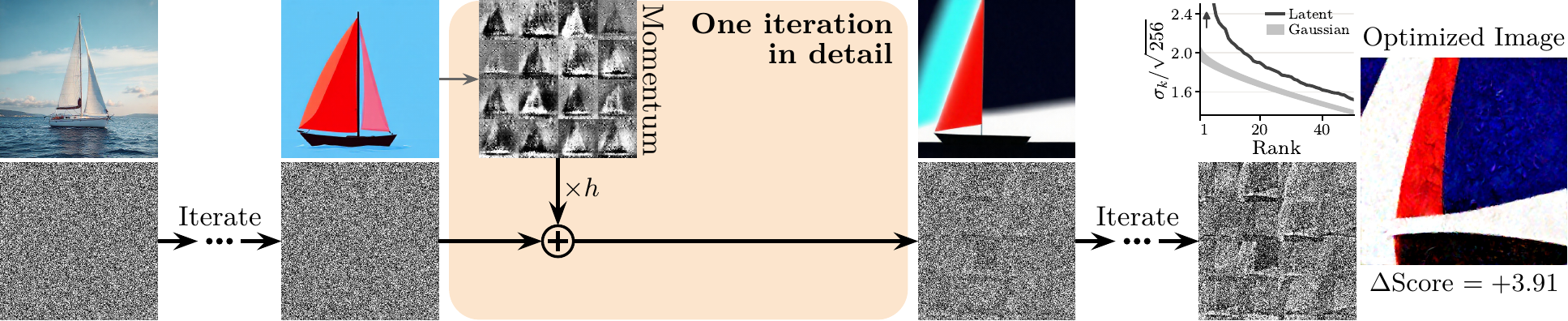} \\
\midrule
\teaserrowlabel{Latent Gaussian\\SV Constraint} &
\teaserpanel{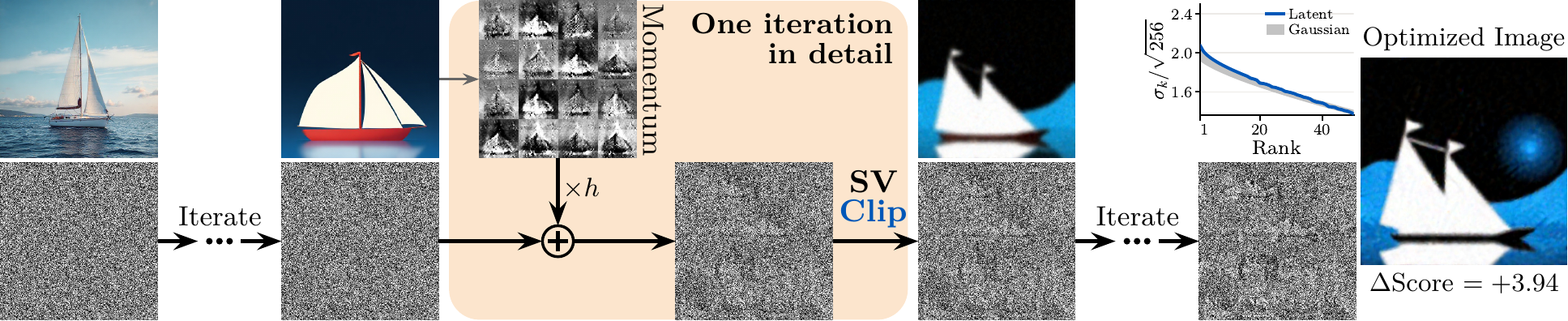} \\
\midrule
\teaserrowlabel{Momentum\\SV Flattening} &
\teaserpanel{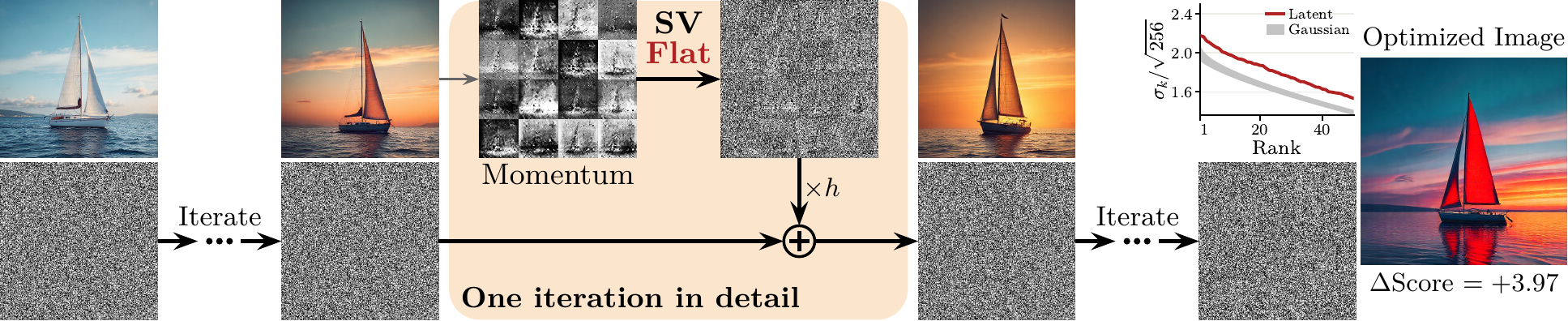}
\end{tabular}%
\endgroup%
  \end{ntfullwidth}%
\hfil}\par
\nointerlineskip\vskip8pt
\box\teasercaptionbox
\endgroup
}
\typeout{PAGEONE teaser=\the\ht\openingfigurebox; teaser-depth=\the\dp\openingfigurebox; budget=\the\teasermaxheight; abstract=\the\ht\openingabstractbox; remaining=\the\openingremaining}
\ifdim\dimexpr\ht\openingfigurebox+\dp\openingfigurebox\relax>\dimexpr\teasermaxheight+0.1pt\relax
  \errmessage{Opening teaser and abstract exceed the first-page budget}
\fi
\par\nointerlineskip
\vbox to \openingremaining{%
  \vskip3pt
  \box\openingfigurebox
  \nointerlineskip\vskip5pt
  \box\openingabstractbox
  \vfil
}
\endgroup

\clearpage
\twocolumn[{\setlength{\columnwidth}{\textwidth}\setlength{\linewidth}{\textwidth}\begin{figure}[H]
\vspace*{-22pt}
\centering
\begingroup
\newcommand{\sourcemodelheading}[2]{%
  \begingroup
  \setbox0=\hbox{\footnotesize FLUX.1-schnell}%
  \setbox2=\hbox{#1 #2}%
  \makebox[\sourcepanelwidth][c]{\raisebox{\dimexpr(\ht0-\dp0-\ht2+\dp2)/2\relax}[\ht0][\dp0]{\copy2}}%
  \endgroup}
\setlength{\tabcolsep}{0pt}
\edef\sourcepanelwidth{\the\dimexpr(\linewidth-0.28in-9pt)/5\relax}
\setlength{\fboxsep}{0pt}
\setlength{\fboxrule}{0.25pt}
\newcommand{\sourceexampleimage}[1]{%
  \raisebox{\fboxrule}{\fbox{\includegraphics[%
    width=\dimexpr\sourcepanelwidth-2\fboxrule\relax]{#1}}}}
\begin{ntfullwidth}{F01-1}
\begin{tabular}{@{}>{\centering\arraybackslash}m{\sourcepanelwidth}@{\hspace{3pt}}%
                  >{\centering\arraybackslash}m{0.28in}@{\hspace{1.5pt}}%
                  >{\centering\arraybackslash}m{\sourcepanelwidth}@{\hspace{1.5pt}}%
                  >{\centering\arraybackslash}m{\sourcepanelwidth}@{\hspace{1.5pt}}%
                  >{\centering\arraybackslash}m{\sourcepanelwidth}@{\hspace{1.5pt}}%
                  >{\centering\arraybackslash}m{\sourcepanelwidth}@{}}
  \parbox[c][2.6em][b]{\sourcepanelwidth}{\centering
    \footnotesize Two-Valued Noise\\{\scriptsize $\{-1/\sqrt3,\,+\sqrt3\}$}}
  & &
  \parbox[c][2.6em][b]{\sourcepanelwidth}{\centering
    \footnotesize \sourcemodelheading{\footnotesize}{FLUX.1-schnell}\\{\scriptsize $512^2$, 4 steps}}
  &
  \parbox[c][2.6em][b]{\sourcepanelwidth}{\centering
    \footnotesize Z-Image-Turbo\\{\scriptsize $512^2$, 8 steps}}
  &
  \parbox[c][2.6em][b]{\sourcepanelwidth}{\centering
    \footnotesize \sourcemodelheading{\footnotesize}{FLUX.2-klein-4B}\\{\scriptsize $1024^2$, 4 steps}}
  &
  \parbox[c][2.6em][b]{\sourcepanelwidth}{\centering
    \footnotesize \sourcemodelheading{\scriptsize}{Qwen-Image-2.1-Turbo}\\{\scriptsize $1024^2$, 8 steps}}\\[1pt]
  \noalign{\vskip3pt}
  \includegraphics[trim={0 0 2bp 0},width=\sourcepanelwidth]{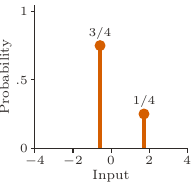}
  & \raisebox{\depth}{\rotatebox[origin=c]{90}{%
      \parbox{\sourcepanelwidth}{\centering\footnotesize\itshape
        A fox sleeping among autumn leaves}}}
  & \sourceexampleimage{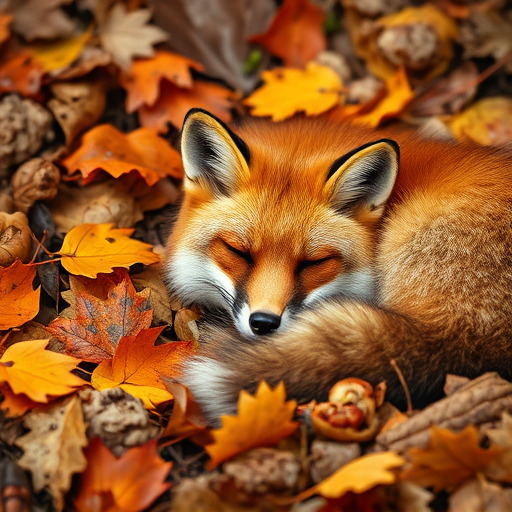}
  & \sourceexampleimage{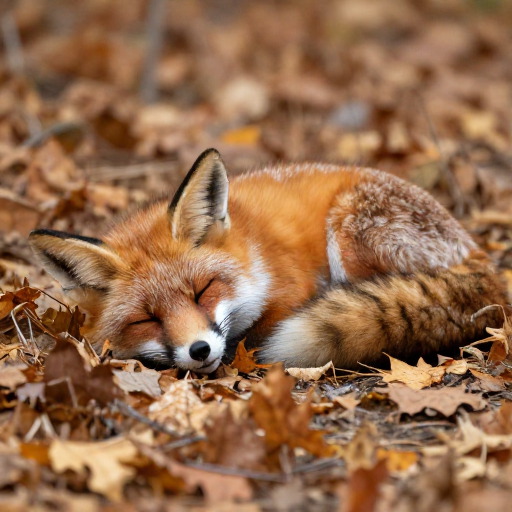}
  & \sourceexampleimage{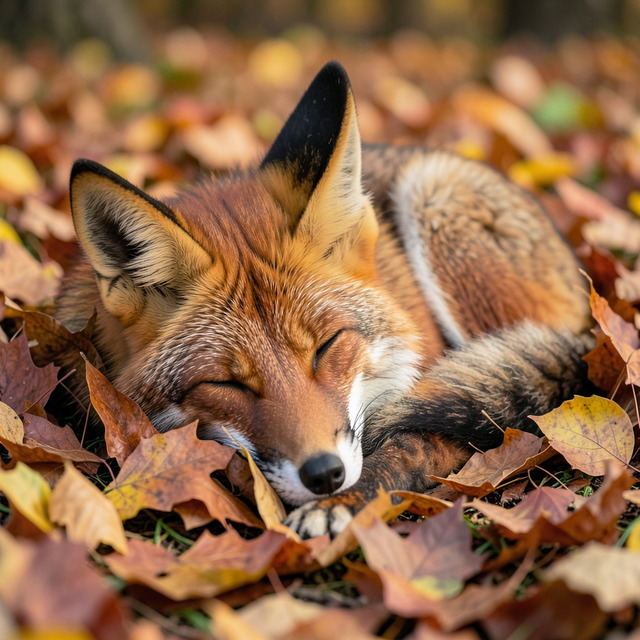}
  & \sourceexampleimage{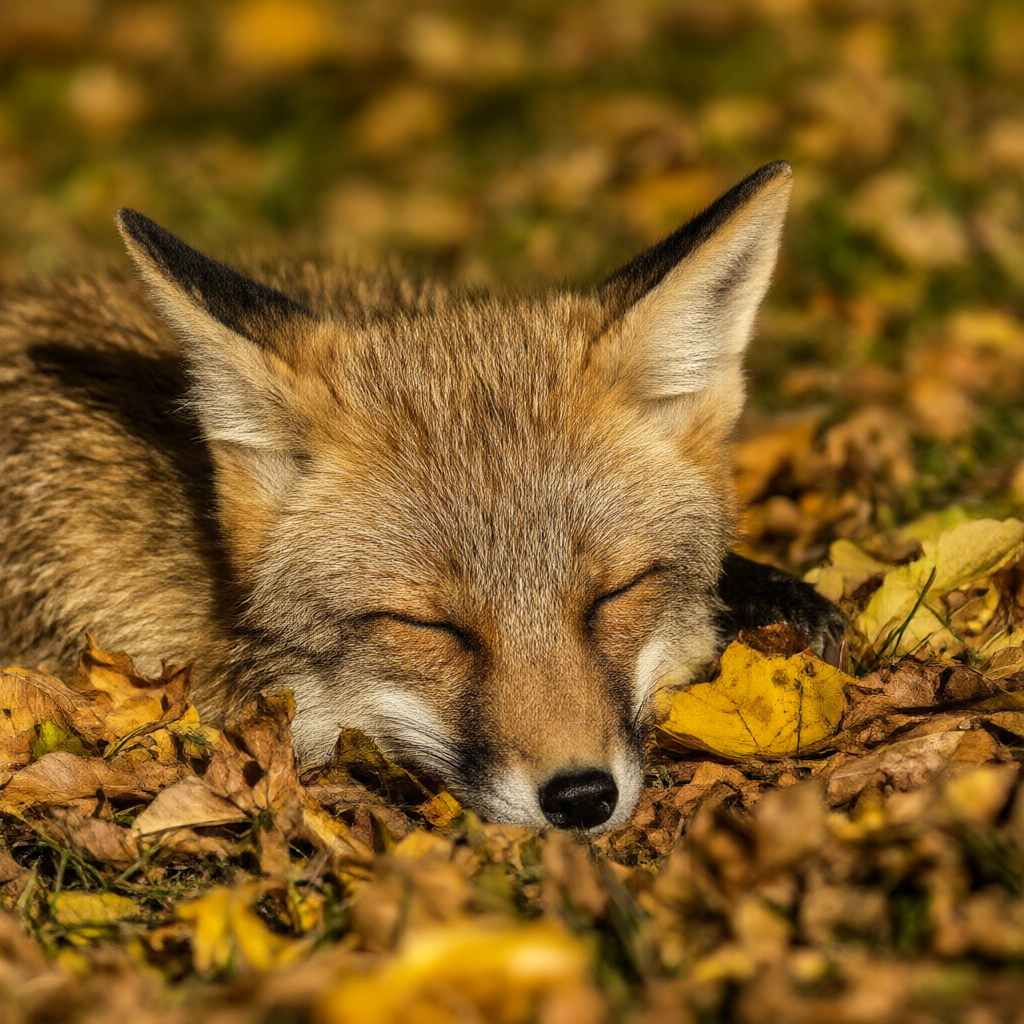}\\[\dimexpr1.5pt-\dp\strutbox\relax]
  \includegraphics[trim={0 0 2bp 0},width=\sourcepanelwidth]{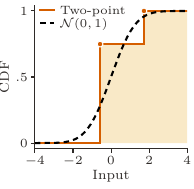}
  & \raisebox{\depth}{\rotatebox[origin=c]{90}{%
      \parbox{\sourcepanelwidth}{\centering\footnotesize\itshape
        A squirrel wearing glasses}}}
  & \sourceexampleimage{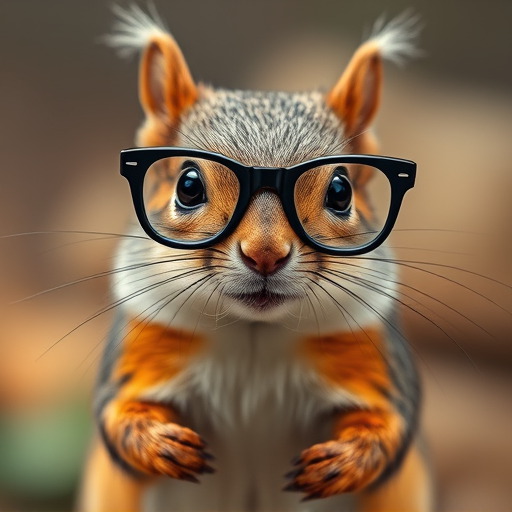}
  & \sourceexampleimage{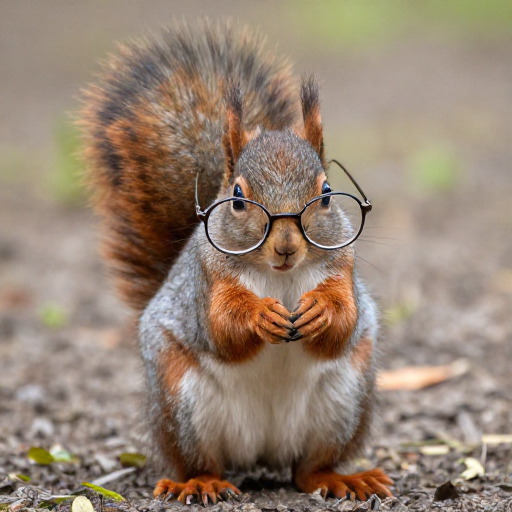}
  & \sourceexampleimage{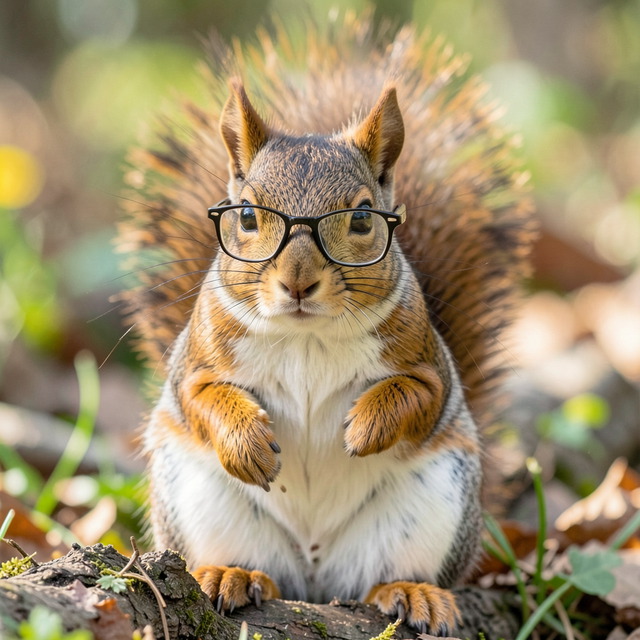}
  & \sourceexampleimage{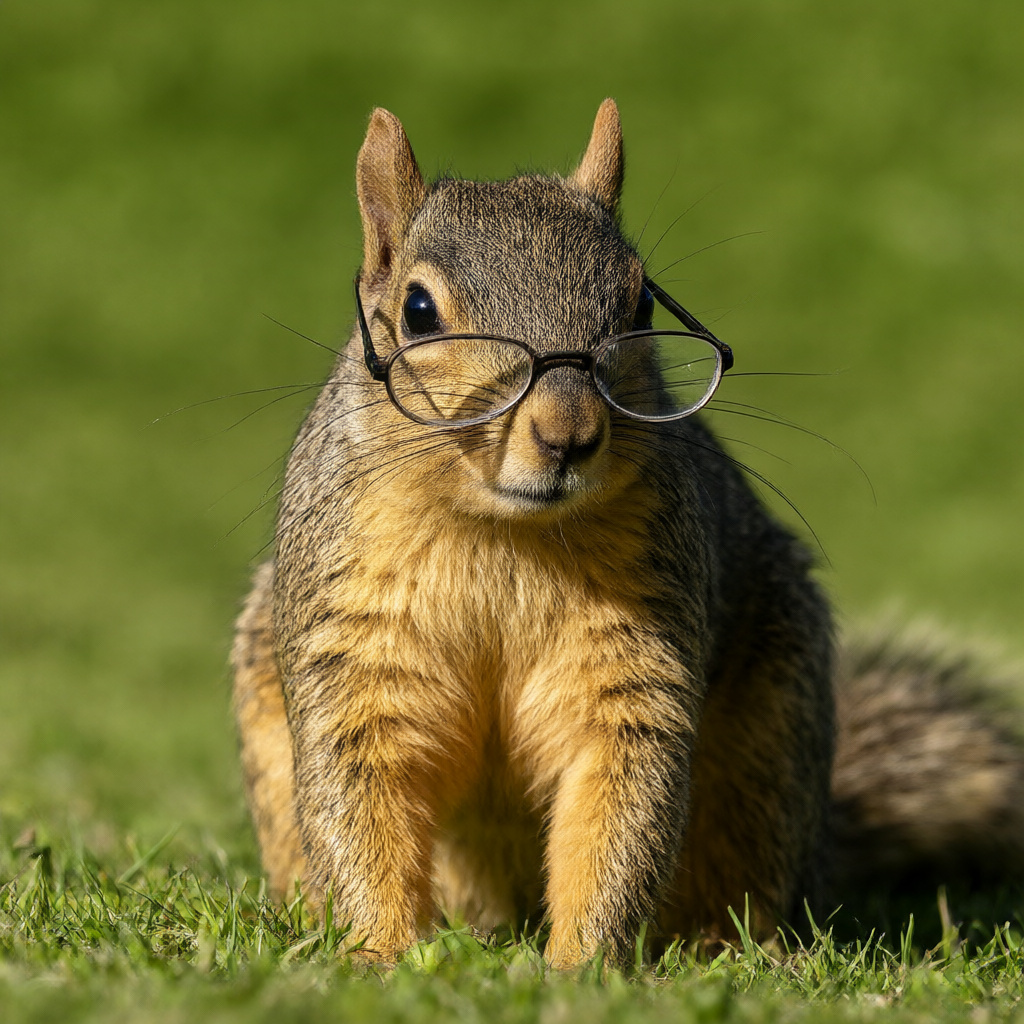}
\end{tabular}%
\end{ntfullwidth}
\endgroup
\captionsetup{skip=1pt}
\caption{\textbf{Noise taking only two values generates realistic images on four generators.}
Left: the noise's PMF and CDF (dashed: Gaussian).
Corresponding Gaussian generations appear in
Figure~\ref{fig:two-point-gaussian-controls}.}
\label{fig:two-point-three-models}
\label{fig:two-point-extended}
\end{figure}
}]
\ntlastline
\setcounter{topnumber}{1}
\setcounter{dbltopnumber}{1}
\section{Introduction}
\label{sec:intro}

Diffusion~\citep{ho2020ddpm} and flow models~\citep{lipman2023flowmatching} generate a sample by transforming an \emph{initial latent}, a vector drawn from Gaussian \emph{noise}. Throughout this paper, \emph{noise} refers to the distribution and its statistics, and \emph{initial latent}, or simply \emph{latent}, to the vector itself. Reward-guided noise optimization~\citep{wallace2023doodl,benhamu2024dflow,tang2024dno} keeps the pretrained generator fixed and adjusts the initial latent along reward gradients, seeking samples that score higher on a downstream reward. The reward, however, is only a proxy for what we want. As Figure~\ref{fig:reward-hacking} shows, optimizing an aesthetic score for ``a wooden rocking chair'' more than doubles the score while the chair disappears.

Existing methods guard against such failures by keeping the latent close to Gaussian. They regularize its norm~\citep{eyring2024reno}, control its entry-wise and spatial statistics~\citep{mpgr,chang2026noiseentropy}, or combine Fourier-domain gradient preconditioning with projection of the latent~\citep{gper}. But does a pretrained generator need Gaussian noise at all? And if not, which noise does it tolerate, and what breaks it?

It does not need Gaussianity. Across four generators, many non-Gaussian distributions generate as well as Gaussian noise when their entries are placed at random, including noise that takes only two values (Figure~\ref{fig:two-point-three-models}). Every distribution we tested that matches the Gaussian mean and variance and avoids extreme token energies and entries does so. Part of the reason lies in the generator's first layer, where independent entries with the right mean and variance produce features with the same means and covariances as Gaussian noise.

However, what matters more to the generator is how the values are \emph{arranged}~\citep{mpgr}. Moving the same token vectors to different positions can turn a realistic image into colorful stripes, and shuffling them back restores it, although every value and every token norm stays the same (Figure~\ref{fig:arrangement}). We call an arrangement that breaks generation a \emph{harmful pattern}. Such patterns are the real danger for noise optimization. A latent can contain exactly the values of Gaussian noise and still carry one, so matching the distribution of its values does not keep them out.

Which statistic of a latent, then, reveals a harmful pattern? Singular values (SVs) come close. They hardly change from one distribution to another when the values are placed at random, but they react to structured arrangements (Figure~\ref{fig:singular-spectra}). Yet clipping or even flattening the spectrum can leave a harmful pattern intact (Figure~\ref{fig:sv-diagnostic-blindspot}). Statistics of the latent can flag patterns, but they cannot certify that a latent is free of them. Pushing the optimized latent toward Gaussian statistics therefore cannot guarantee a good sample.

We therefore ask where the patterns come from. Optimization starts from a latent drawn from Gaussian noise, which generates well, and repeatedly adds small reward-driven updates. Following actual runs (Figure~\ref{fig:actual-trajectories}), we find that the updates of momentum SGD carry coherent patterns that accumulate in the latent as the sample deteriorates, while its mean and variance barely move. This is where a partial diagnostic becomes useful. Certifying a latent requires detecting every harmful pattern, but filtering an update only requires weakening the patterns it carries, and equalizing its SVs does so at the same step size. This is why we \emph{filter the update, not the latent}, where filtering means any processing of an update before it is added to the latent. At comparable reward gains, correcting the latent can meet every Gaussian SV interval and still yield an artifact, whereas filtering the update yields a realistic image (Figures~\ref{fig:opening-teaser} and~\ref{fig:latent-sv-spatial-mosaic}). The simplest such filter keeps the update's singular vectors and equalizes its singular values. This is exactly the orthogonalization of Muon~\citep{jordan2024muon}, an optimizer prominent in large-language-model training~\citep{liu2025muonscalable} and available in PyTorch~\citep{pytorch2025muon}. We call Muon used to optimize the initial latent \emph{NoiseMuon}.

Several ingredients of this study come from prior work. Muon builds on spectral descent and gradient orthogonalization~\citep{carlson2015spectral,tuddenham2022orthogonalising,bernstein2024oldoptimizer}, and Muse studies how the matrix representation changes the geometry of its update~\citep{chang2026muse}. Muon has also been applied to diffusion latents for attention distillation~\citep{muonlatent2025edge}. MPGR observed the sensitivity to arrangement~\citep{mpgr}, and GPER preconditions the reward gradient in the Fourier domain while also projecting the latent~\citep{gper}. We add a reason to use Muon on noise and a controlled comparison that supports it. Muon is usually motivated by the geometry of parameter optimization~\citep{bernstein2024oldoptimizer} or by the amplification of weak singular directions~\citep{jordan2024muon}, whereas our reason comes from what a generator tolerates in its noise. Applying the same operator to the update or to the latent then shows how much the location matters, since flattening the spectrum of the update raises the reward far more (Figure~\ref{fig:filter-location}).

Our contributions are as follows.
\begin{itemize}
\item \textbf{What generators tolerate in noise.} On four generators, we show that Gaussianity is not required, whereas a harmful arrangement of the same values can break samples, as can a shifted mean or extreme token energies (Section~\ref{sec:admissible}). A first-layer analysis explains part of this tolerance.
\item \textbf{Filter the update, not the latent.} A statistic that cannot certify a latent can still filter its updates. Following actual optimization runs, we show that patterns enter through the updates and accumulate, and that filtering each update outperforms correcting the latent afterwards, in both the SV and the Fourier representation (Section~\ref{sec:filters}, Appendix~\ref{app:prior-A3}).
\item \textbf{A reason to orthogonalize.} The simplest such filter is Muon. As a drop-in replacement for momentum SGD or Adam, NoiseMuon improves the trade-off between target and held-out rewards against six prior methods across four text-to-image generators and two rewards, at under $1.5\%$ extra time on FLUX.1 (Section~\ref{sec:tests}). A variant that combines Fourier and SV processing performs better still.
\end{itemize}

\section{When Higher Rewards Break Samples}
\label{sec:noise-optimization}

Raising a reward by changing the initial latent can move it to where the generator no longer produces good samples. Diffusion and flow models learn to transport Gaussian noise into the data distribution~\citep{ho2020ddpm,lipman2023flowmatching}. Let $\mathbb F$ be the data space and $\vz\in\mathbb R^L$ the initial latent, or simply the latent. The pretrained generator $\mathcal M:\mathbb R^L\to\mathbb F$ includes the fixed input packing that places the vector's entries in its native layout, and a reward model $r:\mathbb F\to\mathbb R$ scores the generated sample. For a fixed prompt, reward-guided noise optimization ideally solves
\begin{equation}
 \max_{\vz\in\mathcal A_{\mathcal M}}
 r\bigl(\mathcal M(\vz)\bigr),
 \label{eq:noise-objective}
\end{equation}
where $\mathcal A_{\mathcal M}$ is the set of latents that the pretrained generator maps to high-quality outputs. This set may differ between prompts, and it is not known explicitly. Noise optimization methods iteratively update $\vz$ along reward gradients while keeping the generator fixed, which gives test-time control without retraining~\citep{wallace2023doodl,benhamu2024dflow}.

\begin{figure}[t]
\centering
\begingroup
\setlength{\tabcolsep}{0pt}
\setlength{\fboxsep}{0pt}
\setlength{\fboxrule}{0.25pt}
\setlength{\arrayrulewidth}{0.4pt}
\renewcommand{\arraystretch}{0.82}
\edef\rhpanelwidth{\the\dimexpr(\linewidth-6.4pt)/4\relax}
\edef\rhpairwidth{\the\dimexpr\rhpanelwidth*2+1.5pt\relax}
\newcommand{\rhimg}[1]{\fbox{\includegraphics[width=\dimexpr\rhpanelwidth-2\fboxrule\relax]{#1}}}
\newcommand{\rhpair}[2]{%
  \begin{tabular}{@{}>{\centering\arraybackslash}m{\rhpanelwidth}@{\hspace{1.5pt}}%
    >{\centering\arraybackslash}m{\rhpanelwidth}@{}}
    \footnotesize Latent & \footnotesize Image\\[0.5pt]
    \rhimg{#1} & \rhimg{#2}
  \end{tabular}}
\newsavebox{\rhgridbox}
\begin{lrbox}{\rhgridbox}
\begin{tabular}{@{}>{\centering\arraybackslash}m{\rhpairwidth}@{\hspace{3.4pt}}%
  >{\centering\arraybackslash}m{\rhpairwidth}@{}}
  \specialrule{\heavyrulewidth}{0pt}{1.5pt}
  \footnotesize Step 0\enspace$\cdot$\enspace Score \textbf{5.52} &
  \footnotesize Step 100\enspace$\cdot$\enspace Score \textbf{13.67}\\[0.5pt]
  \hline\noalign{\vskip1pt}
  \rhpair{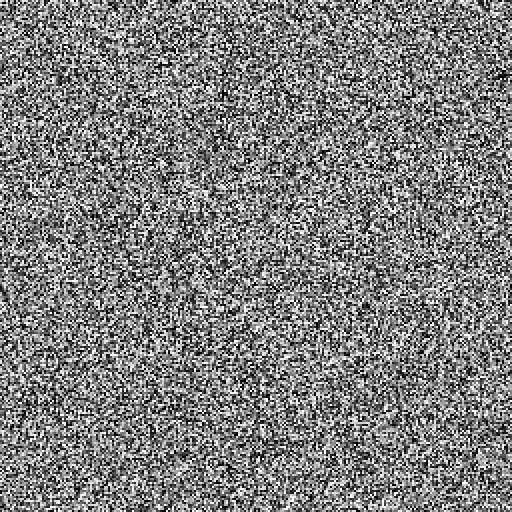}%
    {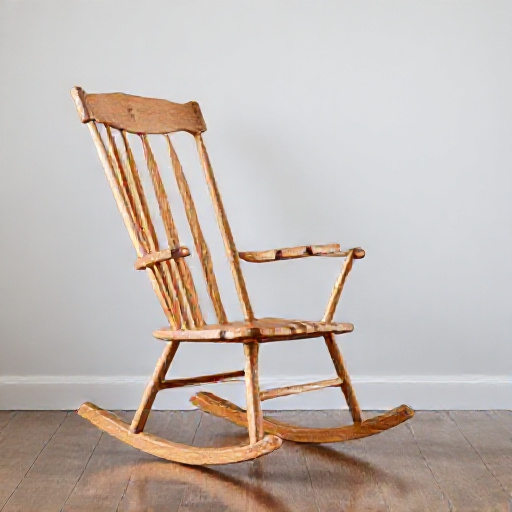} &
  \rhpair{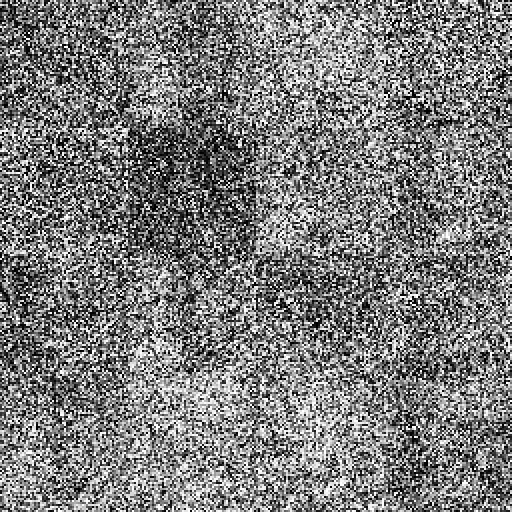}%
    {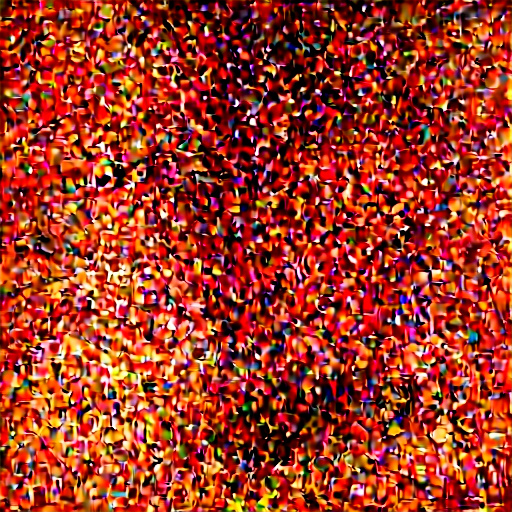}\\[-1.5pt]
  \specialrule{\heavyrulewidth}{0pt}{0pt}
\end{tabular}%
\end{lrbox}
\begin{ntfullwidth}{F02-1}
\rlap{\hspace{\dimexpr\wd\rhgridbox/2-0.2pt\relax}%
  \raisebox{-\dp\rhgridbox}{\color{NTMuted}%
    \rule{0.4pt}{\dimexpr\ht\rhgridbox+\dp\rhgridbox\relax}}}%
\usebox{\rhgridbox}%
\end{ntfullwidth}
\endgroup
\captionsetup{skip=2pt}
\caption{\textbf{Raising a reward can break the image.} Optimizing the initial latent for
``a wooden rocking chair'' raises the aesthetic score from $5.52$ to $13.67$ as the chair disappears.}
\label{fig:reward-hacking}
\vspace{-0.5\textfloatsep}
\end{figure}

When this constraint is ignored, reward ascent can leave $\mathcal A_{\mathcal M}$. In Figure~\ref{fig:reward-hacking}, the target score keeps rising after the chair has disappeared. Because generators are trained on Gaussian noise, existing methods approximate $\mathcal A_{\mathcal M}$ with Gaussian statistics. ReNO regularizes the latent norm~\citep{eyring2024reno}, MPGR and What Is Noise control higher-order or spatial statistics~\citep{mpgr,chang2026noiseentropy}, and GPER combines reward-gradient preconditioning with projection of the latent~\citep{gper}. Whatever statistic is used, it can act at one of two places.

\paragraph{Correcting the latent versus filtering the update.}
Let $\vm$ denote raw momentum accumulated from reward gradients and $h$ the step coefficient. Correcting the latent and filtering the update, respectively, give
\begin{align}
 \vz&\leftarrow\Pi\!\left(\vz+h\vm\right),\label{eq:latent-intervention}\\
 \vz&\leftarrow\vz+h\Phi(\vm).
 \label{eq:update-intervention}
\end{align}
Here $\Pi$ \emph{corrects the latent} after a proposed step, whereas $\Phi$ \emph{filters the update} by processing the momentum before it is added. We use \emph{momentum} for the unfiltered vector and \emph{update} for the vector actually added, up to step scaling. A method may combine both, as GPER does. The same statistic can therefore serve either as a constraint on the latent or as a filter on what enters it. Section~\ref{sec:admissible} asks what the generator tolerates and what breaks it, and Section~\ref{sec:filters} compares the two places to act.

\section{Generators Do Not Need Gaussian Noise}
\label{sec:admissible}
\label{sec:inherited-picture}

\begin{figure*}[t]
\centering
\begingroup
\setlength{\tabcolsep}{0.5pt}
\setlength{\fboxsep}{0pt}
\setlength{\fboxrule}{0.25pt}
\setlength{\arrayrulewidth}{0.4pt}
\renewcommand{\arraystretch}{0}
\edef\arrpanelwidth{\the\dimexpr0.118\linewidth\relax}
\newcommand{\arrrow}[1]{\raisebox{\dimexpr(\arrpanelwidth-\height+\depth)/2-\fboxrule\relax}{\rotatebox[origin=c]{90}{\scriptsize #1}}}
\newcommand{\arrimg}[1]{\fbox{\includegraphics[width=\dimexpr\arrpanelwidth-2\fboxrule\relax]{#1}}}
\begin{ntfullwidth}{F05-1}
\begin{tabular}{@{}c@{\hspace{2pt}}
  *{2}{c}@{\hspace{2pt}}
  *{2}{c}@{\hspace{2pt}}
  *{2}{c}@{\hspace{2pt}}
  *{2}{c}@{}}
& \footnotesize Latent & \footnotesize Image
& \footnotesize Latent & \footnotesize Image
& \footnotesize Latent & \footnotesize Image
& \footnotesize Latent & \footnotesize Image \\[3pt]
\arrrow{Original} &
\arrimg{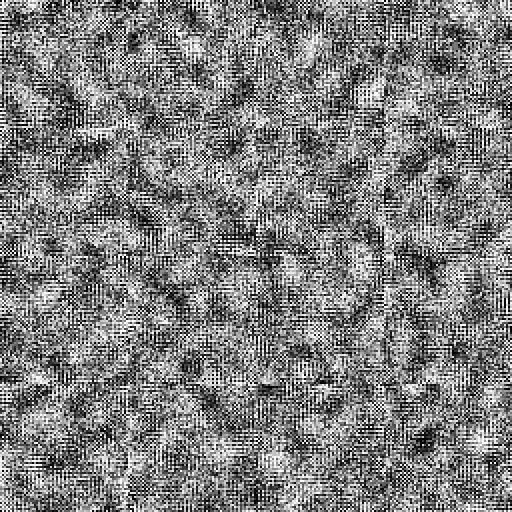} &
\arrimg{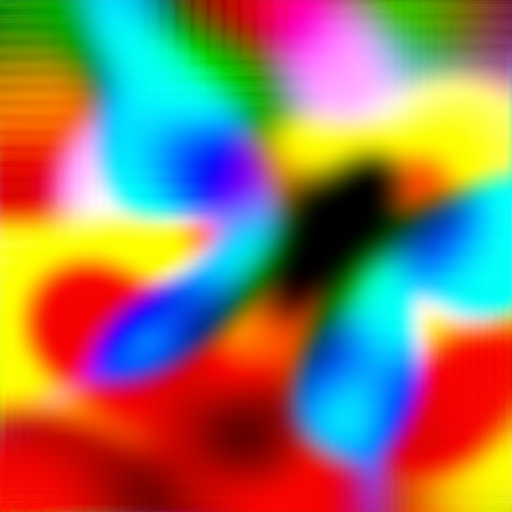} &
\arrimg{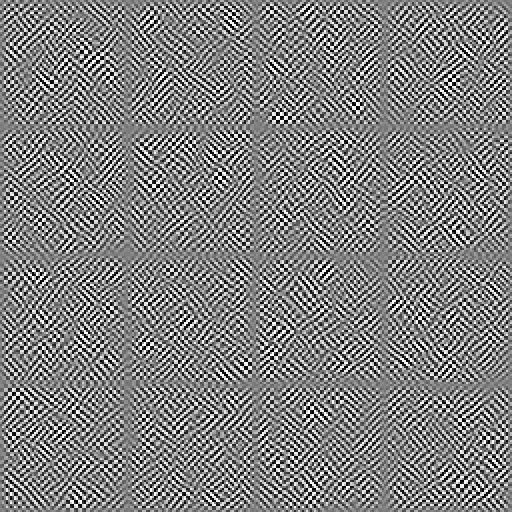} &
\arrimg{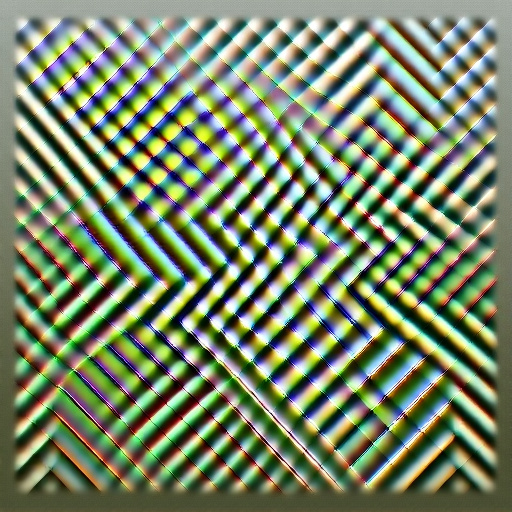} &
\arrimg{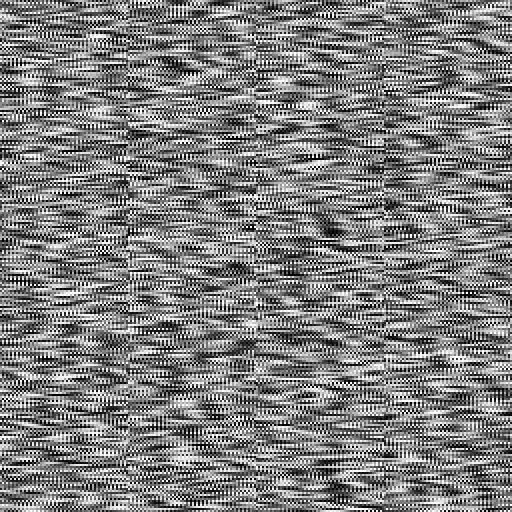} &
\arrimg{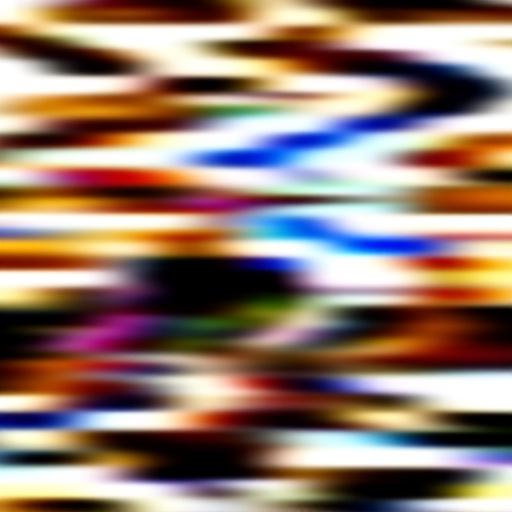} &
\arrimg{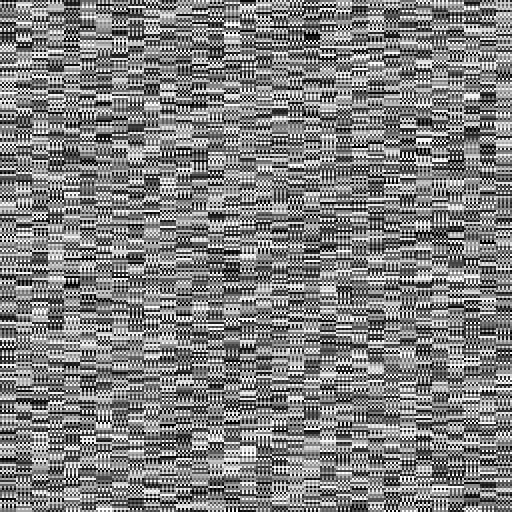} &
\arrimg{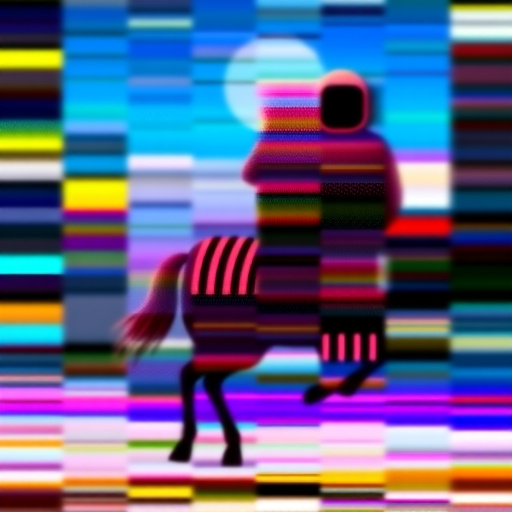} \\[\dimexpr1pt+\fboxrule\relax]
\arrrow{Row-Permuted} &
\arrimg{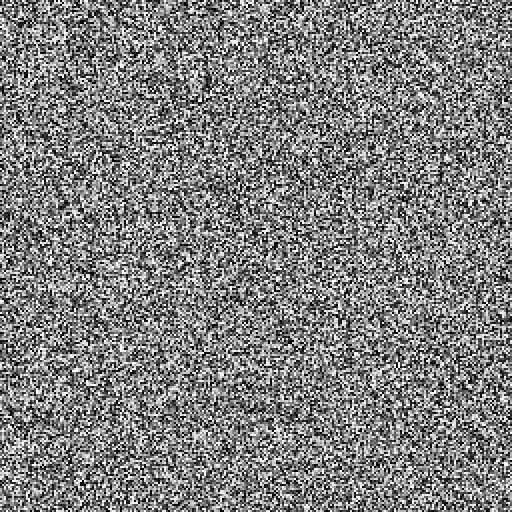} &
\arrimg{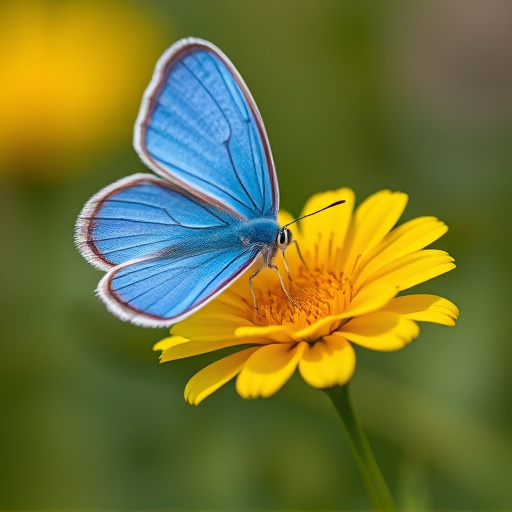} &
\arrimg{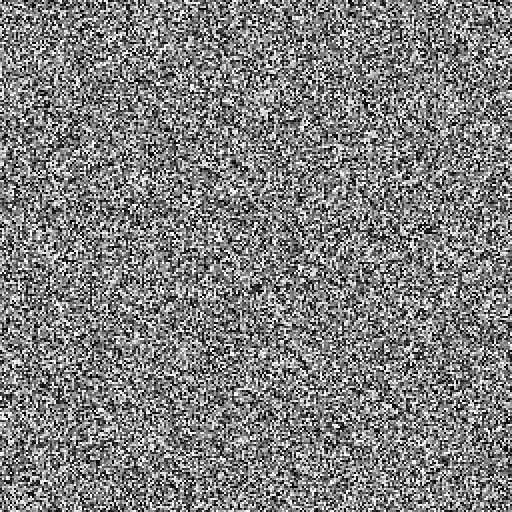} &
\arrimg{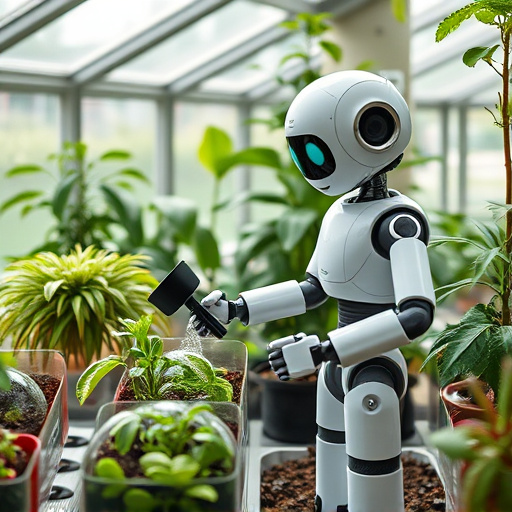} &
\arrimg{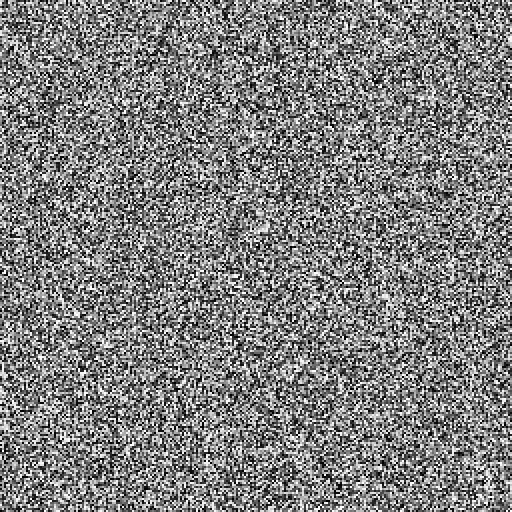} &
\arrimg{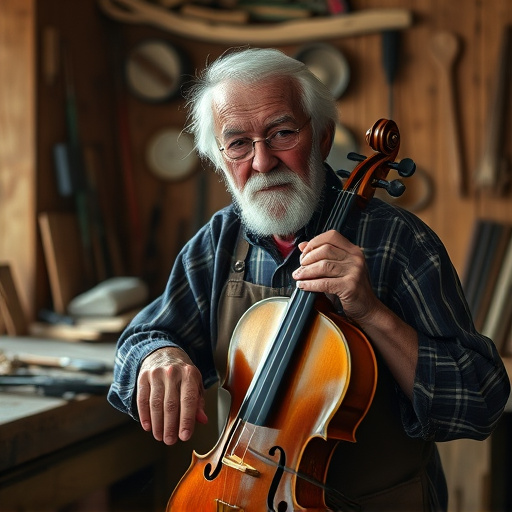} &
\arrimg{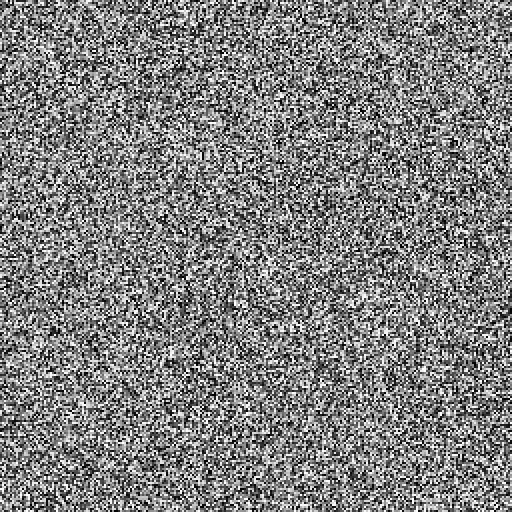} &
\arrimg{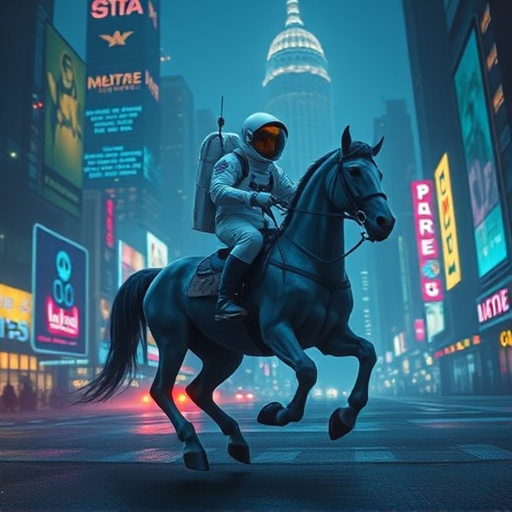} \\[\dimexpr1pt+\fboxrule\relax]
\end{tabular}%
\end{ntfullwidth}
\endgroup
\caption{\textbf{Where the values sit decides whether the image survives.}
Each image is generated from the latent to its left using FLUX.1-schnell.
Shuffling the token rows turns each top latent into the one below it
while keeping every token's values and norm.}
\label{fig:arrangement}
\vspace{-0.5\dbltextfloatsep}
\end{figure*}

\suppressfloats[t]
\begin{table}[t]
\centering
\newcommand{\srcshape}[1]{\raisebox{-1.9pt}{\includegraphics[width=50pt]{tables/t01_source_marginals/assets/#1.pdf}}}
\caption{\textbf{Noise of very different shapes generates as well as Gaussian noise; lognormal noise and a small mean shift do not.} Distribution of the latent entries (dashed: standard normal density) and change in PickScore from Gaussian noise.
Shading marks violations of the moment (M), token-energy (E), or tail (T)
condition (Section~\ref{sec:embedding}; Appendix~\ref{app:source-class}).
F.1, Z, F.2, Q: FLUX.1-schnell, Z-Image-Turbo, FLUX.2-klein, Qwen-Image-2.1-Turbo.
Details: Appendix~\ref{app:source-evaluation-protocol}.}
\label{tab:marginals}
\scriptsize
\setlength{\tabcolsep}{1.5pt}
\setbox\strutbox\hbox{\vrule height7.5pt depth2.3pt width0pt}
\begin{ntfullwidth}{T01-1}
\begin{tabular*}{\linewidth}{@{\extracolsep{\fill}}lc@{\hspace{3pt}}|@{\hspace{2pt}}rrrr@{}}
\toprule
\multirow{2}{*}{\footnotesize Noise} & \multicolumn{1}{c@{\hspace{3pt}}}{\multirow{2}{*}{\footnotesize Distribution}} & \multicolumn{4}{c}{\footnotesize $\Delta$Pick\,$\uparrow$} \\
\cmidrule(l){3-6}
 & \multicolumn{1}{c@{\hspace{3pt}}}{} & \multicolumn{1}{c}{\footnotesize F.1} & \multicolumn{1}{c}{\footnotesize Z} & \multicolumn{1}{c}{\footnotesize F.2}  & \multicolumn{1}{c}{\footnotesize Q} \\
\midrule
$\mathcal{N}(0,1)$ & \srcshape{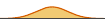} & $0.00$ & $0.00$ & $0.00$  & $+0.00$ \\
Rademacher & \srcshape{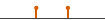} & $+0.01$ & $+0.01$ & $+0.01$ & $+0.01$ \\
Two-point, $p=1/3$ & \srcshape{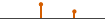} & $+0.01$ & $+0.02$ & $-0.02$ & $+0.01$ \\
Two-point, $p=1/4$ & \srcshape{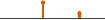} & $+0.01$ & $+0.01$ & $-0.01$ & $+0.01$ \\
Four-point & \srcshape{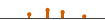} & $+0.02$ & $+0.01$ & $+0.02$ & $-0.01$ \\
Uniform & \srcshape{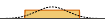} & $+0.00$ & $+0.02$ & $+0.02$ & $+0.01$ \\
Arcsine & \srcshape{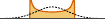} & $-0.01$ & $+0.00$ & $+0.01$ & $+0.00$ \\
Wave & \srcshape{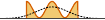} & $+0.00$ & $+0.01$ & $+0.01$ & $+0.01$ \\
Skewed bumps & \srcshape{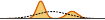} & $-0.00$ & $+0.02$ & $-0.00$ & $-0.01$ \\
Wedge & \srcshape{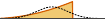} & $+0.02$ & $+0.01$ & $+0.00$ & $+0.00$ \\
\midrule
\rowcolor{black!8}\multicolumn{6}{@{}l}{\itshape Outside the class} \\
\rowcolor{black!8} \ntrowbackground{black!8} $-\Gamma(4)$\,\emph{(T,E)} & \srcshape{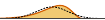} & $+0.01$ & $-0.02$ & $+0.00$ & $+0.01$ \\
\rowcolor{black!8} \ntrowbackground{black!8} Lognormal\,\emph{(T,E)} & \srcshape{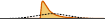} & $-2.56$ & $-3.01$ & $-0.91$ & $-1.01$ \\
\rowcolor{black!8} \ntrowbackground{black!8} $\mathcal{N}(0.2,1)$\,\emph{(M,T,E)} & \srcshape{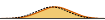} & $-6.86$ & $-5.45$ & $-7.52$ & $-7.59$ \\
\bottomrule
\end{tabular*}%
\end{ntfullwidth}
\vspace{-0.5\textfloatsep}
\end{table}

\begin{table}[t]
\centering
\caption{\textbf{Coherent arrangements break generation; permuting the same tokens restores it.} Changing arrangement at fixed token vectors. Metrics follow
Table~\ref{tab:marginals}; full details are in
Table~\ref{tab:arrangement-response}.}
\label{tab:arrangement}
\footnotesize
\setlength{\tabcolsep}{2pt}
\begin{ntfullwidth}{T02-1}
\begin{tabular*}{\linewidth}{@{\extracolsep{\fill}}l@{\hskip 4pt}c@{\hskip 4pt}rrrr@{}}
\toprule
\multirow{2}{*}{\makecell{Construc-\\tion}} &
\multirow{2}{*}{\makecell{Arrange-\\ment}} &
\multicolumn{4}{c}{$\Delta$Pick$\uparrow$} \\
\cmidrule(l){3-6}
& & \multicolumn{1}{c}{F.1}
  & \multicolumn{1}{c}{Z}
  & \multicolumn{1}{c}{F.2}  & \multicolumn{1}{c}{Q} \\
\midrule
\multirow{2}{*}{Low-DCT} & Coherent & $-9.05$ & $-9.12$ & $-8.75$ & $-8.66$ \\
 & Permuted & $-0.00$ & $-0.21$ & $-0.01$ & $+0.02$ \\
\multirow{2}{*}{Hadamard} & Coherent & $-7.98$ & $-7.64$ & $-8.93$ & $-7.65$ \\
 & Permuted & $+0.02$ & $-0.00$ & $+0.01$ & $+0.04$ \\
\bottomrule
\end{tabular*}%
\end{ntfullwidth}
\vspace{-0.5\textfloatsep}
\end{table}

As in MPGR~\citep{mpgr}, we vary two properties of noise separately. We can change which values a latent contains, or keep every value and change only where it sits. Generators tolerate large changes of the first kind (Section~\ref{sec:embedding}). The second kind is where the danger lies, since the same values can form a harmful pattern that breaks the image (Section~\ref{sec:arrangement}). And no statistic that we know of certifies that a latent is free of such patterns (Section~\ref{sec:singular-universality}).

\subsection{Many Very Different Noises Work}
\label{sec:embedding}
\label{sec:what-required}

The shape of the noise distribution matters little. Consider drawing every entry of the latent from just two values,
\begin{equation}
 \Pr\left(\xi=-\frac{1}{\sqrt{3}}\right)=\frac{3}{4},\quad
 \Pr\left(\xi=\sqrt{3}\right)=\frac{1}{4}.
 \label{eq:two-point-law}
\end{equation}
This asymmetric noise has zero mean and unit variance. With randomly placed entries it produces realistic images across all four frozen generators, as illustrated in Figure~\ref{fig:two-point-three-models}. Which other entry distributions share this tolerance?

In the native layout, the $L=Nd$ latent entries form a token matrix $\mX\in\mathbb R^{N\times d}$ of $N$ tokens with $d$ features each. We place entries drawn from a distribution $F$ at random and require, for $\xi\sim F$, the \emph{moment condition}
{\renewcommand{\theHequation}{main-M}%
\begin{equation}
 \mathbb E[\xi]=0,\qquad \mathbb E[\xi^2]=1.
 \tag{M}\label{eq:source-conditions}
\end{equation}}
The main condition, (M), matches the mean and variance of Gaussian noise. Two further conditions exclude rare extremes. The \emph{token-energy condition} (E) limits how often a token is unusually strong or weak, and the \emph{tail condition} (T) limits how often an entry is unusually large (Appendix~\ref{app:source-class}). Neither implies the other (Appendix~\ref{app:tail}). Together, the three conditions leave the shape of the distribution largely free.

As reported in Table~\ref{tab:marginals}, eight further distributions generate with quality close to Gaussian noise. We measure quality by PickScore~\citep{pickscore2023}, a learned predictor of human preference for an image given its prompt. In the full comparison (Appendix~\ref{app:shapes-full}), every distribution that satisfies (M), (E), and (T) does so on all four generators. Several distributions outside this class also work, so the conditions are not necessary. Two-valued noise also keeps the diversity of the outputs, and the images of a prompt differ from each other about as much as with Gaussian noise (Appendix~\ref{app:source-diversity}). The conditions do rule out noise that fails. A small shift of the mean spoils most images on FLUX.1 (Appendix~\ref{app:moment-controls}), and so does setting a random $30\%$ of the tokens to zero (Appendix~\ref{app:token-interventions}).

\begin{figure}[t]
\centering
\begingroup
\setlength{\tabcolsep}{0pt}
\newlength{\embeddingpairwidth}
\setlength{\embeddingpairwidth}{\dimexpr\linewidth-2pt\relax}
\begin{ntfullwidth}{F04-1}
\begin{tabular}{@{}c@{\hspace{2pt}}c@{}}
\includegraphics[width=0.43\embeddingpairwidth]{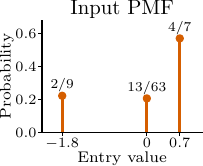} &
\includegraphics[width=0.57\embeddingpairwidth]{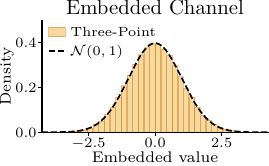}
\end{tabular}%
\end{ntfullwidth}
\endgroup
\captionsetup{skip=2pt}
\caption{\textbf{After the first layer, even three-valued noise looks Gaussian.} Distribution of a randomly selected first-layer channel of FLUX.1-schnell for asymmetric three-point noise.}
\label{fig:embedding-distribution}
\vspace{-0.5\textfloatsep}
\end{figure}

Why does the generator tolerate such different noise? Its first layer maps each input token $\rvx\in\mathbb R^d$ to $\rvy=\mW^\top\rvx+\vb$, with frozen $\mW$ and $\vb$, so each feature is a weighted sum of many entries. When the entries are independent and satisfy (M), the mean and covariance of these features are exactly those obtained from Gaussian noise (Appendix~\ref{app:proof-exact-moments}, Proposition~\ref{prop:embedding-second-order}). Because a feature mixes many independent entries, its distribution also moves toward a Gaussian~\citep{lindeberg1922}, as Figure~\ref{fig:embedding-distribution} shows for one channel and a three-valued noise. On all four generators, the two-valued noise is more than a hundred times closer to a Gaussian after the first layer than before it, in the median channel (Appendix~\ref{app:embedding-evidence}). This explains part of the observed tolerance.

\begin{figure*}[t]
\centering
\begingroup
\setlength{\tabcolsep}{0pt}
\newlength{\spectraunit}
\setlength{\spectraunit}{\dimexpr(\linewidth-2pt)/13\relax}
\newcommand{\spectrahead}[2]{\parbox[c]{#1}{\centering\small #2}}
\begin{ntfullwidth}{F06-1}
\begin{tabular}{@{}c@{\hspace{1pt}}c@{\hspace{1pt}}c@{}}
\spectrahead{3\spectraunit}{Singular Spectra} &
\spectrahead{5\spectraunit}{(a) Non-Gaussian law, random arr.} &
\spectrahead{5\spectraunit}{\textcolor[HTML]{D55E00}{(b) Gaussian law, coherent arr.}} \\[0.3mm]
\includegraphics[width=3\spectraunit]{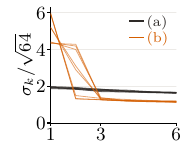} &
\includegraphics[width=5\spectraunit]{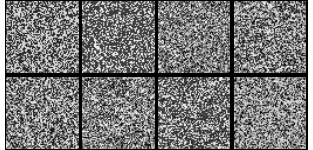} &
\includegraphics[width=5\spectraunit]{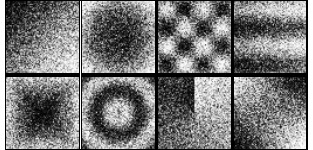}
\end{tabular}%
\end{ntfullwidth}
\endgroup
\captionsetup{skip=0pt}
\caption{\textbf{Singular spectra vary little across noise distributions but change with coherent arrangement.}
(a) Eight noise distributions randomly placed (black).
(b) Eight coherent arrangements of the same Gaussian-shaped values (orange).
Curves: six leading singular values of $64\times64$ matrices, divided by $\sqrt{64}$.}
\label{fig:singular-spectra}
\vspace{-0.5\dbltextfloatsep}
\end{figure*}

\subsection{The Same Values Can Form a Harmful Pattern}
\label{sec:arrangement}

Where the values sit matters more than how they are distributed. Moving the same token vectors to other positions can destroy a sample, and shuffling them back restores it, as illustrated in Figure~\ref{fig:arrangement}. Every value and every token's norm stay the same in this control. What breaks the image is the pattern that the values form across positions.

To measure this, we build latents with a coherent pattern across the token grid and pair each one with a random permutation of its token rows, keeping the generator's positional assignments fixed. Table~\ref{tab:arrangement} reports smooth waves (low-DCT) and block patterns (Hadamard). Both score below every distribution in Table~\ref{tab:marginals} on all four generators, whereas permuting the same tokens restores almost the full quality of Gaussian noise.

Harmful patterns need not be designed. When every token of Gaussian noise appears twice, quality drops if the two copies sit next to each other and holds if they are scattered. A coherent pattern is also harmful when it is only mixed into Gaussian noise, and more so as its share grows (Appendix~\ref{app:arrangement-controls}). Even a latent made entirely of Gaussian values can thus fail because of its arrangement. A useful diagnostic should therefore tolerate broad changes in the distribution while detecting harmful patterns in the arrangement.

\begin{figure}[t]
\centering\begingroup
\setlength{\tabcolsep}{0pt}\setlength{\fboxsep}{0pt}\setlength{\fboxrule}{.3pt}
\newlength{\svdiagnosticunit}
\newlength{\svdiagnosticfirstwidth}
\newlength{\svdiagnosticpanelwidth}
\setlength{\svdiagnosticunit}{\dimexpr(\linewidth-4pt)/30\relax}
\setlength{\svdiagnosticfirstwidth}{13\svdiagnosticunit}
\setlength{\svdiagnosticpanelwidth}{8.5\svdiagnosticunit}
\newcommand{\svdiagnosticimage}[1]{\fbox{\includegraphics[width=\dimexpr\svdiagnosticpanelwidth-2\fboxrule\relax]{#1}}}
\newcommand{\svdiagnosticcell}[3]{\vtop{\offinterlineskip
\hbox to #1{\hfil\strut #2\hfil}\kern1pt
\hbox to #1{\hfil #3\hfil}}}
\begin{tabular}{@{}c@{\hspace{2pt}}c@{\hspace{2pt}}c@{}}
\svdiagnosticcell{\svdiagnosticfirstwidth}{\small\textcolor[HTML]{2E2A28}{Input Vector}}{\svdiagnosticimage{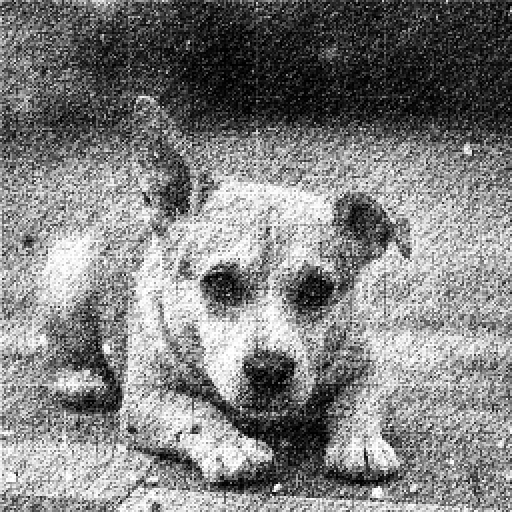}} &
\svdiagnosticcell{\svdiagnosticpanelwidth}{\small\textcolor[HTML]{0057B8}{SV Clipping}}{\svdiagnosticimage{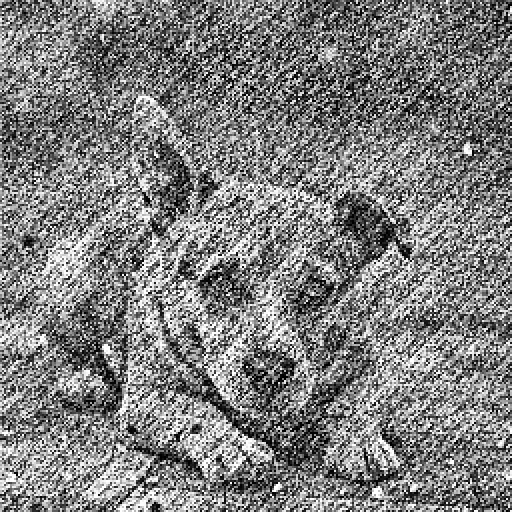}} &
\svdiagnosticcell{\svdiagnosticpanelwidth}{\small\textcolor[HTML]{B22222}{SV Flattening}}{\svdiagnosticimage{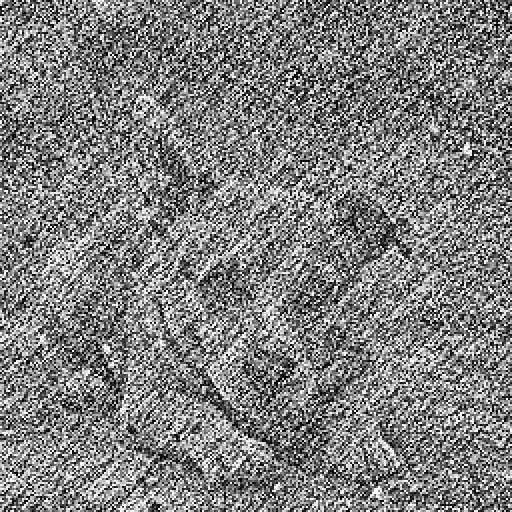}} \\\noalign{\vskip2.4pt}
\svdiagnosticcell{\svdiagnosticfirstwidth}{\small Singular Spectra}{\includegraphics[width=\svdiagnosticfirstwidth]{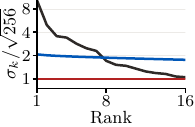}} &
\svdiagnosticcell{\svdiagnosticpanelwidth}{\small $\downarrow$ Generation}{\svdiagnosticimage{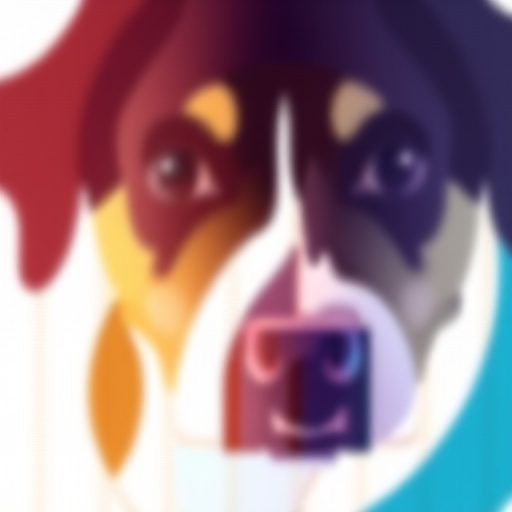}} &
\svdiagnosticcell{\svdiagnosticpanelwidth}{\small $\downarrow$ Generation}{\svdiagnosticimage{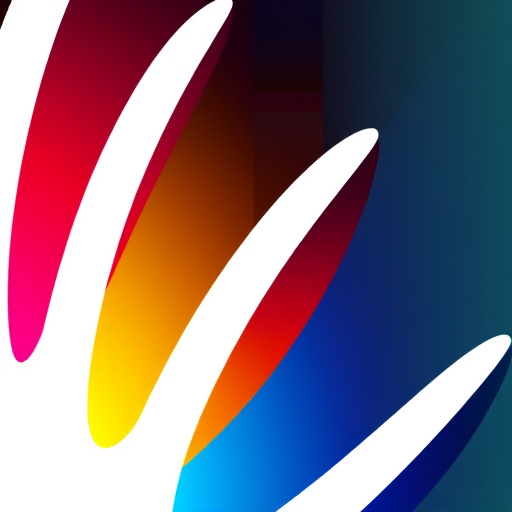}}
\end{tabular}\endgroup
\captionsetup{skip=6pt}
\caption{\textbf{Clipping or flattening the spectrum of the latent does not ensure a realistic image.} Each bottom image is generated from the latent directly above it using the prompt ``dog''.}
\label{fig:sv-diagnostic-blindspot}
\vspace{-0.5\textfloatsep}
\end{figure}

\subsection{Singular Values Flag Patterns but Cannot Certify a Latent}
\label{sec:singular-universality}
\label{sec:diagnostic-blindspots}

Singular values (SVs) come close to such a diagnostic. As shown in Figure~\ref{fig:singular-spectra}, randomly placing values from eight working distributions at $64\times64$ gives similar leading spectra, whereas eight coherent arrangements of the same Gaussian-shaped values deviate strongly. SVs thus reveal patterns in the arrangement while tolerating large changes in the distribution. Random-matrix theory explains the tolerance, since independent, standardized entries from many distributions share a limiting spectral law~\citep{marchenko1967distribution} (Appendix~\ref{app:spectral-forward}).

The spectrum depends on how the $L$ entries of a latent are arranged into a matrix. A matrix has only as many singular values as its shorter side is long, so the native $1024\times64$ token layout of FLUX.1 gives $64$ of them, while a square $256\times256$ layout of the same entries gives $256$. To describe a latent with as many singular values as possible, we reshape it into a near-square matrix $\mZ\in\mathbb R^{m\times n}$ with $mn=L$ and use this form from here on.

\begin{figure}[t]
\centering\begingroup\setlength{\tabcolsep}{0pt}\setlength{\fboxsep}{0pt}\setlength{\fboxrule}{.3pt}
\newlength{\momentumpanelwidth}
\setlength{\momentumpanelwidth}{\dimexpr(\linewidth-4pt)/3\relax}
\begin{tabular}{@{}>{\centering\arraybackslash}m{\momentumpanelwidth}@{\hspace{2pt}}>{\centering\arraybackslash}m{\momentumpanelwidth}@{\hspace{2pt}}>{\centering\arraybackslash}m{\momentumpanelwidth}@{}}
\small \shortstack{\textcolor[HTML]{2E2A28}{Momentum}\\{\scriptsize Top-10: 77.8\%}} &
\small \shortstack{\textcolor[HTML]{0057B8}{SV Clipping}\\{\scriptsize Top-10: 14.6\%}} &
\small \shortstack{\textcolor[HTML]{B22222}{SV Flattening}\\{\scriptsize Top-10: 3.9\%}} \\[2pt]
\fbox{\includegraphics[width=\dimexpr\linewidth-2\fboxrule\relax]{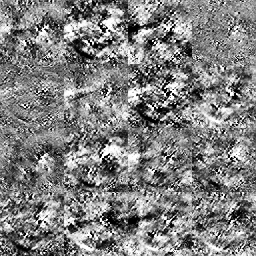}} &
\fbox{\includegraphics[width=\dimexpr\linewidth-2\fboxrule\relax]{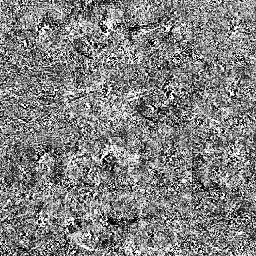}} &
\fbox{\includegraphics[width=\dimexpr\linewidth-2\fboxrule\relax]{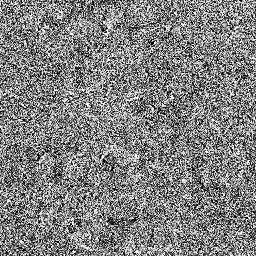}}
\end{tabular}\endgroup
\captionsetup{skip=2pt}
\caption{\textbf{Clipping or flattening the update's singular values weakens its visible patterns.} At fixed RMS, both make the momentum look more random; top-ten SV energy shares quantify the reduction.}
\label{fig:momentum-sv-flattening}
\vspace{-0.5\textfloatsep}
\end{figure}

\begin{figure*}[t]
\centering
\begin{minipage}{\linewidth}\centering
\begingroup
\setlength{\tabcolsep}{0pt}
\setlength{\fboxsep}{0pt}
\setlength{\fboxrule}{.3pt}
\footnotesize
\setlength{\aboverulesep}{2pt}
\setlength{\belowrulesep}{2pt}
\def\compactGap{1pt}
\newlength{\compactPanelWidth}
\setlength{\compactPanelWidth}{\dimexpr(\linewidth-61pt)/11\relax}
\newcommand{\compactCell}[3]{\raisebox{\dimexpr-.5\height+.5\depth+.5ex\relax}{\fbox{\includegraphics[width=\dimexpr\compactPanelWidth-2\fboxrule\relax]{figures/f33_actual_update_trajectories/assets/boathouse_20644/#1_#2_#3}}}}
\newcommand{\compactSteps}[2]{\compactCell{#1}{002}{#2} & \compactCell{#1}{005}{#2} & \compactCell{#1}{010}{#2} & \compactCell{#1}{020}{#2} & \compactCell{#1}{050}{#2}}
\newcommand{\compactRow}[3]{\scriptsize\raisebox{\dimexpr-.5\height+.5\depth+.5ex\relax}{\shortstack[l]{#1}} & #3 & \compactSteps{sgdm}{#2} & \compactSteps{muon}{#2} \\}
\begin{tabular}{@{}l@{\hspace{3pt}}c@{\hspace{4pt}}*{4}{c@{\hspace{\compactGap}}}c@{\hspace{5pt}}*{4}{c@{\hspace{\compactGap}}}c@{}}
& \scriptsize\textbf{Start} & \multicolumn{5}{c}{\footnotesize\textbf{SGDM}\,\scriptsize(update = momentum)} & \multicolumn{5}{c}{\footnotesize\textbf{SV flattening}\,\scriptsize(update = flattened momentum)} \\
\cmidrule(l{0pt}r{4pt}){2-2}\cmidrule(l{0pt}r{5pt}){3-7}\cmidrule(l{0pt}r{0pt}){8-12}
\scriptsize Step $t$ & \scriptsize 0 & \scriptsize 2 & \scriptsize 5 & \scriptsize 10 & \scriptsize 20 & \scriptsize 50 & \scriptsize 2 & \scriptsize 5 & \scriptsize 10 & \scriptsize 20 & \scriptsize 50 \\[1pt]
\compactRow{Image\\$\mathcal M(\mX_t)$}{image}{\compactCell{sgdm}{000}{image}}
\noalign{\vskip\compactGap}
\compactRow{Latent\\$\mX_t$}{latent}{\compactCell{sgdm}{000}{latent}}
\noalign{\vskip\compactGap}
\compactRow{Update\\$\bm\Delta_t$}{incoming}{\textemdash}
\noalign{\vskip2pt}
\csname @@input\endcsname{figures/f33_actual_update_trajectories/compact_scores.tex}
\bottomrule
\end{tabular}
\endgroup

\end{minipage}
\captionsetup{skip=5pt}
\caption{\textbf{SGDM's updates carry a coherent pattern that builds up in the latent and breaks the image; SV-flattened updates do not.} Both optimize Aesthetic Score for ``a boathouse reflected in water'' from the same start (left). Each update $\bm\Delta_t$ is scaled to the step size and added to form the latent above it, from which the image is generated. The bottom rows give the changes in the target reward (Aesthetic Score) and in the held-out reward (PickScore) relative to the start.}
\label{fig:actual-trajectories}
\end{figure*}

\begin{figure}[!t]
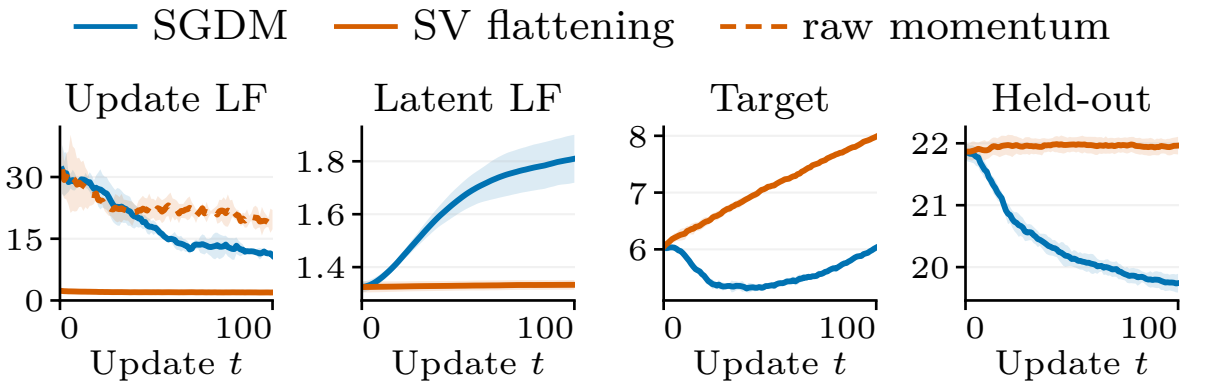

\centering
\input{figures/f34_population_trajectories/legend_compact}\par\vspace{4pt}
\input{figures/f34_population_trajectories/panels}\par
\captionsetup{skip=3pt}
\caption{\textbf{Under SGDM, low-frequency (LF) energy builds up in the latent as the held-out score falls; SV flattening prevents both.} The momentum still carries LF energy (dashed), but flattening removes most of it from the update. Target: Aesthetic Score; held-out: PickScore. LF: share of total energy (\%); shading: SD across seeds.}
\label{fig:population-trajectories}
\end{figure}

Even so, the spectrum captures only part of the arrangement. Figure~\ref{fig:sv-diagnostic-blindspot} compares a latent with its SV-clipped and SV-flattened versions, which keep its singular vectors and its scale. Clipping all singular values to their Gaussian reference intervals still produces an unrealistic image, and so does making them all equal. The native token layout has a blind spot of its own. Permuting the token rows leaves every singular value unchanged, so the spectrum cannot tell the broken images of Figure~\ref{fig:arrangement} from the restored ones (Appendix~\ref{app:row-permutation}). Gaussian-like singular values therefore do not certify that a latent will generate well.

An incomplete statistic can still be useful if we ask less of it. To certify a latent, it must detect every harmful pattern. To make a change to the latent safer, it only has to weaken the patterns that it does detect. Noise optimization allows this second use, because it starts from a draw of Gaussian noise and adds small updates. Section~\ref{sec:filters} shows that harmful patterns enter through these updates, and that weakening them there works better than correcting the latent afterwards.

\section{Filter the Update, Not the Latent}
\label{sec:filters}
\label{sec:update-interventions}

This section follows harmful patterns through an optimization run. They arrive with the updates (Section~\ref{sec:update-concentration}) and accumulate in the latent until the image breaks (Section~\ref{sec:actual-incoming-trajectories}). Correcting the latent afterwards leaves some of them behind (Section~\ref{sec:latent-compliance-quality}), while filtering each update raises the reward further and keeps the image intact (Section~\ref{sec:control-strength}). To tell whether an image is still good, we report \emph{held-out} rewards, which the optimizer never uses, next to the \emph{target} reward that it maximizes.

\subsection{Updates Carry Patterns}
\label{sec:update-concentration}

The momentum of the reward gradient carries coherent patterns that are visible to the eye (Figure~\ref{fig:momentum-sv-flattening}). In this snapshot, ten of the $256$ singular directions carry more than three quarters of the energy, and equalizing the singular values weakens the patterns. \emph{SV clipping}, which brings each ordered singular value into a Gaussian reference interval, lowers that share sharply; \emph{SV flattening}, which makes all singular values equal, lowers it further. Both keep the singular vectors and overall scale, so only the relative amplitudes change (Appendix~\ref{app:sv-strength}).

Such momentum is a poor substitute for the initial noise. Standardized and used as the entire initial latent, it scores below the paired Gaussian latent on both Aesthetic Score~\citep{laionaesthetic2022} and PickScore in every case we tested (Appendix~\ref{app:source-diagnostic}). An update, however, is added at a small scale. What happens when that addition is repeated?

\subsection{Unfiltered Patterns Accumulate}
\label{sec:actual-incoming-trajectories}

Under plain momentum SGD (SGDM), these patterns enter with every update and accumulate in the latent as the sample degrades. Every method's update is rescaled to a prescribed root-mean-square (RMS) size, its step size, so SGDM is the unfiltered control at the same update size. Figure~\ref{fig:actual-trajectories} follows two runs on FLUX.1 that optimize Aesthetic Score for the prompt ``a boathouse reflected in water'' from the same Gaussian start and with the same step size. Under SGDM, the scene has collapsed into a black-and-white silhouette by step 10, and it does not recover. When every update is flattened, the boathouse, dock, and reflection remain distinct as the sky turns pink. At step 50, the flattened run also has the larger target gain. By step 100, SGDM's target gain has overtaken it, but its held-out reward has fallen and the scene is still a silhouette (Figure~\ref{fig:actual-trajectories-full}). As in Figure~\ref{fig:reward-hacking}, the higher target reward belongs to a broken image.

\begin{figure}[t]
\centering
\begingroup
\setlength{\fboxsep}{0pt}
\setlength{\fboxrule}{.3pt}
\newlength{\svexamplegap}\setlength{\svexamplegap}{2pt}
\newlength{\svexamplelabelwidth}\setlength{\svexamplelabelwidth}{18pt}
\input{figures/f20_latent_vs_momentum_example/assets/layout}
\newlength{\svexamplewidth}
\setlength{\svexamplewidth}{\svexampleimagesize}
\newlength{\svexamplespectrumwidth}
\setlength{\svexamplespectrumwidth}{\svexamplespectrasize}
\newlength{\svexamplebottompad}
\setlength{\svexamplebottompad}{\svexamplebottompadding}
\newcommand{\svexamplehead}[2][\svexamplewidth]{\makebox[#1][c]{\scriptsize #2}}
\newcommand{\svexampleimage}[1]{\raisebox{\fboxrule}{\fbox{\includegraphics[width=\dimexpr\svexamplewidth-2\fboxrule\relax]{#1}}}}
\newcommand{\svexamplerowlabel}[2]{\vbox to \svexamplewidth{\vfil
  \hbox to \svexamplelabelwidth{\hfil\rotatebox[origin=c]{90}{\fontsize{6.8}{7.8}\selectfont\shortstack{\textbf{#1}\\Aesthetic #2}}\hfil}\vfil}}
\vbox{\offinterlineskip
\hbox{\hspace{\dimexpr\svexamplelabelwidth+\svexamplegap\relax}%
\svexamplehead{Latent}\hspace{\svexamplegap}%
\svexamplehead{Image}\hspace{\svexamplegap}%
\svexamplehead[\svexamplespectrumwidth]{Singular Spectra}}
\vskip3pt
\hbox{\svexamplerowlabel{Latent SV Clip}{10.01}\hspace{\svexamplegap}%
\svexampleimage{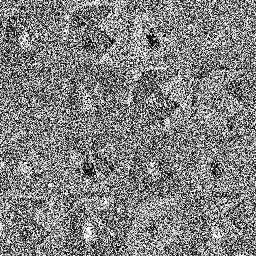}\hspace{\svexamplegap}%
\svexampleimage{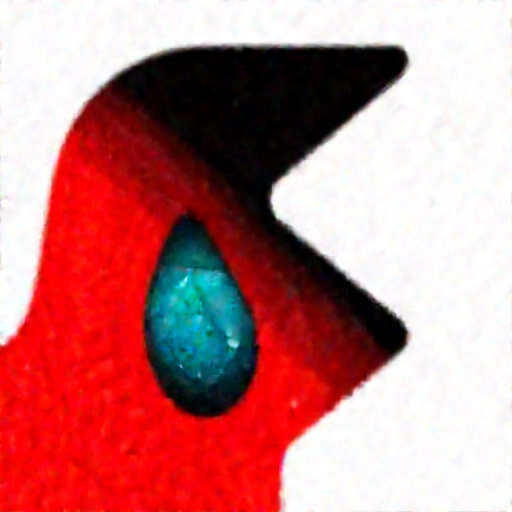}\hspace{\svexamplegap}%
\includegraphics[width=\svexamplespectrumwidth]{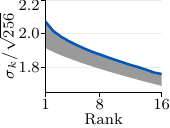}}
\vskip\svexamplegap
\hbox{\raisebox{\svexamplebottompad}{\svexamplerowlabel{Update SV Flat}{10.01}}\hspace{\svexamplegap}%
\raisebox{\svexamplebottompad}{\svexampleimage{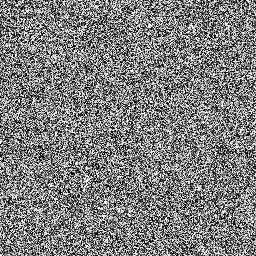}}\hspace{\svexamplegap}%
\raisebox{\svexamplebottompad}{\svexampleimage{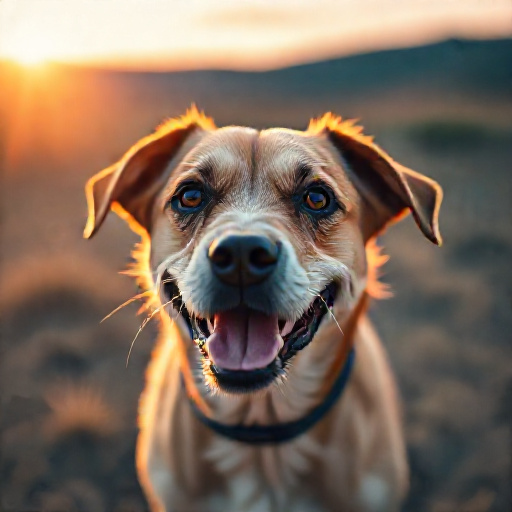}}\hspace{\svexamplegap}%
\includegraphics[width=\svexamplespectrumwidth]{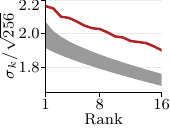}}
}
\typeout{F20 image-width=\the\svexamplewidth; spectrum-width=\the\svexamplespectrumwidth; tile-gap=\the\svexamplegap}
\endgroup
\captionsetup{skip=6pt}
\caption{\textbf{Keeping the latent inside Gaussian SV intervals does not prevent artifacts.} Optimization with SV clipping of the latent (top) versus SV flattening of the update (bottom). Gray: 99.99\% Gaussian SV intervals. Clipping meets the intervals yet leaves patterns in the latent and an artifact; flattening gives a realistic dog with weaker patterns.}
\label{fig:latent-sv-spatial-mosaic}
\vspace{-0.5\textfloatsep}
\end{figure}

Does flattening change anything beyond the singular values it equalizes by construction? We measure the share of energy in low spatial frequencies on the generator's token grid, a quantity that does not depend on the matrix used for flattening (Figure~\ref{fig:population-trajectories}). Across prompts and seeds, flattening removes most of the low-frequency energy that the momentum carries. The latent's low-frequency share then stays near its initial value, whereas under SGDM it grows. The contrast is sharper in what 100 updates add to the latent, $\vz_{100}-\vz_0$. The RMS of this net change is similar, $0.22$ under SGDM and $0.19$ under SV flattening, but low frequencies hold $13.3\%$ of its energy under SGDM and only $1.7\%$ under SV flattening, close to their share in the initial noise. The two methods thus move the latent by comparable amounts, and what differs is how much of that movement is pattern.

The scores follow the patterns. We hold out PickScore, ImageReward~\citep{imagereward2023}, and HPSv2.1~\citep{hpsv22023}, and compare the two methods over all prompts and seeds at one common step size. SV flattening raises the mean target score and ends with all three held-out means above their initial values. SGDM gains nothing on the target, and all three held-out means decline. The mean and variance of the latent stay close to those of Gaussian noise and do not explain this decline (Appendix~\ref{app:actual-trajectories}).

\subsection{Correcting the Latent Is Not Enough}
\label{sec:latent-compliance-quality}

Correcting the latent after each step does not remove these patterns. As illustrated in Figure~\ref{fig:latent-sv-spatial-mosaic}, a latent that meets the Gaussian spectral reference can still generate poorly. Clipping the latent keeps every singular value inside its Gaussian interval, yet coherent patterns remain and the image is an abstract artifact. Flattening the update leaves weaker patterns in the latent and gives a realistic dog, even though the spectrum of this latent lies outside those intervals. Both runs start from the same Gaussian latent and are compared at essentially the same target score (Appendix~\ref{app:sv-location}). The Fourier domain gives the same picture. A latent that meets the Gaussian reference in every frequency band can still give an artifact, and the same filters reach higher rewards on the update (Appendices~\ref{app:fourier-reference}--\ref{app:fourier-strength}).

A correction of the latent acts only after a pattern has entered, and a pattern that its statistic misses can stay in the latent. Filtering each update weakens the pattern before it accumulates.

\subsection{Where and How Strongly to Filter}
\label{sec:control-strength}
\label{sec:clip-to-muon}

\begin{figure}[t]
\centering
\includegraphics[width=\linewidth]{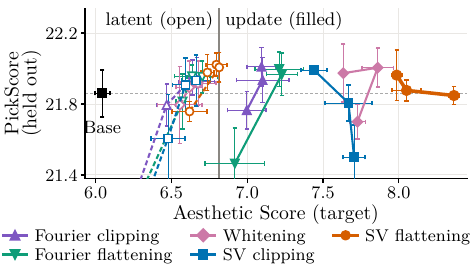}
\captionsetup{skip=3pt}
\caption{\textbf{Every filter reaches higher rewards on the update than on the latent.}
FLUX.1-schnell; upper-right is better. Lines connect step sizes; bars show SD across seeds.
Vertical line: highest mean on the latent. Table~\ref{tab:latent-momentum-full-aesthetic} reports all scores.}
\label{fig:filter-location}
\vspace{-0.5\textfloatsep}
\end{figure}

Where the filter acts matters, and flattening is stronger than clipping. Figure~\ref{fig:filter-location} applies five filters, each to the latent and to the update, over a range of step sizes. They include the Fourier band projection used by GPER~\citep{gper} and the whitening of NoiseTilt~\citep{noisetilt2026}. On the latent, the target score soon peaks, and larger steps eventually lower both the target and the held-out score. On the update, every filter goes beyond the highest of these peaks at a comparable held-out score.

On the latent, the choice of filter makes little difference. Clipping pulls the singular values toward those of Gaussian noise and flattening pushes them away, yet both end close to what SGDM reaches without any filter, far below what the same two operations reach on the update.

On the update, the operation matters as well. Flattening reaches a higher target score than clipping in both representations at a comparable held-out score, and flattening the singular values reaches the highest target score of the five filters. It raises the mean from $6.04$ to $8.36$ while the held-out score stays close to its starting value (Appendix~\ref{app:operator-protocol}). Section~\ref{sec:muon-connection} identifies this filter.

\Needspace{7\baselineskip}
\section{The Simplest Filter Is Muon}
\label{sec:muon-displacement}
\label{sec:muon-connection}

The strongest filter in Section~\ref{sec:filters}, flattening the singular values of the update, is exactly the orthogonalization that Muon~\citep{jordan2024muon} is built on. Write the singular value decomposition (SVD) of the momentum as $\mM=\mU\bm\Sigma\mV^\top$. Setting every singular value to one gives
\begin{equation}
 \polar(\mM)=\mU\mV^\top,
 \label{eq:muon-recovery}
\end{equation}
and the common amplitude is absorbed into the step size $h$. Earlier optimizers already orthogonalized gradients in this way, computing $\mU\mV^\top$ with an SVD~\citep{carlson2015spectral,tuddenham2022orthogonalising}, which is slow for the weight matrices of a large network. Muon applies the operation to the momentum and makes it fast by approximating $\mU\mV^\top$ with a few Newton--Schulz iterations. A latent is a single small matrix, so we compute $\mU\mV^\top$ exactly instead, at a negligible share of the time of an update (Appendix~\ref{app:muon-implementation}).

Algorithm~\ref{alg:muon-sgdm} gives the resulting method, which we call NoiseMuon. It differs from momentum SGD in a single line, which adds $\polar(\mM)$ instead of $\mM$, and it needs neither a Gaussianity penalty nor a projection of the latent.

\begin{figure}[H]
\centering
\refstepcounter{algorithm}\label{alg:muon-sgdm}
\begin{minipage}{\linewidth}
\hrule height .6pt\vspace{4pt}
\noindent{\small\textbf{Algorithm \thealgorithm}\quad NoiseMuon for Noise Optimization}
\vspace{4pt}\hrule height .3pt\vspace{5pt}
\small
\setlength{\parskip}{0pt}
\newlength{\muonloopindent}
\settowidth{\muonloopindent}{\textbf{For}\ }
\noindent Initialize $\mM=\vzero$\par
\noindent\textbf{For each update:}\par
\kern4pt\nointerlineskip
\hbox{\hspace{\muonloopindent}$\begin{aligned}
 \mG&\leftarrow\nabla_{\mZ}\,r(\mathcal M(\mZ))\\
 \mM&\leftarrow\beta\mM+\mG\\
 \mZ&\leftarrow\mZ+h\,\polar(\mM)
\end{aligned}$}
\kern3pt\hrule height .6pt
\end{minipage}
\vspace{-0.5\intextsep}
\end{figure}

The operation acts on a matrix, and we use the near-square form $\mZ\in\mathbb R^{m\times n}$ of Section~\ref{sec:singular-universality} for the latent, its gradient, and its momentum. It gives the largest number $\min(m,n)$ of singular directions over which an update can be spread~\citep{chang2026muse}. Only the optimizer sees this form, and the generator's input is unchanged. The shape matters in practice as well. At the step sizes reported for both in Table~\ref{tab:latent-momentum-full-aesthetic}, the near-square form gives higher means than the native token layout on the target and on all three held-out rewards.

Muon was designed to train network weights, and its usual motivation is steepest descent under the spectral norm~\citep{bernstein2024oldoptimizer}. Here the reason comes from the latent. A flat spectrum prevents a few directions from dominating what is added to the latent, so coherent patterns build up more slowly (Section~\ref{sec:update-interventions}). Among updates of the same Frobenius norm and rank, the flat one also has the smallest operator norm, which limits how far a single step can move the singular values of the latent (Appendix~\ref{app:proof-muon}).

NoiseMuon is the simplest filter of this kind, and better ones exist. Flattening singular values within Fourier blocks of the update gives higher means on the target and on all three held-out rewards at the same step sizes (Appendix~\ref{sec:combination-scope}). We use Muon because it needs no design choices beyond the matrix shape. Section~\ref{sec:reward-frontiers} compares it with prior methods.

\section{Experimental Results}
\label{sec:tests}
\label{sec:reward-frontiers}

\begin{figure*}[t]
\centering
\begingroup
\setlength{\tabcolsep}{0pt}
\newlength{\figEightPanelWidth}
\setlength{\figEightPanelWidth}{\dimexpr(\linewidth-34pt)/3\relax}
\newlength{\figEightPanelHeight}
\setlength{\figEightPanelHeight}{\dimexpr\figEightPanelWidth*4877/9000\relax}
\begin{ntfullwidth}{F08-1}
\begin{tabular}{@{}c@{\hspace{4pt}}c@{\hspace{2pt}}c@{\hspace{2pt}}c@{}}
&\multicolumn{3}{c@{}}{\includegraphics[width=\dimexpr3\figEightPanelWidth+4pt\relax]{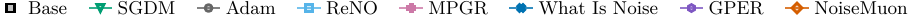}} \\
\makebox[26pt][c]{\raisebox{\dimexpr(\figEightPanelHeight-\totalheight)/2+\depth+4pt\relax}{%
  \rotatebox[origin=c]{90}{\normalsize\makecell{\textbf{Aesthetic}\\\textbf{Generation}}}}} &
\includegraphics[width=\figEightPanelWidth]{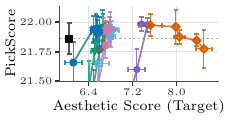} &
\includegraphics[width=\figEightPanelWidth]{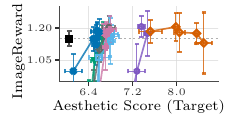} &
\includegraphics[width=\figEightPanelWidth]{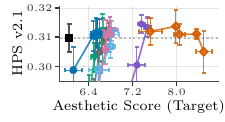} \\
\noalign{\vskip-5pt}\midrule
\makebox[26pt][c]{\raisebox{\dimexpr(\figEightPanelHeight-\totalheight)/2+\depth+4pt\relax}{%
  \rotatebox[origin=c]{90}{\normalsize\makecell{\textbf{Text-Aligned}\\\textbf{Generation}}}}} &
\includegraphics[width=\figEightPanelWidth]{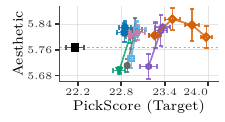} &
\includegraphics[width=\figEightPanelWidth]{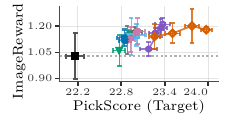} &
\includegraphics[width=\figEightPanelWidth]{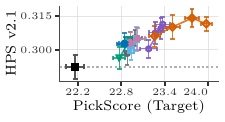}
\end{tabular}%
\end{ntfullwidth}
\endgroup
\captionsetup{skip=-1.2pt}
\caption{\textbf{NoiseMuon is at the front for both rewards.}
FLUX.1-schnell optimizing Aesthetic Score (top) or PickScore (bottom) for 100 updates.
Target reward increases to the right and held-out score upward, so upper-right points are better.
Lines connect step sizes (RMS) and error bars show SD across seeds. Tables~\ref{tab:aesthetic-points}
and~\ref{tab:pickscore-points} list all scores with the remaining settings.}
\label{fig:reward-quality}
\vspace{-0.5\dbltextfloatsep}
\end{figure*}

\begin{figure*}[t]
\centering
\small
\begingroup
\setlength{\tabcolsep}{0pt}
\setlength{\fboxsep}{0pt}
\setlength{\fboxrule}{0.25pt}
\newlength{\qualcellwidth}
\setlength{\qualcellwidth}{\dimexpr(\linewidth-12pt)/7\relax}
\newcommand{\qualimg}[1]{\fbox{\includegraphics[width=\dimexpr\qualcellwidth-2\fboxrule\relax]{#1}}}
\begin{ntfullwidth}{F09-1}
\begin{tabular}{@{}*{6}{c@{\hspace{2pt}}}c@{}}
{SGDM} &
{Adam} &
{ReNO} &
{MPGR} &
{What Is Noise} &
{GPER} &
{NoiseMuon} \\
\midrule
\multicolumn{7}{@{}l@{}}{%
  \makebox[\linewidth][l]{%
    \textbf{Aesthetic Image Generation}\hfill
    \emph{dolphin}%
  }%
} \\[2pt]
\qualimg{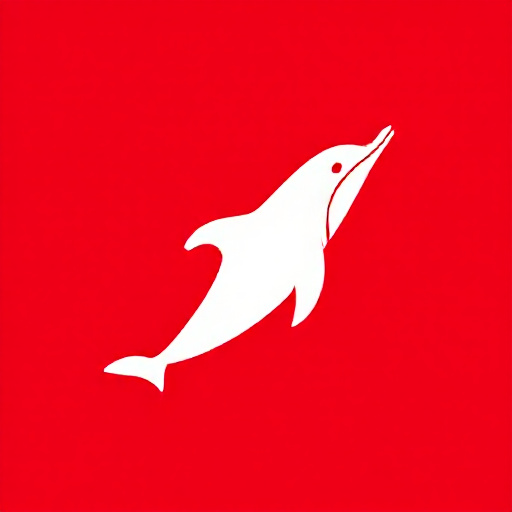} &
\qualimg{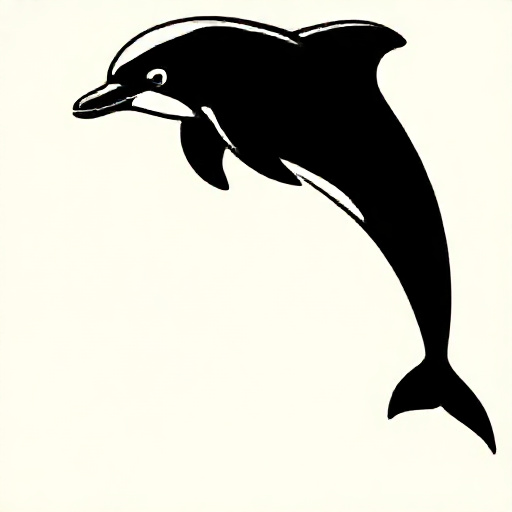} &
\qualimg{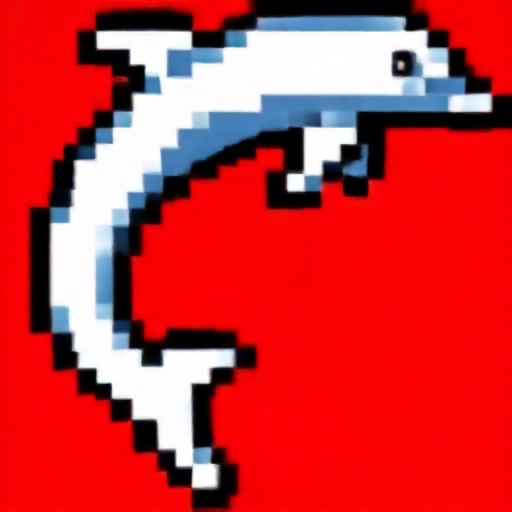} &
\qualimg{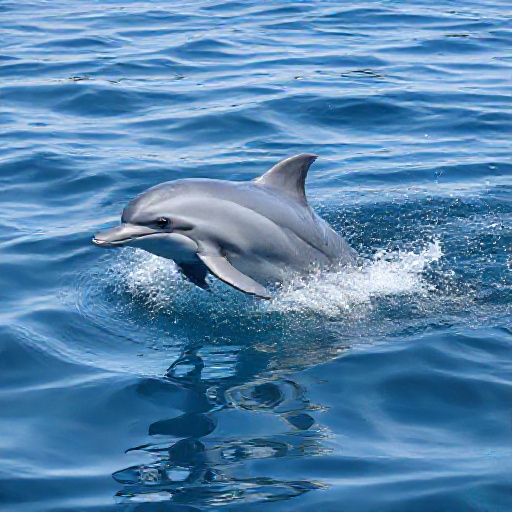} &
\qualimg{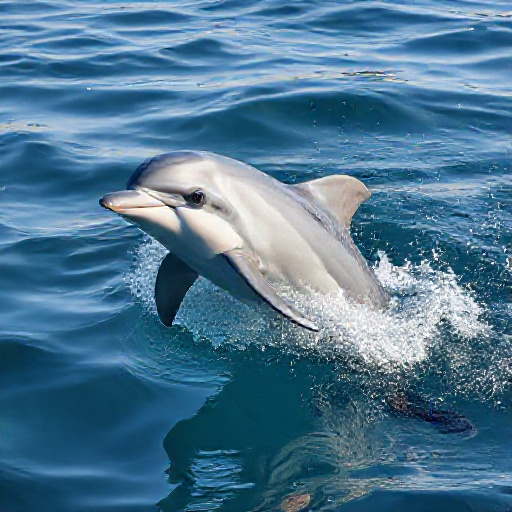} &
\qualimg{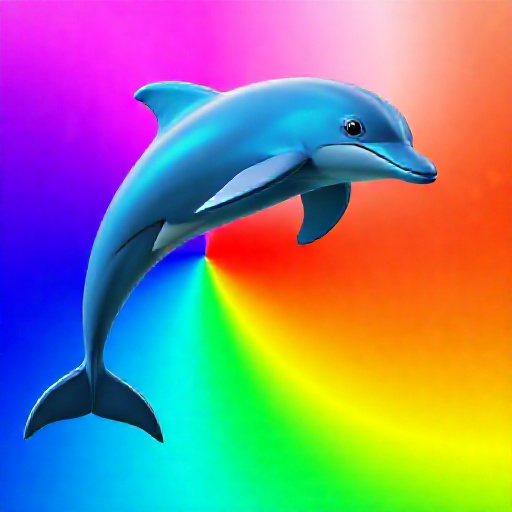} &
\qualimg{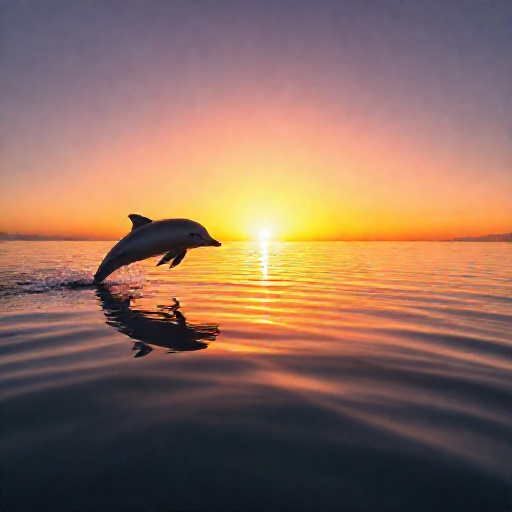} \\
{5.40} & {5.12} & {4.58} &
{6.04} & {6.04} & {6.83} &
{8.80} \\
\midrule
\multicolumn{7}{@{}l@{}}{%
  \makebox[\linewidth][l]{%
    \textbf{Text-Aligned Image Generation}\hfill
    \emph{three peaches and two cups}%
  }%
} \\[2pt]
\qualimg{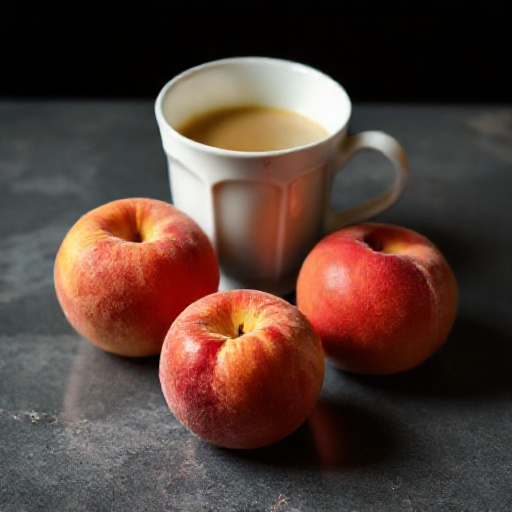} &
\qualimg{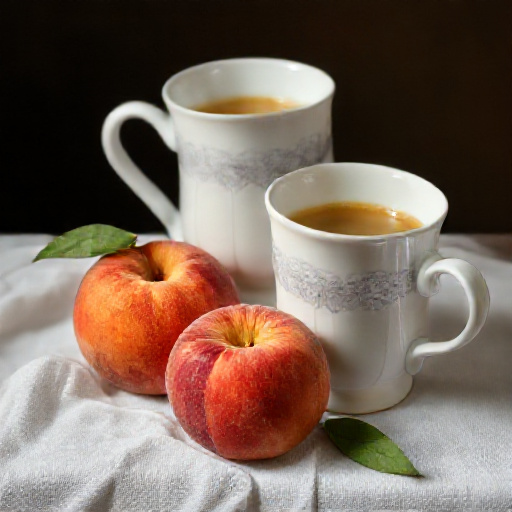} &
\qualimg{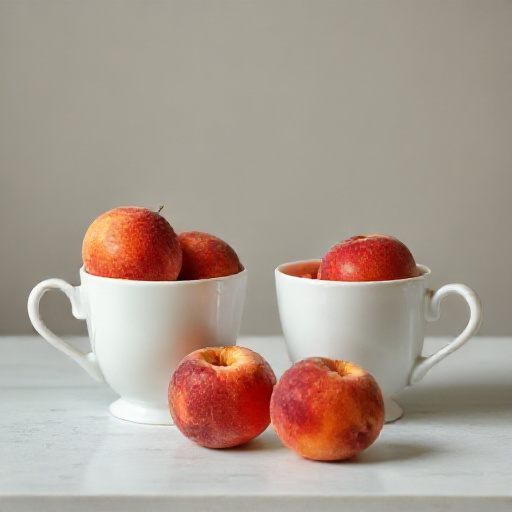} &
\qualimg{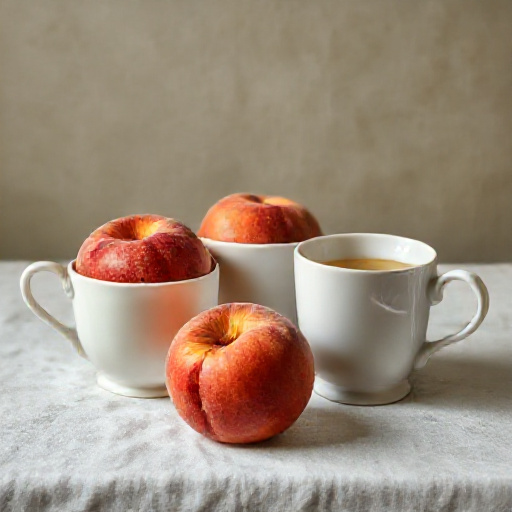} &
\qualimg{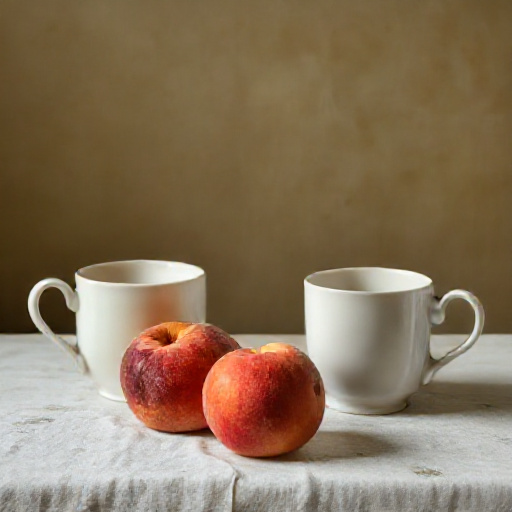} &
\qualimg{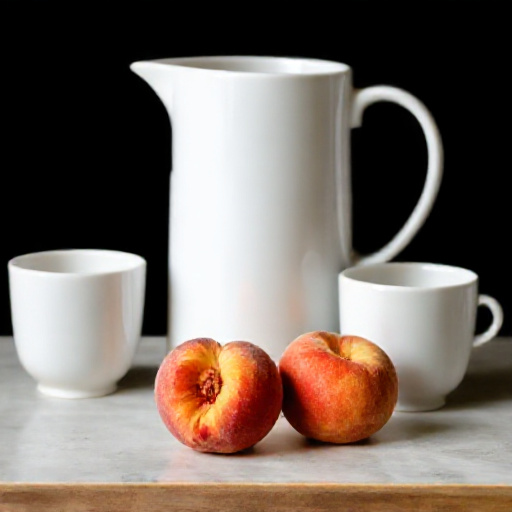} &
\qualimg{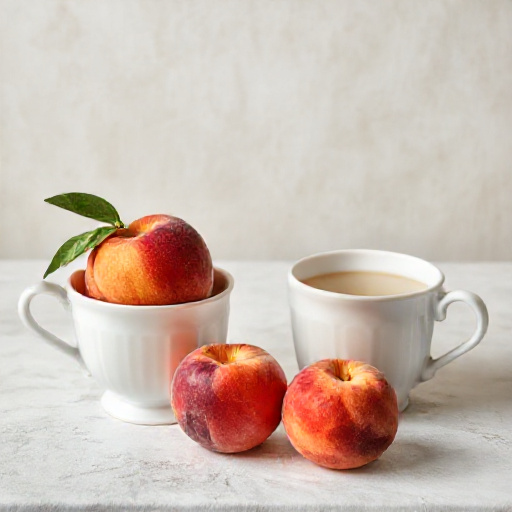} \\
{23.62} & {22.83} & {23.08} &
{24.04} & {23.22} & {23.16} &
{25.25} \\
\bottomrule
\end{tabular}%
\end{ntfullwidth}
\endgroup
\caption{\textbf{NoiseMuon reaches the highest target reward while staying photographic.}
Selected examples after 100 updates on FLUX.1. Within each row, all methods share the prompt (upper right) and the
initial latent. Numbers below the images are the target rewards, Aesthetic Score (top)
and PickScore (bottom).}
\label{fig:optimization-qualitative}
\vspace{-0.5\dbltextfloatsep}
\end{figure*}

We compare NoiseMuon with six prior methods on four text-to-image generators and two rewards. This section reports FLUX.1-schnell~\citep{bflflux1schnell}, and Appendix~\ref{app:additional-generators} gives the results for Z-Image-Turbo, FLUX.2-klein-4B, and Qwen-Image-2.1-Turbo.

We optimize Aesthetic Score on 45 animal prompts and PickScore on 100 prompts from T2I-CompBench++~\citep{huang2025t2icompbenchpp}. When one of the two is the target, the other is held out together with ImageReward and HPSv2.1, and the three serve as proxies for image quality. All methods start from the same initial latent for each prompt and seed, denoted Base, and run 100 updates. The six prior methods are SGDM~\citep{polyak1964momentum,sutskever2013momentum}, Adam~\citep{kingma2015adam}, ReNO~\citep{eyring2024reno}, MPGR~\citep{mpgr}, What Is Noise~\citep{chang2026noiseentropy}, and GPER~\citep{gper}. We sweep the step size of every method and compare the resulting curves of target against held-out reward. Appendix~\ref{app:prior-A6} gives the full protocol and numerical results.

For Aesthetic Score, NoiseMuon lies at the front for all three held-out rewards (Figure~\ref{fig:reward-quality}, top). Its smallest step already scores higher than every setting of the prior methods, with all three held-out means above Base, and larger steps extend the curve to $8.49$, against at most $7.47$ for the prior methods. At its largest step size, every baseline has fallen below its own best setting on all four rewards, whereas the target score of NoiseMuon keeps rising up to its largest step.

For PickScore, the picture is the same (Figure~\ref{fig:reward-quality}, bottom). At small steps, GPER keeps up with NoiseMuon but then turns back, while NoiseMuon goes on to higher target scores with all three held-out means still above Base.

Figure~\ref{fig:optimization-qualitative} shows each method from the same prompt and the same initial latent. For ``dolphin'', NoiseMuon produces a photographic sunset scene with a leaping dolphin, whereas SGDM, Adam, ReNO, and GPER drift toward flat, icon-like graphics, and MPGR and What Is Noise stay photographic at much lower Aesthetic Scores. For ``three peaches and two cups'', only NoiseMuon draws both counts correctly. Appendix~\ref{app:prior-A6} gives further examples, tests other regularization coefficients, and measures the diversity and the compositional accuracy of the optimized images.

\section{Related Work}
\label{sec:main-related}

\paragraph{Non-Gaussian noise.}
\citet{liang2025reconsidering} studies non-Gaussian noise in DDPM~\citep{ho2020ddpm} and proposes an exact-recovery guarantee for symmetric densities, which Appendix~\ref{app:liang-probability-flow} examines. We ask instead which noise a pretrained flow generator tolerates in practice. Our conditions cover discrete and asymmetric noise, and rearranging fixed token vectors shows the separate role of position.

\paragraph{Noise optimization.}
ReNO~\citep{eyring2024reno} regularizes the norm of the latent, while MPGR~\citep{mpgr} and What Is Noise~\citep{chang2026noiseentropy} keep entry-wise and spatial statistics close to Gaussian references. ZeNOVA~\citep{chang2026zenova} optimizes the latent without gradients, using the spherical geometry of its Gaussian prior. SES~\citep{ye2026ses}, also gradient-free, searches only the low frequencies of the latent and attributes reward hacking to high-frequency perturbations. In our gradient-based runs, the excess energy builds up at low frequencies instead (Section~\ref{sec:actual-incoming-trajectories}). This agrees with \citet{harrington2026nevertoolate}, who find that optimizing the initial noise changes mostly its lowest frequencies.

\paragraph{Processing reward gradients.}
GPER~\citep{gper} preconditions the reward gradient in the Fourier domain and also projects the latent, and its ablation compares the preconditioning alone with the combination. NoiseTilt~\citep{noisetilt2026} whitens the reward gradient before injecting it into the noise of the reverse process, without optimizing a latent. We apply operators from both either to the latent or to the update of the same optimizer, which shows that a statistic that cannot certify a latent is still useful on the update (Appendix~\ref{app:gper-distinction}).

\paragraph{Muon.}
Muon~\citep{jordan2024muon} builds on spectral descent and gradient orthogonalization~\citep{carlson2015spectral,tuddenham2022orthogonalising,bernstein2024oldoptimizer}, with strong results in training large language models~\citep{liu2025muonscalable}. Prior studies analyze spectral descent, convergence, spectral flattening, and implicit regularization in parameter training~\citep{bernstein2024oldoptimizer,chen2026muonconstraint,ma2026preconditioning,nguyen2026spectralflattening}. Muse~\citep{chang2026muse} studies how the matrix representation changes the geometry of the polar update. Muon has also been applied to diffusion latents for attention-distillation objectives~\citep{muonlatent2025edge}. Our measurements give a reason for using it on the initial latent of a frozen generator, since flattening the update keeps harmful patterns from building up in the latent (Appendix~\ref{app:extended-related}).

\Needspace{8\baselineskip}
\section{What This Means}
\label{sec:limitations}
\label{sec:conclusion}

\paragraph{For generators.}
A pretrained generator does not need Gaussian noise. With values placed at random, it tolerated every distribution we tested that has the right mean and variance and avoids extreme token energies and entries. What it does need is noise without harmful patterns, and no statistic that we know of certifies that a latent is free of them.

\paragraph{For noise optimization.}
The reward gradient carries coherent patterns, which accumulate in the latent over many updates as the sample degrades. Correcting the latent acts only after a pattern has entered. Filtering each update before it is added works better, even with a statistic that cannot certify a latent.

\paragraph{For optimizer research.}
The simplest such filter is Muon's orthogonalization, designed for training network weights. Used to optimize the initial latent, it improves the trade-off between target and held-out rewards on four generators at almost no extra time. The reason comes from the generator rather than from the geometry of weight space, since equal singular values keep a few directions from dominating an update.

\paragraph{Open problems.}
(i)~\emph{Which patterns to filter, and how strongly.} We do not yet know which property of a latent does the most damage to a generator. Singular values and Fourier bands each capture a part of it, and combining the two by flattening within Fourier blocks already does better than NoiseMuon. Identifying the most damaging patterns would tell a filter what to remove and what to leave. (ii)~\emph{Which noise generates well.} Our three conditions organize the tolerance we observe, but some noise outside them works too, so a more comprehensive definition of working noise is still needed. The degree of tolerance also differs between generators, and explaining these differences remains open.

\bibliography{bibliography/references}
\bibliographystyle{styles/noisetilt_arxiv}

\ntappendix
\ntlastline
\addtocontents{toc}{\protect\setcounter{tocdepth}{2}}
\pdfbookmark[0]{Appendix contents}{appendix.contents}
\begingroup
  \small
  \hypersetup{linktoc=all}
  \setstretch{0.95}%
  \renewcommand{\contentsname}{Contents}
  \tableofcontents
\endgroup
\clearpage

\FloatBarrier
\section{Technical Comparisons with Prior Work}
\label{app:prior-A0}
This appendix supplements Section~\ref{sec:main-related} by distinguishing which noise generates well in practice from exact distribution recovery, and by identifying the optimizer designs used in our analysis.

\subsection{Non-Gaussian Noise and Exact Distribution Recovery}
\label{app:liang-probability-flow}
Producing realistic images from non-Gaussian noise is a different claim from recovering the exact data distribution. Theorem~5 of \citet{liang2025reconsidering} states that an exact-score probability-flow ODE for Gaussian-trained VP diffusion recovers the data law from any zero-mean symmetric terminal density with finite second moment. Our discrete, asymmetric noise lies outside these assumptions. Even within the stated class, however, the following transport argument and counterexample show that the exact-recovery conclusion does not hold.

Following the probability-flow ODE formulation of \citet{song2021sde}, let $q_t$ be the marginal defining the exact-score velocity $v_t=f_t-\tfrac12g(t)^2\nabla\log q_t$, and let $\mu_t$ be the law obtained from another terminal law $r_T$ under the same deterministic ODE. Both densities satisfy
\begin{equation}
 \partial_t\mu_t+\nabla\!\cdot(\mu_t v_t)=0,
 \qquad
 \partial_tq_t+\nabla\!\cdot(q_t v_t)=0.
 \label{eq:liang-common-transport}
\end{equation}
For smooth densities with finite KL divergence and vanishing boundary terms, these equations give
\begin{align}
 \frac{d}{dt}\operatorname{KL}(\mu_t\|q_t)
 &=\int\mu_t v_t\cdot\nabla\log\frac{\mu_t}{q_t}\,dx
   -\int\mu_t\,\partial_t\log q_t\,dx \notag\\
 &=\int\mu_t\bigl(v_t\cdot\nabla\log\mu_t
                     +\nabla\!\cdot v_t\bigr)\,dx \notag\\
 &=\int\nabla\!\cdot(\mu_t v_t)\,dx=0,
 \label{eq:liang-kl-invariant}
\end{align}
where we substitute $\partial_t\log q_t=-\nabla\!\cdot v_t-v_t\cdot\nabla\log q_t$. Equivalently, a common bijective flow preserves the KL divergence between the two input laws.

In Appendix~H of the cited proof, the transition after Eq.~(70) replaces $-\tfrac12g(t)^2\nabla\log q_t\cdot (\nabla\log\mu_t-\nabla\log q_t)$ by $-\tfrac12g(t)^2\|\nabla\log\mu_t-\nabla\log q_t\|^2$. These expressions differ, so the claimed dissipation identity in its Eq.~(71) does not follow. Well-posedness and $q_0$ being the data law also do not imply $\mu_0=q_0$ for another terminal law.

\paragraph{A counterexample with matched moments.}
Take a VP process with data law $q_0=\mathcal N(0,I_d)$. Then $q_t=\mathcal N(0,I_d)$, its exact score is $-x$, and $f_t(x)=-\tfrac12\beta(t)x$, $g(t)^2=\beta(t)$ give $v_t(x)=0$. Choose
\begin{equation}
 r_T=\tfrac12\mathcal N(0,\tfrac12 I_d)
    +\tfrac12\mathcal N(0,\tfrac32 I_d).
 \label{eq:liang-counterexample}
\end{equation}
This symmetric density has zero mean and covariance $I_d$, but is non-Gaussian. The ODE is the identity map, so $\mu_0=r_T\ne q_0$ and $\operatorname{KL}(\mu_0\|q_0)>0$. Thus even matching the first two moments does not imply exact recovery. Our noise study asks a different question, namely which inputs keep the generation quality of a pretrained model.

\subsection{Orthogonalized Updates and Prior Optimizer Designs}
\label{app:extended-related}
Muon~\citep{jordan2024muon} continues earlier work on spectral descent and gradient orthogonalization \citep{carlson2015spectral,tuddenham2022orthogonalising,bernstein2024oldoptimizer}. Muon has also been applied to diffusion latents for attention-distillation objectives~\citep{muonlatent2025edge}. We use it to optimize the initial latent under pretrained reward models, where orthogonalization weakens the harmful patterns to which the generator is sensitive.

Muse~\citep{chang2026muse} studies how the matrix representation supplied to the polar map changes optimizer geometry, including nearest-square reshaping. Our near-square latent matrix (Section~\ref{sec:singular-universality}) follows that design, and Appendix~\ref{app:sv-strength} compares it with Layout Muon, which keeps the native token layout.

Muon-C~\citep{qing2026muonc} applies a DFT along a convolution kernel's spatial axes and independently orthogonalizes the resulting frequency-wise channel maps. Related frequency-domain constructions are also discussed by \citet{cesista2026freqmuon}. These provide precedents for combining a transform with blockwise polar operations. Our Fourier-block variant applies the same idea to the momentum of the latent, and Appendix~\ref{app:fbm} shows that it improves on processing singular values alone.

GPER~\citep{gper} already preconditions the gradient spectrally. Appendix~\ref{app:gper-distinction} explains what our comparison of the latent and the update adds to it.

\FloatBarrier
\section{Noise Conditions and First-Layer Evidence}
\label{app:prior-A1}
\label{app:proofs}

This appendix supports Section~\ref{sec:embedding}. We define the noise conditions, explain and measure what they imply for the first layer of the generator, and then test how well noise inside and outside these conditions generates. Appendix~\ref{app:liang-probability-flow} compares our setting with \citet{liang2025reconsidering}.

\subsection{Noise Conditions and Construction}
\label{app:source-class}
\label{sec:class}

We use three conditions on noise whose entries are placed at random, namely matched moments (M), Gaussian-like token energy (E), and controlled tails (T). Condition (M) makes the feature means and covariances after the first layer identical to those of Gaussian noise, while (E) and (T) limit how often tokens have unusual energy and how often entries are very large.

\begin{definition}[Noise class for analysis]
\label{def:admissible}
Let a latent consist of $N\ge2$ tokens of dimension $d$, with scalar entries $\mathrm{X}_{ti}\overset{\rm iid}\sim F$ in the independent-entry model.  Write $\mathrm{S}_d=\sum_{i=1}^d\mathrm{X}_i^2$ for the energy of one token, let $[L_d,U_d]$ be the central interval of the $\chi^2_d$ law that carries probability $1-1/N$, so that a Gaussian token leaves it with probability exactly $1/N$, and let $\mathrm{Z}\sim\mathcal N(0,1)$.  The law $F$ belongs to the class for $(N,d)$ with tail threshold $B$ if
\begin{align}
 &\mathbb E[\mathrm{X}]=0,\qquad \operatorname{Var}(\mathrm{X})=1, \tag{M}\\
 &\Pr[L_d\le \mathrm{S}_d\le U_d]\ge1-1/N, \tag{E}\\
 &\Pr[|\mathrm{X}|>t]\le\Pr[|\mathrm{Z}|>t]\quad\text{for every }t\ge B. \tag{T}
\end{align}
\end{definition}

\paragraph{From the definition to the experiments.}
The analysis treats the entries as independent draws from $F$. The experiments instead take all $M=Nd$ values as quantiles of $F$ and place them by a uniform random permutation; Appendix~\ref{app:proof-permutation} shows that the difference is small at our sizes. The paired two-valued and Gaussian images use one Gaussian draw for both (Appendix~\ref{app:two-point-controls}). We set $B=8$ in (T), and check (E) numerically for each distribution and generator.

\paragraph{Gaussian token-energy reference.}\label{app:energy-envelope}
The endpoints $L_d,U_d$ are the $\chi_d^2$ quantiles at $1/(2N)$ and $1-1/(2N)$, and Appendix~\ref{app:generators} lists $N$ and $d$ for each generator. A Gaussian latent has one token outside this interval in expectation. The two-valued noise of Equation~\ref{eq:two-point-law} has about ten times fewer. Appendix~\ref{app:tail} examines the two conditions together, with a bound on the energy hidden in rare entries and examples that separate them.
\FloatBarrier

\subsection{Exact First-Layer Statistics}
\label{app:proof-exact-moments}
\label{app:source:sec-embedding}

The first embedding preserves some statistics of Gaussian noise exactly, while others depend on the distribution of the entries or hold approximately. The overview below sorts the statistics into these groups for noise with independent entries.

\begin{center}
\small
\setlength{\tabcolsep}{4pt}
\renewcommand{\arraystretch}{1.12}
\begin{ntfullwidth}{B-overview}
\begin{tabular}{@{}p{0.19\linewidth}p{0.45\linewidth}p{0.30\linewidth}@{}}
\toprule
Status & Embedding quantities & Basis \\
\midrule
Exact agreement & Feature mean and covariance; mean centered token energy;
first two moments of centered inner products between distinct tokens
& Independence and (M) \\[3pt]
Distribution-dependent & Channel skewness and kurtosis; covariance fluctuations;
token-energy variance & Higher noise moments and embedding weights \\[3pt]
Approximate or empirical & Standardized channel CDFs; full token-energy
and inter-token distributions & Channelwise bounds and finite-dimensional measurements \\
\bottomrule
\end{tabular}%
\end{ntfullwidth}
\end{center}

Proposition~\ref{prop:embedding-second-order} gives exact identities and distribution-dependent corrections. Appendix~\ref{app:proof-permutation} treats channelwise approximation and finite-population corrections; Appendix~\ref{app:embedding-evidence} has the measurements.

\label{app:law-dependence}
Write $\mu_3=\mathbb E[\mathrm X^3]$, $\kappa_4=\mathbb E[\mathrm X^4]-3$, $\vw_k$ for the $k$-th column of $\mW$, and $\va_k=\vw_k/\|\vw_k\|_2$. Set $\mG=\mW\mW^\top/K$, $\mQ=\mW\mW^\top$, $\vc=\mW\vb/K$, and $\beta=\|\vb\|_2^2/K$. The weight factors $\lambda(\vw_k)=\sum_i a_{ki}^4$ and $s_3(\vw_k)=\sum_i a_{ki}^3$ measure how the input's fourth and third moments enter the embedding.

\begin{proposition}[Embedding statistics and distribution-dependent corrections]
\label{prop:embedding-second-order}
Let $\rvy_t=\mW^\top\rvx_t+\vb$, with fixed $\mW\in\mathbb R^{d\times K}$ and $\vb\in\mathbb R^K$, and let all input entries be i.i.d.\ and satisfy (M). Then
\begin{equation}
 \mathbb E[\rvy_t]=\vb,\qquad
 \operatorname{Cov}(\rvy_t)=\mW^\top\mW,\qquad
 \mathbb E\bigl[\|\rvy_t-\vb\|_2^2\bigr]=\|\mW\|_F^2.
 \label{app:source:eq-embedding-moments}
\end{equation}
The higher-order formulas below assume the corresponding moments exist; the variance formulas involving $\kappa_4$ require a finite fourth moment. Write $w_{ki}=(\vw_k)_i$.
\begin{enumerate}
 \item[(i)] \emph{One element.} For $m\ge3$, the $m$-th cumulant is $\kappa_m(\ry_{tk})=\kappa_m(\mathrm{X})\sum_iw_{ki}^m$; in standardized form the skewness is $\mu_3s_3(\vw_k)$ and the excess kurtosis is $\kappa_4\lambda(\vw_k)$.
 \item[(ii)] \emph{Two elements.}  $\operatorname{Cov}(\ry_{tk},\ry_{tl})=\vw_k^\top \vw_l$, and the empirical covariance over tokens, $\hat {\mathrm{C}}_{kl}=N^{-1}\sum_t(\ry_{tk}-b_k)(\ry_{tl}-b_l)$, satisfies $\mathbb E[\hat {\mathrm{C}}_{kl}]=\vw_k^\top \vw_l$ and
 \begin{equation}
  N\operatorname{Var}(\hat {\mathrm{C}}_{kl})
  =\|\vw_k\|_2^2\|\vw_l\|_2^2+(\vw_k^\top \vw_l)^2+\kappa_4\sum_iw_{ki}^2w_{li}^2 .
  \label{eq:cov-fluctuation}
 \end{equation}
 \item[(iii)] \emph{One row.}  The embedded token energy $\mathrm{v}_t=K^{-1}\|\rvy_t\|_2^2=\rvx_t^\top \mG{}\rvx_t+2\vc^\top \rvx_t+\beta$ has $\mathbb E[\mathrm{v}_t]=\operatorname{tr}\mG+\beta$ and
 \begin{equation}
  \operatorname{Var}(\mathrm{v}_t)
  =2\|\mG\|_F^2+4\|\vc\|_2^2+\kappa_4\sum_iG_{ii}^2+4\mu_3\sum_iG_{ii}c_i .
  \label{eq:row-energy-variance}
 \end{equation}
 \item[(iv)] \emph{Two rows.}  For $t\ne s$ the centered dot product $\mathrm{D}_{ts}=(\rvy_t-\vb)^\top(\rvy_s-\vb)=\rvx_t^\top \mQ{}\rvx_s$ has $\mathbb E[\mathrm{D}_{ts}]=0$ and $\mathbb E[\mathrm{D}_{ts}^2]=\|\mQ\|_F^2$, with no dependence on the law. Higher moments can differ: $\mathbb E[\mathrm D_{ts}^3]=\mu_3^2\sum_{i,j}Q_{ij}^3$, and $\mathbb E[\mathrm D_{ts}^4]$ depends on $\kappa_4$.
\end{enumerate}
For $\rvg\sim\mathcal N(0,\mI_d)$ every $\kappa_4$ and $\mu_3$ term vanishes, leaving the Gaussian value of each quantity.
\end{proposition}

\begin{proof}[Proof of Proposition~\ref{prop:embedding-second-order}]
Under (M) and independence, $\mathbb E[\rvx]=0$ and $\mathbb E[\rvx{}\rvx^\top]=\mI_d$, so $\mathbb E[\rvy]=\vb$ and $\operatorname{Cov}(\rvy)=\mW^\top\operatorname{Cov}(\rvx)\mW=\mW^\top \mW$; the Gaussian reference has the same input covariance.  For (i), cumulants of independent summands add and $\kappa_m(w_{ki}\mathrm{X}_i)=w_{ki}^m\kappa_m(\mathrm{X})$; dividing by $\|\vw_k\|_2^m$ gives the standardized forms, with $\kappa_3(\mathrm{X})=\mu_3$ and $\kappa_4(\mathrm{X})=\kappa_4$. For (ii), $\hat {\mathrm{C}}_{kl}$ is an average of $N$ independent copies of $(\vw_k^\top \rvx)(\vw_l^\top \rvx)$, and for independent entries satisfying (M)
\begin{equation*}
\begin{aligned}
 \mathbb E\bigl[(\vu^\top \rvx)^2(\vv^\top \rvx)^2\bigr]
 &=\mu_4\sum_iu_i^2v_i^2+\sum_{i\ne j}\bigl(u_i^2v_j^2+2u_iv_iu_jv_j\bigr)\\
 &=\|\vu\|_2^2\|\vv\|_2^2+2(\vu^\top \vv)^2+\kappa_4\sum_iu_i^2v_i^2 ;
\end{aligned}
\end{equation*}
subtracting $(\vu^\top \vv)^2$ gives Equation~\ref{eq:cov-fluctuation}. For (iii), $\mathrm{v}_t=\rvx^\top \mG{}\rvx+2\vc^\top \rvx+\beta$, so $\mathbb E[\mathrm{v}_t]=\operatorname{tr}(\mG\,\mathbb E[\rvx{}\rvx^\top])+0+\beta=\operatorname{tr}\mG+\beta$. For (iv), $\mathrm{D}_{ts}=\rvx^\top \mQ{}\rvx'$ with $\rvx,\rvx'$ independent, so $\mathbb E[\mathrm{D}_{ts}]=0$ and $\mathbb E[(\rvx^\top \mQ{}\rvx')^2]=\mathbb E[\rvx^\top \mQ\,\mathbb E[\rvx'\rvx'^\top]\,\mQ{}\rvx]=\operatorname{tr}(\mQ^2)=\|\mQ\|_F^2$, using only $\mathbb E[\rvx{}\rvx^\top]=\mathbb E[\rvx'\rvx'^\top]=\mI_d$. Expanding the third moment leaves only terms with all three indices equal within each independent token, giving $\mathbb E[\mathrm D_{ts}^3]=\mu_3^2\sum_{i,j}Q_{ij}^3$. For the fourth moment, conditioning on one token reduces the calculation to fourth moments of weighted sums; these involve the input variance and $\kappa_4$. To obtain Equation~\ref{eq:row-energy-variance}, we expand $\mathrm{v}_t-\mathbb E[\mathrm{v}_t]=\sum_i\{G_{ii}(\mathrm{X}_i^2-1)+2c_i\mathrm{X}_i\}+2\sum_{i<j}G_{ij}\mathrm{X}_i\mathrm{X}_j$. Distinct diagonal/linear groups are independent; every covariance involving an off-diagonal term vanishes because a mean-zero coordinate appears exactly once.  Summing the remaining variances gives $(\mu_4-1)\sum_iG_{ii}^2+4\|\vc\|_2^2+4\mu_3\sum_iG_{ii}c_i+4\sum_{i<j}G_{ij}^2$, which equals Equation~\ref{eq:row-energy-variance} since $\mu_4-1=2+\kappa_4$ and $2\|\mG\|_F^2=2\sum_iG_{ii}^2+4\sum_{i<j}G_{ij}^2$.
\end{proof}

We use the same calculation for mean and scale interventions. For input mean $\mu$ and variance $\sigma^2$, $\mathbb E[\rvy]=\vb+\mu\mW^\top\mathbf1$ and $\operatorname{Cov}(\rvy)=\sigma^2\mW^\top\mW$. A mean shift therefore adds the same vector, $\mu\mW^\top\mathbf1$, to every embedded token, and a scale change multiplies the covariance by $\sigma^2$.

\paragraph{From token energy to centered embedding energy.}
For i.i.d. entries satisfying (M) with excess kurtosis $\kappa_4$,
\begin{equation}
 \operatorname{Var}(\mathrm{S}_d)=d(2+\kappa_4),\qquad
 \operatorname{Var}\!\left(\|\rvy-\vb\|_2^2\right)
 =2\|\mQ\|_F^2+\kappa_4\sum_iQ_{ii}^2,\quad \mQ=\mW{}\mW^\top.
 \label{eq:centered-energy-variance}
\end{equation}
The first identity follows by summing independent squared coordinates; the second is Equation~\ref{eq:row-energy-variance} with the bias removed and the normalization by $K$ undone. For the law in Equation~\ref{eq:two-point-law}, $\mathbb E[\xi^4]=7/3$ and $\kappa_4=-2/3$. Thus $\operatorname{Var}(\mathrm{S}_d)=4d/3$, compared with $2d$ for Gaussian entries, while the centered embedding-energy variance is reduced by $\tfrac23\sum_iQ_{ii}^2$. Its mean remains $\operatorname{tr}\mQ$. These moment identities hold for i.i.d. entries; we discuss sampling from a fixed multiset in Appendix~\ref{app:proof-permutation}.

\paragraph{Matching low-order moments does not imply matching tails.}
The law with probability $1/6$ at each of $\pm\sqrt3$ and probability $2/3$ at zero has $\mu_3=\kappa_4=0$. It therefore matches the Gaussian covariance-fluctuation and token-energy variance formulas above, and the leading skewness/kurtosis correction to a channel CDF vanishes. It still fails (E). For $d=64$, $\mathrm S_d=3\mathrm K$ with $\mathrm K\sim\mathrm{Binomial}(64,1/3)$, and $\Pr[\mathrm S_d<33.1]=\Pr[\mathrm K\le11]\approx0.00316>1/1024$. The law satisfies (T) for $B\ge\sqrt3$ but gives too many tokens of low energy. Table~\ref{tab:embedding-statistics} includes it as a moment-matching example.

\subsection{Channelwise Gaussian Approximation}
\label{app:proof-permutation}
\label{app:moved-statements}

Since each embedding channel is a weighted sum, classical central-limit and invariance arguments~\citep{lindeberg1922,chatterjee2006} motivate its Gaussian approximation. We quantify this agreement channelwise. For independent entries satisfying (M), write $\rho_3=\mathbb E[|\mathrm X|^3]$, $\alpha(\vw)=\sum_i|w_i|^3/\|\vw\|_2^3$, and $d_K(U,V)=\sup_z|\Pr(U\le z)-\Pr(V\le z)|$. The weighted Berry--Esseen inequality gives
\begin{equation}
 d_K\!\left(\frac{\sum_iw_i\mathrm X_i}{\|\vw\|_2},\mathrm Z\right)
 \le 0.56\,\rho_3\,\alpha(\vw),\qquad
 \mathrm Z\sim\mathcal N(0,1),
 \label{eq:weighted-be}
\end{equation}
for $\vw\ne0$ and finite $\rho_3$~\citep{shevtsova2010,pinelis2013nonuniform}. This follows from the independent-summand bound for $w_i\mathrm X_i/\|\vw\|_2$.

\paragraph{As the number of mixed entries grows.}
For $a_i=w_i/\|\vw\|_2$, we have $\alpha(\vw)=\sum_i|a_i|^3\le\max_i|a_i|$. Thus, along a sequence with uniformly bounded $\rho_3$ and $\max_i|a_i|\to0$, the standardized channel converges to a Gaussian. This is the weighted central-limit mechanism: no single entry retains a nonvanishing share of the variance~\citep{lindeberg1922,pitman2002clt}. Under (M) and (T),
\begin{equation*}
 \rho_3\le B+\mathbb E\bigl[|\mathrm Z|^3\mathbf1\{|\mathrm Z|>B\}\bigr],
\end{equation*}
so a fixed tail threshold controls this noise moment. For $|\mathrm X|\le B$, the bound $\rho_3\le B$ holds directly.

\paragraph{Random placement of a fixed multiset.}
The quantitative experiments randomly permute $M=Nd$ values with mean zero and mean square one. Let $\pi$ be a uniform permutation, $\mathrm Y_\pi=\sum_{i=1}^d w_iv_{\pi(i)}$, and $\rho_3=M^{-1}\sum_j|v_j|^3$. Combinatorial CLTs treat such permutation sums directly~\citep{chenfang2015combinatorial}; here we use an elementary coupling. Sampling with replacement gives the independent bound above. When conditioned on distinct indices, the ordered sample follows exactly the same law as sampling without replacement. Consequently,
\begin{equation}
 d_K\!\left(\frac{\mathrm Y_\pi}{\|\vw\|_2},\mathrm Z\right)
 \le0.56\,\rho_3\,\alpha(\vw)+q_{M,d},\qquad
 q_{M,d}=1-\frac{(M)_d}{M^d}\le\frac{d(d-1)}{2M},
 \label{eq:perm-bound}
\end{equation}
where $(M)_d=M(M-1)\cdots(M-d+1)$ and $1\le d\le M$. The last term bounds the probability of an index collision. In particular, the Gaussian limit also holds for these permutation sums when the conditions above hold and $d^2/M\to0$.

The exact finite-population moments are
\begin{equation}
 \mathbb E[\mathrm Y_\pi]=0,\qquad
 \operatorname{Var}(\mathrm Y_\pi)
 =\frac{M\|\vw\|_2^2-(\sum_iw_i)^2}{M-1}.
 \label{eq:perm-var}
\end{equation}
Indeed, distinct sampled entries have covariance $-1/(M-1)$; expanding the variance gives Equation~\ref{eq:perm-var}. It differs from $\|\vw\|_2^2$ by less than $0.1\%$ at our sizes.

\paragraph{Finite-dimensional evidence.}
The bound explains the roles of noise tails and weight mixing. Because our generators have fixed embedding widths, we also measure the agreement directly on every output channel in Appendix~\ref{app:embedding-evidence}. Condition (T) also permits standard sub-Gaussian bounds for weighted sums and quadratic forms~\citep{vershynin2012rmt,rudelson2013hansonwright}.

\FloatBarrier

\subsection{Empirical First-Layer Evidence}
\label{app:embedding-evidence}

We test the moment identities, the channelwise approximation, and the higher-order corrections on the frozen first layers of the four generators.

\subsubsection{Moments of the first embedding}
\label{app:embedding-verification}
Table~\ref{tab:embedding-three-model-moments} compares the predicted and measured moments for randomly placed two-valued noise, over all output channels. The feature means, covariance, token magnitude, and second moments of token pairs all agree with the predictions, with errors similar to those of Gaussian noise at the same sample size. Independent draws show the same pattern.

\begin{table*}[!ht]
\centering
\small
\setlength{\tabcolsep}{4pt}
\caption{Predicted and measured moments after the first layer, for two-valued
noise on four generators. Mean and covariance errors are relative to the
predicted standard deviation and covariance. Energy and Dot$^2$ are the measured
squared norm of a token and the squared inner product of two tokens, divided by
their references. Intervals are $95\%$ $t$ intervals over independent draws.}
\label{tab:embedding-three-model-moments}
\resizebox{\textwidth}{!}{\begin{ntfullwidth}{T03-1}
\begin{tabular}{lrrrr}
\toprule
Model & Mean error / SD & Cov. error & Energy ratio [95\% CI] & Dot$^2$ ratio [95\% CI] \\
\midrule
FLUX.1-schnell & 0.00101 & 0.485\% & $1.0003\,[0.9999,1.0008]$ & $0.9987\,[0.9949,1.0025]$ \\
Z-Image-Turbo & 0.00094 & 0.681\% & $1.0000\,[0.9998,1.0001]$ & $0.9993\,[0.9964,1.0023]$ \\
FLUX.2-klein-4B & 0.00120 & 1.060\% & $1.0000\,[0.9999,1.0001]$ & $1.0026\,[0.9997,1.0054]$ \\
Qwen-Image-2.1-Turbo & 0.00090 & 0.419\% & $1.0004\,[0.9998,1.0009]$ & $1.0011\,[0.9958,1.0063]$ \\
\bottomrule
\end{tabular}%
\end{ntfullwidth}
}
\end{table*}

\FloatBarrier
\subsubsection{Noise and embedding channel CDFs}
\label{app:embedding-measurements}

\paragraph{Main-text illustration.}
Figure~\ref{fig:embedding-distribution} uses noise with the three values $-1.8$, $0$, and $0.7$, taken with probabilities $2/9$, $13/63$, and $4/7$. This asymmetric distribution satisfies all three conditions. The figure shows one randomly chosen channel of FLUX.1-schnell, whose output is nearly Gaussian.

\begin{figure*}[!ht]
\centering
\begingroup
\setlength{\tabcolsep}{1.5pt}
\edef\cdfpanelwidth{\the\dimexpr(\linewidth-12pt)/5\relax}
\newcommand{\cdfheading}[1]{%
  \makebox[\cdfpanelwidth][l]{%
    \hspace*{\dimexpr\cdfpanelwidth*185/1000\relax}%
    \raisebox{\dimexpr(\depth-\height)/2\relax}{%
      \parbox{\dimexpr\cdfpanelwidth*805/1000\relax}{\centering\footnotesize #1}}}}
\begin{ntfullwidth}{F10-1}
\begin{tabular}{@{}ccccc@{}}
\cdfheading{Input noise} & \cdfheading{FLUX.1-schnell} & \cdfheading{Z-Image-Turbo} & \cdfheading{FLUX.2-klein-4B} & \cdfheading{Qwen-Image\\[-1pt]2.1-Turbo} \\[1pt]
\includegraphics[trim={0 0 2bp 0},width=\cdfpanelwidth]{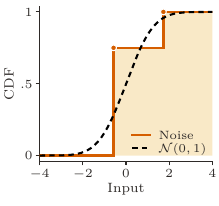} &
\includegraphics[trim={0 0 2bp 0},width=\cdfpanelwidth]{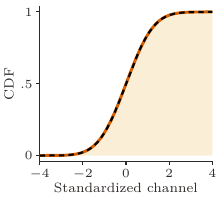} &
\includegraphics[trim={0 0 2bp 0},width=\cdfpanelwidth]{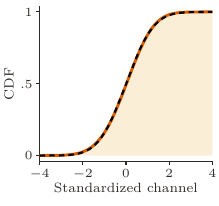} &
\includegraphics[trim={0 0 2bp 0},width=\cdfpanelwidth]{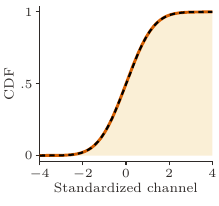} &
\includegraphics[trim={0 0 2bp 0},width=\cdfpanelwidth]{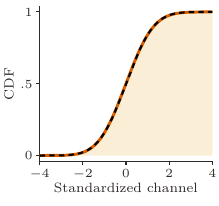}
\end{tabular}%
\end{ntfullwidth}
\endgroup
\captionsetup{skip=2pt}
\caption{Two-valued noise has a stepped CDF, but a typical output channel of the
first layer is much closer to Gaussian (dashed) on every generator.
Table~\ref{tab:embedding-cdf-three-models} covers all channels.}
\label{fig:embedding-cdf-three-models}
\end{figure*}

\paragraph{All generators and channels.}
Figure~\ref{fig:embedding-cdf-three-models} compares two-valued noise with a typical channel of each generator, the one with the median weight concentration $\alpha(\vw_k)$. After the first layer, its CDF is much closer to a Gaussian than the stepped CDF of the input.

Table~\ref{tab:embedding-cdf-three-models} and Figure~\ref{fig:embedding-channel-outliers} cover every output channel, using the Kolmogorov--Smirnov (KS) distance, the largest gap between two CDFs. For two-valued noise, the median channel of every generator is more than a hundred times closer to a Gaussian than the input is. All tested distributions that satisfy (M), (E), and (T) stay close to Gaussian in every channel, including two probes chosen near the limit of (E). Lognormal noise, which fails (E) and (T), deviates much more, although it starts closer to a Gaussian than two-valued noise does. The distance at the input therefore does not predict the distance after the layer.

\begin{table*}[!ht]
\centering
\small
\setlength{\tabcolsep}{3pt}
\caption{KS distance to a Gaussian ($\downarrow$) over all output channels of the
first layer; input KS is that of the noise itself. Shaded distributions fail (E)
and (T). The boundary probes lie near the limit of (E). The i.i.d.\ Gaussian row
shows how small the distance can get with finite samples.}
\label{tab:embedding-cdf-three-models}
\resizebox{\textwidth}{!}{\begin{ntfullwidth}{T04-1}
\begin{tabular}{lccccccccccccc}
\toprule
 & & \multicolumn{3}{c}{FLUX.1} & \multicolumn{3}{c}{Z-Image} & \multicolumn{3}{c}{FLUX.2}  & \multicolumn{3}{c}{Qwen} \\
\cmidrule(lr){3-5}\cmidrule(lr){6-8}\cmidrule(lr){9-11}\cmidrule(lr){12-14}
Noise law & Input KS & med & p99 & max & med & p99 & max & med & p99 & max  & med & p99 & max \\
\midrule
\multicolumn{14}{@{}l}{\textit{Noise laws satisfying (M), (E), and (T)}} \\
Gaussian (i.i.d. reference) & --- & 0.0008 & 0.0015 & 0.0020 & 0.0008 & 0.0016 & 0.0020 & 0.0008 & 0.0015 & 0.0020  & 0.0008 & 0.0016 & 0.0022 \\
Gaussian quantile multiset & $<10^{-4}$ & 0.0008 & 0.0016 & 0.0020 & 0.0008 & 0.0015 & 0.0022 & 0.0009 & 0.0017 & 0.0022  & 0.0008 & 0.0016 & 0.0021 \\
Two-point $\{-1/\sqrt3,+\sqrt3\}$ & 0.4681 & 0.0031 & 0.0120 & 0.0190 & 0.0036 & 0.0124 & 0.0221 & 0.0020 & 0.0072 & 0.0108  & 0.0031 & 0.0114 & 0.0166 \\
Five-level Gaussian quantization & 0.1303 & 0.0015 & 0.0025 & 0.0029 & 0.0015 & 0.0024 & 0.0040 & 0.0011 & 0.0020 & 0.0028  & 0.0015 & 0.0024 & 0.0042 \\
Three-point boundary ($a=1.67$) & 0.3207 & 0.0008 & 0.0016 & 0.0021 & 0.0009 & 0.0016 & 0.0020 & 0.0009 & 0.0016 & 0.0019  & 0.0008 & 0.0016 & 0.0020 \\
Two-point boundary ($p=0.218$) & 0.4832 & 0.0036 & 0.0141 & 0.0222 & 0.0041 & 0.0144 & 0.0260 & 0.0023 & 0.0084 & 0.0128  & 0.0035 & 0.0135 & 0.0186 \\
\midrule
\rowcolor{black!10}\multicolumn{14}{@{}l}{\textbf{Outside the noise class: (E) and (T) fail}} \\
\rowcolor{black!10}
Centered exponential & 0.1587 & 0.0077 & 0.0190 & 0.0282 & 0.0083 & 0.0198 & 0.0269 & 0.0046 & 0.0119 & 0.0171  & 0.0077 & 0.0186 & 0.0255 \\
\rowcolor{black!10}
Centered lognormal & 0.2287 & 0.0338 & 0.0491 & 0.0635 & 0.0349 & 0.0500 & 0.0594 & 0.0227 & 0.0333 & 0.0424  & 0.0339 & 0.0487 & 0.0571 \\
\bottomrule
\multicolumn{14}{l}{\footnotesize Input KS for the two shaded controls is computed from their population CDFs.} \\
\end{tabular}%
\end{ntfullwidth}
}
\end{table*}

\begin{figure*}[!ht]
\centering
\begingroup
\setlength{\tabcolsep}{1pt}
\edef\kspanelwidth{\the\dimexpr(\linewidth-.17in-6pt)/4\relax}
\edef\ksfirstwidth{\the\dimexpr\kspanelwidth+.17in\relax}
\begin{ntfullwidth}{F11-1}
\begin{tabular}{@{}cccc@{}}
\footnotesize FLUX.1-schnell & \footnotesize Z-Image-Turbo & \footnotesize FLUX.2-klein-4B & \shortstack{\footnotesize Qwen-Image\\[-1pt]\footnotesize 2.1-Turbo} \\[1pt]
\includegraphics[width=\ksfirstwidth]{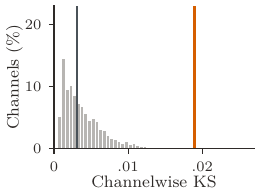} &
\includegraphics[width=\kspanelwidth]{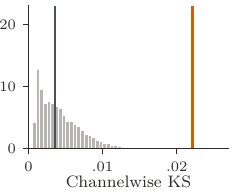} &
\includegraphics[width=\kspanelwidth]{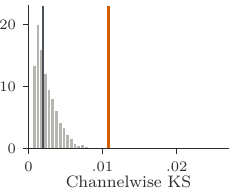} &
\includegraphics[width=\kspanelwidth]{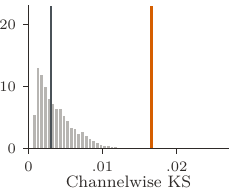}
\end{tabular}%
\end{ntfullwidth}
\endgroup
\captionsetup{skip=2pt}
\caption{Channelwise KS to $\Phi$ for the fixed two-point noise across all
first-embedding output channels. Gray/orange lines: median/observed maximum.
Axes are shared.}
\label{fig:embedding-channel-outliers}
\end{figure*}

\FloatBarrier

\subsubsection{Token magnitudes and inter-token distributions}
\begin{figure*}[!ht]
\centering
\begingroup%
\setlength{\tabcolsep}{0pt}%
\newcommand{\bpanelwidth}{\dimexpr(\linewidth-12pt-.20in)/4\relax}%
\newcommand{\bfirstwidth}{\dimexpr\bpanelwidth+.20in\relax}%
\newcommand{\bplothead}[3]{\makebox[#1][l]{\hspace{#2}\parbox[c]{\dimexpr#1-#2-.05in\relax}{\centering\small #3}}}%
\newcommand{\bplotkey}[2]{\raisebox{-0.7pt}{\includegraphics[width=20bp]{#1}}\hspace{3pt}#2}%
\begin{ntfullwidth}{F12-1}
\begin{tabular}{@{}c@{\hspace{4pt}}c@{\hspace{4pt}}c@{\hspace{4pt}}c@{}}
\multicolumn{4}{@{}c@{}}{\small \bplotkey{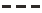}{Gaussian quantile}\hspace{12pt}\bplotkey{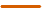}{Two-point}\hspace{12pt}\bplotkey{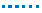}{Lognormal: \textbf{fails (E), (T)}}} \\[5pt]
\bplothead{\bfirstwidth}{.425in}{FLUX.1-schnell} &
\bplothead{\bpanelwidth}{.225in}{Z-Image-Turbo} &
\bplothead{\bpanelwidth}{.225in}{FLUX.2-klein-4B} &
\bplothead{\bpanelwidth}{.225in}{\scriptsize Qwen-Image-2.1-Turbo} \\[2pt]
\includegraphics[width=\bfirstwidth]{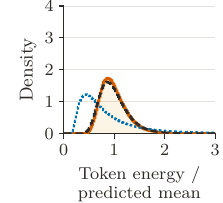} &
\includegraphics[width=\bpanelwidth]{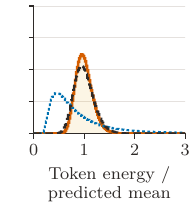} &
\includegraphics[width=\bpanelwidth]{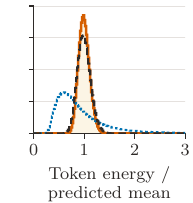} &
\includegraphics[width=\bpanelwidth]{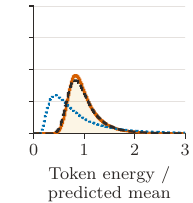} \\[5pt]
\includegraphics[width=\bfirstwidth]{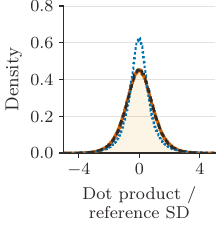} &
\includegraphics[width=\bpanelwidth]{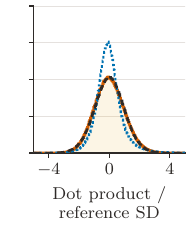} &
\includegraphics[width=\bpanelwidth]{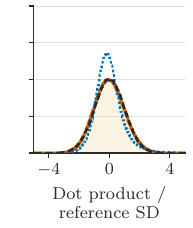} &
\includegraphics[width=\bpanelwidth]{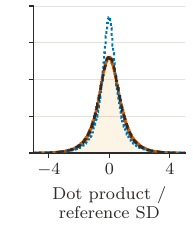}
\end{tabular}%
\end{ntfullwidth}%
\endgroup%

\caption{Token energy (top) and inner products of token pairs (bottom) after the
first layer, relative to their predicted mean and scale. Two-valued noise
satisfies (M), (E), and (T); lognormal noise fails (E) and (T).}
\label{fig:embedding-token-distributions}
\end{figure*}

Figure~\ref{fig:embedding-token-distributions} compares full empirical distributions of centered token energy and token-pair inner products. The two-point curves remain close to the Gaussian-quantile controls across all four models. The lognormal control instead has a much broader token energy distribution even though its mean is matched. Matching the moments is therefore not enough for the distributions to agree.

\FloatBarrier

\paragraph{Higher-order predictions and measurements.}
Table~\ref{tab:embedding-statistics} checks the distribution-dependent corrections of Proposition~\ref{prop:embedding-second-order} on FLUX.1. The embedding strongly reduces channel kurtosis, while differences in the variance of token energy remain visible.
\par\begingroup
\noindent
\begin{minipage}[t]{0.55\linewidth}
\vspace{0pt}
\ntprose
Table~\ref{tab:embedding-statistics} quantifies these similarities to
Gaussian inputs on FLUX.1-schnell. The two-point noise has near-zero
channel excess kurtosis and measured embedding-energy variance about
$13\%$ below the Gaussian value. These modest shifts under a substantially
different input law are consistent with the near-reference generation quality
reported in Table~\ref{tab:marginals}. The symmetric three-point law with
$\kappa_4=0$ also yields similar statistics but fails (E), so statistical
similarity alone cannot certify the token-energy tail condition.
\end{minipage}\hfill
\begin{minipage}[t]{0.41\linewidth}
\vspace{0pt}
\captionsetup{font=small,skip=3pt}
\captionof{table}{FLUX.1-schnell: predicted (pred.) and measured (meas.)
embedding statistics. Shading marks failure of (E).}
\label{tab:embedding-statistics}
\footnotesize\setlength{\tabcolsep}{2pt}
\renewcommand{\arraystretch}{1.04}
\begin{ntfullwidth}{T05-inset}
\begin{tabular*}{\linewidth}{@{\extracolsep{\fill}}lrrrr@{}}
\toprule
& \multicolumn{2}{c}{Excess kurtosis} & \multicolumn{2}{c}{$10^4\operatorname{Var}(\mathrm v_t)$} \\
\cmidrule(lr){2-3}\cmidrule(l){4-5}
Law & pred. & meas. & pred. & meas. \\
\midrule
Gaussian & $0.000$ & $-0.007$ & $14.74$ & $14.63$ \\
Two-point & $-0.027$ & $-0.033$ & $12.87$ & $12.67$ \\
\rowcolor{black!8}\ntrowbackground{black!8} Three-point & $0.000$ & $-0.004$ & $14.74$ & $14.83$ \\
\bottomrule
\end{tabular*}%
\end{ntfullwidth}

\end{minipage}
\par
\endgroup

\subsection{Generation Quality and Diversity}
\label{app:evaluation}
\label{app:additional}

\subsubsection{Evaluation protocol}
\label{app:source-evaluation-protocol}
We evaluate $97$ noise interventions on each generator: $49$ distributions, together with controls of the mean, the scale, the token energy, and the arrangement. Each intervention uses the ten prompts of Table~\ref{tab:resampled-prompts} and $100$ images per prompt, and is compared with a separate, larger set of images from Gaussian noise. We use the sampling settings of Appendix~\ref{app:experimental-details}.

We report the mean change in PickScore and ImageReward from Gaussian noise, with $95\%$ intervals over prompts. We also report $r_{1\%}$, the percentage of images that score below the first percentile of Gaussian noise for the same prompt. Gaussian noise itself gives about $1\%$.

\subsubsection{Noise laws and generation quality}
\label{app:shapes-full}
\label{app:two-point-controls}
\label{app:source:sec-inherited-picture}
\label{app:source:sec-what-required}
Table~\ref{tab:full-response} relates generation quality to the three conditions. Its $49$ distributions cover all eight combinations of (M), (E), and (T). They are centered and scaled to unit variance unless their name or the list below, which gives their definitions, says otherwise.

\begin{center}
\small
\setlength{\tabcolsep}{4pt}
\renewcommand{\arraystretch}{1.12}
\begin{ntfullwidth}{B-laws}
\begin{tabular}{@{}>{\raggedright\arraybackslash}p{0.27\linewidth}>{\raggedright\arraybackslash}p{0.71\linewidth}@{}}
\toprule
Distribution & Definition \\
\midrule
Two-point, $p$ & $+\sqrt{(1-p)/p}$ with probability $p$, otherwise $-\sqrt{p/(1-p)}$; Rademacher: $p=1/2$ \\
Bernoulli $(0.5)$ & $\{0,1\}$ with equal probability, neither centered nor rescaled \\
Three-point, $\mu_3=\pm1$ & $\{-1,0,2\}$ with probabilities $\{1/3,1/2,1/6\}$, and its reflection \\
Three-point, $a$ & $\pm a$ with probability $1/(2a^2)$ each, otherwise zero \\
Four-point & $\{-1.4,-0.3,0.6,1.9\}$ with weights $2\!:\!4\!:\!3\!:\!1$ \\
Five-level quantization & Gaussian, rounded to the means of five equally likely bins \\
Semicircle; raised cosine & Radius $2.1$; density $\propto1+\cos(x/0.9)$ on $[-0.9\pi,0.9\pi]$; neither rescaled \\
Beta $(2.05,1.95)$ & $U\sim\mathrm{Beta}(2.05,1.95)$ mapped to $\sqrt5(2U-1)$, not standardized further \\
Wave; wedge & Density $\propto1+0.9\cos(2\pi x)$ on $[-1,1]$; $\propto(x+3.2)^2$ on $[-2.6,2.6]$ \\
Skewed bumps & Density $\propto2.4\,\phi((x+0.55)/0.22)+\phi((x-1.15)/0.30)$ on $[-1.5,2.2]$; $\phi$: standard normal density \\
Double Gamma; double Weibull & Random sign times $\Gamma(4,1)$; random sign times Weibull$(3/2)$ \\
Lognormal; signed lognormal & $\exp(\mathrm Z)$, standardized; random sign times $1.05\exp(0.25\,\mathrm Z-0.0625)$, not rescaled \\
Signed Pareto, $\alpha=8$ & Random sign times a Pareto variable with minimum $1.05\sqrt{3/4}$, not rescaled \\
Gaussian body $+\pm a$ spikes & One entry at each of $\pm a$ per latent, in a Gaussian body; total variance one \\
\bottomrule
\end{tabular}%
\end{ntfullwidth}
\end{center}

\begingroup\scriptsize
\setlength{\tabcolsep}{2.35pt}
\renewcommand{\arraystretch}{0.98}
\setlength{\LTcapwidth}{\linewidth}
\typeout{NTWIDTH T06: xltabular target=\the\linewidth}
\begin{xltabular}{\linewidth}{@{}>{\raggedright\arraybackslash}Xccccccc>{\centering\arraybackslash}p{59pt}|lrrr@{}}
\caption{Generation with 49 noise distributions.
$\mu,\sigma,\mu_3,\kappa_4$: mean, standard deviation, skewness, and excess kurtosis.
Panels show each distribution on $[-4,4]$ (dashed: standard Gaussian; triangles: values outside this range).
$\Delta$Pick/$\Delta$IR: change from Gaussian noise, with $95\%$ intervals over prompts.
$r_{1\%}$: percentage of images below the first PickScore percentile of Gaussian noise.
F.1/Z/F.2/Q: FLUX.1-schnell/Z-Image-Turbo/FLUX.2-klein/Qwen-Image-2.1-Turbo.
Shading marks violated conditions (Appendix~\ref{app:source-class}).}\label{tab:full-response}\\
\toprule
Noise & (M) & (E) & (T) & $\mu$ & $\sigma$ & $\mu_3$ & $\kappa_4$ & \shortstack{Entry-wise\\distribution} & Model & \multicolumn{1}{c}{$\Delta$Pick$\uparrow$} & \multicolumn{1}{c}{$\Delta$IR$\uparrow$} & $r_{1\%}\downarrow$ \\
\midrule
\endfirsthead
\multicolumn{13}{l}{\textit{Table~\ref{tab:full-response} continued}}\\
\toprule
Noise & (M) & (E) & (T) & $\mu$ & $\sigma$ & $\mu_3$ & $\kappa_4$ & \shortstack{Entry-wise\\distribution} & Model & \multicolumn{1}{c}{$\Delta$Pick$\uparrow$} & \multicolumn{1}{c}{$\Delta$IR$\uparrow$} & $r_{1\%}\downarrow$ \\
\midrule
\endhead
\bottomrule
\endfoot
\bottomrule
\endlastfoot
\multirow{4}{=}{Gaussian quantile control} & \multirow{4}{*}{$\checkmark$} & \multirow{4}{*}{$\checkmark$} & \multirow{4}{*}{$\checkmark$} & \multirow{4}{*}{$0.00$} & \multirow{4}{*}{$1.00$} & \multirow{4}{*}{$0.00$} & \multirow{4}{*}{$0.00$} & \multirow{4}{*}{\includegraphics[width=56pt]{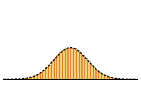}} & F.1 & $+0.02\mathbin{\pm}0.04$ & $+0.001\mathbin{\pm}0.006$ & 0.9 \\*
 &  &  &  &  &  &  &  &  & Z & $+0.01\mathbin{\pm}0.02$ & $+0.005\mathbin{\pm}0.007$ & 0.9 \\*
 &  &  &  &  &  &  &  &  & F.2 & $+0.01\mathbin{\pm}0.02$ & $+0.003\mathbin{\pm}0.017$ & 0.9 \\*
 &  &  &  &  &  &  &  &  & Q & $-0.01\mathbin{\pm}0.04$ & $+0.002\mathbin{\pm}0.016$ & 1.2 \\
\addlinespace[1.5pt]
\multirow{4}{=}{Two-point, $p=1/3$} & \multirow{4}{*}{$\checkmark$} & \multirow{4}{*}{$\checkmark$} & \multirow{4}{*}{$\checkmark$} & \multirow{4}{*}{$0.00$} & \multirow{4}{*}{$1.00$} & \multirow{4}{*}{$0.71$} & \multirow{4}{*}{$-1.50$} & \multirow{4}{*}{\includegraphics[width=56pt]{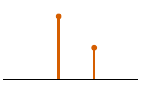}} & F.1 & $+0.01\mathbin{\pm}0.03$ & $+0.006\mathbin{\pm}0.017$ & 1.0 \\*
 &  &  &  &  &  &  &  &  & Z & $+0.02\mathbin{\pm}0.03$ & $+0.007\mathbin{\pm}0.014$ & 1.1 \\*
 &  &  &  &  &  &  &  &  & F.2 & $-0.02\mathbin{\pm}0.04$ & $-0.003\mathbin{\pm}0.016$ & 1.5 \\*
 &  &  &  &  &  &  &  &  & Q & $+0.01\mathbin{\pm}0.02$ & $-0.002\mathbin{\pm}0.007$ & 1.4 \\
\addlinespace[1.5pt]
\multirow{4}{=}{Rademacher} & \multirow{4}{*}{$\checkmark$} & \multirow{4}{*}{$\checkmark$} & \multirow{4}{*}{$\checkmark$} & \multirow{4}{*}{$0.00$} & \multirow{4}{*}{$1.00$} & \multirow{4}{*}{$0.00$} & \multirow{4}{*}{$-2.00$} & \multirow{4}{*}{\includegraphics[width=56pt]{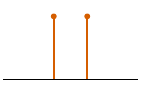}} & F.1 & $+0.01\mathbin{\pm}0.04$ & $+0.009\mathbin{\pm}0.009$ & 0.6 \\*
 &  &  &  &  &  &  &  &  & Z & $+0.01\mathbin{\pm}0.04$ & $+0.004\mathbin{\pm}0.009$ & 0.5 \\*
 &  &  &  &  &  &  &  &  & F.2 & $+0.01\mathbin{\pm}0.03$ & $+0.001\mathbin{\pm}0.010$ & 1.2 \\*
 &  &  &  &  &  &  &  &  & Q & $+0.01\mathbin{\pm}0.02$ & $-0.002\mathbin{\pm}0.008$ & 1.2 \\
\addlinespace[1.5pt]
\multirow{4}{=}{Bernoulli $(0.5)$} & \multirow{4}{*}{$\times$} & \multirow{4}{*}{$\times$} & \multirow{4}{*}{$\checkmark$} & \multirow{4}{*}{$0.50$} & \multirow{4}{*}{$0.50$} & \multirow{4}{*}{$0.00$} & \multirow{4}{*}{$-2.00$} & \multirow{4}{*}{\includegraphics[width=56pt]{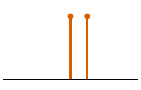}} & F.1 & $-7.03\mathbin{\pm}0.73$ & $-3.974\mathbin{\pm}0.132$ & 100.0 \\*
 &  &  &  &  &  &  &  &  & Z & $-7.09\mathbin{\pm}0.83$ & $-3.810\mathbin{\pm}0.225$ & 100.0 \\*
 &  &  &  &  &  &  &  &  & F.2 & $-8.36\mathbin{\pm}1.22$ & $-3.850\mathbin{\pm}0.258$ & 100.0 \\*
 &  &  &  &  &  &  &  &  & Q & $-7.80\mathbin{\pm}1.16$ & $-3.917\mathbin{\pm}0.208$ & 100.0 \\
\addlinespace[1.5pt]
\multirow{4}{=}{Uniform, normalized} & \multirow{4}{*}{$\checkmark$} & \multirow{4}{*}{$\checkmark$} & \multirow{4}{*}{$\checkmark$} & \multirow{4}{*}{$0.00$} & \multirow{4}{*}{$1.00$} & \multirow{4}{*}{$0.00$} & \multirow{4}{*}{$-1.20$} & \multirow{4}{*}{\includegraphics[width=56pt]{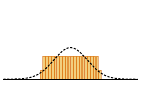}} & F.1 & $+0.00\mathbin{\pm}0.04$ & $-0.004\mathbin{\pm}0.010$ & 1.2 \\*
 &  &  &  &  &  &  &  &  & Z & $+0.02\mathbin{\pm}0.03$ & $+0.012\mathbin{\pm}0.007$ & 1.1 \\*
 &  &  &  &  &  &  &  &  & F.2 & $+0.02\mathbin{\pm}0.02$ & $+0.002\mathbin{\pm}0.016$ & 1.0 \\*
 &  &  &  &  &  &  &  &  & Q & $+0.01\mathbin{\pm}0.03$ & $+0.005\mathbin{\pm}0.012$ & 1.0 \\
\addlinespace[1.5pt]
\multirow{4}{=}{Uniform $(-1,1)$} & \multirow{4}{*}{$\times$} & \multirow{4}{*}{$\times$} & \multirow{4}{*}{$\checkmark$} & \multirow{4}{*}{$0.00$} & \multirow{4}{*}{$0.58$} & \multirow{4}{*}{$0.00$} & \multirow{4}{*}{$-1.20$} & \multirow{4}{*}{\includegraphics[width=56pt]{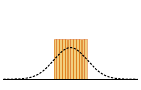}} & F.1 & $-2.63\mathbin{\pm}0.80$ & $-1.337\mathbin{\pm}0.918$ & 90.8 \\*
 &  &  &  &  &  &  &  &  & Z & $-1.14\mathbin{\pm}0.66$ & $-0.545\mathbin{\pm}0.725$ & 57.8 \\*
 &  &  &  &  &  &  &  &  & F.2 & $-0.04\mathbin{\pm}0.23$ & $+0.009\mathbin{\pm}0.097$ & 3.3 \\*
 &  &  &  &  &  &  &  &  & Q & $-1.09\mathbin{\pm}0.47$ & $-0.550\mathbin{\pm}0.440$ & 50.3 \\
\addlinespace[1.5pt]
\multirow{4}{=}{Semicircle, $r=2.1$} & \multirow{4}{*}{$\times$} & \multirow{4}{*}{$\checkmark$} & \multirow{4}{*}{$\checkmark$} & \multirow{4}{*}{$0.00$} & \multirow{4}{*}{$1.05$} & \multirow{4}{*}{$0.00$} & \multirow{4}{*}{$-1.00$} & \multirow{4}{*}{\includegraphics[width=56pt]{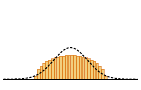}} & F.1 & $-0.14\mathbin{\pm}0.08$ & $-0.004\mathbin{\pm}0.024$ & 1.7 \\*
 &  &  &  &  &  &  &  &  & Z & $-0.02\mathbin{\pm}0.03$ & $+0.010\mathbin{\pm}0.018$ & 1.4 \\*
 &  &  &  &  &  &  &  &  & F.2 & $-0.01\mathbin{\pm}0.04$ & $-0.002\mathbin{\pm}0.024$ & 1.8 \\*
 &  &  &  &  &  &  &  &  & Q & $+0.01\mathbin{\pm}0.03$ & $+0.005\mathbin{\pm}0.018$ & 1.4 \\
\addlinespace[1.5pt]
\multirow{4}{=}{Raised cosine} & \multirow{4}{*}{$\times$} & \multirow{4}{*}{$\checkmark$} & \multirow{4}{*}{$\checkmark$} & \multirow{4}{*}{$0.00$} & \multirow{4}{*}{$1.02$} & \multirow{4}{*}{$0.00$} & \multirow{4}{*}{$-0.59$} & \multirow{4}{*}{\includegraphics[width=56pt]{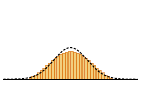}} & F.1 & $-0.05\mathbin{\pm}0.03$ & $+0.001\mathbin{\pm}0.013$ & 1.2 \\*
 &  &  &  &  &  &  &  &  & Z & $+0.00\mathbin{\pm}0.02$ & $+0.007\mathbin{\pm}0.011$ & 1.2 \\*
 &  &  &  &  &  &  &  &  & F.2 & $+0.00\mathbin{\pm}0.03$ & $+0.000\mathbin{\pm}0.024$ & 1.2 \\*
 &  &  &  &  &  &  &  &  & Q & $+0.00\mathbin{\pm}0.03$ & $+0.003\mathbin{\pm}0.009$ & 1.3 \\
\addlinespace[1.5pt]
\multirow{4}{=}{Arcsine} & \multirow{4}{*}{$\checkmark$} & \multirow{4}{*}{$\checkmark$} & \multirow{4}{*}{$\checkmark$} & \multirow{4}{*}{$0.00$} & \multirow{4}{*}{$1.00$} & \multirow{4}{*}{$0.00$} & \multirow{4}{*}{$-1.50$} & \multirow{4}{*}{\includegraphics[width=56pt]{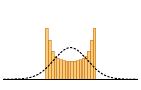}} & F.1 & $-0.01\mathbin{\pm}0.05$ & $-0.001\mathbin{\pm}0.012$ & 0.9 \\*
 &  &  &  &  &  &  &  &  & Z & $+0.00\mathbin{\pm}0.04$ & $+0.011\mathbin{\pm}0.010$ & 1.0 \\*
 &  &  &  &  &  &  &  &  & F.2 & $+0.01\mathbin{\pm}0.03$ & $-0.002\mathbin{\pm}0.017$ & 1.0 \\*
 &  &  &  &  &  &  &  &  & Q & $+0.00\mathbin{\pm}0.03$ & $+0.005\mathbin{\pm}0.011$ & 1.8 \\
\addlinespace[1.5pt]
\multirow{4}{=}{Five-level quantization} & \multirow{4}{*}{$\checkmark$} & \multirow{4}{*}{$\checkmark$} & \multirow{4}{*}{$\checkmark$} & \multirow{4}{*}{$0.00$} & \multirow{4}{*}{$1.00$} & \multirow{4}{*}{$0.00$} & \multirow{4}{*}{$-1.05$} & \multirow{4}{*}{\includegraphics[width=56pt]{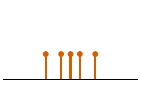}} & F.1 & $+0.01\mathbin{\pm}0.03$ & $+0.006\mathbin{\pm}0.014$ & 0.6 \\*
 &  &  &  &  &  &  &  &  & Z & $+0.00\mathbin{\pm}0.03$ & $+0.003\mathbin{\pm}0.008$ & 1.4 \\*
 &  &  &  &  &  &  &  &  & F.2 & $+0.02\mathbin{\pm}0.02$ & $+0.007\mathbin{\pm}0.018$ & 0.8 \\*
 &  &  &  &  &  &  &  &  & Q & $+0.00\mathbin{\pm}0.03$ & $+0.004\mathbin{\pm}0.012$ & 1.4 \\
\addlinespace[1.5pt]
\multirow{4}{=}{Gaussian clipped at $1.0$} & \multirow{4}{*}{$\checkmark$} & \multirow{4}{*}{$\checkmark$} & \multirow{4}{*}{$\checkmark$} & \multirow{4}{*}{$0.00$} & \multirow{4}{*}{$1.00$} & \multirow{4}{*}{$0.00$} & \multirow{4}{*}{$-1.39$} & \multirow{4}{*}{\includegraphics[width=56pt]{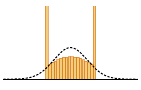}} & F.1 & $-0.01\mathbin{\pm}0.05$ & $-0.006\mathbin{\pm}0.016$ & 1.5 \\*
 &  &  &  &  &  &  &  &  & Z & $+0.01\mathbin{\pm}0.03$ & $+0.012\mathbin{\pm}0.009$ & 1.0 \\*
 &  &  &  &  &  &  &  &  & F.2 & $+0.01\mathbin{\pm}0.03$ & $-0.002\mathbin{\pm}0.020$ & 1.1 \\*
 &  &  &  &  &  &  &  &  & Q & $+0.00\mathbin{\pm}0.03$ & $+0.004\mathbin{\pm}0.012$ & 1.3 \\
\addlinespace[1.5pt]
\multirow{4}{=}{Gaussian clipped at $1.5$} & \multirow{4}{*}{$\checkmark$} & \multirow{4}{*}{$\checkmark$} & \multirow{4}{*}{$\checkmark$} & \multirow{4}{*}{$0.00$} & \multirow{4}{*}{$1.00$} & \multirow{4}{*}{$0.00$} & \multirow{4}{*}{$-0.96$} & \multirow{4}{*}{\includegraphics[width=56pt]{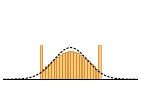}} & F.1 & $-0.01\mathbin{\pm}0.04$ & $+0.000\mathbin{\pm}0.009$ & 1.0 \\*
 &  &  &  &  &  &  &  &  & Z & $+0.00\mathbin{\pm}0.03$ & $+0.012\mathbin{\pm}0.009$ & 1.1 \\*
 &  &  &  &  &  &  &  &  & F.2 & $+0.02\mathbin{\pm}0.02$ & $+0.003\mathbin{\pm}0.016$ & 1.1 \\*
 &  &  &  &  &  &  &  &  & Q & $-0.01\mathbin{\pm}0.04$ & $+0.007\mathbin{\pm}0.012$ & 1.1 \\
\addlinespace[1.5pt]
\multirow{4}{=}{Skewed bumps} & \multirow{4}{*}{$\checkmark$} & \multirow{4}{*}{$\checkmark$} & \multirow{4}{*}{$\checkmark$} & \multirow{4}{*}{$0.00$} & \multirow{4}{*}{$1.00$} & \multirow{4}{*}{$0.58$} & \multirow{4}{*}{$-1.31$} & \multirow{4}{*}{\includegraphics[width=56pt]{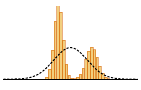}} & F.1 & $+0.00\mathbin{\pm}0.04$ & $+0.001\mathbin{\pm}0.008$ & 0.6 \\*
 &  &  &  &  &  &  &  &  & Z & $+0.02\mathbin{\pm}0.03$ & $+0.005\mathbin{\pm}0.010$ & 0.7 \\*
 &  &  &  &  &  &  &  &  & F.2 & $+0.00\mathbin{\pm}0.03$ & $-0.001\mathbin{\pm}0.012$ & 1.0 \\*
 &  &  &  &  &  &  &  &  & Q & $-0.01\mathbin{\pm}0.02$ & $-0.004\mathbin{\pm}0.010$ & 1.6 \\
\addlinespace[1.5pt]
\multirow{4}{=}{\shortstack[l]{Beta\\$(2.05,1.95)$}} & \multirow{4}{*}{$\times$} & \multirow{4}{*}{$\checkmark$} & \multirow{4}{*}{$\checkmark$} & \multirow{4}{*}{$0.06$} & \multirow{4}{*}{$1.00$} & \multirow{4}{*}{$-0.04$} & \multirow{4}{*}{$-0.86$} & \multirow{4}{*}{\includegraphics[width=56pt]{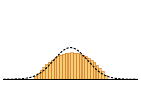}} & F.1 & $-0.77\mathbin{\pm}0.29$ & $-0.064\mathbin{\pm}0.093$ & 26.6 \\*
 &  &  &  &  &  &  &  &  & Z & $-0.30\mathbin{\pm}0.19$ & $-0.048\mathbin{\pm}0.058$ & 11.8 \\*
 &  &  &  &  &  &  &  &  & F.2 & $-1.36\mathbin{\pm}0.49$ & $-0.036\mathbin{\pm}0.057$ & 69.0 \\*
 &  &  &  &  &  &  &  &  & Q & $-0.94\mathbin{\pm}0.28$ & $-0.271\mathbin{\pm}0.195$ & 44.1 \\
\addlinespace[1.5pt]
\multirow{4}{=}{Wave} & \multirow{4}{*}{$\checkmark$} & \multirow{4}{*}{$\checkmark$} & \multirow{4}{*}{$\checkmark$} & \multirow{4}{*}{$0.00$} & \multirow{4}{*}{$1.00$} & \multirow{4}{*}{$0.00$} & \multirow{4}{*}{$-1.07$} & \multirow{4}{*}{\includegraphics[width=56pt]{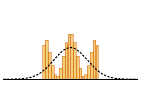}} & F.1 & $+0.00\mathbin{\pm}0.04$ & $+0.004\mathbin{\pm}0.010$ & 0.5 \\*
 &  &  &  &  &  &  &  &  & Z & $+0.01\mathbin{\pm}0.03$ & $+0.010\mathbin{\pm}0.009$ & 0.5 \\*
 &  &  &  &  &  &  &  &  & F.2 & $+0.01\mathbin{\pm}0.02$ & $+0.002\mathbin{\pm}0.014$ & 1.4 \\*
 &  &  &  &  &  &  &  &  & Q & $+0.01\mathbin{\pm}0.03$ & $+0.008\mathbin{\pm}0.013$ & 1.2 \\
\addlinespace[1.5pt]
\multirow{4}{=}{Gaussian clipped at $2.0$} & \multirow{4}{*}{$\checkmark$} & \multirow{4}{*}{$\checkmark$} & \multirow{4}{*}{$\checkmark$} & \multirow{4}{*}{$0.00$} & \multirow{4}{*}{$1.00$} & \multirow{4}{*}{$0.00$} & \multirow{4}{*}{$-0.55$} & \multirow{4}{*}{\includegraphics[width=56pt]{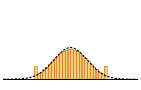}} & F.1 & $+0.02\mathbin{\pm}0.04$ & $+0.008\mathbin{\pm}0.008$ & 1.0 \\*
 &  &  &  &  &  &  &  &  & Z & $+0.01\mathbin{\pm}0.03$ & $+0.006\mathbin{\pm}0.007$ & 1.1 \\*
 &  &  &  &  &  &  &  &  & F.2 & $+0.01\mathbin{\pm}0.02$ & $+0.004\mathbin{\pm}0.017$ & 1.1 \\*
 &  &  &  &  &  &  &  &  & Q & $+0.00\mathbin{\pm}0.04$ & $+0.001\mathbin{\pm}0.012$ & 0.6 \\
\addlinespace[1.5pt]
\multirow{4}{=}{Two-point, $p=1/4$} & \multirow{4}{*}{$\checkmark$} & \multirow{4}{*}{$\checkmark$} & \multirow{4}{*}{$\checkmark$} & \multirow{4}{*}{$0.00$} & \multirow{4}{*}{$1.00$} & \multirow{4}{*}{$1.15$} & \multirow{4}{*}{$-0.67$} & \multirow{4}{*}{\includegraphics[width=56pt]{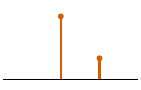}} & F.1 & $+0.01\mathbin{\pm}0.02$ & $+0.007\mathbin{\pm}0.012$ & 1.2 \\*
 &  &  &  &  &  &  &  &  & Z & $+0.01\mathbin{\pm}0.03$ & $+0.012\mathbin{\pm}0.016$ & 0.7 \\*
 &  &  &  &  &  &  &  &  & F.2 & $-0.01\mathbin{\pm}0.05$ & $+0.000\mathbin{\pm}0.011$ & 1.1 \\*
 &  &  &  &  &  &  &  &  & Q & $+0.01\mathbin{\pm}0.03$ & $+0.004\mathbin{\pm}0.013$ & 0.9 \\
\addlinespace[1.5pt]
\multirow{4}{=}{Triangular} & \multirow{4}{*}{$\checkmark$} & \multirow{4}{*}{$\checkmark$} & \multirow{4}{*}{$\checkmark$} & \multirow{4}{*}{$0.00$} & \multirow{4}{*}{$1.00$} & \multirow{4}{*}{$0.00$} & \multirow{4}{*}{$-0.60$} & \multirow{4}{*}{\includegraphics[width=56pt]{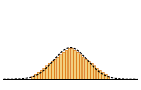}} & F.1 & $+0.02\mathbin{\pm}0.03$ & $+0.007\mathbin{\pm}0.006$ & 1.1 \\*
 &  &  &  &  &  &  &  &  & Z & $+0.00\mathbin{\pm}0.03$ & $+0.007\mathbin{\pm}0.005$ & 1.1 \\*
 &  &  &  &  &  &  &  &  & F.2 & $+0.01\mathbin{\pm}0.02$ & $+0.006\mathbin{\pm}0.018$ & 1.1 \\*
 &  &  &  &  &  &  &  &  & Q & $+0.00\mathbin{\pm}0.03$ & $+0.003\mathbin{\pm}0.012$ & 1.0 \\
\addlinespace[1.5pt]
\multirow{4}{=}{Four-point} & \multirow{4}{*}{$\checkmark$} & \multirow{4}{*}{$\checkmark$} & \multirow{4}{*}{$\checkmark$} & \multirow{4}{*}{$0.00$} & \multirow{4}{*}{$1.00$} & \multirow{4}{*}{$0.32$} & \multirow{4}{*}{$-0.33$} & \multirow{4}{*}{\includegraphics[width=56pt]{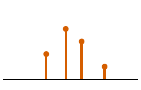}} & F.1 & $+0.02\mathbin{\pm}0.03$ & $-0.001\mathbin{\pm}0.013$ & 0.9 \\*
 &  &  &  &  &  &  &  &  & Z & $+0.01\mathbin{\pm}0.03$ & $+0.008\mathbin{\pm}0.006$ & 0.7 \\*
 &  &  &  &  &  &  &  &  & F.2 & $+0.02\mathbin{\pm}0.02$ & $+0.011\mathbin{\pm}0.018$ & 0.7 \\*
 &  &  &  &  &  &  &  &  & Q & $-0.01\mathbin{\pm}0.03$ & $-0.004\mathbin{\pm}0.007$ & 1.3 \\
\addlinespace[1.5pt]
\multirow{4}{=}{Wedge} & \multirow{4}{*}{$\checkmark$} & \multirow{4}{*}{$\checkmark$} & \multirow{4}{*}{$\checkmark$} & \multirow{4}{*}{$0.00$} & \multirow{4}{*}{$1.00$} & \multirow{4}{*}{$-0.84$} & \multirow{4}{*}{$0.02$} & \multirow{4}{*}{\includegraphics[width=56pt]{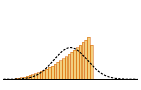}} & F.1 & $+0.02\mathbin{\pm}0.03$ & $+0.002\mathbin{\pm}0.011$ & 0.6 \\*
 &  &  &  &  &  &  &  &  & Z & $+0.01\mathbin{\pm}0.03$ & $+0.004\mathbin{\pm}0.018$ & 0.6 \\*
 &  &  &  &  &  &  &  &  & F.2 & $+0.00\mathbin{\pm}0.05$ & $+0.005\mathbin{\pm}0.010$ & 1.1 \\*
 &  &  &  &  &  &  &  &  & Q & $+0.00\mathbin{\pm}0.05$ & $+0.001\mathbin{\pm}0.013$ & 1.1 \\
\addlinespace[1.5pt]
\multirow{4}{=}{Three-point, $\mu_3=-1$} & \multirow{4}{*}{$\checkmark$} & \multirow{4}{*}{$\times$} & \multirow{4}{*}{$\checkmark$} & \multirow{4}{*}{$0.00$} & \multirow{4}{*}{$1.00$} & \multirow{4}{*}{$-1.00$} & \multirow{4}{*}{$0.00$} & \multirow{4}{*}{\includegraphics[width=56pt]{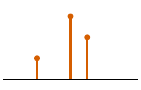}} & F.1 & $+0.01\mathbin{\pm}0.04$ & $-0.001\mathbin{\pm}0.011$ & 1.3 \\*
 &  &  &  &  &  &  &  &  & Z & $+0.00\mathbin{\pm}0.04$ & $+0.007\mathbin{\pm}0.015$ & 1.3 \\*
 &  &  &  &  &  &  &  &  & F.2 & $-0.01\mathbin{\pm}0.06$ & $+0.002\mathbin{\pm}0.013$ & 1.3 \\*
 &  &  &  &  &  &  &  &  & Q & $-0.01\mathbin{\pm}0.03$ & $+0.000\mathbin{\pm}0.005$ & 0.9 \\
\addlinespace[1.5pt]
\multirow{4}{=}{Three-point, $\mu_3=+1$} & \multirow{4}{*}{$\checkmark$} & \multirow{4}{*}{$\times$} & \multirow{4}{*}{$\checkmark$} & \multirow{4}{*}{$0.00$} & \multirow{4}{*}{$1.00$} & \multirow{4}{*}{$1.00$} & \multirow{4}{*}{$0.00$} & \multirow{4}{*}{\includegraphics[width=56pt]{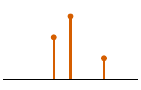}} & F.1 & $+0.00\mathbin{\pm}0.04$ & $-0.004\mathbin{\pm}0.011$ & 1.6 \\*
 &  &  &  &  &  &  &  &  & Z & $+0.00\mathbin{\pm}0.04$ & $+0.000\mathbin{\pm}0.010$ & 1.3 \\*
 &  &  &  &  &  &  &  &  & F.2 & $-0.03\mathbin{\pm}0.05$ & $-0.006\mathbin{\pm}0.016$ & 1.5 \\*
 &  &  &  &  &  &  &  &  & Q & $+0.01\mathbin{\pm}0.02$ & $-0.002\mathbin{\pm}0.008$ & 1.3 \\
\addlinespace[1.5pt]
\multirow{4}{=}{Three-point, $a=2$} & \multirow{4}{*}{$\checkmark$} & \multirow{4}{*}{$\times$} & \multirow{4}{*}{$\checkmark$} & \multirow{4}{*}{$0.00$} & \multirow{4}{*}{$1.00$} & \multirow{4}{*}{$0.00$} & \multirow{4}{*}{$1.00$} & \multirow{4}{*}{\includegraphics[width=56pt]{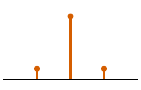}} & F.1 & $+0.02\mathbin{\pm}0.05$ & $+0.003\mathbin{\pm}0.014$ & 0.8 \\*
 &  &  &  &  &  &  &  &  & Z & $+0.01\mathbin{\pm}0.02$ & $+0.004\mathbin{\pm}0.013$ & 0.8 \\*
 &  &  &  &  &  &  &  &  & F.2 & $+0.02\mathbin{\pm}0.03$ & $+0.007\mathbin{\pm}0.013$ & 0.3 \\*
 &  &  &  &  &  &  &  &  & Q & $+0.00\mathbin{\pm}0.03$ & $+0.002\mathbin{\pm}0.011$ & 0.9 \\
\addlinespace[1.5pt]
\multirow{4}{=}{Three-point, $a=3$} & \multirow{4}{*}{$\checkmark$} & \multirow{4}{*}{$\times$} & \multirow{4}{*}{$\checkmark$} & \multirow{4}{*}{$0.00$} & \multirow{4}{*}{$1.00$} & \multirow{4}{*}{$0.00$} & \multirow{4}{*}{$6.00$} & \multirow{4}{*}{\includegraphics[width=56pt]{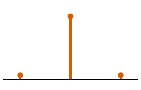}} & F.1 & $+0.01\mathbin{\pm}0.06$ & $-0.016\mathbin{\pm}0.020$ & 1.4 \\*
 &  &  &  &  &  &  &  &  & Z & $-0.18\mathbin{\pm}0.29$ & $-0.013\mathbin{\pm}0.043$ & 10.0 \\*
 &  &  &  &  &  &  &  &  & F.2 & $+0.00\mathbin{\pm}0.03$ & $+0.003\mathbin{\pm}0.007$ & 1.0 \\*
 &  &  &  &  &  &  &  &  & Q & $+0.00\mathbin{\pm}0.02$ & $-0.006\mathbin{\pm}0.011$ & 1.6 \\
\addlinespace[1.5pt]
\multirow{4}{=}{Three-point, $a=4$} & \multirow{4}{*}{$\checkmark$} & \multirow{4}{*}{$\times$} & \multirow{4}{*}{$\checkmark$} & \multirow{4}{*}{$0.00$} & \multirow{4}{*}{$1.00$} & \multirow{4}{*}{$0.00$} & \multirow{4}{*}{$13.00$} & \multirow{4}{*}{\includegraphics[width=56pt]{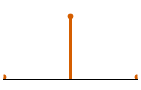}} & F.1 & $-0.43\mathbin{\pm}0.31$ & $-0.102\mathbin{\pm}0.154$ & 12.9 \\*
 &  &  &  &  &  &  &  &  & Z & $-0.95\mathbin{\pm}0.73$ & $-0.144\mathbin{\pm}0.226$ & 46.9 \\*
 &  &  &  &  &  &  &  &  & F.2 & $-0.02\mathbin{\pm}0.03$ & $+0.001\mathbin{\pm}0.014$ & 1.9 \\*
 &  &  &  &  &  &  &  &  & Q & $-0.03\mathbin{\pm}0.03$ & $+0.006\mathbin{\pm}0.023$ & 2.1 \\
\addlinespace[1.5pt]
\multirow{4}{=}{Two-point, $p=0.05$} & \multirow{4}{*}{$\checkmark$} & \multirow{4}{*}{$\times$} & \multirow{4}{*}{$\checkmark$} & \multirow{4}{*}{$0.00$} & \multirow{4}{*}{$1.00$} & \multirow{4}{*}{$4.13$} & \multirow{4}{*}{$15.05$} & \multirow{4}{*}{\includegraphics[width=56pt]{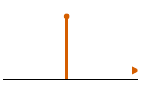}} & F.1 & $-0.97\mathbin{\pm}0.58$ & $-0.276\mathbin{\pm}0.477$ & 35.6 \\*
 &  &  &  &  &  &  &  &  & Z & $-1.32\mathbin{\pm}0.90$ & $-0.277\mathbin{\pm}0.452$ & 60.5 \\*
 &  &  &  &  &  &  &  &  & F.2 & $-0.19\mathbin{\pm}0.18$ & $-0.012\mathbin{\pm}0.047$ & 9.0 \\*
 &  &  &  &  &  &  &  &  & Q & $-0.04\mathbin{\pm}0.04$ & $-0.020\mathbin{\pm}0.023$ & 2.1 \\
\addlinespace[1.5pt]
\multirow{4}{=}{Three-point, $a=6$} & \multirow{4}{*}{$\checkmark$} & \multirow{4}{*}{$\times$} & \multirow{4}{*}{$\checkmark$} & \multirow{4}{*}{$0.00$} & \multirow{4}{*}{$1.00$} & \multirow{4}{*}{$0.00$} & \multirow{4}{*}{$33.00$} & \multirow{4}{*}{\includegraphics[width=56pt]{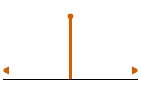}} & F.1 & $-3.41\mathbin{\pm}0.83$ & $-1.245\mathbin{\pm}0.857$ & 96.3 \\*
 &  &  &  &  &  &  &  &  & Z & $-3.00\mathbin{\pm}0.94$ & $-0.875\mathbin{\pm}0.673$ & 97.6 \\*
 &  &  &  &  &  &  &  &  & F.2 & $-0.14\mathbin{\pm}0.09$ & $-0.022\mathbin{\pm}0.033$ & 3.7 \\*
 &  &  &  &  &  &  &  &  & Q & $-0.25\mathbin{\pm}0.16$ & $-0.119\mathbin{\pm}0.192$ & 12.0 \\
\addlinespace[1.5pt]
\multirow{4}{=}{Two-point, $p=0.02$} & \multirow{4}{*}{$\checkmark$} & \multirow{4}{*}{$\times$} & \multirow{4}{*}{$\checkmark$} & \multirow{4}{*}{$0.00$} & \multirow{4}{*}{$1.00$} & \multirow{4}{*}{$6.86$} & \multirow{4}{*}{$45.02$} & \multirow{4}{*}{\includegraphics[width=56pt]{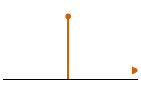}} & F.1 & $-4.03\mathbin{\pm}0.60$ & $-1.504\mathbin{\pm}0.813$ & 100.0 \\*
 &  &  &  &  &  &  &  &  & Z & $-4.10\mathbin{\pm}0.94$ & $-1.419\mathbin{\pm}0.769$ & 100.0 \\*
 &  &  &  &  &  &  &  &  & F.2 & $-1.39\mathbin{\pm}0.54$ & $-0.101\mathbin{\pm}0.177$ & 61.9 \\*
 &  &  &  &  &  &  &  &  & Q & $-0.57\mathbin{\pm}0.27$ & $-0.149\mathbin{\pm}0.237$ & 30.3 \\
\addlinespace[1.5pt]
\multirow{4}{=}{Gaussian body + $\pm10$ spikes} & \multirow{4}{*}{$\checkmark$} & \multirow{4}{*}{$\times$} & \multirow{4}{*}{$\times$} & \multirow{4}{*}{$0.00$} & \multirow{4}{*}{$1.00$} & \multirow{4}{*}{$0.00$} & $0.29$ & \multirow{4}{*}{\includegraphics[width=56pt]{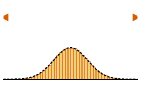}} & F.1 & $+0.00\mathbin{\pm}0.04$ & $-0.003\mathbin{\pm}0.007$ & 1.0 \\*
 &  &  &  &  &  &  & $0.29$ &  & Z & $-0.01\mathbin{\pm}0.02$ & $+0.003\mathbin{\pm}0.009$ & 1.4 \\*
 &  &  &  &  &  &  & $0.04$ &  & F.2 & $+0.01\mathbin{\pm}0.02$ & $+0.002\mathbin{\pm}0.015$ & 1.4 \\*
 &  &  &  &  &  &  & $0.07$ &  & Q & $-0.01\mathbin{\pm}0.04$ & $+0.001\mathbin{\pm}0.016$ & 1.4 \\
\addlinespace[1.5pt]
\multirow{4}{=}{Gaussian body + $\pm20$ spikes} & \multirow{4}{*}{$\checkmark$} & \multirow{4}{*}{$\times$} & \multirow{4}{*}{$\times$} & \multirow{4}{*}{$0.00$} & \multirow{4}{*}{$1.00$} & \multirow{4}{*}{$0.00$} & $4.81$ & \multirow{4}{*}{\includegraphics[width=56pt]{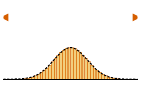}} & F.1 & $-0.16\mathbin{\pm}0.13$ & $-0.051\mathbin{\pm}0.105$ & 4.6 \\*
 &  &  &  &  &  &  & $4.81$ &  & Z & $-0.36\mathbin{\pm}0.18$ & $-0.062\mathbin{\pm}0.086$ & 20.1 \\*
 &  &  &  &  &  &  & $0.60$ &  & F.2 & $+0.01\mathbin{\pm}0.03$ & $+0.005\mathbin{\pm}0.014$ & 0.9 \\*
 &  &  &  &  &  &  & $1.20$ &  & Q & $-0.02\mathbin{\pm}0.03$ & $+0.000\mathbin{\pm}0.015$ & 1.1 \\
\addlinespace[1.5pt]
\multirow{4}{=}{Gumbel, original} & \multirow{4}{*}{$\times$} & \multirow{4}{*}{$\times$} & \multirow{4}{*}{$\times$} & \multirow{4}{*}{$0.58$} & \multirow{4}{*}{$1.28$} & \multirow{4}{*}{$1.14$} & \multirow{4}{*}{$2.40$} & \multirow{4}{*}{\includegraphics[width=56pt]{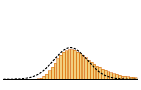}} & F.1 & $-7.87\mathbin{\pm}0.80$ & $-3.976\mathbin{\pm}0.132$ & 100.0 \\*
 &  &  &  &  &  &  &  &  & Z & $-7.63\mathbin{\pm}0.89$ & $-3.874\mathbin{\pm}0.228$ & 100.0 \\*
 &  &  &  &  &  &  &  &  & F.2 & $-8.12\mathbin{\pm}1.09$ & $-3.853\mathbin{\pm}0.258$ & 100.0 \\*
 &  &  &  &  &  &  &  &  & Q & $-7.67\mathbin{\pm}1.10$ & $-3.916\mathbin{\pm}0.208$ & 100.0 \\
\addlinespace[1.5pt]
\multirow{4}{=}{Gumbel, centered} & \multirow{4}{*}{$\times$} & \multirow{4}{*}{$\times$} & \multirow{4}{*}{$\times$} & \multirow{4}{*}{$0.00$} & \multirow{4}{*}{$1.28$} & \multirow{4}{*}{$1.14$} & \multirow{4}{*}{$2.40$} & \multirow{4}{*}{\includegraphics[width=56pt]{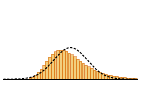}} & F.1 & $-1.21\mathbin{\pm}0.38$ & $-0.210\mathbin{\pm}0.120$ & 47.5 \\*
 &  &  &  &  &  &  &  &  & Z & $-0.54\mathbin{\pm}0.37$ & $-0.062\mathbin{\pm}0.084$ & 26.7 \\*
 &  &  &  &  &  &  &  &  & F.2 & $-0.54\mathbin{\pm}0.19$ & $-0.039\mathbin{\pm}0.098$ & 24.5 \\*
 &  &  &  &  &  &  &  &  & Q & $-0.56\mathbin{\pm}0.12$ & $-0.038\mathbin{\pm}0.111$ & 21.3 \\
\addlinespace[1.5pt]
\multirow{4}{=}{Gumbel, normalized} & \multirow{4}{*}{$\checkmark$} & \multirow{4}{*}{$\times$} & \multirow{4}{*}{$\times$} & \multirow{4}{*}{$0.00$} & \multirow{4}{*}{$1.00$} & \multirow{4}{*}{$1.14$} & \multirow{4}{*}{$2.40$} & \multirow{4}{*}{\includegraphics[width=56pt]{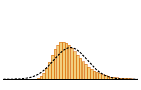}} & F.1 & $+0.01\mathbin{\pm}0.04$ & $-0.006\mathbin{\pm}0.011$ & 0.6 \\*
 &  &  &  &  &  &  &  &  & Z & $-0.03\mathbin{\pm}0.05$ & $+0.000\mathbin{\pm}0.012$ & 2.7 \\*
 &  &  &  &  &  &  &  &  & F.2 & $-0.01\mathbin{\pm}0.04$ & $+0.000\mathbin{\pm}0.019$ & 1.4 \\*
 &  &  &  &  &  &  &  &  & Q & $+0.00\mathbin{\pm}0.03$ & $-0.004\mathbin{\pm}0.009$ & 1.0 \\
\addlinespace[1.5pt]
\multirow{4}{=}{$\Gamma(4)$} & \multirow{4}{*}{$\checkmark$} & \multirow{4}{*}{$\times$} & \multirow{4}{*}{$\times$} & \multirow{4}{*}{$0.00$} & \multirow{4}{*}{$1.00$} & \multirow{4}{*}{$1.00$} & \multirow{4}{*}{$1.50$} & \multirow{4}{*}{\includegraphics[width=56pt]{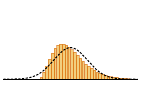}} & F.1 & $+0.02\mathbin{\pm}0.04$ & $-0.002\mathbin{\pm}0.008$ & 0.6 \\*
 &  &  &  &  &  &  &  &  & Z & $+0.00\mathbin{\pm}0.02$ & $+0.000\mathbin{\pm}0.009$ & 1.4 \\*
 &  &  &  &  &  &  &  &  & F.2 & $-0.01\mathbin{\pm}0.03$ & $+0.003\mathbin{\pm}0.018$ & 1.2 \\*
 &  &  &  &  &  &  &  &  & Q & $+0.00\mathbin{\pm}0.04$ & $-0.005\mathbin{\pm}0.009$ & 1.3 \\
\addlinespace[1.5pt]
\multirow{4}{=}{Reflected $\Gamma(4)$} & \multirow{4}{*}{$\checkmark$} & \multirow{4}{*}{$\times$} & \multirow{4}{*}{$\times$} & \multirow{4}{*}{$0.00$} & \multirow{4}{*}{$1.00$} & \multirow{4}{*}{$-1.00$} & \multirow{4}{*}{$1.50$} & \multirow{4}{*}{\includegraphics[width=56pt]{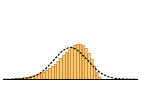}} & F.1 & $+0.01\mathbin{\pm}0.03$ & $+0.000\mathbin{\pm}0.009$ & 0.6 \\*
 &  &  &  &  &  &  &  &  & Z & $-0.02\mathbin{\pm}0.02$ & $+0.004\mathbin{\pm}0.021$ & 1.5 \\*
 &  &  &  &  &  &  &  &  & F.2 & $+0.00\mathbin{\pm}0.06$ & $+0.008\mathbin{\pm}0.016$ & 1.3 \\*
 &  &  &  &  &  &  &  &  & Q & $+0.01\mathbin{\pm}0.02$ & $+0.005\mathbin{\pm}0.013$ & 0.7 \\
\addlinespace[1.5pt]
\multirow{4}{=}{Double Gamma, $k=4$} & \multirow{4}{*}{$\checkmark$} & \multirow{4}{*}{$\checkmark$} & \multirow{4}{*}{$\times$} & \multirow{4}{*}{$0.00$} & \multirow{4}{*}{$1.00$} & \multirow{4}{*}{$0.00$} & \multirow{4}{*}{$-0.90$} & \multirow{4}{*}{\includegraphics[width=56pt]{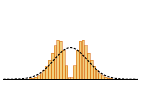}} & F.1 & $+0.01\mathbin{\pm}0.04$ & $+0.000\mathbin{\pm}0.012$ & 1.0 \\*
 &  &  &  &  &  &  &  &  & Z & $+0.01\mathbin{\pm}0.03$ & $+0.004\mathbin{\pm}0.011$ & 1.2 \\*
 &  &  &  &  &  &  &  &  & F.2 & $+0.02\mathbin{\pm}0.02$ & $+0.004\mathbin{\pm}0.010$ & 0.9 \\*
 &  &  &  &  &  &  &  &  & Q & $+0.00\mathbin{\pm}0.03$ & $-0.001\mathbin{\pm}0.013$ & 0.7 \\
\addlinespace[1.5pt]
\multirow{4}{=}{Double Weibull, $k=3/2$} & \multirow{4}{*}{$\checkmark$} & \multirow{4}{*}{$\checkmark$} & \multirow{4}{*}{$\times$} & \multirow{4}{*}{$0.00$} & \multirow{4}{*}{$1.00$} & \multirow{4}{*}{$0.00$} & \multirow{4}{*}{$-0.17$} & \multirow{4}{*}{\includegraphics[width=56pt]{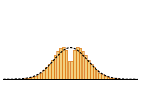}} & F.1 & $+0.01\mathbin{\pm}0.05$ & $+0.006\mathbin{\pm}0.007$ & 0.9 \\*
 &  &  &  &  &  &  &  &  & Z & $+0.00\mathbin{\pm}0.03$ & $+0.004\mathbin{\pm}0.009$ & 0.8 \\*
 &  &  &  &  &  &  &  &  & F.2 & $+0.01\mathbin{\pm}0.02$ & $+0.004\mathbin{\pm}0.015$ & 1.3 \\*
 &  &  &  &  &  &  &  &  & Q & $+0.00\mathbin{\pm}0.03$ & $+0.002\mathbin{\pm}0.014$ & 0.7 \\
\addlinespace[1.5pt]
\multirow{4}{=}{Student $t_7$} & \multirow{4}{*}{$\checkmark$} & \multirow{4}{*}{$\times$} & \multirow{4}{*}{$\times$} & \multirow{4}{*}{$0.00$} & \multirow{4}{*}{$1.00$} & \multirow{4}{*}{$0.00$} & \multirow{4}{*}{$2.00$} & \multirow{4}{*}{\includegraphics[width=56pt]{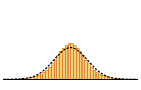}} & F.1 & $+0.02\mathbin{\pm}0.03$ & $-0.005\mathbin{\pm}0.005$ & 0.6 \\*
 &  &  &  &  &  &  &  &  & Z & $-0.01\mathbin{\pm}0.03$ & $+0.005\mathbin{\pm}0.014$ & 1.9 \\*
 &  &  &  &  &  &  &  &  & F.2 & $+0.01\mathbin{\pm}0.02$ & $+0.007\mathbin{\pm}0.015$ & 0.8 \\*
 &  &  &  &  &  &  &  &  & Q & $+0.01\mathbin{\pm}0.03$ & $+0.003\mathbin{\pm}0.013$ & 0.8 \\
\addlinespace[1.5pt]
\multirow{4}{=}{Laplace, normalized} & \multirow{4}{*}{$\checkmark$} & \multirow{4}{*}{$\times$} & \multirow{4}{*}{$\times$} & \multirow{4}{*}{$0.00$} & \multirow{4}{*}{$1.00$} & \multirow{4}{*}{$0.00$} & \multirow{4}{*}{$3.00$} & \multirow{4}{*}{\includegraphics[width=56pt]{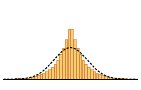}} & F.1 & $+0.01\mathbin{\pm}0.04$ & $-0.014\mathbin{\pm}0.012$ & 1.4 \\*
 &  &  &  &  &  &  &  &  & Z & $-0.03\mathbin{\pm}0.06$ & $+0.004\mathbin{\pm}0.018$ & 2.4 \\*
 &  &  &  &  &  &  &  &  & F.2 & $+0.00\mathbin{\pm}0.02$ & $+0.006\mathbin{\pm}0.014$ & 1.2 \\*
 &  &  &  &  &  &  &  &  & Q & $+0.01\mathbin{\pm}0.03$ & $+0.004\mathbin{\pm}0.012$ & 1.2 \\
\addlinespace[1.5pt]
\multirow{4}{=}{Laplace, scale $1$} & \multirow{4}{*}{$\times$} & \multirow{4}{*}{$\times$} & \multirow{4}{*}{$\times$} & \multirow{4}{*}{$0.00$} & \multirow{4}{*}{$1.41$} & \multirow{4}{*}{$0.00$} & \multirow{4}{*}{$3.00$} & \multirow{4}{*}{\includegraphics[width=56pt]{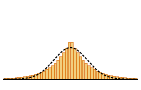}} & F.1 & $-2.05\mathbin{\pm}0.39$ & $-0.506\mathbin{\pm}0.286$ & 82.5 \\*
 &  &  &  &  &  &  &  &  & Z & $-1.08\mathbin{\pm}0.50$ & $-0.139\mathbin{\pm}0.143$ & 59.3 \\*
 &  &  &  &  &  &  &  &  & F.2 & $-1.11\mathbin{\pm}0.43$ & $-0.096\mathbin{\pm}0.151$ & 56.0 \\*
 &  &  &  &  &  &  &  &  & Q & $-1.30\mathbin{\pm}0.21$ & $-0.139\mathbin{\pm}0.179$ & 70.9 \\
\addlinespace[1.5pt]
\multirow{4}{=}{Student $t_5$} & \multirow{4}{*}{$\checkmark$} & \multirow{4}{*}{$\times$} & \multirow{4}{*}{$\times$} & \multirow{4}{*}{$0.00$} & \multirow{4}{*}{$1.00$} & \multirow{4}{*}{$0.00$} & \multirow{4}{*}{$6.00$} & \multirow{4}{*}{\includegraphics[width=56pt]{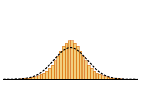}} & F.1 & $-0.04\mathbin{\pm}0.07$ & $-0.025\mathbin{\pm}0.044$ & 1.6 \\*
 &  &  &  &  &  &  &  &  & Z & $-0.28\mathbin{\pm}0.22$ & $-0.032\mathbin{\pm}0.054$ & 15.2 \\*
 &  &  &  &  &  &  &  &  & F.2 & $-0.01\mathbin{\pm}0.02$ & $+0.006\mathbin{\pm}0.019$ & 1.1 \\*
 &  &  &  &  &  &  &  &  & Q & $+0.00\mathbin{\pm}0.04$ & $-0.002\mathbin{\pm}0.010$ & 0.8 \\
\addlinespace[1.5pt]
\multirow{4}{=}{Exponential, rate $1$} & \multirow{4}{*}{$\times$} & \multirow{4}{*}{$\times$} & \multirow{4}{*}{$\times$} & \multirow{4}{*}{$1.00$} & \multirow{4}{*}{$1.00$} & \multirow{4}{*}{$2.00$} & \multirow{4}{*}{$6.00$} & \multirow{4}{*}{\includegraphics[width=56pt]{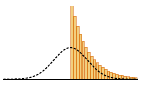}} & F.1 & $-7.60\mathbin{\pm}0.80$ & $-3.979\mathbin{\pm}0.133$ & 100.0 \\*
 &  &  &  &  &  &  &  &  & Z & $-7.56\mathbin{\pm}0.88$ & $-3.872\mathbin{\pm}0.227$ & 100.0 \\*
 &  &  &  &  &  &  &  &  & F.2 & $-8.44\mathbin{\pm}1.20$ & $-3.852\mathbin{\pm}0.259$ & 100.0 \\*
 &  &  &  &  &  &  &  &  & Q & $-8.35\mathbin{\pm}1.03$ & $-3.913\mathbin{\pm}0.208$ & 100.0 \\
\addlinespace[1.5pt]
\multirow{4}{=}{Centered exponential} & \multirow{4}{*}{$\checkmark$} & \multirow{4}{*}{$\times$} & \multirow{4}{*}{$\times$} & \multirow{4}{*}{$0.00$} & \multirow{4}{*}{$1.00$} & \multirow{4}{*}{$2.00$} & \multirow{4}{*}{$6.00$} & \multirow{4}{*}{\includegraphics[width=56pt]{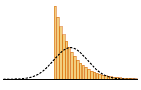}} & F.1 & $-0.08\mathbin{\pm}0.10$ & $-0.022\mathbin{\pm}0.033$ & 2.1 \\*
 &  &  &  &  &  &  &  &  & Z & $-0.36\mathbin{\pm}0.40$ & $-0.039\mathbin{\pm}0.064$ & 17.6 \\*
 &  &  &  &  &  &  &  &  & F.2 & $-0.03\mathbin{\pm}0.08$ & $-0.001\mathbin{\pm}0.023$ & 2.1 \\*
 &  &  &  &  &  &  &  &  & Q & $-0.01\mathbin{\pm}0.04$ & $-0.003\mathbin{\pm}0.008$ & 1.0 \\
\addlinespace[1.5pt]
\multirow{4}{=}{Reflected exponential} & \multirow{4}{*}{$\checkmark$} & \multirow{4}{*}{$\times$} & \multirow{4}{*}{$\times$} & \multirow{4}{*}{$0.00$} & \multirow{4}{*}{$1.00$} & \multirow{4}{*}{$-2.00$} & \multirow{4}{*}{$6.00$} & \multirow{4}{*}{\includegraphics[width=56pt]{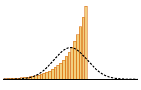}} & F.1 & $-0.13\mathbin{\pm}0.12$ & $-0.045\mathbin{\pm}0.055$ & 3.7 \\*
 &  &  &  &  &  &  &  &  & Z & $-0.51\mathbin{\pm}0.47$ & $-0.059\mathbin{\pm}0.110$ & 25.0 \\*
 &  &  &  &  &  &  &  &  & F.2 & $-0.04\mathbin{\pm}0.08$ & $+0.014\mathbin{\pm}0.020$ & 2.2 \\*
 &  &  &  &  &  &  &  &  & Q & $+0.00\mathbin{\pm}0.03$ & $+0.001\mathbin{\pm}0.007$ & 0.8 \\
\addlinespace[1.5pt]
\multirow{4}{=}{Student $t_4$} & \multirow{4}{*}{$\checkmark$} & \multirow{4}{*}{$\times$} & \multirow{4}{*}{$\times$} & \multirow{4}{*}{$0.00$} & \multirow{4}{*}{$1.00$} & \multirow{4}{*}{$0.00$} & \multirow{4}{*}{$\infty$} & \multirow{4}{*}{\includegraphics[width=56pt]{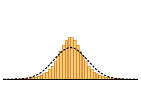}} & F.1 & $-0.39\mathbin{\pm}0.29$ & $-0.083\mathbin{\pm}0.135$ & 12.0 \\*
 &  &  &  &  &  &  &  &  & Z & $-0.97\mathbin{\pm}0.51$ & $-0.116\mathbin{\pm}0.145$ & 52.7 \\*
 &  &  &  &  &  &  &  &  & F.2 & $-0.03\mathbin{\pm}0.04$ & $+0.000\mathbin{\pm}0.018$ & 1.7 \\*
 &  &  &  &  &  &  &  &  & Q & $-0.07\mathbin{\pm}0.05$ & $-0.012\mathbin{\pm}0.013$ & 2.6 \\
\addlinespace[1.5pt]
\multirow{4}{=}{Student $t_3$} & \multirow{4}{*}{$\checkmark$} & \multirow{4}{*}{$\times$} & \multirow{4}{*}{$\times$} & \multirow{4}{*}{$0.00$} & \multirow{4}{*}{$1.00$} & \multirow{4}{*}{$\text{--}$} & \multirow{4}{*}{$\infty$} & \multirow{4}{*}{\includegraphics[width=56pt]{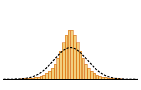}} & F.1 & $-1.38\mathbin{\pm}0.56$ & $-0.232\mathbin{\pm}0.242$ & 57.0 \\*
 &  &  &  &  &  &  &  &  & Z & $-2.13\mathbin{\pm}0.75$ & $-0.324\mathbin{\pm}0.247$ & 82.8 \\*
 &  &  &  &  &  &  &  &  & F.2 & $-0.23\mathbin{\pm}0.16$ & $-0.019\mathbin{\pm}0.046$ & 9.9 \\*
 &  &  &  &  &  &  &  &  & Q & $-0.81\mathbin{\pm}0.32$ & $-0.136\mathbin{\pm}0.145$ & 43.0 \\
\addlinespace[1.5pt]
\multirow{4}{=}{Lognormal} & \multirow{4}{*}{$\checkmark$} & \multirow{4}{*}{$\times$} & \multirow{4}{*}{$\times$} & \multirow{4}{*}{$0.00$} & \multirow{4}{*}{$1.00$} & \multirow{4}{*}{$6.18$} & \multirow{4}{*}{$110.94$} & \multirow{4}{*}{\includegraphics[width=56pt]{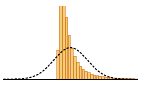}} & F.1 & $-2.56\mathbin{\pm}0.80$ & $-0.721\mathbin{\pm}0.709$ & 87.3 \\*
 &  &  &  &  &  &  &  &  & Z & $-3.01\mathbin{\pm}0.91$ & $-0.707\mathbin{\pm}0.517$ & 97.9 \\*
 &  &  &  &  &  &  &  &  & F.2 & $-0.91\mathbin{\pm}0.40$ & $-0.078\mathbin{\pm}0.120$ & 50.7 \\*
 &  &  &  &  &  &  &  &  & Q & $-1.01\mathbin{\pm}0.40$ & $-0.166\mathbin{\pm}0.131$ & 51.8 \\
\addlinespace[1.5pt]
\multirow{4}{=}{Signed lognormal} & \multirow{4}{*}{$\times$} & \multirow{4}{*}{$\checkmark$} & \multirow{4}{*}{$\times$} & \multirow{4}{*}{$0.00$} & \multirow{4}{*}{$1.05$} & \multirow{4}{*}{$0.00$} & \multirow{4}{*}{$-1.72$} & \multirow{4}{*}{\includegraphics[width=56pt]{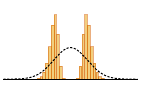}} & F.1 & $-0.16\mathbin{\pm}0.08$ & $-0.001\mathbin{\pm}0.023$ & 2.2 \\*
 &  &  &  &  &  &  &  &  & Z & $-0.02\mathbin{\pm}0.04$ & $+0.001\mathbin{\pm}0.031$ & 1.4 \\*
 &  &  &  &  &  &  &  &  & F.2 & $-0.02\mathbin{\pm}0.04$ & $+0.001\mathbin{\pm}0.027$ & 1.5 \\*
 &  &  &  &  &  &  &  &  & Q & $+0.00\mathbin{\pm}0.05$ & $-0.005\mathbin{\pm}0.029$ & 1.8 \\
\addlinespace[1.5pt]
\multirow{4}{=}{Signed Pareto, $\alpha=8$} & \multirow{4}{*}{$\times$} & \multirow{4}{*}{$\checkmark$} & \multirow{4}{*}{$\times$} & \multirow{4}{*}{$0.00$} & \multirow{4}{*}{$1.05$} & \multirow{4}{*}{$0.00$} & \multirow{4}{*}{$-1.88$} & \multirow{4}{*}{\includegraphics[width=56pt]{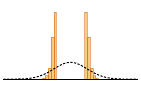}} & F.1 & $-0.14\mathbin{\pm}0.08$ & $+0.001\mathbin{\pm}0.025$ & 1.7 \\*
 &  &  &  &  &  &  &  &  & Z & $-0.02\mathbin{\pm}0.03$ & $+0.002\mathbin{\pm}0.030$ & 1.1 \\*
 &  &  &  &  &  &  &  &  & F.2 & $-0.02\mathbin{\pm}0.05$ & $-0.005\mathbin{\pm}0.025$ & 1.4 \\*
 &  &  &  &  &  &  &  &  & Q & $+0.00\mathbin{\pm}0.04$ & $-0.001\mathbin{\pm}0.022$ & 1.6 \\
\end{xltabular}
\endgroup

\FloatBarrier

Every distribution that satisfies (M), (E), and (T) stays close to Gaussian quality on all four generators, whether it is discrete or continuous, symmetric or asymmetric.

Some distributions outside this class work as well. Double Gamma and double Weibull noise violate (T), and normalized Gumbel, Laplace, and reflected $\Gamma(4)$ noise violate both (E) and (T), yet all of them stay close to Gaussian quality. The three conditions thus describe a large part of the noise that works, but not all of it.

What a violation of (M) costs depends on the distribution and the generator. A slightly wrong variance costs a little on FLUX.1 and almost nothing elsewhere, as semicircle, raised cosine, signed lognormal, and signed Pareto noise show. A small mean is worse: Beta noise has nearly unit variance and a mean of only $0.056$, but loses quality on every generator, in line with Appendix~\ref{app:moment-controls}. Exponential and Bernoulli noise that is not centered fails everywhere, whereas Uniform $(-1,1)$ is nearly harmless on FLUX.2 only.

\begin{figure}[!t]
\centering
\begingroup
\newcommand{\sourcemodelheading}[2]{%
  \begingroup
  \setbox0=\hbox{\footnotesize FLUX.1-schnell}%
  \setbox2=\hbox{#1 #2}%
  \makebox[\sourcepanelwidth][c]{\raisebox{\dimexpr(\ht0-\dp0-\ht2+\dp2)/2\relax}[\ht0][\dp0]{\copy2}}%
  \endgroup}
\setlength{\tabcolsep}{0pt}
\edef\sourcepanelwidth{\the\dimexpr(\linewidth-0.28in-9pt)/5\relax}
\setlength{\fboxsep}{0pt}
\setlength{\fboxrule}{0.25pt}
\newcommand{\sourceexampleimage}[1]{%
  \raisebox{\fboxrule}{\fbox{\includegraphics[%
    width=\dimexpr\sourcepanelwidth-2\fboxrule\relax]{#1}}}}
\begin{ntfullwidth}{F13-1}
\begin{tabular}{@{}>{\centering\arraybackslash}m{\sourcepanelwidth}@{\hspace{3pt}}%
                  >{\centering\arraybackslash}m{0.28in}@{\hspace{1.5pt}}%
                  >{\centering\arraybackslash}m{\sourcepanelwidth}@{\hspace{1.5pt}}%
                  >{\centering\arraybackslash}m{\sourcepanelwidth}@{\hspace{1.5pt}}%
                  >{\centering\arraybackslash}m{\sourcepanelwidth}@{\hspace{1.5pt}}%
                  >{\centering\arraybackslash}m{\sourcepanelwidth}@{}}
  \parbox[c][2.6em][b]{\sourcepanelwidth}{\centering
    \footnotesize Gaussian noise\\{\scriptsize $\mathcal N(0,1)$}}
  & &
  \parbox[c][2.6em][b]{\sourcepanelwidth}{\centering
    \footnotesize \sourcemodelheading{\footnotesize}{FLUX.1-schnell}\\{\scriptsize $512^2$, 4 steps}}
  &
  \parbox[c][2.6em][b]{\sourcepanelwidth}{\centering
    \footnotesize Z-Image-Turbo\\{\scriptsize $512^2$, 8 steps}}
  &
  \parbox[c][2.6em][b]{\sourcepanelwidth}{\centering
    \footnotesize \sourcemodelheading{\footnotesize}{FLUX.2-klein-4B}\\{\scriptsize $1024^2$, 4 steps}}
  &
  \parbox[c][2.6em][b]{\sourcepanelwidth}{\centering
    \footnotesize \sourcemodelheading{\scriptsize}{Qwen-Image-2.1-Turbo}\\{\scriptsize $1024^2$, 8 steps}}\\[1pt]
  \noalign{\vskip3pt}
  \includegraphics[trim={0 0 2bp 0},width=\sourcepanelwidth]{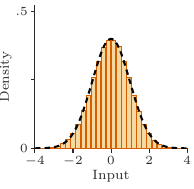}
  & \raisebox{\depth}{\rotatebox[origin=c]{90}{%
      \parbox{\sourcepanelwidth}{\centering\footnotesize\itshape
        A fox sleeping among autumn leaves}}}
  & \sourceexampleimage{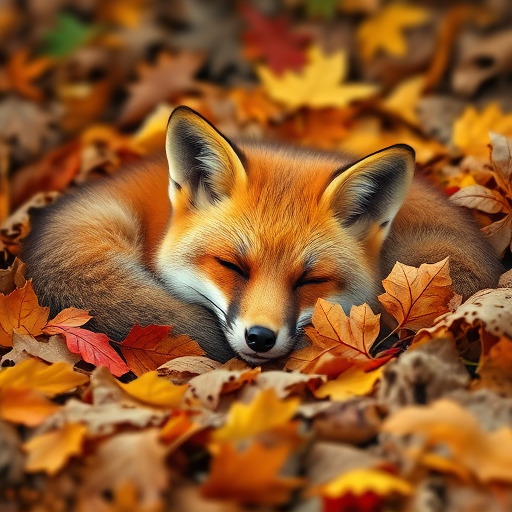}
  & \sourceexampleimage{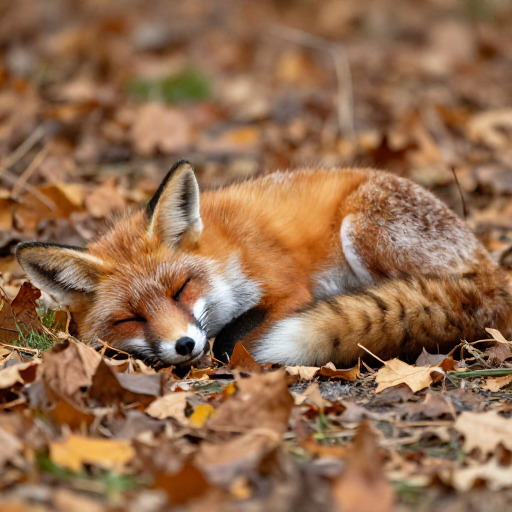}
  & \sourceexampleimage{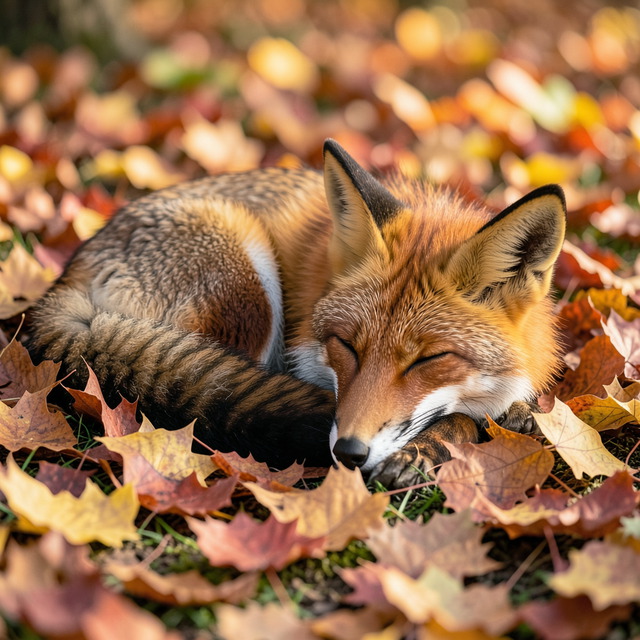}
  & \sourceexampleimage{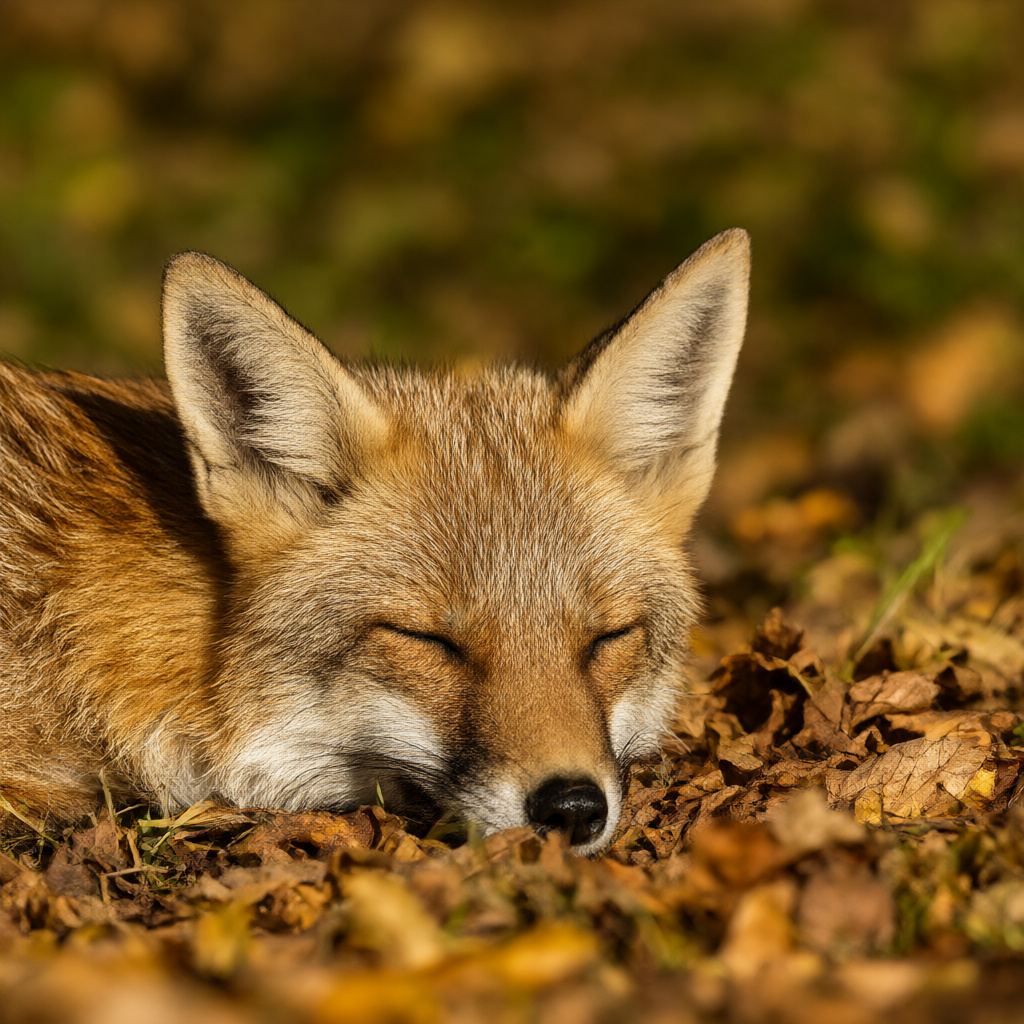}\\[\dimexpr1.5pt-\dp\strutbox\relax]
  \includegraphics[trim={0 0 2bp 0},width=\sourcepanelwidth]{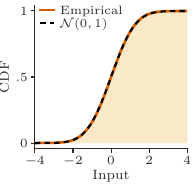}
  & \raisebox{\depth}{\rotatebox[origin=c]{90}{%
      \parbox{\sourcepanelwidth}{\centering\footnotesize\itshape
        A squirrel wearing glasses}}}
  & \sourceexampleimage{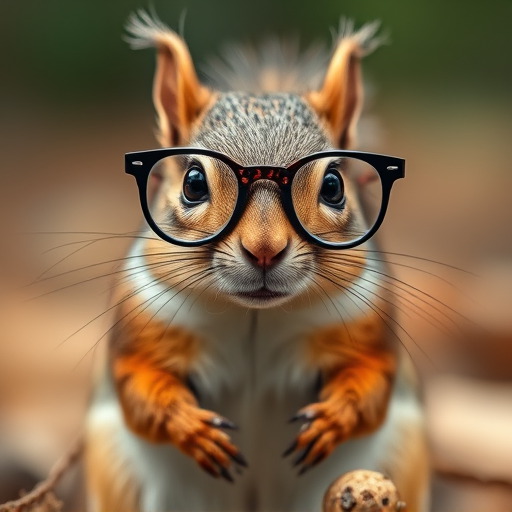}
  & \sourceexampleimage{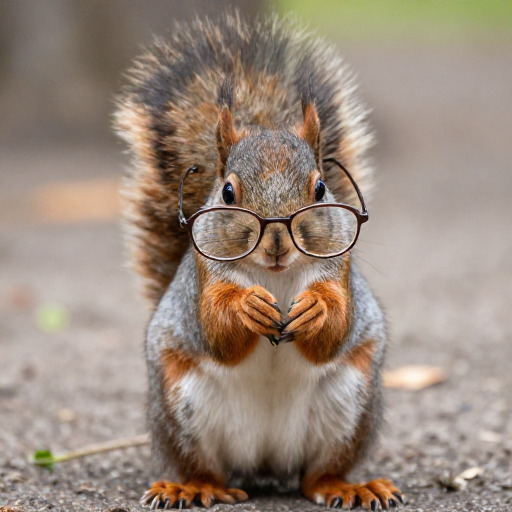}
  & \sourceexampleimage{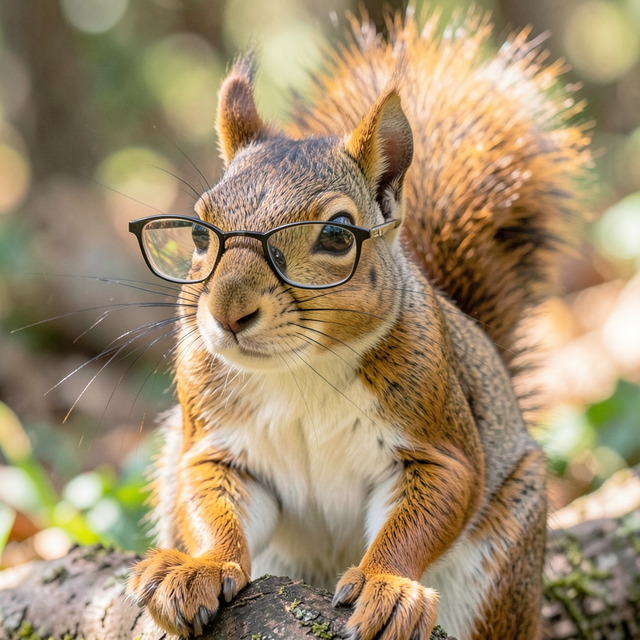}
  & \sourceexampleimage{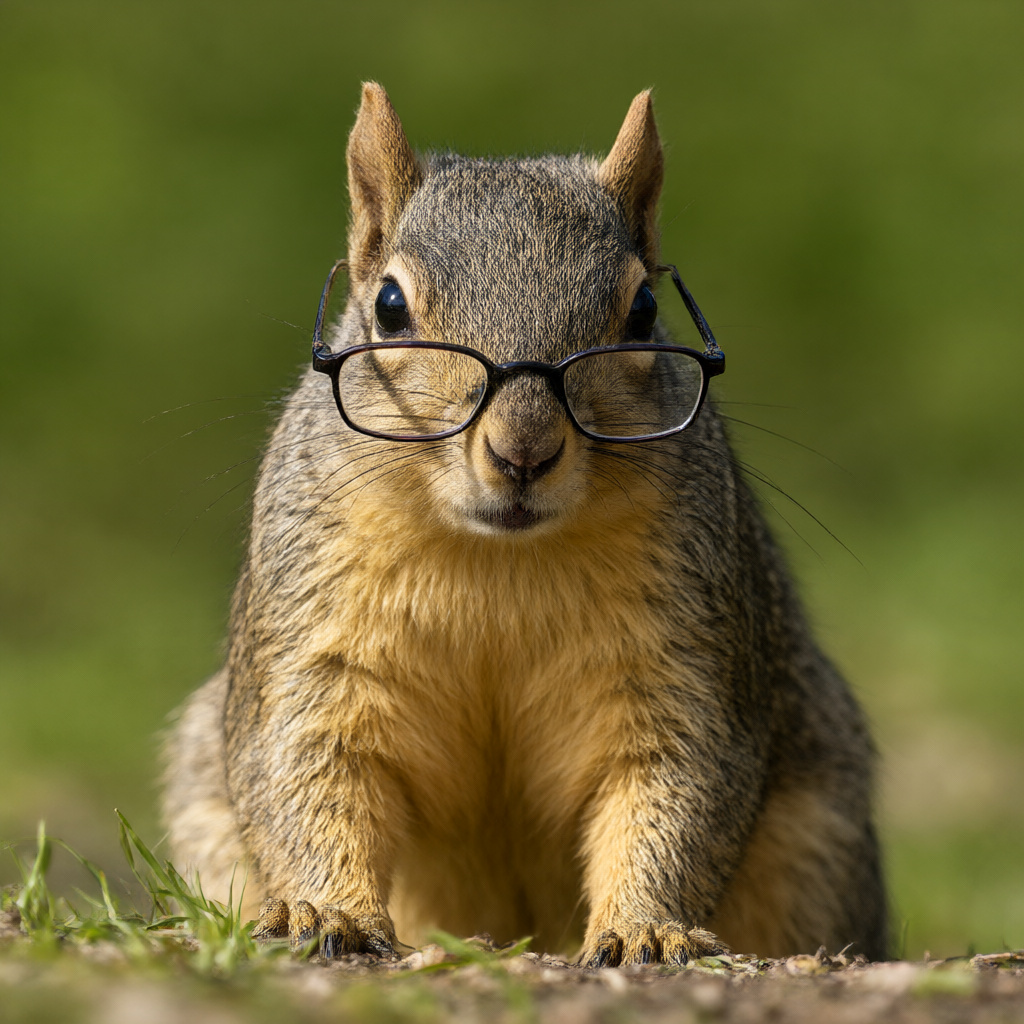}
\end{tabular}%
\end{ntfullwidth}
\endgroup
\captionsetup{skip=1pt}
\caption{Gaussian noise for the prompts of Figure~\ref{fig:two-point-three-models}.
Left: density and CDF of the input (dashed: standard Gaussian). Right: images
of the same two prompts for each model.}
\label{fig:two-point-gaussian-controls}
\end{figure}

\paragraph{Paired Gaussian images.}
Figures~\ref{fig:two-point-three-models} and~\ref{fig:two-point-gaussian-controls} show the same prompts for two-valued and Gaussian noise. Each pair comes from one Gaussian draw, and the two-valued noise maps the entries of this draw to its two values according to their rank.

\FloatBarrier

\subsubsection{Output diversity}
\label{app:source-diversity}
Good images could still all look alike. We therefore compare the diversity of one hundred images per prompt from two-valued and from Gaussian noise. Within each prompt, we measure the mean pairwise distance and the Vendi score~\citep{friedman2023vendi}, using DreamSim~\citep{fu2023dreamsim} and LPIPS~\citep{zhang2018perceptual}. As Table~\ref{tab:diversity} shows, neither measure changes by more than $2\%$ on any generator, and no change is significant after correction for multiple comparisons.

\begin{table*}[!ht]
\centering
\caption{Output diversity of two-valued and Gaussian noise. $t_9$ is the paired
$t$ statistic over the ten prompts.}
\label{tab:diversity}
\small
\setlength{\tabcolsep}{4pt}
\resizebox{\textwidth}{!}{\begin{ntfullwidth}{T07-1}
\begin{tabular}{ll rrr r rrr r}
\toprule
 & & \multicolumn{4}{c}{mean pairwise distance} & \multicolumn{4}{c}{Vendi score} \\
\cmidrule(lr){3-6}\cmidrule(lr){7-10}
Backbone & Generator & Gauss. & two-pt & change & $t_9$ & Gauss. & two-pt & change & $t_9$ \\
\midrule
DreamSim & FLUX.1-schnell & $0.1720$ & $0.1727$ & $+0.4\%$ & $+0.40$ & $3.09$ & $3.10$ & $+0.5\%$ & $+0.46$ \\
 & Z-Image-Turbo & $0.0978$ & $0.0989$ & $+1.2\%$ & $+0.45$ & $1.92$ & $1.93$ & $+0.3\%$ & $+0.26$ \\
 & FLUX.2-klein & $0.1247$ & $0.1243$ & $-0.3\%$ & $-0.29$ & $2.36$ & $2.36$ & $-0.1\%$ & $-0.12$ \\
 & Qwen-Image-2.1-Turbo & $0.1460$ & $0.1439$ & $-1.5\%$ & $-0.88$ & $2.55$ & $2.51$ & $-1.4\%$ & $-0.94$ \\
\addlinespace
LPIPS & FLUX.1-schnell & $0.6350$ & $0.6304$ & $-0.7\%$ & $-2.12$ & $32.78$ & $32.17$ & $-1.9\%$ & $-2.26$ \\
 & Z-Image-Turbo & $0.4840$ & $0.4839$ & $-0.0\%$ & $-0.05$ & $16.29$ & $16.11$ & $-1.1\%$ & $-1.22$ \\
 & FLUX.2-klein & $0.5986$ & $0.5934$ & $-0.9\%$ & $-2.10$ & $29.47$ & $29.00$ & $-1.6\%$ & $-1.98$ \\
 & Qwen-Image-2.1-Turbo & $0.5766$ & $0.5738$ & $-0.5\%$ & $-1.26$ & $25.90$ & $25.66$ & $-0.9\%$ & $-1.21$ \\
\bottomrule
\end{tabular}%
\end{ntfullwidth}
}
\end{table*}

\subsection{Sensitivity and Limits of the Noise Conditions}
\label{app:source-analysis}

\subsubsection{Mean and scale controls}
\label{app:moment-controls}

\begin{figure*}[!ht]
\centering
\begingroup%
\setlength{\tabcolsep}{0pt}%
\newlength{\bmeanscalepanelwidth}%
\setlength{\bmeanscalepanelwidth}{\dimexpr(\linewidth-34pt)/3\relax}%
\newlength{\bmeanscalepanelheight}%
\setlength{\bmeanscalepanelheight}{\dimexpr\bmeanscalepanelwidth*3/4\relax}%
\newcommand{\bplothead}[1]{\makebox[\bmeanscalepanelwidth][l]{\hspace{.30in}\parbox[c]{\dimexpr\bmeanscalepanelwidth-.35in\relax}{\centering\small #1}}}%
\newcommand{\bplotkey}[2]{\raisebox{-0.7pt}{\includegraphics[width=20bp]{#1}}\hspace{3pt}#2}%
\newcommand{\browlabel}[1]{\makebox[16pt][c]{\raisebox{\dimexpr(\bmeanscalepanelheight-\totalheight)/2+\depth+4pt\relax}{%
  \rotatebox[origin=c]{90}{\small #1}}}}%
\begin{ntfullwidth}{F14-1}
\begin{tabular}{@{}c@{\hspace{4pt}}c@{\hspace{2pt}}c@{\hspace{2pt}}c@{}}
&\multicolumn{3}{c@{}}{\small\shortstack{\bplotkey{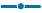}{FLUX.1-schnell}\hspace{12pt}\bplotkey{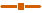}{Z-Image-Turbo}\\[3pt]\bplotkey{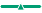}{FLUX.2-klein-4B}\hspace{12pt}\bplotkey{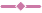}{Qwen-Image-2.1-Turbo}}} \\[5pt]
& \bplothead{$\Delta$PickScore} &
\bplothead{$\Delta$ImageReward} &
\bplothead{Below Gaussian\\1st percentile (\%)} \\[4pt]
\browlabel{Mean shift} &
\includegraphics[width=\bmeanscalepanelwidth]{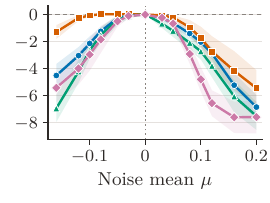} &
\includegraphics[width=\bmeanscalepanelwidth]{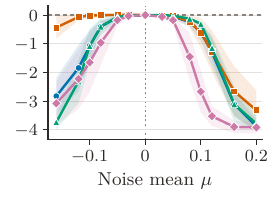} &
\includegraphics[width=\bmeanscalepanelwidth]{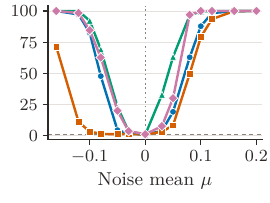} \\[2pt]
\browlabel{Scale change} &
\includegraphics[width=\bmeanscalepanelwidth]{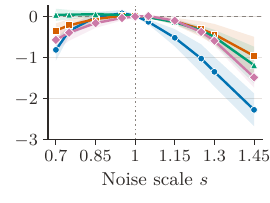} &
\includegraphics[width=\bmeanscalepanelwidth]{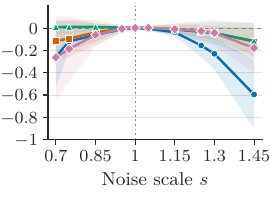} &
\includegraphics[width=\bmeanscalepanelwidth]{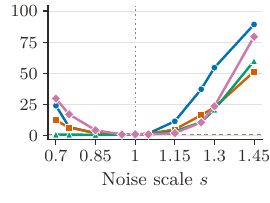}
\end{tabular}%
\end{ntfullwidth}%
\endgroup%
\caption{Mean shifts (top) and changes of scale (bottom) on four generators.
Left and middle: change from Gaussian noise, with $95\%$ intervals over prompts.
Right: fraction of images below the first PickScore percentile of Gaussian noise
(dashed: $1\%$). The two rows use separate vertical scales.}
\label{fig:source-mean-scale}
\end{figure*}

We change one moment at a time and keep the Gaussian shape, with $\mathrm X=\mathrm G+\mu$ or $\mathrm X=s\mathrm G$ (Figure~\ref{fig:source-mean-scale}). A small shift of the mean can do more harm than a much larger change of the energy. On FLUX.1-schnell, a shift of $0.10$ barely changes the expected energy of a token but spoils most images, whereas scaling the noise up by $15\%$ adds far more energy and spoils far fewer. The sign of the shift matters as well. On Z-Image-Turbo, a negative shift is almost harmless, while the positive shift of the same size is not.

The first layer suggests why the two differ. A mean shift adds the same vector $\mu\mW^\top\mathbf1$ to every token, so the whole latent moves in one direction, whereas scaling only stretches each token's own embedding and leaves the mean unchanged (Appendix~\ref{app:proof-exact-moments}).

\FloatBarrier

\subsubsection{Scalar bounds and token-energy excursions}
\label{app:tail}
A bounded entry-wise distribution can still produce large token-energy excursions. Consider the three-point law placing mass $1/(2a^2)$ at each of $\pm a$ and the rest at zero. It satisfies (M), and for $a=6$ it also satisfies (T) at $B=8$. Its token energy is $\mathrm S_d=a^2\mathrm K_d$, where $\mathrm K_d\sim\mathrm{Binomial}(d,1/a^2)$. At $d=64$ and $N=1024$, a token with no spike has too little energy and a token with three or more has too much. Nearly half of all tokens therefore leave the interval, although no entry exceeds $6$.

Generation follows the same distinction. On FLUX.1-schnell, a few isolated entries of $\pm20$ in a Gaussian body do little harm, whereas the bounded three-point noise with $a=6$ spoils almost every image (Table~\ref{tab:full-response}). A bound on single entries is therefore not enough, and condition (E) limits their combined energy within a token.

\paragraph{Why both auxiliary conditions are used.}
Condition (E) bounds the probability of a token-energy excursion. Condition (T) additionally limits the energy carried by rare scalar values. Combining these two conditions gives the following bound.

\begin{proposition}[Token and scalar tails jointly control hidden energy]
\label{prop:energy-budget}
Let $F$ satisfy (M), (E), and (T), and let $\mathcal E=\{\mathrm{S}_d\notin[L_d,U_d]\}$. Write $\varepsilon_B=\mathbb E[(\mathrm{Z}^2-B^2)_+]$ for the Gaussian excess energy beyond the scalar threshold. Then
\begin{equation}
 \mathbb E\bigl[\mathrm{S}_d\mathbf 1_{\mathcal E}\bigr]
 \le dB^2\Pr[\mathcal E]+d\varepsilon_B
 \le dB^2/N+d\varepsilon_B.
 \label{eq:energy-budget}
\end{equation}
The first term decreases with $N$; the second is a Gaussian-tail remainder at the chosen $B$.
\end{proposition}
\begin{proof}
We decompose $\mathrm{S}_d=A_d+R_d$, where $A_d=\sum_i\min(\mathrm{X}_i^2,B^2)\le dB^2$ and $R_d=\sum_i(\mathrm{X}_i^2-B^2)_+$. By (T) and tail integration, $\mathbb E[R_d]\le d\mathbb E[(\mathrm{Z}^2-B^2)_+]=d\varepsilon_B$. Consequently, $\mathbb E[\mathrm{S}_d\mathbf1_{\mathcal E}]
\le dB^2\Pr[\mathcal E]+\mathbb E[R_d]$, and (E) bounds $\Pr[\mathcal E]$ by $1/N$, giving the final bound.
\end{proof}

\paragraph{Neither auxiliary condition implies the other.}
The bounded sparse law above satisfies (M) and (T) but violates (E). Conversely, set $q=10^{-8}$, $c=\sqrt{0.9/(1-q)}$, and $\sigma=\sqrt{0.1/q}$. Give each of $\pm c$ probability $(1-q)/2$, and draw $\sigma\mathrm Z$ with probability $q$. This symmetric law satisfies (M), with the rare component contributing $0.1$ of the variance. If a token contains no rare draw, its energy is $0.9d/(1-q)$, inside the reference interval at both experimental geometries. Hence the excursion probability is at most $dq<1/N$, so (E) holds. However, $\Pr[|\mathrm X|>8]\approx q$ greatly exceeds the standard Gaussian tail; (T) fails. Most latents then miss the rare component entirely and have too little energy.
\FloatBarrier

\subsubsection{Token-energy interventions outside the class}
\label{app:token-interventions}

\begin{figure*}[!ht]
\centering
\begingroup%
\setlength{\tabcolsep}{0pt}%
\newcommand{\bpanelwidth}{\dimexpr(\linewidth-12pt-.35in)/4\relax}%
\newcommand{\bfirstwidth}{\dimexpr\bpanelwidth+.35in\relax}%
\newcommand{\bplothead}[3]{\makebox[#1][l]{\hspace{#2}\parbox[c]{\dimexpr#1-#2-.05in\relax}{\centering\small #3}}}%
\newcommand{\bplotkey}[2]{\raisebox{-0.7pt}{\includegraphics[width=20bp]{#1}}\hspace{3pt}#2}%
\begin{ntfullwidth}{F15-1}
\begin{tabular}{@{}c@{\hspace{4pt}}c@{\hspace{4pt}}c@{\hspace{4pt}}c@{}}
\multicolumn{4}{@{}c@{}}{\small \bplotkey{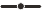}{Zero tokens}\hspace{12pt}\bplotkey{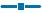}{Token energy 8}\hspace{12pt}\bplotkey{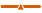}{Token energy 160}} \\[5pt]
\bplothead{\bfirstwidth}{.575in}{FLUX.1-schnell} &
\bplothead{\bpanelwidth}{.225in}{Z-Image-Turbo} &
\bplothead{\bpanelwidth}{.225in}{FLUX.2-klein-4B} &
\bplothead{\bpanelwidth}{.225in}{\scriptsize Qwen-Image-2.1-Turbo} \\[2pt]
\includegraphics[width=\bfirstwidth]{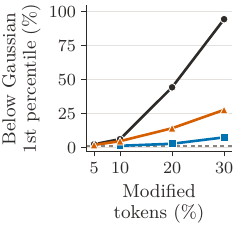} &
\includegraphics[width=\bpanelwidth]{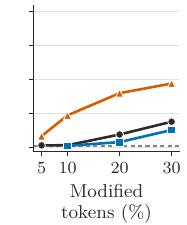} &
\includegraphics[width=\bpanelwidth]{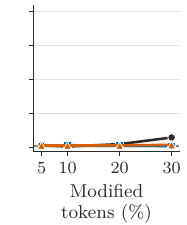} &
\includegraphics[width=\bpanelwidth]{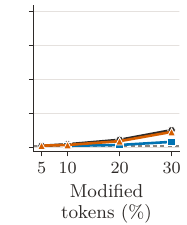}
\end{tabular}%
\end{ntfullwidth}%
\endgroup%
\caption{Changing the energy of some tokens in Gaussian noise. The lower-tail
fraction follows Figure~\ref{fig:source-mean-scale}. Zero-energy and energy-$8$
tokens lie below the Gaussian interval. Tokens of energy $160$ lie above it on three
generators and inside it on FLUX.2.}
\label{fig:source-token-interventions}
\end{figure*}

We set randomly chosen Gaussian tokens to zero, or rescale them to squared norm $8$ or $160$ (Figure~\ref{fig:source-token-interventions}). The response depends on the generator: zeroed tokens do the most damage on FLUX.1-schnell, and tokens of energy $160$ on Z-Image-Turbo. For FLUX.2, energy $160$ still lies inside the Gaussian interval, so the same energy is a different intervention on different generators.

\FloatBarrier

\begin{figure*}[p]
\centering
\begingroup
\setlength{\tabcolsep}{0pt}
\setlength{\fboxsep}{0pt}
\setlength{\fboxrule}{0.25pt}
\renewcommand{\arraystretch}{0}
\newlength{\sourcelabelwidth}\setlength{\sourcelabelwidth}{100pt}
\newlength{\sourcegutter}\setlength{\sourcegutter}{2pt}
\edef\sourcecell{\the\dimexpr(\linewidth-\sourcelabelwidth-4pt-4\sourcegutter)/5\relax}
\newcommand{\sourceimg}[1]{%
  \raisebox{\fboxrule}{\fbox{\includegraphics[%
    width=\dimexpr\sourcecell-2\fboxrule\relax]{#1}}}}
\newcommand{\sourcemodel}[1]{%
  \makebox[\sourcelabelwidth][l]{%
    \raisebox{\dimexpr\sourcecell/2-\height/2+\depth/2\relax}{\footnotesize #1}}}
\begin{ntfullwidth}[.92\textheight]{F16-1}
\begin{tabular}{@{}l@{\hspace{4pt}}*{4}{c@{\hspace{\sourcegutter}}}c@{}}
 & \small Gaussian & \small $-\Gamma(4)$ & \small Sparse $a=6$ & \small Mean $+0.10$ & \small Scale $1.15$ \\[3pt]
 & \scriptsize Satisfies (M,E,T) & \scriptsize\textbf{Fails (E), (T)} & \scriptsize\textbf{Fails (E)} & \scriptsize\textbf{Fails (M)} & \scriptsize\textbf{Fails (M)} \\[1pt]
\midrule
 & \multicolumn{5}{c}{\small\itshape a photo of a red fox in tall grass} \\[5pt]
\sourcemodel{FLUX.1-schnell} & \sourceimg{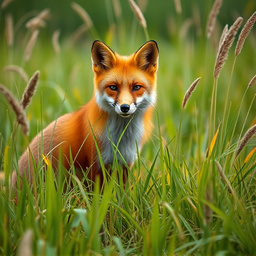} & \sourceimg{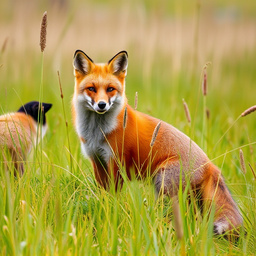} & \sourceimg{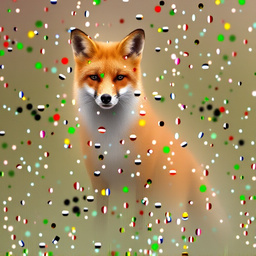} & \sourceimg{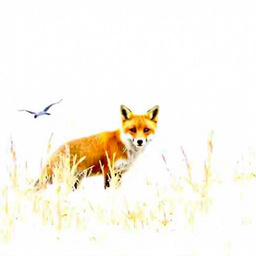} & \sourceimg{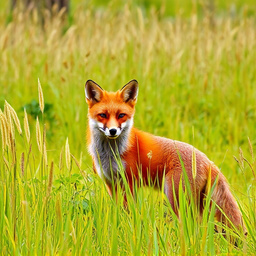} \\[\sourcegutter]
\sourcemodel{Z-Image-Turbo} & \sourceimg{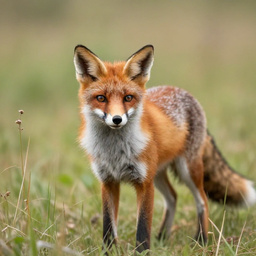} & \sourceimg{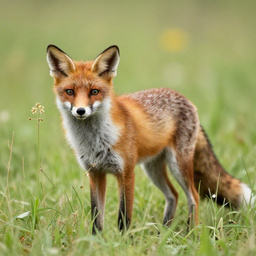} & \sourceimg{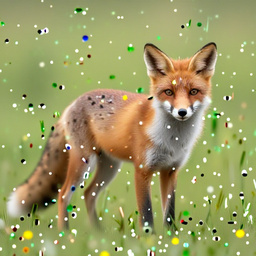} & \sourceimg{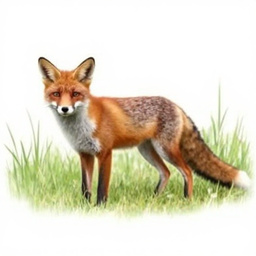} & \sourceimg{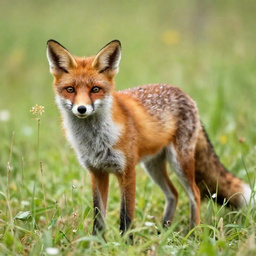} \\[\sourcegutter]
\sourcemodel{FLUX.2-klein-4B} & \sourceimg{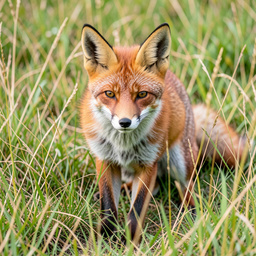} & \sourceimg{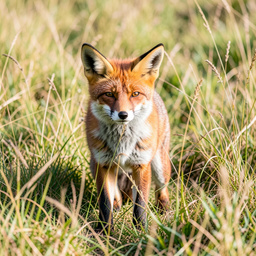} & \sourceimg{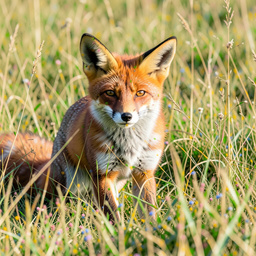} & \sourceimg{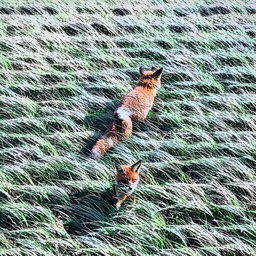} & \sourceimg{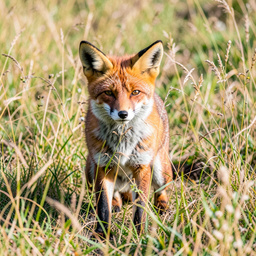} \\[\sourcegutter]
\sourcemodel{Qwen-Image-2.1-Turbo} & \sourceimg{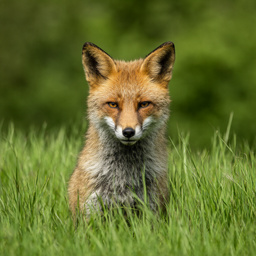} & \sourceimg{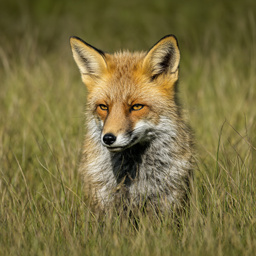} & \sourceimg{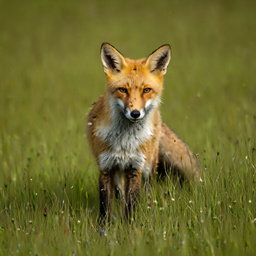} & \sourceimg{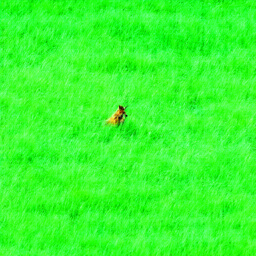} & \sourceimg{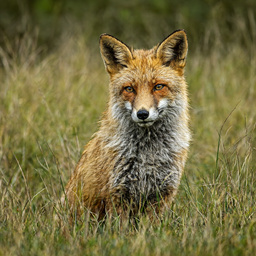} \\
\addlinespace[1pt]
\midrule
 & \multicolumn{5}{c}{\small\itshape a photo of a tabby cat on a wooden stool} \\[5pt]
\sourcemodel{FLUX.1-schnell} & \sourceimg{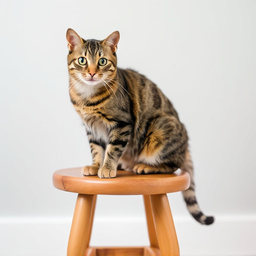} & \sourceimg{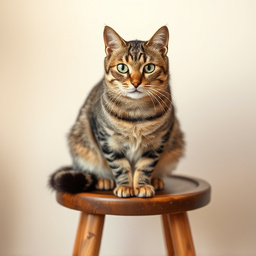} & \sourceimg{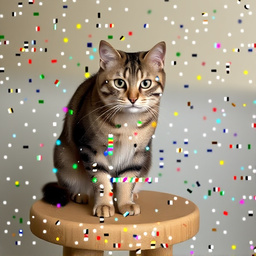} & \sourceimg{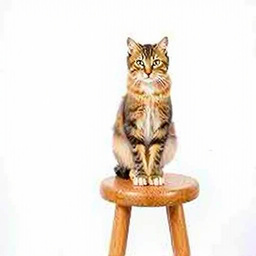} & \sourceimg{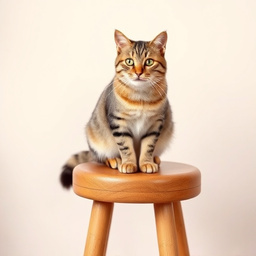} \\[\sourcegutter]
\sourcemodel{Z-Image-Turbo} & \sourceimg{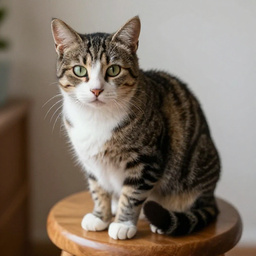} & \sourceimg{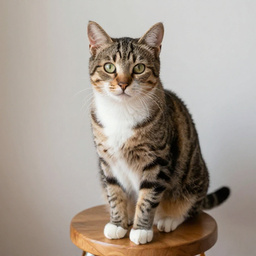} & \sourceimg{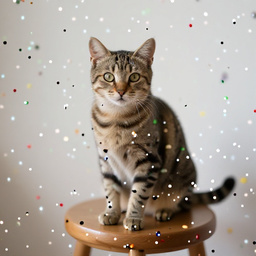} & \sourceimg{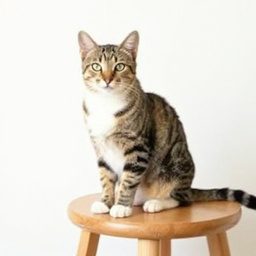} & \sourceimg{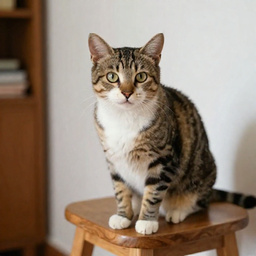} \\[\sourcegutter]
\sourcemodel{FLUX.2-klein-4B} & \sourceimg{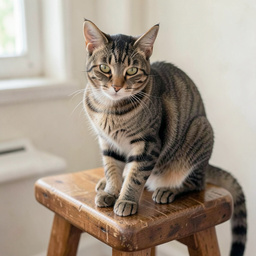} & \sourceimg{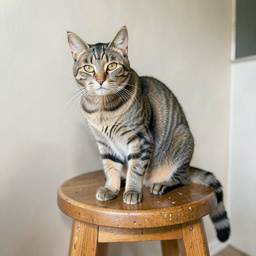} & \sourceimg{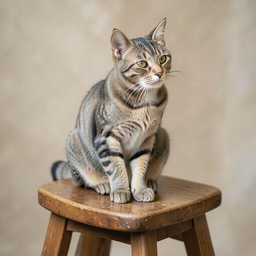} & \sourceimg{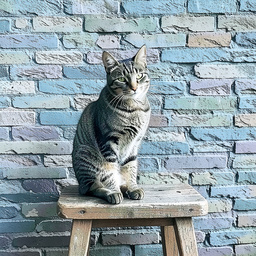} & \sourceimg{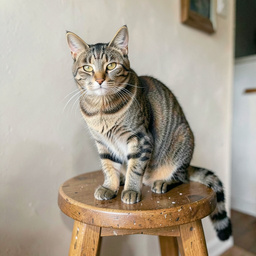} \\[\sourcegutter]
\sourcemodel{Qwen-Image-2.1-Turbo} & \sourceimg{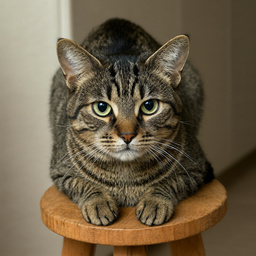} & \sourceimg{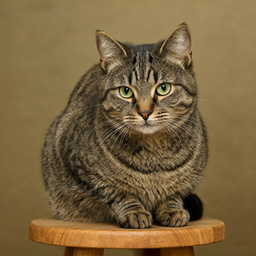} & \sourceimg{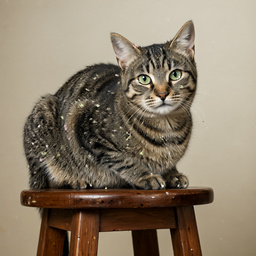} & \sourceimg{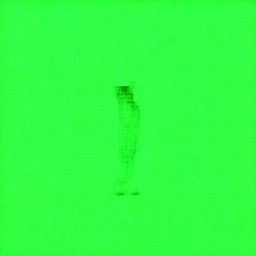} & \sourceimg{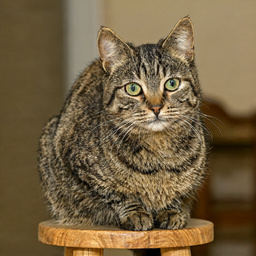} \\
\bottomrule
\end{tabular}%
\end{ntfullwidth}
\endgroup
\caption{Examples of noise interventions for two prompts. Reflected Gamma noise
stays close to Gaussian quality although it violates the marked conditions.
Table~\ref{tab:full-response} and Figure~\ref{fig:source-mean-scale} give the
scores.}
\label{fig:source-intervention-pairs}
\end{figure*}

\paragraph{Examples.}
Figure~\ref{fig:source-intervention-pairs} shows images for four kinds of noise outside the class. Reflected $\Gamma(4)$ noise works although it violates (E) and (T), while the sparse three-point noise with $a=6$ satisfies (T) and still damages the images. The generators thus tolerate many shapes of the distribution. Appendix~\ref{app:arrangement-controls} turns to the arrangement, where they are far less tolerant.

\section{Arrangement and Generation}
\label{app:arrangement-controls}
\label{app:source-results-transferred}
\label{app:source:sec-arrangement}

Appendix~\ref{app:prior-A1} shows that many entry-wise distributions work when their values are placed at random. This appendix shows that the same values stop working when they form a harmful pattern. In every control, the token vectors stay fixed and only their positions change. We first use designed patterns, and then repeated Gaussian tokens and partial mixtures, which show how little structure is needed.

\subsection{Controlled Arrangements}
For each structured latent, we form a paired control by uniformly permuting complete rows while keeping the generator's positional assignments fixed. Both latents therefore contain the same scalar values, the same token vectors, and the same norms. Only the position of each token changes, so any difference in quality comes from the arrangement.

We use three families of spatial patterns on the token grid: smooth waves (low-DCT), rapid oscillations (high-DCT), and block patterns (Hadamard). The first two take the lowest and the highest nonconstant modes of the two-dimensional DCT, and the third takes the first nonconstant Hadamard columns. We mix the patterns at random across the features and whiten the result, so that the feature covariance and the overall scale match those of ordinary noise before we form the paired control.

\subsection{Generation Results across Models}
Table~\ref{tab:arrangement-response} follows the protocol and the metrics of Appendix~\ref{app:source-evaluation-protocol}. Coherent low-DCT and Hadamard latents break generation on all four models: every image scores below the first percentile of Gaussian noise. High-DCT latents degrade it as well, though less on FLUX.2-klein-4B. Permuting the same tokens largely restores the scores. The recovery is not always complete, for example for low-DCT on Z-Image-Turbo, but the gap between each coherent latent and its permuted control is large throughout, although the two contain exactly the same tokens.

\paragraph{Qualitative examples.}
Figure~\ref{fig:arrangement} shows four kinds of structure on FLUX.1-schnell: smooth waves mixed with Gaussian noise (butterfly), rapid oscillations (robot), low-pass filtering along the token order (portrait), and repeated tokens (astronaut).

\subsection{Duplication and Dose Controls}
\paragraph{Beyond designed basis patterns.}
To test whether the arrangement effect requires a designed basis pattern, we repeat Gaussian tokens instead. We sample $N/2$ token vectors and use each twice, placing the copies either at consecutive positions in the token order (adjacent) or at random positions (dispersed). Both latents contain exactly the same token vectors. Table~\ref{tab:arrangement-response} shows that adjacent placement lowers the scores on all four models, whereas dispersed copies remain close to the Gaussian reference. The damage therefore comes from where the copies are placed, not from the duplication itself.

\paragraph{Partial coherent contributions.}
A pattern is also harmful when it is only one part of the latent. Given a Gaussian latent $\rmG$ and the feature-whitened low-DCT latent $\mC$, we mix the two as
\begin{equation}
 \mX_\lambda=\sqrt{1-\lambda}\,\rmG+\sqrt\lambda\,\mC,
 \qquad \lambda\in\{0.25,0.50,0.75\}.
\end{equation}
Here $\lambda$ is the share of the coherent component. Table~\ref{tab:arrangement-response} shows that quality drops at every dose and drops further as the share grows. Permuting the rows of the mixed latent brings the scores back close to those of Gaussian noise. This case is the closest to noise optimization, where patterns are added little by little to a Gaussian latent.

\begingroup\scriptsize
\setlength{\tabcolsep}{2pt}\renewcommand{\arraystretch}{1.08}
\setlength{\LTcapwidth}{\linewidth}
\typeout{NTWIDTH T08: xltabular target=\the\linewidth}
\begin{xltabular}{\linewidth}{@{}p{80pt}l>{\centering\arraybackslash}X>{\centering\arraybackslash}Xr|>{\centering\arraybackslash}X>{\centering\arraybackslash}Xr@{}}
\caption{Coherent latents and their permuted controls. In the last block, duplicated
tokens are placed next to each other or dispersed. Metrics are those of
Table~\ref{tab:full-response}.}\label{tab:arrangement-response}\\
\toprule
\multicolumn{1}{c}{\multirow{2}{*}[-2.6pt]{Intervention}} & \multicolumn{1}{c}{\multirow{2}{*}[-2.6pt]{Model}} & \multicolumn{3}{c}{Coherent} & \multicolumn{3}{c}{Permuted} \\
\cmidrule(lr){3-5}\cmidrule(l){6-8}
& & $\Delta$Pick$\uparrow$ & $\Delta$IR$\uparrow$ & $r_{1\%}\downarrow$ & $\Delta$Pick$\uparrow$ & $\Delta$IR$\uparrow$ & $r_{1\%}\downarrow$ \\
\midrule
\endfirsthead
\multicolumn{8}{@{}l}{\textit{Table~\ref{tab:arrangement-response} continued}}\\
\toprule
\multicolumn{1}{c}{\multirow{2}{*}[-2.6pt]{Intervention}} & \multicolumn{1}{c}{\multirow{2}{*}[-2.6pt]{Model}} & \multicolumn{3}{c}{Coherent} & \multicolumn{3}{c}{Permuted} \\
\cmidrule(lr){3-5}\cmidrule(l){6-8}
& & $\Delta$Pick$\uparrow$ & $\Delta$IR$\uparrow$ & $r_{1\%}\downarrow$ & $\Delta$Pick$\uparrow$ & $\Delta$IR$\uparrow$ & $r_{1\%}\downarrow$ \\
\midrule
\endhead
\bottomrule
\endfoot
\multirow{4}{=}{Low-DCT} & F.1 & $-9.05\mathbin{\pm}0.61$ & $-3.978\mathbin{\pm}0.133$ & 100.0 & $+0.00\mathbin{\pm}0.07$ & $+0.001\mathbin{\pm}0.011$ & 2.0 \\*
 & Z & $-9.12\mathbin{\pm}0.65$ & $-3.873\mathbin{\pm}0.226$ & 100.0 & $-0.21\mathbin{\pm}0.22$ & $-0.026\mathbin{\pm}0.040$ & 10.8 \\*
 & F.2 & $-8.75\mathbin{\pm}0.95$ & $-3.854\mathbin{\pm}0.258$ & 100.0 & $-0.01\mathbin{\pm}0.03$ & $-0.003\mathbin{\pm}0.010$ & 1.0 \\*
 & Q & $-8.66\mathbin{\pm}0.86$ & $-3.915\mathbin{\pm}0.208$ & 100.0 & $+0.02\mathbin{\pm}0.03$ & $+0.002\mathbin{\pm}0.016$ & 0.9 \\
\addlinespace[2pt]
\multirow{4}{=}{High-DCT} & F.1 & $-7.08\mathbin{\pm}0.85$ & $-3.801\mathbin{\pm}0.224$ & 100.0 & $+0.07\mathbin{\pm}0.11$ & $-0.004\mathbin{\pm}0.013$ & 1.0 \\*
 & Z & $-8.11\mathbin{\pm}0.85$ & $-3.849\mathbin{\pm}0.225$ & 100.0 & $-0.01\mathbin{\pm}0.07$ & $+0.011\mathbin{\pm}0.026$ & 1.3 \\*
 & F.2 & $-2.92\mathbin{\pm}0.99$ & $-1.364\mathbin{\pm}0.859$ & 87.8 & $-0.01\mathbin{\pm}0.05$ & $-0.007\mathbin{\pm}0.010$ & 1.1 \\*
 & Q & $-3.74\mathbin{\pm}0.92$ & $-2.262\mathbin{\pm}0.669$ & 99.1 & $+0.02\mathbin{\pm}0.04$ & $+0.007\mathbin{\pm}0.012$ & 0.4 \\
\addlinespace[2pt]
\multirow{4}{=}{Hadamard} & F.1 & $-7.98\mathbin{\pm}0.58$ & $-3.972\mathbin{\pm}0.131$ & 100.0 & $+0.02\mathbin{\pm}0.03$ & $+0.008\mathbin{\pm}0.007$ & 1.0 \\*
 & Z & $-7.64\mathbin{\pm}0.69$ & $-3.877\mathbin{\pm}0.229$ & 100.0 & $+0.00\mathbin{\pm}0.03$ & $+0.000\mathbin{\pm}0.008$ & 2.1 \\*
 & F.2 & $-8.93\mathbin{\pm}0.99$ & $-3.855\mathbin{\pm}0.258$ & 100.0 & $+0.01\mathbin{\pm}0.02$ & $+0.000\mathbin{\pm}0.009$ & 0.6 \\*
 & Q & $-7.65\mathbin{\pm}0.87$ & $-3.915\mathbin{\pm}0.208$ & 100.0 & $+0.04\mathbin{\pm}0.03$ & $+0.009\mathbin{\pm}0.013$ & 0.9 \\
\addlinespace[2pt]
\multirow{4}{=}{Low-DCT dose 0.25} & F.1 & $-3.98\mathbin{\pm}0.65$ & $-2.086\mathbin{\pm}0.728$ & 98.7 & $+0.02\mathbin{\pm}0.03$ & $+0.009\mathbin{\pm}0.009$ & 1.2 \\*
 & Z & $-2.72\mathbin{\pm}1.10$ & $-1.111\mathbin{\pm}0.767$ & 90.8 & $-0.01\mathbin{\pm}0.02$ & $+0.001\mathbin{\pm}0.011$ & 1.6 \\*
 & F.2 & $-4.44\mathbin{\pm}1.04$ & $-1.797\mathbin{\pm}0.707$ & 96.6 & $+0.00\mathbin{\pm}0.04$ & $+0.005\mathbin{\pm}0.006$ & 1.4 \\*
 & Q & $-7.98\mathbin{\pm}0.78$ & $-3.899\mathbin{\pm}0.210$ & 100.0 & $+0.02\mathbin{\pm}0.03$ & $-0.006\mathbin{\pm}0.009$ & 0.6 \\
\addlinespace[2pt]
\multirow{4}{=}{Low-DCT dose 0.50} & F.1 & $-7.26\mathbin{\pm}0.66$ & $-3.868\mathbin{\pm}0.151$ & 100.0 & $+0.04\mathbin{\pm}0.04$ & $+0.012\mathbin{\pm}0.009$ & 0.7 \\*
 & Z & $-6.68\mathbin{\pm}0.98$ & $-3.394\mathbin{\pm}0.369$ & 100.0 & $-0.03\mathbin{\pm}0.02$ & $-0.004\mathbin{\pm}0.007$ & 1.2 \\*
 & F.2 & $-7.51\mathbin{\pm}0.93$ & $-3.629\mathbin{\pm}0.287$ & 100.0 & $+0.01\mathbin{\pm}0.03$ & $-0.002\mathbin{\pm}0.007$ & 1.3 \\*
 & Q & $-8.61\mathbin{\pm}0.87$ & $-3.916\mathbin{\pm}0.208$ & 100.0 & $+0.03\mathbin{\pm}0.04$ & $+0.002\mathbin{\pm}0.008$ & 1.0 \\
\addlinespace[2pt]
\multirow{4}{=}{Low-DCT dose 0.75} & F.1 & $-8.60\mathbin{\pm}0.58$ & $-3.977\mathbin{\pm}0.133$ & 100.0 & $+0.03\mathbin{\pm}0.05$ & $+0.000\mathbin{\pm}0.011$ & 1.1 \\*
 & Z & $-8.44\mathbin{\pm}0.71$ & $-3.839\mathbin{\pm}0.213$ & 100.0 & $-0.05\mathbin{\pm}0.05$ & $-0.007\mathbin{\pm}0.016$ & 2.1 \\*
 & F.2 & $-8.43\mathbin{\pm}0.95$ & $-3.847\mathbin{\pm}0.256$ & 100.0 & $+0.00\mathbin{\pm}0.03$ & $+0.004\mathbin{\pm}0.010$ & 1.2 \\*
 & Q & $-8.64\mathbin{\pm}0.87$ & $-3.915\mathbin{\pm}0.208$ & 100.0 & $+0.03\mathbin{\pm}0.03$ & $+0.011\mathbin{\pm}0.012$ & 0.5 \\
\midrule
& & \multicolumn{3}{c}{Adjacent} & \multicolumn{3}{c}{Dispersed} \\
\cmidrule(lr){3-5}\cmidrule(l){6-8}
\multirow{4}{=}{Duplicates} & F.1 & $-2.83\mathbin{\pm}0.90$ & $-1.249\mathbin{\pm}0.823$ & 86.3 & $-0.08\mathbin{\pm}0.05$ & $-0.007\mathbin{\pm}0.009$ & 1.5 \\*
 & Z & $-2.53\mathbin{\pm}1.28$ & $-1.011\mathbin{\pm}0.828$ & 87.3 & $-0.02\mathbin{\pm}0.03$ & $-0.002\mathbin{\pm}0.013$ & 1.0 \\*
 & F.2 & $-0.66\mathbin{\pm}0.26$ & $-0.105\mathbin{\pm}0.083$ & 36.4 & $-0.02\mathbin{\pm}0.03$ & $+0.002\mathbin{\pm}0.008$ & 0.9 \\*
 & Q & $-0.95\mathbin{\pm}0.15$ & $-0.150\mathbin{\pm}0.125$ & 50.2 & $-0.02\mathbin{\pm}0.02$ & $+0.000\mathbin{\pm}0.008$ & 1.5 \\
\end{xltabular}
\endgroup

\subsection{What Harmful Patterns Mean for a Diagnostic}
These controls change neither the values of a latent nor the norm of any token, and yet they decide whether the image survives. A diagnostic that looks only at the distribution of the values therefore misses the main risk. It has to respond to the arrangement, and Appendix~\ref{app:prior-A2} examines how far the singular values of a latent can do so.

\section{Singular-Value Analysis}
\label{app:prior-A2}
\label{app:prior-A4}

This appendix gives the definitions, controls, and proofs behind Sections~\ref{sec:singular-universality}--\ref{sec:muon-connection}. We first show what the singular values of a latent reveal about harmful patterns and what they miss. We then turn to the update, where weakening the patterns that they do reveal is already enough to help. Appendix~\ref{app:prior-A3} asks the same questions in the Fourier domain.

\subsection{Singular Values as an Incomplete Latent Diagnostic}
\label{sec:structure-diagnostics}
\subsubsection{A spectral reference across entry-wise distributions}
\label{app:spectral-forward}

For an $N\times d$ matrix with $N\ge d$, the squared singular values divided by $N$ are the eigenvalues of $\mX^\top\mX/N$. Their empirical distribution records how energy is spread across singular directions. The following classical result explains why this distribution provides a reference beyond Gaussian inputs.

\begin{theorem}[Common limiting spectrum of independent entries]
\label{thm:main-universality}
Let $(\xi_{ij})_{i,j\ge1}$ be an infinite array of i.i.d. real variables with a fixed law, $\mathbb{E}[\xi_{ij}]=0$, and $\mathbb{E}[\xi_{ij}^2]=1$. Let $\rmX_{N,d}=(\xi_{ij})_{1\le i\le N,\,1\le j\le d}$, where $N,d\to\infty$, $d\le N$, and $d/N\to\gamma\in(0,1]$. Then
\begin{equation}
 \mu_{N,d}:=\frac1d\sum_{i=1}^d
 \delta_{\sigma_i^2(\rmX_{N,d})/N}
 \ \Longrightarrow\ \mathrm{MP}_\gamma
 \quad\text{almost surely},
 \label{eq:main-universality}
\end{equation}
where $\delta_a$ is a unit point mass and $\mathrm{MP}_\gamma$ is the Marchenko--Pastur law~\citep{marchenko1967distribution}, supported on $[(1-\sqrt\gamma)^2,(1+\sqrt\gamma)^2]$. If $\mathbb{E}[\xi_{ij}^4]<\infty$, the largest and smallest singular values of $\rmX_{N,d}/\sqrt N$ also converge almost surely to $1+\sqrt\gamma$ and $1-\sqrt\gamma$, respectively~\citep{bai1993limit}.
\end{theorem}

The limiting law depends on the aspect ratio, not on the particular standardized entry-wise distribution. For a square matrix, the normalized singular values have limiting density $\pi^{-1}\sqrt{4-s^2}$ on $0\le s\le2$. Thus Gaussian, Rademacher, uniform, and asymmetric standardized laws can share a spectral reference. Finite variance suffices for the empirical law; the finite fourth moment supplies the stated control of its extreme singular values.

The theorem is an asymptotic statement about independent entries. Figure~\ref{fig:singular-spectra} shows that the agreement already holds at $64\times64$, and Appendix~\ref{app:gaussian-spectral-geometry} describes its construction.

\subsubsection{What singular values measure, and what they leave out}
\label{app:proof-marginal-free}

Singular values measure more than the histogram of the entries. In the token--feature layout, they fix the total energy and the largest aggregate response along a feature direction.

\begin{proposition}[Norm, mean, and directional bounds]
\label{prop:spectral-summaries}
For $\mX\in\mathbb R^{N\times d}$, let $\bar x=(Nd)^{-1}\mathbf1_N^\top\mX\mathbf1_d$ and let $\vx_t$ be its rows. Then
\begin{equation}
\begin{aligned}
 \|\mX\|_F^2&=\sum_i\sigma_i(\mX)^2, &
 |\bar x|&\le\frac{\sigma_1(\mX)}{\sqrt{Nd}},\\
 \max_{\|\va\|_2=1}\|\mX\va\|_2&=\sigma_1(\mX), &
 \max_t\|\vx_t\|_2&\le\sigma_1(\mX).
\end{aligned}
\end{equation}
\end{proposition}
\begin{proof}
The first identity follows from the SVD. For the mean, $|\mathbf1_N^\top\mX\mathbf1_d|
\le\sqrt N\,\|\mX\|_{\mathrm{op}}\sqrt d$. The variational definition of the operator norm gives the third identity, and $\|\vx_t\|_2=\|\mX^\top\ve_t\|_2\le\|\mX\|_{\mathrm{op}}$ gives the final bound.
\end{proof}

For a unit feature direction $\va$, $\|\mX\va\|_2^2$ is the energy of that direction across tokens. A large leading singular value therefore permits strong directional concentration. A mean shift adds the rank-one component $\mu\mathbf1_N\mathbf1_d^\top$, whereas multiplying the latent by a scalar multiplies every singular value by its absolute value. The spectrum thus tolerates changes in the entry-wise distribution and still reacts to scale and to patterns that concentrate energy in a few directions. What it does not measure is where the tokens sit (Appendix~\ref{app:row-permutation}).

\subsubsection{Harmful patterns that singular values miss}
\label{app:row-permutation}
A harmful pattern can pass a diagnostic that does not measure it, and no diagnostic that we know of measures all of them. We show two blind spots of the spectrum, one in each matrix form.

The first is the permutation of tokens. Let $\mX$ have its original token--feature layout, $\mP$ permute complete rows, and $H(\mX)=\mX\mW+\mathbf1\vb^\top$ be the tokenwise affine embedding. Since $\mP^\top\mP=\mI$ and $\mP\mathbf1=\mathbf1$,
\begin{equation}
 H(\mP\mX)=\mP H(\mX),\qquad
 (\mP\mX)^\top(\mP\mX)=\mX^\top\mX.
 \label{eq:row-permutation-equivariance}
\end{equation}
The values, the token vectors, the singular spectrum, and the distribution of every channel after the first layer are thus unchanged, and none of them can tell a harmful pattern from its permuted control. Yet the two generate very differently (Table~\ref{tab:arrangement-response}). This invariance holds for the native token--feature matrix, which is $1024\times64$ for FLUX.1. The near-square matrix of the main text mixes tokens within its rows, so its spectrum generally does change.

The dose controls of Appendix~\ref{app:arrangement-controls} show how this spectrum differs from a token-Fourier summary. As the coherent dose grows, so does the share of energy in the lowest token-Fourier band. Permutation brings that share back to the level of noise but leaves the token--feature spectrum unchanged. The two summaries respond to different aspects of arrangement.

The second blind spot is in the near-square form. Figure~\ref{fig:sv-diagnostic-blindspot} clips or flattens the spectrum of a latent and still obtains conspicuous artifacts, and Figure~\ref{fig:fourier-diagnostic-blindspot} shows the same for Fourier bands. Agreement with the Gaussian reference and a flat profile are two different criteria, and neither certifies a latent.

\subsubsection{Finite-size construction and verification}
\label{app:gaussian-spectral-geometry}

Figure~\ref{fig:singular-spectra} separates two interventions on $64\times64$ matrices: changing the distribution under random placement, and changing the arrangement of one fixed set of Gaussian values. The first group places values from eight distributions of Table~\ref{tab:marginals} at random: Rademacher through wedge, without the two-point noise with $p=1/4$. The second orders the same Gaussian values along eight spatial patterns, such as a ramp, a checkerboard, and rings, with some randomness added. These eight matrices share every value and differ only in arrangement. All sixteen matrices have mean zero and variance one.

We compare each singular value with its central $99.99\%$ interval over simulated Gaussian matrices. For the randomly placed matrices, every singular value lies inside its interval. For every coherent matrix, the leading ten and most of the others lie outside. Matrices of independent draws from the eight distributions confirm that their median spectra nearly coincide with the Gaussian one. The spectrum thus tolerates large changes in the distribution and responds to coherent arrangements of the same values.

\subsection{Where to Apply SV Clipping}
\label{app:sv-location}
\label{app:state-measurements}
\label{app:matched-update-controls}

The near-square controls use the same contiguous $256\times256$ reshape of the packed FLUX.1 latent. For $s_i=\sigma_i/(16a)$, where $a$ is the reference RMS, clipping sets
\begin{equation}
 \widehat s_i=\operatorname{clip}(\lambda s_i;\ell_i,u_i),
 \qquad \sum_{i=1}^{256}\widehat s_i^2=256.
 \label{eq:energy-matched-clipping}
\end{equation}
Here $[\ell_i,u_i]$ is the central $99.99\%$ interval of $\sigma_i/16$ over simulated $256\times256$ standard Gaussian matrices, and $\lambda$ is chosen so that the constraint holds. The singular vectors are kept.

For latent clipping, $a=1$ and the projection follows each SGDM step. For update clipping, $a=\operatorname{RMS}(\mM)$, so clipping preserves the RMS of the momentum before it is scaled to the step size. Latent flattening sets all singular values to one common value after each SGDM step, again at unit RMS. All runs share the Gaussian start and the optimizer settings of Appendix~\ref{app:optimizer-settings}.

As Figure~\ref{fig:filter-location} and Table~\ref{tab:latent-momentum-full-aesthetic} show, flattening the latent improves slightly on clipping it, but stays far from the gains of flattening the update. The matrix form does not change this. In the native token layout and in Fourier blocks (Equation~\ref{eq:fbm}), flattening the latent gains about as much as SGDM without any correction, whereas the same operations on the update reach gains more than three times as large.

\paragraph{Matched-target generation example.}
Figure~\ref{fig:latent-sv-spatial-mosaic} compares latent clipping and update flattening for the prompt ``dog'' at essentially the same Aesthetic Score, from the same initial latent. Clipping keeps every singular value inside its Gaussian interval, yet the image is an abstract artifact with the lower PickScore. Update flattening leaves the intervals, partly because the scale of its latent has grown, yet gives a realistic dog. The intervals measure agreement with Gaussian noise, which is not the same as the absence of harmful patterns.

\subsection{From Update Clipping to Flattening and Muon}
\label{app:sv-strength}

SV flattening replaces the singular amplitudes by one common value, retaining the singular vectors. With RMS normalization, this gives Equation~\ref{eq:muon-recovery}. At the two step sizes that Table~\ref{tab:latent-momentum-full-aesthetic} lists for both, flattening has the higher target score and the higher held-out PickScore. Appendix~\ref{app:operator-protocol} describes how all operators are compared.

\paragraph{Effect on one momentum matrix.}
Figure~\ref{fig:momentum-sv-flattening} applies both operations to one momentum matrix from an Aesthetic run. Both keep the singular vectors and the overall RMS, and all panels share one gray scale, so the weaker patterns are not an effect of scaling. Clipping reduces the energy share of the leading singular directions, and flattening reduces it further. This happens before the momentum is added, so the pattern never reaches the latent at full strength. A projection of the latent, in contrast, corrects the singular values after the pattern has entered and can leave what they do not measure.

\paragraph{Choice of the matrix form.}
Layout SV clipping and Layout Muon apply the same operations to the native $1024\times64$ token matrix instead of the near-square form. That matrix has $64$ singular values instead of $256$, so each of them controls a larger part of the update. At the step sizes that Table~\ref{tab:latent-momentum-full-aesthetic} lists for both, NoiseMuon exceeds Layout Muon on the target and on all three held-out rewards.

\subsection{Mathematical Properties and Limits of Orthogonalized Updates}
\label{app:proof-muon}

A flat spectrum also limits how far one update can move the spectrum of the latent. At fixed total energy, an update concentrated in a few singular directions has a large leading singular value. Spreading the energy evenly over more directions lowers this peak.

To compare matrix coordinates, write the native-layout update as $\mX^+=\mX+h\bm\Delta$. Let $T:\mathbb R^{N\times d}\to\mathbb R^{p\times q}$ be a linear bijection preserving the Frobenius inner product, with $pq=Nd$; a reshape is one example. The represented update is $h T(\bm\Delta)$.

\Needspace{200pt}
\begin{theorem}[Minimum spectral-displacement bound at fixed energy]
\label{thm:main-muon}
\label{prop:main-update}
For any $\mX,\bm\Delta\in\mathbb R^{N\times d}$ and $h\ge0$,
\begin{equation}
 \max_i|\sigma_i(T(\mX+h\bm\Delta))-\sigma_i(T(\mX))|
 \le h\|T(\bm\Delta)\|_{\mathrm{op}}.
 \label{eq:represented-perturbation}
\end{equation}
Fix $\rho>0$ and a rank budget $1\le r\le\min(p,q)$. Then
\begin{equation}
 \min_{\|\bm\Delta\|_F=\rho,\,\rank(T(\bm\Delta))\le r}
 \|T(\bm\Delta)\|_{\mathrm{op}}=\frac{\rho}{\sqrt r}.
 \label{eq:flat-update-minimum}
\end{equation}
The minimum is attained exactly when $T(\bm\Delta)$ has rank $r$ and $r$ equal nonzero singular values. In particular, if the represented momentum has compact rank-$r$ SVD $T(\mM)=\mU_r\bm\Sigma_r\mV_r^\top$, then
\begin{equation}
 \bm\Delta_{\mathrm M}
 =T^{-1}\!\left(\frac{\rho}{\sqrt r}\mU_r\mV_r^\top\right),
 \qquad
 \|\bm\Delta_{\mathrm M}\|_F=\rho,
 \qquad
 \|T(\bm\Delta_{\mathrm M})\|_{\mathrm{op}}=\frac{\rho}{\sqrt r}.
 \label{eq:main-polar}
\end{equation}
\end{theorem}

\begin{proof}
The singular-value perturbation inequality~\citep{higham2021singular}, applied to $T(\mX)$ and $T(\mX)+h T(\bm\Delta)$, gives Equation~\ref{eq:represented-perturbation}. For every feasible update, the isometry of $T$ gives
\begin{equation}
 \rho^2=\sum_i\sigma_i(T(\bm\Delta))^2
 \le r\,\|T(\bm\Delta)\|_{\mathrm{op}}^2.
\end{equation}
Equality requires exactly $r$ nonzero singular values, all equal to $\rho/\sqrt r$. The columns of $\mU_r$ and $\mV_r$ are orthonormal, so $\mU_r\mV_r^\top$ has $r$ unit singular values and attains equality after scaling. This proves both the minimum value and its equality condition.
\end{proof}

Writing $\mZ=T(\mX)$ and $\bm\Delta_Z=T(\bm\Delta)$ gives the matrix-coordinate form
\begin{equation}
 \max_i|\sigma_i(\mZ+h\bm\Delta_Z)-\sigma_i(\mZ)|
 \le h\|\bm\Delta_Z\|_{\mathrm{op}}.
 \label{eq:main-perturbation}
\end{equation}
The operator norm $\|\bm\Delta_Z\|_{\mathrm{op}}$ is the update's largest singular value. It therefore controls this worst-case bound on the change in any latent singular value. For $\|\bm\Delta_Z\|_F=\rho>0$ and rank at most $r$, with $1\le r\le\min(p,q)$, Equation~\ref{eq:flat-update-minimum} gives the smallest right-hand side as $h\rho/\sqrt r$, attained by $r$ equal nonzero singular values. The criterion selects flat amplitudes but leaves the singular vectors undetermined. Retaining those of the momentum yields Muon's scaled polar factor.

\paragraph{Representation and the implemented rank convention.}
At a fixed entry count and Frobenius update norm, a near-square reshape maximizes the available rank $s=\min(p,q)$, reducing the full-rank bound $h\rho/\sqrt s$. For example, refolding $1024\times64$ to $256\times256$ raises $s$ from $64$ to $256$, which reduces the bound to half its value.

Equation~\ref{eq:main-polar} uses the $r$ nonzero directions of a compact SVD. Our implementation uses all $s$ directions of the reduced SVD, which also keeps those with a zero singular value, so it includes a null-space completion for rank-deficient momentum (Appendix~\ref{app:muon-implementation}). In exact arithmetic, $\mU_s\mV_s^\top$ has $s$ unit singular values; scaling by $\rho/\sqrt s$ attains Equation~\ref{eq:flat-update-minimum} with budget $s$. It coincides with the compact factor for full-rank momentum, but it uses additional directions otherwise.

\paragraph{What the bound establishes.}
The perturbation result is deterministic, so it remains valid when the update depends on the current latent. It bounds the worst case, and the realized displacement can be smaller for another update. For example, from $\mX=\operatorname{diag}(2,1)$, the unit-Frobenius update $\bm\Delta_1=\left(\begin{smallmatrix}0&1\\0&0\end{smallmatrix}\right)$ changes its singular values by $O(h^2)$, whereas the flat update $\bm\Delta_2=\mI_2/\sqrt2$ changes both by $h/\sqrt2$. The latter has the smaller operator norm, but the former has the smaller realized displacement for sufficiently small $h$.

The evidence that a flat update preserves image quality comes from the comparisons in Section~\ref{sec:update-interventions}. The related spectral-norm steepest-descent view~\citep{bernstein2024oldoptimizer} concerns the geometry of the parameters being optimized, whereas our bound concerns the perturbation that enters the initial latent of a pretrained generator. Appendix~\ref{app:prior-A3} extends the comparison to Fourier bands and Fourier blocks, and Appendix~\ref{app:operator-protocol} collects all operators.

\FloatBarrier
\begingroup
\setlength{\columnsep}{16pt}
\setlength{\intextsep}{8pt plus1pt minus1pt}
\newlength{\Ewrapremainder}
\newcommand{\Efinishwrap}{\par
  \ifnum\value{WF@wrappedlines}>1
    \setlength{\Ewrapremainder}{\baselineskip}%
    \multiply\Ewrapremainder by\value{WF@wrappedlines}%
    \addtolength{\Ewrapremainder}{-\baselineskip}%
    \vspace{\Ewrapremainder}%
  \fi\WFclear}
\section{Update Patterns and Alternative Update Representations}
\label{app:prior-A3}
\label{app:prior-A5}

We first follow the updates and show how their patterns build up in the latent. We then repeat the analysis of the main text with Fourier bands in place of singular values. The outcome is the same. Fourier statistics also miss harmful patterns in a latent, and they also work better on the update. The appendix ends with the combination of Fourier and SV processing, a comparison of all operators, and images generated from the momentum itself.

\subsection{Update Patterns and Their Accumulation in the Latent}
\label{app:incoming-trajectories}
\label{app:actual-trajectories}

Figures~\ref{fig:actual-trajectories} and~\ref{fig:population-trajectories} examine the vectors added during optimization and the resulting latent states. We use near-square coordinates $\mZ_t$ for the latent and $\mM_t$ for momentum; vector visualizations restore the native layout. The transition into state $t\geq1$ is
\begin{equation}
 \bm\Delta_t=
 \begin{cases}
  \mM_t & \text{SGDM},\\
  \polar(\mM_t) & \text{NoiseMuon},
 \end{cases}
 \qquad
 \mZ_t=\mZ_{t-1}
       +\eta\frac{\bm\Delta_t}{\operatorname{RMS}(\bm\Delta_t)}.
 \label{eq:incoming-accumulation}
\end{equation}
The gradient shown at state $t$ is evaluated at $\mZ_{t-1}$, and its momentum and processed direction produce $\mZ_t$, displayed in the native layout as $\mX_t$.

\paragraph{A complete optimization example.}
Figure~\ref{fig:actual-trajectories-full} shows every quantity along the two runs of Figure~\ref{fig:actual-trajectories}. NoiseMuon's raw momentum carries spatial patterns too, and orthogonalization is what weakens them before they enter the latent. SGDM ends with the higher target score, but its scene remains a silhouette and its held-out PickScore falls, while that of NoiseMuon rises.

\begin{figure}[p]
\centering
\input{figures/f33_actual_update_trajectories/full_panels}
\captionsetup{skip=5pt}
\caption{Every quantity along the two runs of Figure~\ref{fig:actual-trajectories} (RMS $0.0125$). The gradient and momentum at $t$ produced the update that leads to $\mX_t$. Latents share one display scale; gradients, momenta, and updates are shown at unit RMS. Reward changes are relative to the start.}
\label{fig:actual-trajectories-full}
\end{figure}

\begin{figure}[!htb]
\centering
\input{figures/f34_population_trajectories/legend}\par\vspace{3pt}
\begingroup\setlength{\tabcolsep}{0pt}
\begin{tabular}{@{}*{3}{>{\centering\arraybackslash}m{.245\linewidth}@{\hspace{.0066\linewidth}}}>{\centering\arraybackslash}m{.245\linewidth}@{}}
\small Latent Singular Value & \small Latent LF Energy & \small Incoming Singular Value & \small Incoming LF Energy \\[1pt]
\includegraphics[width=\linewidth]{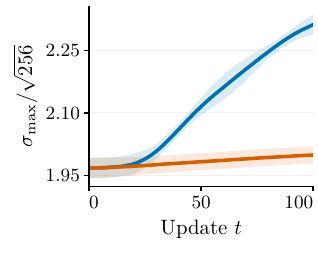} & \includegraphics[width=\linewidth]{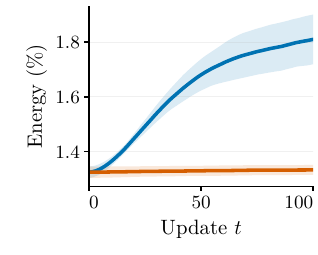} & \includegraphics[width=\linewidth]{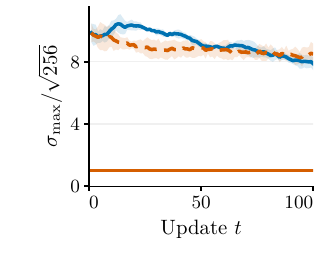} & \includegraphics[width=\linewidth]{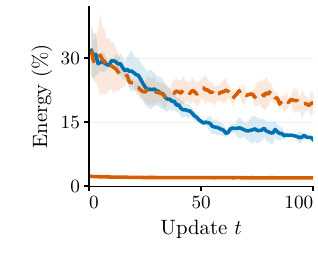} \\
\noalign{\vskip5pt}
\small Aesthetic (Target) & \small PickScore (Held-out) & \small HPSv2 (Held-out) & \small ImageReward (Held-out) \\[1pt]
\includegraphics[width=\linewidth]{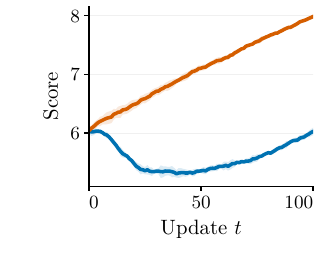} & \includegraphics[width=\linewidth]{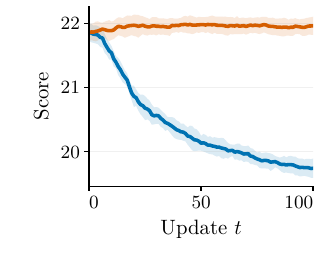} & \includegraphics[width=\linewidth]{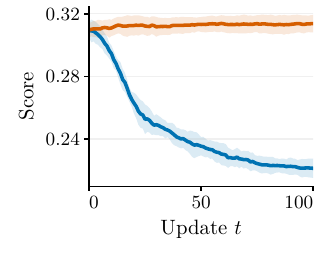} & \includegraphics[width=\linewidth]{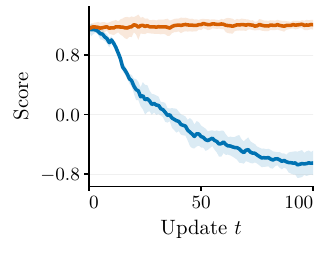} \\
\end{tabular}\endgroup

\captionsetup{skip=5pt}
\caption{Singular values, low-frequency energy, and all four rewards over all prompts (RMS $0.005$).
In the two panels of incoming vectors, the dashed and solid NoiseMuon curves show
the momentum before and after flattening. The shaded bands show SD across seeds.}
\label{fig:population-trajectories-full}
\end{figure}

\paragraph{All prompts.}
Figure~\ref{fig:population-trajectories-full} repeats the comparison over all prompts and seeds of Appendix~\ref{app:protocol-overview}, at one common step size. NoiseMuon raises the target reward and ends with every held-out score above its initial value. SGDM loses held-out scores without gaining in the target. The mean and the variance of the latent stay close to their initial values under both methods, so they do not account for the damage. The two runs differ in how the updates distribute their energy over the positions.

\paragraph{Low-frequency energy.}
To see whether flattening changes more than the singular values it sets, we also measure how much energy lies in low spatial frequencies. We take the two-dimensional DCT of each feature on the token grid and compute the share of non-constant energy at radial frequencies below $0.125$. Flattening does not act on this quantity directly, yet it removes most of the low-frequency energy of the momentum in every run. In the latent, the share grows under SGDM and stays near its initial value under NoiseMuon.

\paragraph{What the updates add to the latent.}
Most of the latent's energy is still that of the initial noise, which hides much of this difference. It is clearer in the net change $\mZ_{100}-\mZ_0$ (Section~\ref{sec:actual-incoming-trajectories}). Under SGDM, low frequencies hold a far larger share of its energy than of the initial noise, and a larger share than under NoiseMuon in every pair of runs. Under NoiseMuon, the share stays close to that of the initial noise. Under both methods, the net change is much larger than uncorrelated updates would produce. Updates thus align over time in either case, and what differs is where the accumulated energy lies.

Low-frequency energy is only one marker of such patterns, and like the singular values it does not detect all of them. Both markers agree that flattening keeps coherent patterns from accumulating. Appendix~\ref{app:source-diagnostic} asks the complementary question of what the momentum generates when it serves as the entire initial latent.

\FloatBarrier

\subsection{Fourier Statistics as an Incomplete Latent Diagnostic}
\label{app:fourier-reference}

The energy in each frequency band describes how the entries are arranged and says little about their distribution. For independent entries, the reference values of Gaussian noise also hold asymptotically for many non-Gaussian distributions.

\begin{proposition}[Fourier reference under independent entries]
\label{prop:marginal-free-statistics}
Let the entries of $\rmX\in\mathbb R^{N\times d}$ be i.i.d. from a fixed law with mean zero, variance one, and finite third absolute moment. Fix $d$, a real unit vector $\va\in\mathbb R^d$, and a finite set of $k$ distinct positive frequency indices $f_1,\ldots,f_k$. For sufficiently large $N$ these lie below $N/2$. With $z_t=\rvx_t^\top\va$, define the orthonormal DFT coefficients
\begin{equation}
 \widehat z_f=\frac1{\sqrt N}\sum_{t=0}^{N-1}
 z_t\exp(-2\pi\mathrm{i}ft/N).
\end{equation}
As $N\to\infty$, $(\widehat z_{f_1},\ldots,\widehat z_{f_k})$ converges jointly to independent complex Gaussian variables whose real and imaginary parts are independent $\mathcal N(0,1/2)$. Consequently,
\begin{equation}
 \frac1k\sum_{j=1}^k|\widehat z_{f_j}|^2
 \ \Longrightarrow\ \frac{\chi^2_{2k}}{2k}.
\end{equation}
Equivalently, the limit is a Gamma variable with shape $k$ and rate $k$. The DC coefficient and, for even $N$, the Nyquist coefficient are real and are excluded.
\end{proposition}
\begin{proof}
The $z_t$ are independent with mean zero, variance one, and finite third absolute moment. Any fixed nonzero real linear combination of the selected real and imaginary DFT parts is a sum $\sum_t w_{N,t}z_t$, with $\max_t|w_{N,t}|=O(N^{-1/2})$. DFT orthogonality gives variance $1/2$ for each part and zero cross-covariances. Thus the combination has a positive constant variance and $\sum_t\mathbb{E}[|w_{N,t}z_t|^3]=O(N^{-1/2})$. The Lyapunov CLT and the Cram\'er--Wold argument yield the joint Gaussian limit. Each squared complex modulus is then unit-mean exponential; summing $k$ independent terms gives the claim.
\end{proof}

For Gaussian entries, the independence and the energy law hold exactly at finite $N$ for all selected coefficients other than DC and Nyquist.

\paragraph{The implemented compact FFT and band reference.}
Let $\widehat x$ be the orthonormal real FFT of a real vector with $L=65{,}536$ entries. GPER's packing~\citep{gper} is
\begin{equation}
 y_0=(\widehat x_0+\mathrm i\widehat x_{L/2})/\sqrt2,
 \qquad y_k=\widehat x_k\quad(1\le k<L/2).
 \label{eq:fourier-compact-packing}
\end{equation}
\Needspace{270pt}
\begin{wrapfigure}{r}{228.71138pt}
\centering
\begin{minipage}{228.71138000pt}
\centering
\centering\begingroup
\setlength{\tabcolsep}{0pt}\setlength{\fboxsep}{0pt}\setlength{\fboxrule}{.3pt}
\newlength{\ftdiagnosticunit}
\newlength{\ftdiagnosticfirstwidth}
\newlength{\ftdiagnosticpanelwidth}
\setlength{\ftdiagnosticunit}{\dimexpr(\linewidth-4pt)/30\relax}
\setlength{\ftdiagnosticfirstwidth}{13\ftdiagnosticunit}
\setlength{\ftdiagnosticpanelwidth}{8.5\ftdiagnosticunit}
\newcommand{\ftdiagnosticimage}[1]{\fbox{\includegraphics[width=\dimexpr\ftdiagnosticpanelwidth-2\fboxrule\relax]{#1}}}
\newcommand{\ftdiagnosticcell}[3]{\vtop{\offinterlineskip
\hbox to #1{\hfil\strut #2\hfil}\kern1pt
\hbox to #1{\hfil #3\hfil}}}
\begin{tabular}{@{}c@{\hspace{2pt}}c@{\hspace{2pt}}c@{}}
\ftdiagnosticcell{\ftdiagnosticfirstwidth}{\small\textcolor[HTML]{2E2A28}{\shortstack{Input\\Vector}}}{\ftdiagnosticimage{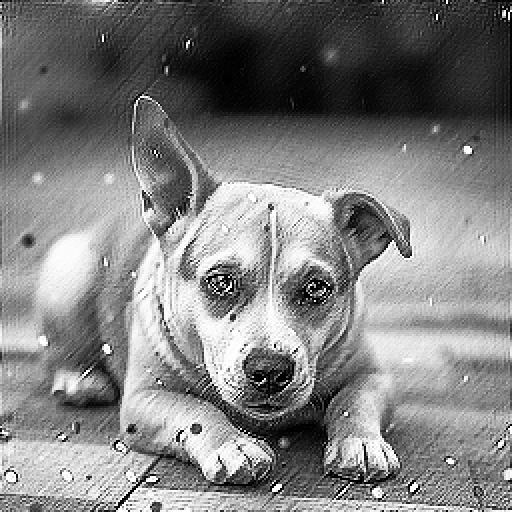}} &
\ftdiagnosticcell{\ftdiagnosticpanelwidth}{\small\textcolor[HTML]{0057B8}{\shortstack{Fourier\\Clipping}}}{\ftdiagnosticimage{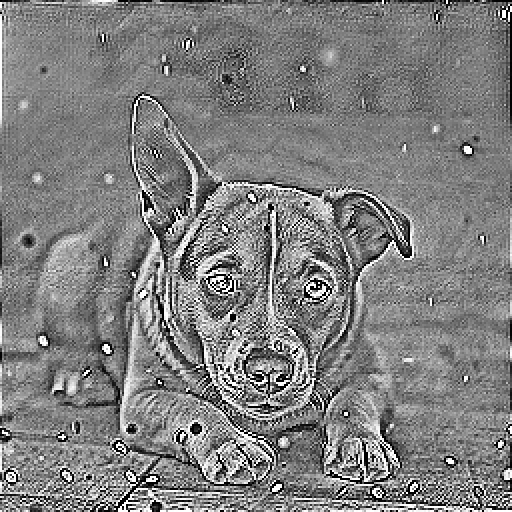}} &
\ftdiagnosticcell{\ftdiagnosticpanelwidth}{\small\textcolor[HTML]{B22222}{\shortstack{Fourier\\Flattening}}}{\ftdiagnosticimage{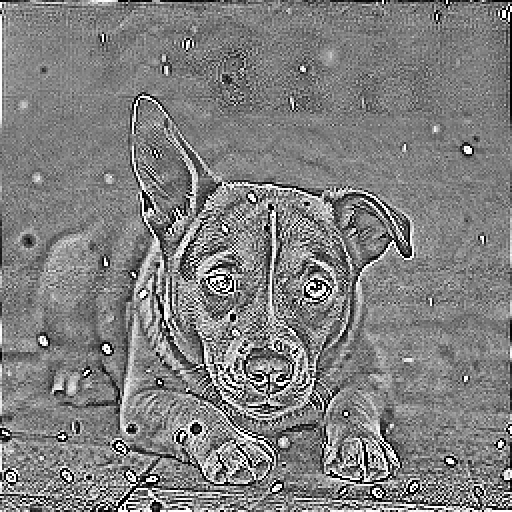}} \\\noalign{\vskip2.4pt}
\ftdiagnosticcell{\ftdiagnosticfirstwidth}{\small Fourier Energies}{\includegraphics[width=\ftdiagnosticfirstwidth]{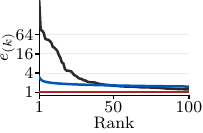}} &
\ftdiagnosticcell{\ftdiagnosticpanelwidth}{\small $\downarrow$ Generation}{\ftdiagnosticimage{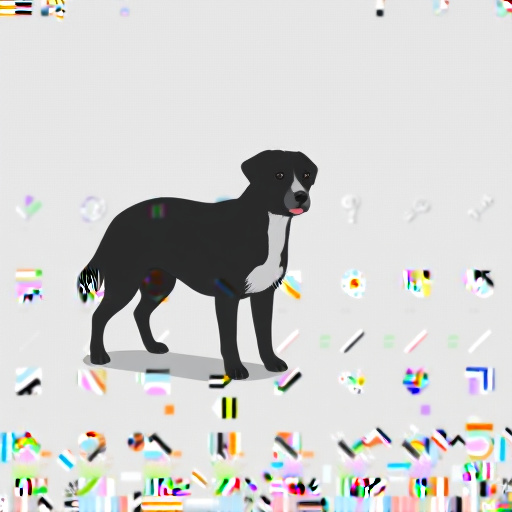}} &
\ftdiagnosticcell{\ftdiagnosticpanelwidth}{\small $\downarrow$ Generation}{\ftdiagnosticimage{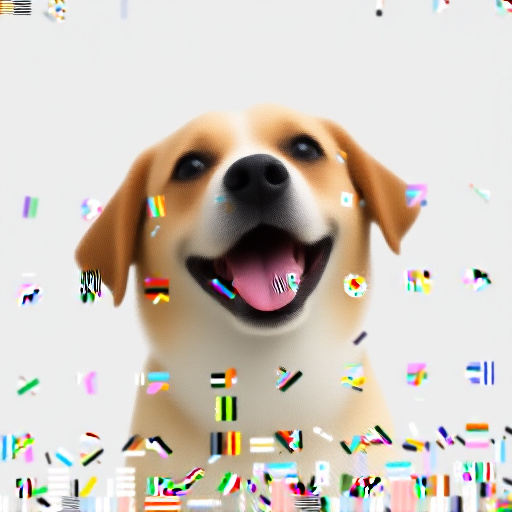}}
\end{tabular}\endgroup
\captionsetup{skip=6pt}
\caption{Fourier counterpart of Figure~\ref{fig:sv-diagnostic-blindspot}. Clipping or flattening band energies can retain harmful patterns and corrupt generation. Each image uses the vector directly above; the profile shows the first 100 bands.}
\label{fig:fourier-diagnostic-blindspot}
\end{minipage}
\end{wrapfigure}

\ntlastlinewidth{224pt}%
It packs the two real DC/Nyquist coordinates into one complex coordinate, so that $\sum_k|y_k|^2=\|x\|_2^2/2$. We partition the $32{,}768$ complex coordinates into 2,048 consecutive bands of 16. Their raw energies are $e_b=\sum_{k\in b}|y_k|^2/16$. For standard Gaussian entries, each band has the $\chi^2_{32}/32$ law. The reference interval of each rank is the central $99.99\%$ interval of the ordered band energy at that rank.\par
\ntlastline

The Gaussian reference again misses harmful patterns. In Figure~\ref{fig:fourier-diagnostic-blindspot}, rescaling the bands without changing their phases brings all 2,048 ordered energies within the reference at unit RMS, yet the generated image is corrupted. Flattening the band energies of the same latent also produces artifacts. The band energies measure how strong each frequency is, and a pattern can survive in what they leave out.

\Efinishwrap

\subsection{Where to Apply the Fourier Filter}
\label{app:fourier-location}

Figure~\ref{fig:fourier-momentum-processing} processes the exact same momentum as Figure~\ref{fig:momentum-sv-flattening}. All panels keep its RMS and share one display scale. Clipping reduces the share of energy in the strongest bands, and flattening reduces it further, before anything is added to the latent. Unlike the diagnostic above, these operators also use GPER's within-band projection.

\begin{figure}[!ht]
\begin{minipage}[t]{228.71138pt}
\vspace{0pt}
\centering
\centering\begingroup\setlength{\tabcolsep}{0pt}\setlength{\fboxsep}{0pt}\setlength{\fboxrule}{.3pt}
\newlength{\ftmomentumpanelwidth}
\setlength{\ftmomentumpanelwidth}{\dimexpr(\linewidth-4pt)/3\relax}
\begin{tabular}{@{}>{\centering\arraybackslash}m{\ftmomentumpanelwidth}@{\hspace{2pt}}>{\centering\arraybackslash}m{\ftmomentumpanelwidth}@{\hspace{2pt}}>{\centering\arraybackslash}m{\ftmomentumpanelwidth}@{}}
\fontsize{9}{10.5}\selectfont \shortstack{\textcolor[HTML]{2E2A28}{Momentum}\\{\scriptsize Top-10: 6.46\%}} &
\fontsize{9}{10.5}\selectfont \shortstack{\textcolor[HTML]{0057B8}{Fourier Clipping}\\{\scriptsize Top-10: 1.09\%}} &
\fontsize{9}{10.5}\selectfont \shortstack{\textcolor[HTML]{B22222}{Fourier Flattening}\\{\scriptsize Top-10: 0.49\%}} \\[2pt]
\fbox{\includegraphics[width=\dimexpr\linewidth-2\fboxrule\relax]{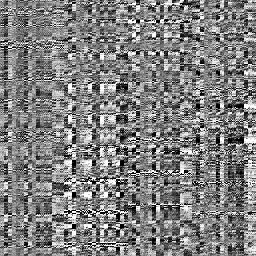}} &
\fbox{\includegraphics[width=\dimexpr\linewidth-2\fboxrule\relax]{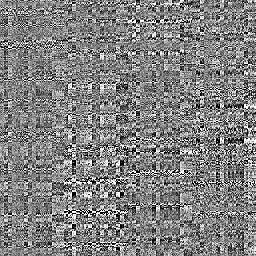}} &
\fbox{\includegraphics[width=\dimexpr\linewidth-2\fboxrule\relax]{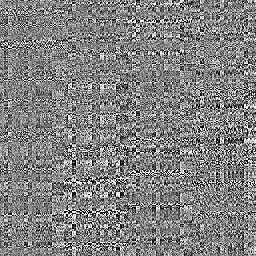}}
\end{tabular}\endgroup

\captionsetup{skip=2pt}
\caption{Fourier clipping and flattening reduce momentum concentration at fixed RMS. Top-ten band-energy shares are shown above.}
\label{fig:fourier-momentum-processing}
\end{minipage}%

\hfill
\input{figures/f28_fourier_latent_vs_update/figure}
\end{figure}

\paragraph{Operator definition and location.}
We sort the band's reference-normalized energies and set
\begin{equation}
 \widehat e_i=\operatorname{clip}(\lambda e_i;\ell_i,u_i),
 \qquad\sum_{i=1}^{2048}\widehat e_i=2048.
 \label{eq:fourier-energy-clipping}
\end{equation}
After restoring the original band order, we scale the within-band projected coefficients to these energies and invert the packing. Latent clipping targets unit RMS after an SGDM proposal. Update clipping normalizes by the incoming momentum RMS and restores that RMS before proposal scaling. Both locations use identical bands, within-band projection, and rank-wise reference definitions.

Figure~\ref{fig:fourier-latent-example} compares the two locations at essentially the same target score. Latent clipping meets the reference in every band and yields a heavily stylized artifact. Update flattening leaves the reference in most bands, partly because the scale of its latent has grown, and yields a realistic dog. As with singular values, agreement with the Gaussian reference does not tell whether harmful patterns are present.

\subsection{From Update Clipping to Fourier Flattening}
\label{app:fourier-strength}

Figure~\ref{fig:fourier-location-strength} shows the same distinction between locations over all prompts. Clipping or flattening the latent gains about as much as SGDM without any correction, while the same two operations on the update reach clearly higher target scores.

\begin{figure}[!ht]
\input{figures/f29_fourier_location_strength/figure}
\hfill
\input{figures/f30_combined_update_processing/figure}
\end{figure}

Flattening sets every band energy to the same value instead of keeping the variation that clipping allows, and both use the same within-band projection. On the update, flattening gains slightly more than clipping at a similar held-out score. The difference is smaller than for singular values, where flattening is clearly stronger. Table~\ref{tab:latent-momentum-full-aesthetic} lists all settings.

\subsection{Relation to GPER}
\label{app:gper-distinction}

GPER~\citep{gper} introduced spectral preconditioning of the reward gradient and combines it with a projection of the latent. Its ablation compares the gradient projection alone with the combination, and the combination improves the target and held-out rewards that it reports.

We ask a different question, namely why a statistic that cannot tell which latents generate well is still useful for processing updates. Applying the same operator to the latent alone and to the update alone separates the two uses. On the latent, a statistic misses harmful patterns that have already accumulated. On the update, it weakens those it can see before they accumulate. The same reading applies to the gradient preconditioning of GPER.

The Fourier operators of this appendix process the momentum of SGDM or project its result, and they are not the full GPER algorithm. The GPER baseline of Section~\ref{sec:tests} uses its released gradient projection, Adam, and latent projection (Appendix~\ref{app:optimizer-settings}).

\subsection{Combining Fourier and SV Flattening}
\label{app:fbm}
\label{sec:fourier-combination}
The Fourier-block variant applies an orthogonal real DFT representation $T_{\mathrm{sr}}$ along the token axis. It lists real nonnegative-frequency coordinates followed by imaginary positive, non-Nyquist coordinates, with $\sqrt2$ scaling outside DC and Nyquist. We split $T_{\mathrm{sr}}\mM$ into sixteen consecutive $64\times64$ blocks $\mB_b$ and set
\begin{equation}
 \mD=T_{\mathrm{sr}}^\top
 \operatorname{stack}_{b=1}^{16}\bigl(8\polar(\mB_b)\bigr),
 \qquad \operatorname{RMS}(\mD)=1.
 \label{eq:fbm}
\end{equation}
These full-feature blocks differ from GPER's bands. For full-column-rank $\mM$, orthogonal $\mT$ satisfies $\mT^\top\polar(\mT\mM)=\polar(\mM)$, so a Fourier transform followed by one global polar map cancels, and the block partition is essential. Appendix~\ref{app:extended-related} discusses related methods that apply polar maps to the blocks of a transformed matrix.

\label{app:representation-identities}
Fourier-block processing further extends the frontier in Figure~\ref{fig:combined-update-processing}. At unit RMS, its direction $\mD$ and that of Layout Muon both satisfy $\mD^\top\mD=N\mI_d$ for full-rank polar factors, and hence have the same token--feature singular values at every step size. Their different outcomes show that this spectrum alone does not explain the trade-off, and that the representation in which an update is flattened matters.

\label{sec:combination-scope}
At each step size that Table~\ref{tab:latent-momentum-full-aesthetic} lists for both, Fourier-block SV flattening matches or exceeds NoiseMuon in the target and in all three held-out means. Combining representations is therefore a promising way to improve on NoiseMuon.

\subsection{Complete Operator Comparisons}
\label{app:operator-protocol}
\label{app:control-implementation}
\label{app:update-analysis}

\paragraph{The processed vector as the initial latent.}
Figure~\ref{fig:momentum-snapshot-gallery} compares all nine operators on one actual momentum snapshot. Each transformed vector is standardized and used as the entire initial latent for prompt ``dog''. Near-square and Fourier-block SV flattening weaken the visible patterns and recover clearer dog shapes. During optimization, such a vector is only added to the latent in small steps.

\begin{figure}[!t]
\centering\begingroup
\setlength{\tabcolsep}{0pt}\setlength{\fboxsep}{0pt}\setlength{\fboxrule}{.3pt}
\newlength{\overviewtile}\setlength{\overviewtile}{\dimexpr(\linewidth-34pt)/9\relax}
\newlength{\overviewgap}\setlength{\overviewgap}{2pt}
\newcommand{\overviewimage}[1]{\raisebox{\fboxrule}{\fbox{\includegraphics[width=\dimexpr\overviewtile-2\fboxrule\relax]{#1}}}}
\newcommand{\overviewrow}[1]{\vbox to\overviewtile{\vfil\hbox to16pt{\hfil\rotatebox[origin=c]{90}{\small #1}\hfil}\vfil}}
\newcommand{\overviewhead}[3]{\vbox to18pt{\vfil\hbox to\overviewtile{\hfil{\fontsize{#1}{8.5}\selectfont\textcolor[HTML]{#2}{\shortstack{#3}}}\hfil}\vfil}}
\vbox{\offinterlineskip
\hbox{\hspace{18pt}%
\overviewhead{7.2}{2E2A28}{Momentum}\hspace{\overviewgap}%
\overviewhead{7.2}{0057B8}{Fourier\\Clipping}\hspace{\overviewgap}%
\overviewhead{7.2}{B22222}{Fourier\\Flattening}\hspace{\overviewgap}%
\overviewhead{7.2}{666666}{NoiseTilt}\hspace{\overviewgap}%
\overviewhead{7.2}{0057B8}{Layout SV\\Clipping}\hspace{\overviewgap}%
\overviewhead{7.2}{B22222}{Layout SV\\Flattening}\hspace{\overviewgap}%
\overviewhead{7.2}{0057B8}{SV\\Clipping}\hspace{\overviewgap}%
\overviewhead{7.2}{B22222}{SV\\Flattening}\hspace{\overviewgap}%
\overviewhead{6.6}{6B448C}{Fourier-block\\SV Flattening}}
\vskip2pt
\hbox{\overviewrow{Latent}\hspace{\overviewgap}%
\overviewimage{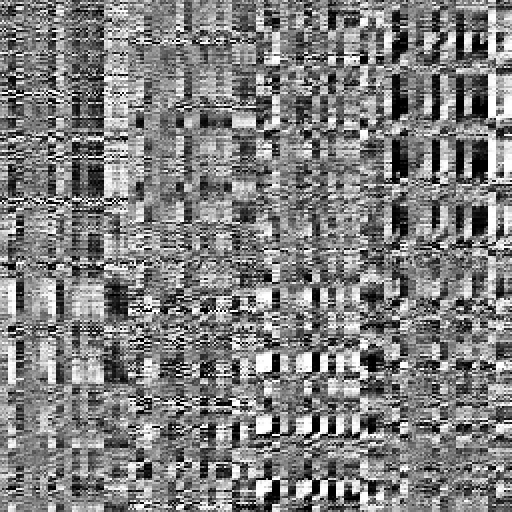}\hspace{\overviewgap}%
\overviewimage{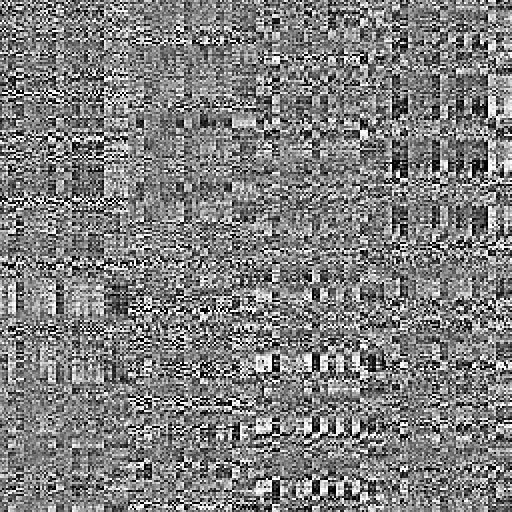}\hspace{\overviewgap}%
\overviewimage{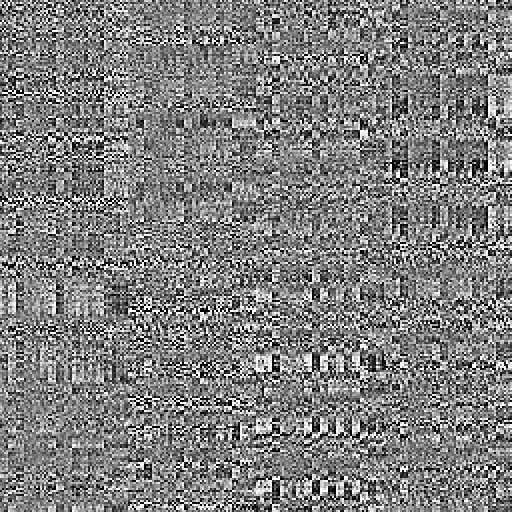}\hspace{\overviewgap}%
\overviewimage{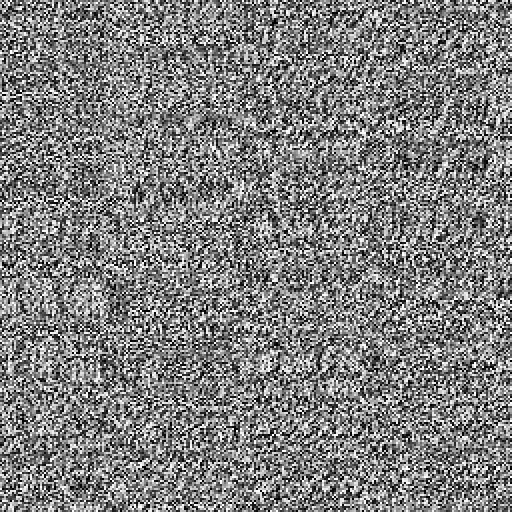}\hspace{\overviewgap}%
\overviewimage{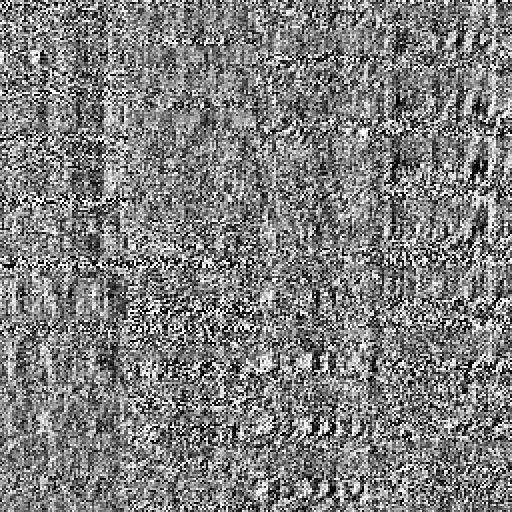}\hspace{\overviewgap}%
\overviewimage{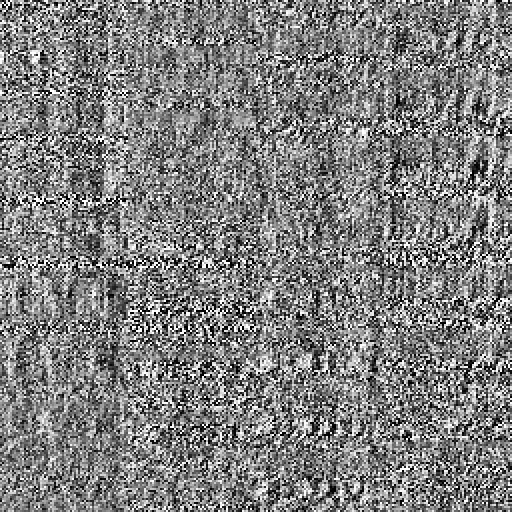}\hspace{\overviewgap}%
\overviewimage{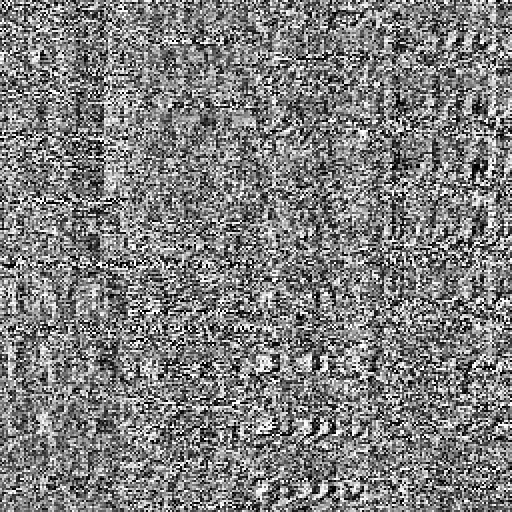}\hspace{\overviewgap}%
\overviewimage{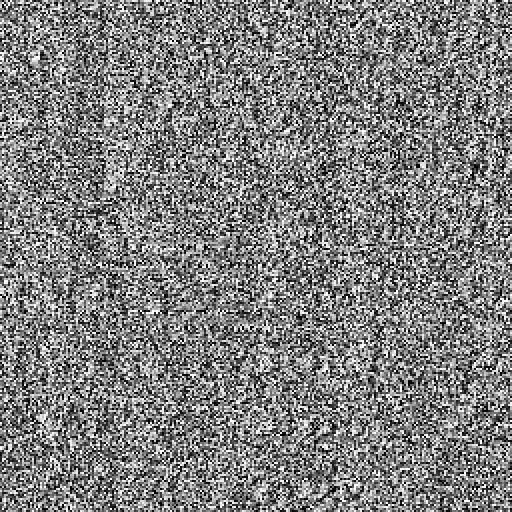}\hspace{\overviewgap}%
\overviewimage{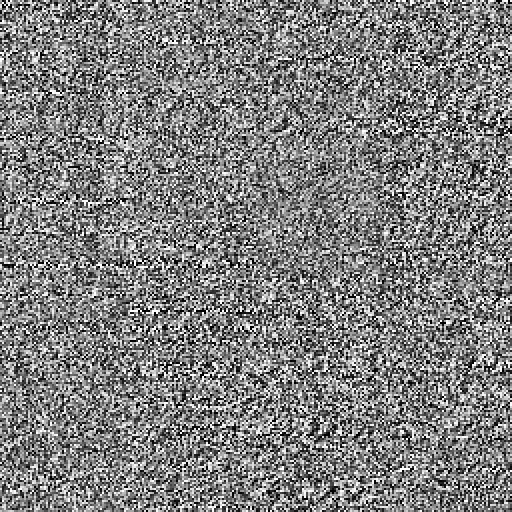}}
\vskip\overviewgap
\hbox{\overviewrow{Image}\hspace{\overviewgap}%
\overviewimage{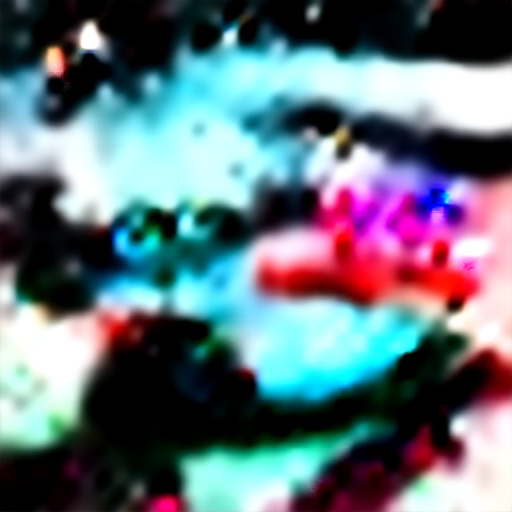}\hspace{\overviewgap}%
\overviewimage{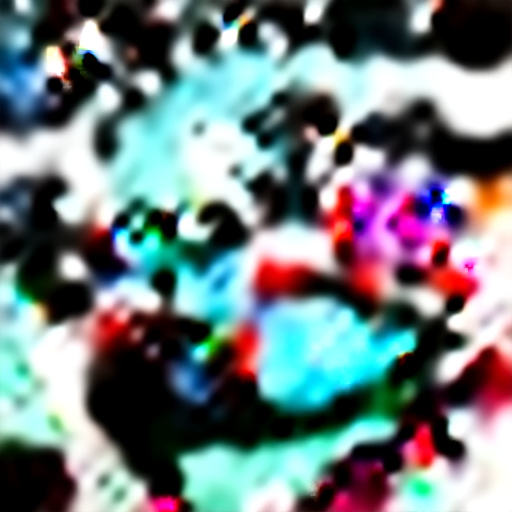}\hspace{\overviewgap}%
\overviewimage{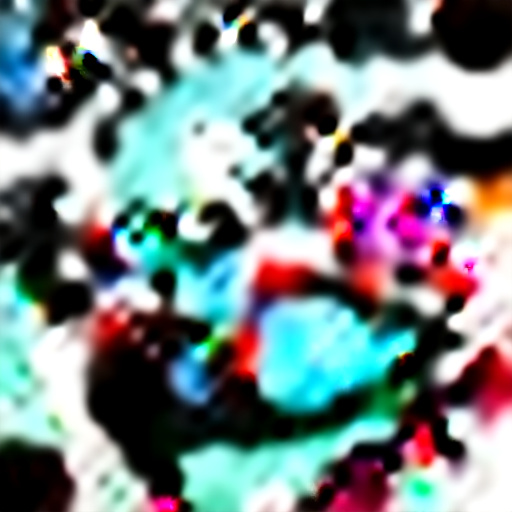}\hspace{\overviewgap}%
\overviewimage{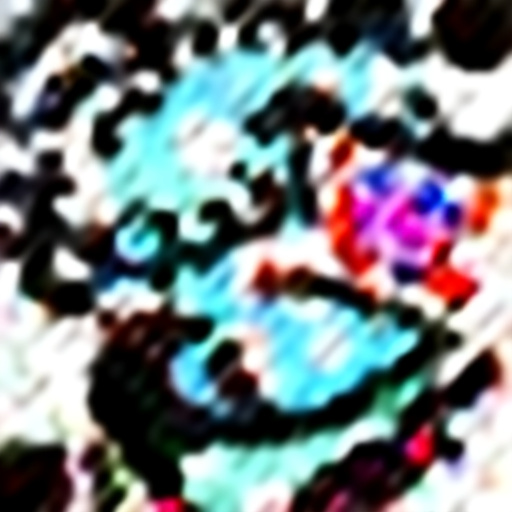}\hspace{\overviewgap}%
\overviewimage{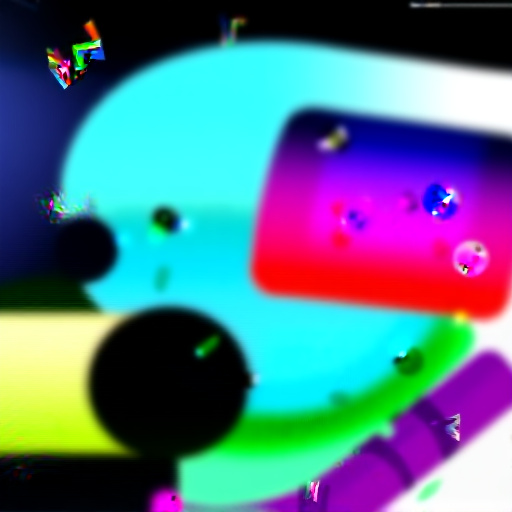}\hspace{\overviewgap}%
\overviewimage{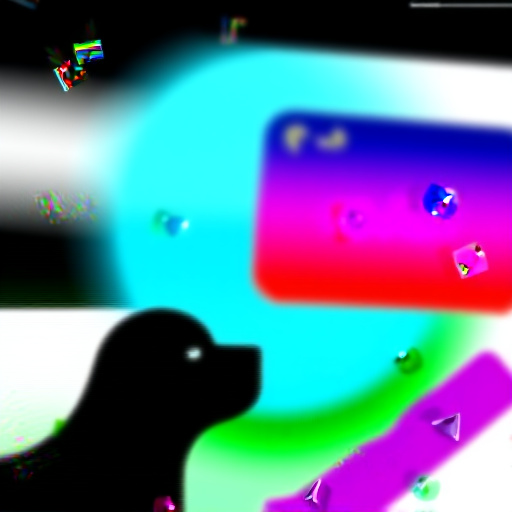}\hspace{\overviewgap}%
\overviewimage{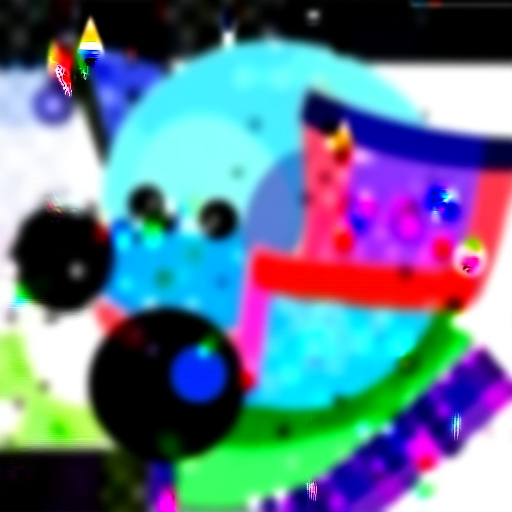}\hspace{\overviewgap}%
\overviewimage{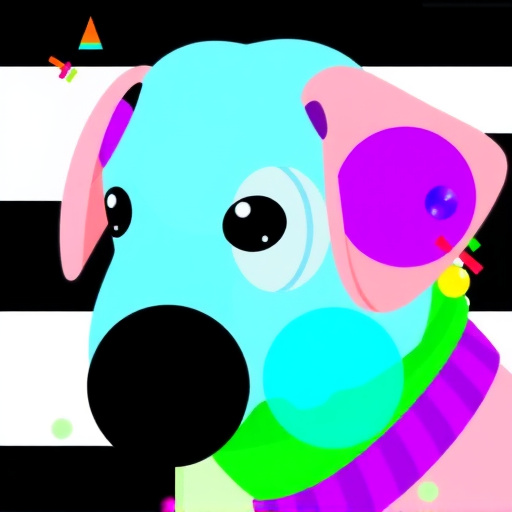}\hspace{\overviewgap}%
\overviewimage{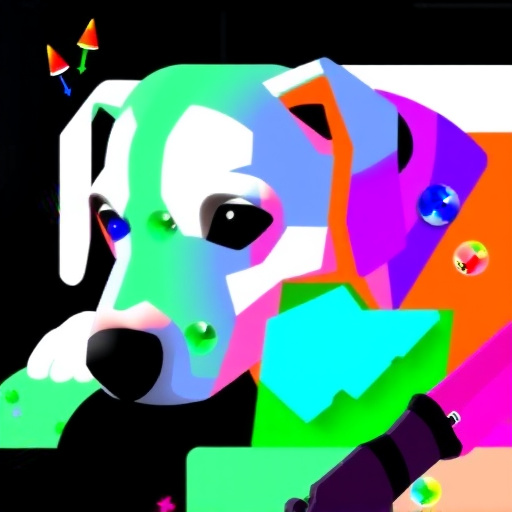}}
}
\typeout{F19 tile-size=\the\overviewtile; horizontal-gap=\the\overviewgap; vertical-gap=\the\overviewgap}
\endgroup
\captionsetup{skip=6pt}
\caption{One momentum snapshot processed by nine operators. Each is standardized and used as the initial latent for ``dog''. Near-square and Fourier-block SV flattening weaken patterns and recover clearer dog shapes.}
\label{fig:momentum-snapshot-gallery}
\end{figure}

\paragraph{Shared quantitative protocol.}
All controls in Figure~\ref{fig:latent-momentum-pareto} optimize Aesthetic Score on FLUX.1-schnell with the prompts, seeds, and optimizer settings of Appendix~\ref{app:experimental-details}, and differ only in the operator and in where it is applied. Table~\ref{tab:latent-momentum-full-aesthetic} gives every operating point with all three held-out rewards.

The NoiseTilt controls apply its whitening operator~\citep{noisetilt2026} with $\alpha=10^{-4}$ to the latent or to the momentum, without its full reverse-kernel sampler. On the momentum, it reaches a target gain close to that of SV flattening at the same step size, with a slightly higher PickScore. Layout and near-square SV definitions are in Appendix~\ref{app:sv-strength}, and Fourier definitions are above.

\begin{figure}[!t]
\centering
\vbox{\offinterlineskip
\hbox{\includegraphics[width=\linewidth]{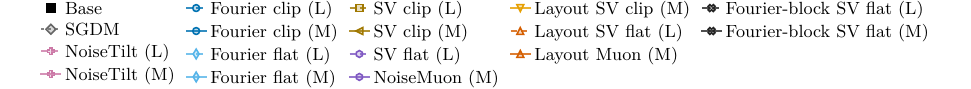}}
\vskip2pt
\hbox{\includegraphics[width=\linewidth]{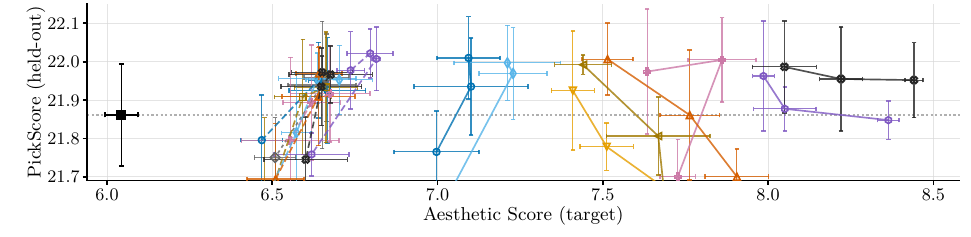}}}
\captionsetup{skip=6pt}
\caption{All filters on the latent (L) and on the momentum (M). Lines connect step
sizes; bars show SD across seeds; dashed lines mark Base. Values are in
Table~\ref{tab:latent-momentum-full-aesthetic}.}
\label{fig:latent-momentum-pareto}
\end{figure}

\begin{table*}[p]
\centering
\caption{All filters on FLUX.1-schnell, optimized for Aesthetic Score (100 updates).
Mean $\pm$ SD across seeds. RMS is the size of the proposed update, before any
projection of the latent.}
\label{tab:latent-momentum-full-aesthetic}
\footnotesize
\setlength{\tabcolsep}{3pt}
\renewcommand{\arraystretch}{0.92}
\begin{ntfullwidth}{T09-1}
\begin{tabular*}{\linewidth}{@{\extracolsep{\fill}}llrrrr@{}}
\toprule
Method & RMS & Aesthetic (target) & PickScore & ImageReward & HPSv2.1 \\
\midrule
Base (step 0) & -- & $6.043 \pm 0.049$ & $21.861 \pm 0.133$ & $1.152 \pm 0.036$ & $0.3098 \pm 0.0048$ \\
\midrule
\multicolumn{6}{@{}>{}l@{}}{\strut\textbf{A. Reference}\quad\textit{SGDM update only}} \\[4pt]
SGDM & 0.00025 & $6.664 \pm 0.068$ & $21.958 \pm 0.114$ & $1.163 \pm 0.068$ & $0.3123 \pm 0.0045$ \\
 & 0.0005 & $6.651 \pm 0.103$ & $21.939 \pm 0.166$ & $1.149 \pm 0.066$ & $0.3098 \pm 0.0081$ \\
 & 0.001 & $6.509 \pm 0.063$ & $21.750 \pm 0.104$ & $1.047 \pm 0.093$ & $0.3031 \pm 0.0049$ \\
\midrule
\multicolumn{6}{@{}>{}l@{}}{\strut\textbf{B. Latent projection}\quad\textit{SGDM step $\longrightarrow$ project latent}} \\[4pt]
Fourier clip & 0.00025 & $6.667 \pm 0.116$ & $21.926 \pm 0.137$ & $1.157 \pm 0.080$ & $0.3118 \pm 0.0052$ \\
 & 0.0005 & $6.639 \pm 0.029$ & $21.951 \pm 0.099$ & $1.180 \pm 0.054$ & $0.3112 \pm 0.0041$ \\
 & 0.001 & $6.468 \pm 0.063$ & $21.795 \pm 0.118$ & $1.072 \pm 0.111$ & $0.3041 \pm 0.0058$ \\
 & 0.0025 & $6.096 \pm 0.054$ & $20.884 \pm 0.052$ & $0.446 \pm 0.126$ & $0.2665 \pm 0.0018$ \\
\addlinespace[2pt]
Fourier flat & 0.00025 & $6.703 \pm 0.101$ & $21.953 \pm 0.090$ & $1.200 \pm 0.059$ & $0.3120 \pm 0.0048$ \\
 & 0.0005 & $6.636 \pm 0.117$ & $21.956 \pm 0.066$ & $1.154 \pm 0.072$ & $0.3117 \pm 0.0041$ \\
 & 0.001 & $6.573 \pm 0.045$ & $21.814 \pm 0.156$ & $1.112 \pm 0.066$ & $0.3059 \pm 0.0042$ \\
 & 0.0025 & $6.160 \pm 0.080$ & $21.037 \pm 0.064$ & $0.598 \pm 0.107$ & $0.2739 \pm 0.0033$ \\
\addlinespace[2pt]
NoiseTilt & 0.00025 & $6.675 \pm 0.120$ & $21.917 \pm 0.125$ & $1.186 \pm 0.104$ & $0.3112 \pm 0.0057$ \\
 & 0.0005 & $6.618 \pm 0.086$ & $21.894 \pm 0.150$ & $1.150 \pm 0.147$ & $0.3087 \pm 0.0083$ \\
 & 0.001 & $6.555 \pm 0.148$ & $21.795 \pm 0.217$ & $1.048 \pm 0.156$ & $0.3020 \pm 0.0088$ \\
\addlinespace[2pt]
SV clip & 0.00025 & $6.662 \pm 0.095$ & $21.933 \pm 0.144$ & $1.203 \pm 0.026$ & $0.3113 \pm 0.0054$ \\
 & 0.0005 & $6.592 \pm 0.086$ & $21.908 \pm 0.150$ & $1.086 \pm 0.140$ & $0.3079 \pm 0.0081$ \\
 & 0.001 & $6.477 \pm 0.113$ & $21.606 \pm 0.248$ & $0.966 \pm 0.138$ & $0.2981 \pm 0.0066$ \\
 & 0.0025 & $6.163 \pm 0.147$ & $20.859 \pm 0.046$ & $0.425 \pm 0.068$ & $0.2657 \pm 0.0028$ \\
\addlinespace[2pt]
SV flat & 0.00025 & $6.737 \pm 0.042$ & $21.978 \pm 0.101$ & $1.188 \pm 0.050$ & $0.3103 \pm 0.0042$ \\
 & 0.0005 & $6.796 \pm 0.070$ & $22.022 \pm 0.064$ & $1.217 \pm 0.030$ & $0.3109 \pm 0.0024$ \\
 & 0.001 & $6.815 \pm 0.013$ & $22.007 \pm 0.083$ & $1.239 \pm 0.060$ & $0.3095 \pm 0.0040$ \\
 & 0.0025 & $6.619 \pm 0.114$ & $21.758 \pm 0.056$ & $1.083 \pm 0.046$ & $0.3014 \pm 0.0036$ \\
\addlinespace[2pt]
Layout SV flat & 0.00025 & $6.641 \pm 0.070$ & $21.970 \pm 0.070$ & $1.187 \pm 0.021$ & $0.3117 \pm 0.0025$ \\
 & 0.0005 & $6.640 \pm 0.111$ & $21.909 \pm 0.128$ & $1.173 \pm 0.087$ & $0.3099 \pm 0.0048$ \\
 & 0.001 & $6.510 \pm 0.086$ & $21.694 \pm 0.144$ & $1.031 \pm 0.063$ & $0.3011 \pm 0.0057$ \\
 & 0.0025 & $6.218 \pm 0.027$ & $20.942 \pm 0.022$ & $0.492 \pm 0.085$ & $0.2697 \pm 0.0038$ \\
\addlinespace[2pt]
Fourier-block SV flat & 0.00025 & $6.651 \pm 0.093$ & $21.972 \pm 0.042$ & $1.172 \pm 0.017$ & $0.3121 \pm 0.0014$ \\
 & 0.0005 & $6.677 \pm 0.126$ & $21.967 \pm 0.074$ & $1.158 \pm 0.078$ & $0.3115 \pm 0.0028$ \\
 & 0.001 & $6.648 \pm 0.122$ & $21.935 \pm 0.101$ & $1.143 \pm 0.138$ & $0.3100 \pm 0.0039$ \\
 & 0.0025 & $6.601 \pm 0.126$ & $21.745 \pm 0.111$ & $1.078 \pm 0.096$ & $0.3018 \pm 0.0046$ \\
\midrule
\multicolumn{6}{@{}>{}l@{}}{\strut\textbf{C. Momentum modification}\quad\textit{modify momentum $\longrightarrow$ fixed-RMS latent step}} \\[4pt]
Fourier clip & 0.001 & $7.094 \pm 0.095$ & $22.010 \pm 0.108$ & $1.237 \pm 0.055$ & $0.3138 \pm 0.0039$ \\
 & 0.002 & $7.101 \pm 0.173$ & $21.935 \pm 0.127$ & $1.211 \pm 0.096$ & $0.3107 \pm 0.0047$ \\
 & 0.003 & $6.997 \pm 0.128$ & $21.765 \pm 0.106$ & $1.064 \pm 0.088$ & $0.3050 \pm 0.0040$ \\
\addlinespace[2pt]
Fourier flat & 0.001 & $7.211 \pm 0.161$ & $21.997 \pm 0.098$ & $1.249 \pm 0.047$ & $0.3142 \pm 0.0045$ \\
 & 0.0025 & $7.229 \pm 0.103$ & $21.969 \pm 0.120$ & $1.178 \pm 0.055$ & $0.3124 \pm 0.0038$ \\
 & 0.005 & $6.918 \pm 0.196$ & $21.465 \pm 0.201$ & $0.838 \pm 0.173$ & $0.2915 \pm 0.0094$ \\
\addlinespace[2pt]
NoiseTilt & 0.0025 & $7.634 \pm 0.005$ & $21.974 \pm 0.163$ & $1.215 \pm 0.098$ & $0.3132 \pm 0.0068$ \\
 & 0.005 & $7.861 \pm 0.103$ & $22.005 \pm 0.110$ & $1.223 \pm 0.037$ & $0.3145 \pm 0.0040$ \\
 & 0.0075 & $7.727 \pm 0.053$ & $21.700 \pm 0.097$ & $1.004 \pm 0.165$ & $0.3037 \pm 0.0059$ \\
\addlinespace[2pt]
Layout SV clip & 0.0025 & $7.410 \pm 0.065$ & $21.924 \pm 0.155$ & $1.187 \pm 0.149$ & $0.3117 \pm 0.0058$ \\
 & 0.005 & $7.512 \pm 0.081$ & $21.778 \pm 0.062$ & $1.168 \pm 0.008$ & $0.3067 \pm 0.0007$ \\
 & 0.0075 & $7.883 \pm 0.158$ & $21.549 \pm 0.074$ & $0.992 \pm 0.066$ & $0.2973 \pm 0.0038$ \\
\addlinespace[2pt]
Layout Muon & 0.0025 & $7.514 \pm 0.077$ & $22.006 \pm 0.094$ & $1.205 \pm 0.075$ & $0.3133 \pm 0.0036$ \\
 & 0.005 & $7.763 \pm 0.090$ & $21.861 \pm 0.170$ & $1.155 \pm 0.161$ & $0.3096 \pm 0.0083$ \\
 & 0.0075 & $7.906 \pm 0.096$ & $21.700 \pm 0.073$ & $1.040 \pm 0.088$ & $0.3028 \pm 0.0018$ \\
\addlinespace[2pt]
SV clip & 0.0025 & $7.440 \pm 0.086$ & $21.992 \pm 0.025$ & $1.215 \pm 0.050$ & $0.3136 \pm 0.0012$ \\
 & 0.005 & $7.668 \pm 0.157$ & $21.806 \pm 0.102$ & $1.169 \pm 0.092$ & $0.3071 \pm 0.0042$ \\
 & 0.0075 & $7.705 \pm 0.073$ & $21.500 \pm 0.183$ & $1.012 \pm 0.121$ & $0.2992 \pm 0.0053$ \\
\addlinespace[2pt]
NoiseMuon & 0.005 & $7.986 \pm 0.033$ & $21.963 \pm 0.143$ & $1.207 \pm 0.066$ & $0.3137 \pm 0.0056$ \\
 & 0.0075 & $8.051 \pm 0.094$ & $21.877 \pm 0.058$ & $1.181 \pm 0.092$ & $0.3110 \pm 0.0035$ \\
 & 0.01 & $8.364 \pm 0.032$ & $21.848 \pm 0.051$ & $1.176 \pm 0.048$ & $0.3111 \pm 0.0018$ \\
\addlinespace[2pt]
Fourier-block SV flat & 0.005 & $8.049 \pm 0.097$ & $21.986 \pm 0.120$ & $1.236 \pm 0.056$ & $0.3145 \pm 0.0037$ \\
 & 0.0075 & $8.221 \pm 0.065$ & $21.955 \pm 0.135$ & $1.215 \pm 0.116$ & $0.3139 \pm 0.0066$ \\
 & 0.01 & $8.442 \pm 0.027$ & $21.952 \pm 0.098$ & $1.231 \pm 0.022$ & $0.3143 \pm 0.0035$ \\
\bottomrule
\end{tabular*}%
\end{ntfullwidth}
\end{table*}

The SV and Fourier analyses thus end at the same open question of which patterns an update filter should weaken, and how strongly. A weak filter lets harmful patterns accumulate, whereas a strong one can also remove useful information about the reward.

\Needspace{85pt}
\subsection{Momentum Used as the Initial Latent}
\label{app:source-diagnostic}
\label{app:random-momentum}
Figure~\ref{fig:random-momentum} shows raw momentum used as the entire initial latent for two generators and two rewards. We take the momentum early in the optimization, before orthogonalization, standardize it to zero mean and unit variance, and generate from it with the original prompt. In every case, Aesthetic Score and PickScore are both lower than with the Gaussian latent that started the run. Appendix~\ref{app:incoming-trajectories} examines what happens when the momentum is instead added in small steps.

\begin{figure}[p]
\centering
\begingroup
\setlength{\tabcolsep}{0pt}
\setlength{\fboxsep}{0pt}
\setlength{\fboxrule}{.25pt}
\ifdefined\mgCell\else\newlength{\mgCell}\fi
\setlength{\mgCell}{\dimexpr(\linewidth-18pt)/9\relax}
\ifdefined\mgTriplet\else\newlength{\mgTriplet}\fi
\setlength{\mgTriplet}{\dimexpr3\mgCell+2pt\relax}
\newcommand{\mgImg}[1]{\fbox{\includegraphics[width=\dimexpr\mgCell-2\fboxrule\relax]{figures/f38_momentum_diagnostics/assets/#1.jpg}}}
\newcommand{\mgTrip}[1]{\mgImg{#1_native}\hspace{1pt}\mgImg{#1_token_quarters}\hspace{1pt}\mgImg{#1_generation}}
\newcommand{\mgPrompt}[1]{\parbox[t]{\mgTriplet}{\centering\fontsize{6.8}{7.8}\selectfont\itshape\strut#1\strut}}
\newcommand{\mgHead}{\scriptsize\makebox[\mgCell]{Channel}\hspace{1pt}\makebox[\mgCell]{Token}\hspace{1pt}\makebox[\mgCell]{Image}}
\newcommand{\mgSection}[2]{\multicolumn{3}{@{}l@{}}{\makebox[\linewidth][l]{\small\textbf{#1}\hfill\emph{#2}}}}
\fontsize{6.8}{7.8}\selectfont
\begin{tabular}{@{}c@{\hspace{6pt}}c@{\hspace{6pt}}c@{}}
\mgHead & \mgHead & \mgHead \\
\midrule
\mgSection{FLUX.1-schnell}{Aesthetic Score Reward} \\ \noalign{\vskip3pt}
\mgTrip{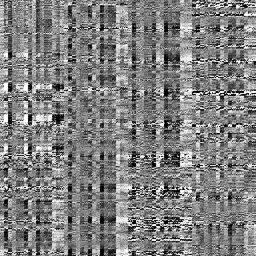} & \mgTrip{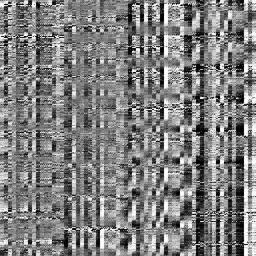} & \mgTrip{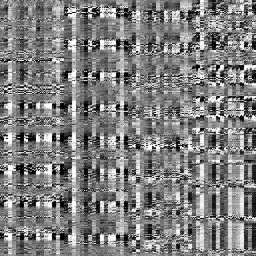} \\ \noalign{\vskip-0.8pt}
\mgPrompt{goat} & \mgPrompt{bee} & \mgPrompt{bird} \\ \noalign{\vskip6pt}
\mgTrip{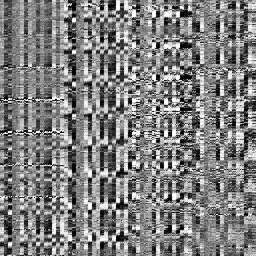} & \mgTrip{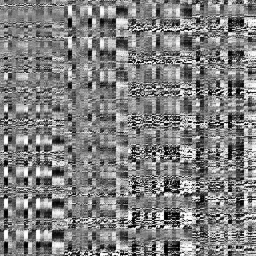} & \mgTrip{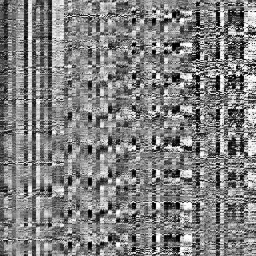} \\ \noalign{\vskip-0.8pt}
\mgPrompt{rabbit} & \mgPrompt{gorilla} & \mgPrompt{hedgehog} \\ \noalign{\vskip6pt}
\mgTrip{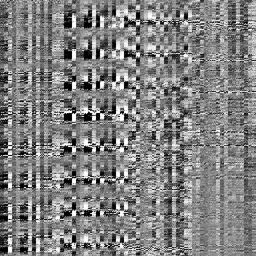} & \mgTrip{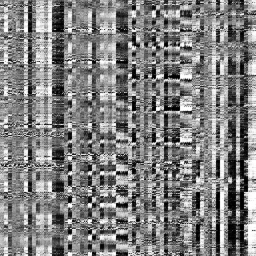} & \mgTrip{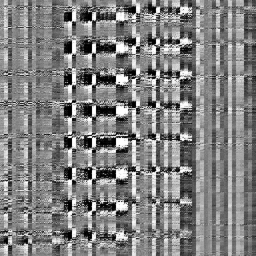} \\ \noalign{\vskip-0.8pt}
\mgPrompt{deer} & \mgPrompt{dog} & \mgPrompt{fly} \\ \noalign{\vskip6pt}
\mgTrip{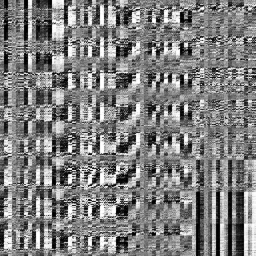} & \mgTrip{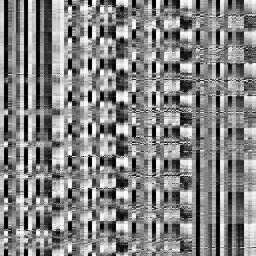} & \mgTrip{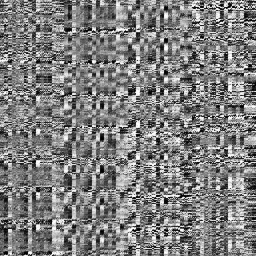} \\ \noalign{\vskip-0.8pt}
\mgPrompt{dolphin} & \mgPrompt{wolf} & \mgPrompt{tiger} \\ \noalign{\vskip1pt}
\midrule
\mgSection{Z-Image-Turbo}{Aesthetic Score Reward} \\ \noalign{\vskip3pt}
\mgTrip{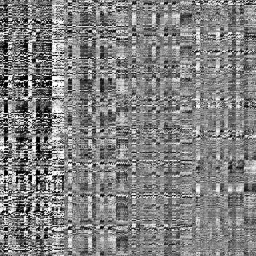} & \mgTrip{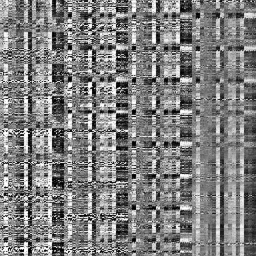} & \mgTrip{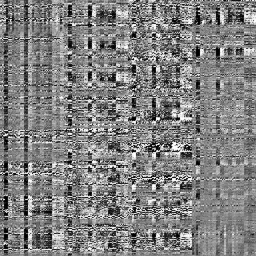} \\ \noalign{\vskip-0.8pt}
\mgPrompt{zebra} & \mgPrompt{ant} & \mgPrompt{rat} \\ \noalign{\vskip6pt}
\mgTrip{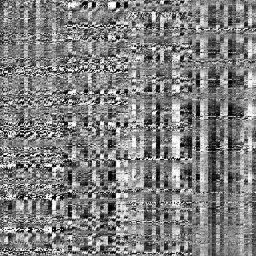} & \mgTrip{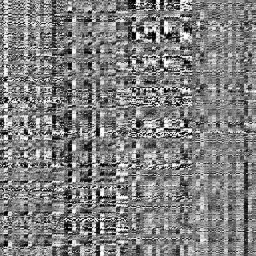} & \mgTrip{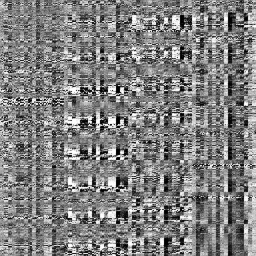} \\ \noalign{\vskip-0.8pt}
\mgPrompt{hedgehog} & \mgPrompt{llama} & \mgPrompt{bee} \\ \noalign{\vskip6pt}
\mgTrip{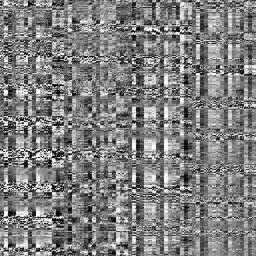} & \mgTrip{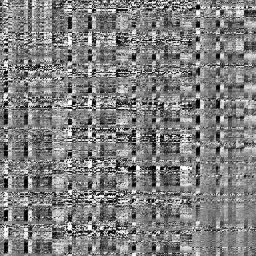} & \mgTrip{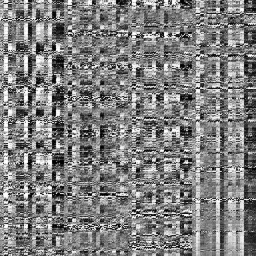} \\ \noalign{\vskip-0.8pt}
\mgPrompt{beetle} & \mgPrompt{squirrel} & \mgPrompt{spider} \\ \noalign{\vskip6pt}
\mgTrip{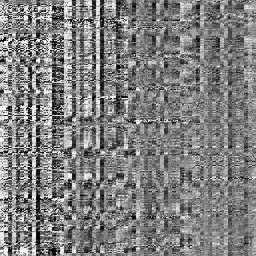} & \mgTrip{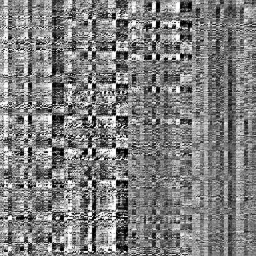} & \mgTrip{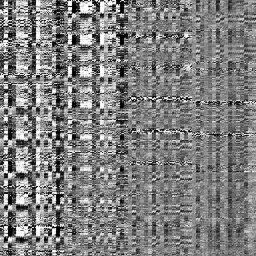} \\ \noalign{\vskip-0.8pt}
\mgPrompt{duck} & \mgPrompt{goose} & \mgPrompt{kangaroo} \\ \noalign{\vskip1pt}
\bottomrule
\end{tabular}
\endgroup
\caption{Momentum as the initial latent for two generators and two rewards: Aesthetic Score (this page) and PickScore (next page). Each triplet shows the same momentum in channel and token layouts, then the image generated from it under the prompt below.}
\label{fig:random-momentum}
\end{figure}
\begin{figure}[p]
\centering
\ContinuedFloat
\begingroup
\setlength{\tabcolsep}{0pt}
\setlength{\fboxsep}{0pt}
\setlength{\fboxrule}{.25pt}
\ifdefined\mgCell\else\newlength{\mgCell}\fi
\setlength{\mgCell}{\dimexpr(\linewidth-18pt)/9\relax}
\ifdefined\mgTriplet\else\newlength{\mgTriplet}\fi
\setlength{\mgTriplet}{\dimexpr3\mgCell+2pt\relax}
\newcommand{\mgImg}[1]{\fbox{\includegraphics[width=\dimexpr\mgCell-2\fboxrule\relax]{figures/f38_momentum_diagnostics/assets/#1.jpg}}}
\newcommand{\mgTrip}[1]{\mgImg{#1_native}\hspace{1pt}\mgImg{#1_token_quarters}\hspace{1pt}\mgImg{#1_generation}}
\newcommand{\mgPrompt}[1]{\parbox[t]{\mgTriplet}{\centering\fontsize{6.8}{7.8}\selectfont\itshape\strut#1\strut}}
\newcommand{\mgHead}{\scriptsize\makebox[\mgCell]{Channel}\hspace{1pt}\makebox[\mgCell]{Token}\hspace{1pt}\makebox[\mgCell]{Image}}
\newcommand{\mgSection}[2]{\multicolumn{3}{@{}l@{}}{\makebox[\linewidth][l]{\small\textbf{#1}\hfill\emph{#2}}}}
\fontsize{6.8}{7.8}\selectfont
\begin{tabular}{@{}c@{\hspace{6pt}}c@{\hspace{6pt}}c@{}}
\mgHead & \mgHead & \mgHead \\
\midrule
\mgSection{FLUX.1-schnell}{PickScore Reward} \\ \noalign{\vskip3pt}
\mgTrip{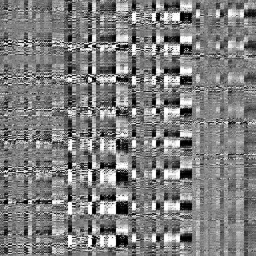} & \mgTrip{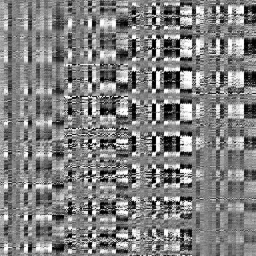} & \mgTrip{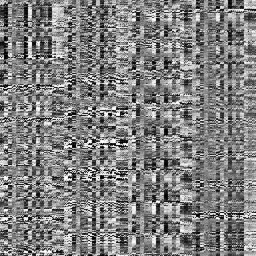} \\ \noalign{\vskip-0.8pt}
\mgPrompt{two white sheep, a black goat and a white goat in a field} & \mgPrompt{The translucent crescent was hovering above the shimmering rhombus and the rough-edged pentagon.} & \mgPrompt{The leather wallet and fluffy keychain hang on the metallic hook by the wooden door.} \\ \noalign{\vskip6pt}
\mgTrip{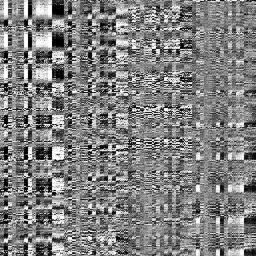} & \mgTrip{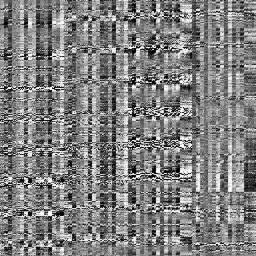} & \mgTrip{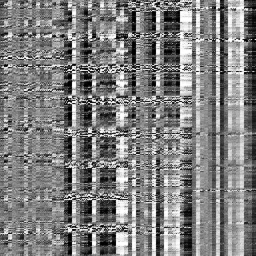} \\ \noalign{\vskip-0.8pt}
\mgPrompt{The fluffy cat and leather collar nap on the wooden windowsill next to the glass vase.} & \mgPrompt{a giraffe behind a sofa} & \mgPrompt{four cameras and three horses} \\ \noalign{\vskip6pt}
\mgTrip{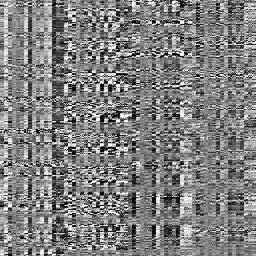} & \mgTrip{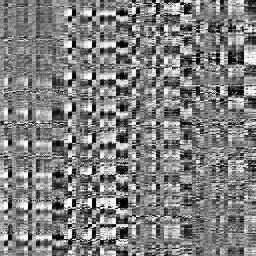} & \mgTrip{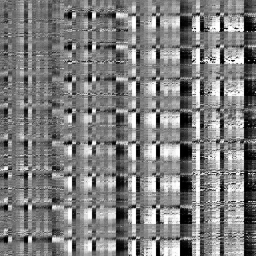} \\ \noalign{\vskip-0.8pt}
\mgPrompt{The glass ornament and wooden hook decorate the metallic Christmas tree on the fabric skirt.} & \mgPrompt{a woman in front of a computer} & \mgPrompt{The cylindrical tower and the spherical dome stood tall against the skyline.} \\ \noalign{\vskip6pt}
\mgTrip{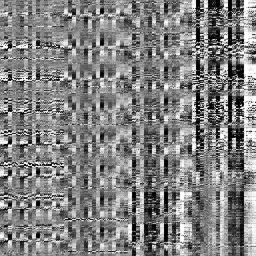} & \mgTrip{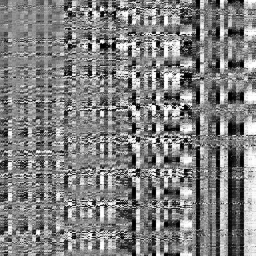} & \mgTrip{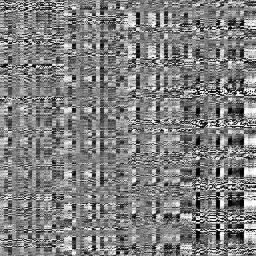} \\ \noalign{\vskip-0.8pt}
\mgPrompt{The triangular sail with its pentagonal stitching and oblong boom propelled the circular boat on the ocean.} & \mgPrompt{The bumpy sphere was nestled between the spiky star and the fuzzy heart.} & \mgPrompt{A blue scooter is parked near a curb in front of a green vintage car.} \\ \noalign{\vskip1pt}
\midrule
\mgSection{Z-Image-Turbo}{PickScore Reward} \\ \noalign{\vskip3pt}
\mgTrip{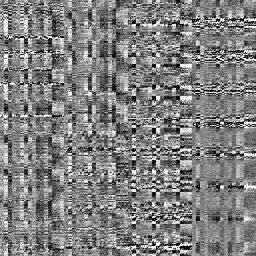} & \mgTrip{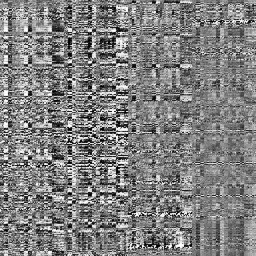} & \mgTrip{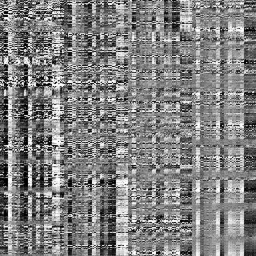} \\ \noalign{\vskip-0.8pt}
\mgPrompt{A row of cubic boxes and a pile of pyramidal stones were stacked neatly in the corner of the room.} & \mgPrompt{a suitcase in front of a horse} & \mgPrompt{a dog in front of a desk} \\ \noalign{\vskip6pt}
\mgTrip{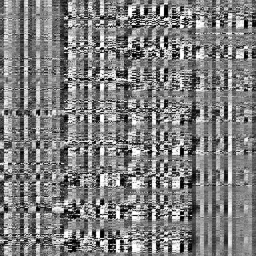} & \mgTrip{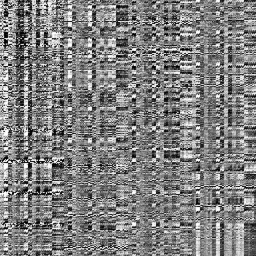} & \mgTrip{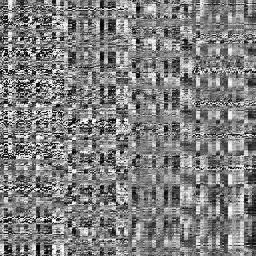} \\ \noalign{\vskip-0.8pt}
\mgPrompt{The blue cylinder was balanced on the edge of the yellow hexagon and the green diamond.} & \mgPrompt{three drums and four men} & \mgPrompt{A man is holding a baseball bat and practicing his swing.} \\ \noalign{\vskip6pt}
\mgTrip{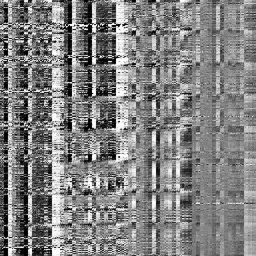} & \mgTrip{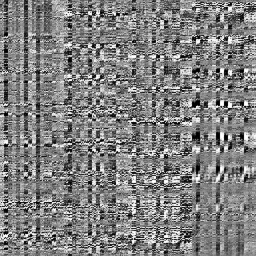} & \mgTrip{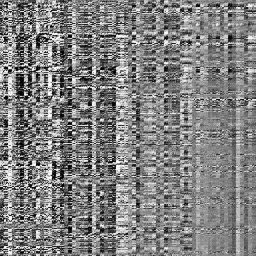} \\ \noalign{\vskip-0.8pt}
\mgPrompt{The leather chair and metallic lamp provide comfort and light for the wooden desk on the fluffy rug.} & \mgPrompt{three pears and two bananas} & \mgPrompt{two deer and four men} \\ \noalign{\vskip6pt}
\mgTrip{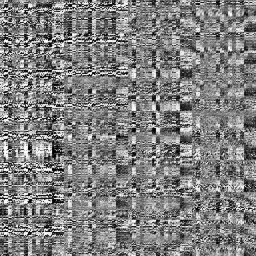} & \mgTrip{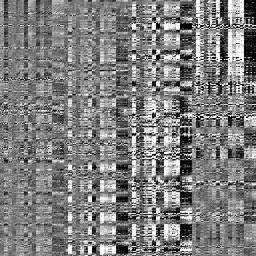} & \mgTrip{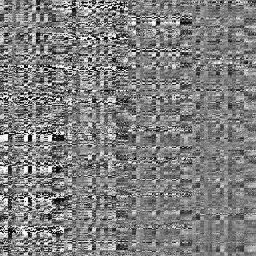} \\ \noalign{\vskip-0.8pt}
\mgPrompt{The leather couch and fluffy pillow provide comfort on the wooden floor by the glass window.} & \mgPrompt{two tables and three lamps illuminated the room} & \mgPrompt{The leather wallet and fluffy keychain hang on the metallic hook by the wooden door.} \\ \noalign{\vskip1pt}
\bottomrule
\end{tabular}
\endgroup
\caption{(Continued.) Momentum as the initial latent under the PickScore reward.}
\end{figure}

\endgroup

\section{Complete Experimental Results and Implementation}
\label{app:prior-A6}

This section first gives the shared settings and the implementation of the optimizers, and then reports the complete results on all four generators.

\subsection{Models, Rewards, Prompts, and Evaluation}
\label{app:protocol-overview}
\label{app:experimental-details}
\label{app:generators}

\paragraph{Generators and sampling.}
The noise and arrangement studies use pretrained FLUX.1-schnell~\citep{bflflux1schnell}, Z-Image-Turbo~\citep{cai2025zimage}, FLUX.2-klein-4B~\citep{bflflux2}, and Qwen-Image-2.1-Turbo~\citep{wu2025qwenimagetechnicalreport,qwenimage21turbo} with the following checkpoint settings. Layouts follow the transformer's token order.
\begin{center}
\begin{tabular*}{\linewidth}{@{\extracolsep{\fill}}lccccc@{}}
\toprule
Model & Resolution & Steps & Guidance & Token layout & Latent matrix \\
\midrule
FLUX.1-schnell & $512^2$ & $4$ & $0$ & $1024\times64$ & $256\times256$ \\
Z-Image-Turbo & $512^2$ & $8$ & $0$ & $1024\times64$ & $256\times256$ \\
FLUX.2-klein-4B & $1024^2$ & $4$ & $1$ & $4096\times128$ & $1024\times512$ \\
Qwen-Image-2.1-Turbo & $1024^2$ & $8$ & $1$ & $4096\times64$ & $512\times512$ \\
\bottomrule
\end{tabular*}
\end{center}
Sampling follows the checkpoint inference schedules. Reward optimization and evaluation use one Euler step for FLUX.1-schnell, eight steps for Z-Image-Turbo and Qwen-Image-2.1-Turbo, and four for FLUX.2-klein-4B. Models use \texttt{bfloat16}; optimized latents use \texttt{float32}.

\paragraph{Rewards and aggregation.}
Aesthetic Score~\citep{laionaesthetic2022} and PickScore~\citep{pickscore2023} are the target rewards. For each target, the other three scorers among these two, ImageReward~\citep{imagereward2023}, and HPSv2.1~\citep{hpsv22023} are held out of the gradient. Aesthetic optimization uses 45 animal prompts~\citep{gper}; PickScore optimization uses 100 fixed prompts from T2I-CompBench++~\citep{huang2025t2icompbenchpp}. We use three random seeds. For each prompt and seed, all methods start from the same initial latent. We first average scores over prompts separately for each seed, then report the mean and sample standard deviation of these three averages. Results are evaluated at update 100 for FLUX.1, 50 for Z-Image and Qwen, and 30 for both FLUX.2 targets. Base denotes the unoptimized generator at update 0.

Each scorer uses bilinear resizing to $224\times224$ without cropping, followed by its own normalization. We report PickScore as the model's logit, without a softmax over candidate images.

\paragraph{Noise evaluation.}
The noise and arrangement studies use the ten prompts of Table~\ref{tab:resampled-prompts}. Appendix~\ref{app:source-evaluation-protocol} describes the evaluation, and Appendix~\ref{app:arrangement-controls} the arrangement controls.
\begin{table}[!ht]
\centering
\footnotesize
\setlength{\tabcolsep}{5pt}
\caption{Fixed prompts for the noise and arrangement studies.}
\label{tab:resampled-prompts}
\begin{ntfullwidth}{T10-1}
\begin{tabular}{@{}r@{\hspace{6pt}}>{\itshape\raggedright\arraybackslash}p{0.70\linewidth}@{\hspace{8pt}}l@{\hspace{8pt}}l@{}}
\toprule
 & \textnormal{Prompt} & Subject & Style \\
\midrule
1 & a photo of a red fox in tall grass & animal & plain \\
2 & a photo of a tabby cat on a wooden stool & animal & plain \\
3 & a photo of a ceramic teapot on a linen cloth & object & plain \\
4 & a macro photograph of a blue butterfly on a yellow flower & animal & photographic \\
5 & a small friendly white robot watering plants in a glass greenhouse & object & rendered \\
6 & an aerial photograph of a winding turquoise river through an autumn forest & scene & photographic \\
7 & a photograph of a snow-covered mountain peak under a clear blue sky & scene & photographic \\
8 & a watercolor painting of a lighthouse on a cliff at sunset & scene & painted \\
9 & a cinematic portrait photograph of an elderly violin maker in a wooden workshop & person & photographic \\
10 & an astronaut riding a horse through a neon-lit city at night & composite & rendered \\
\bottomrule
\end{tabular}%
\end{ntfullwidth}

\end{table}

\subsection{Optimizers and Implementation}
\label{app:optimizer-settings}

\paragraph{Optimizer settings.}
The regularizer and the base optimizer of each baseline follow its original paper or its released code, with the settings below.
\begin{center}
\small
\setlength{\tabcolsep}{4pt}
\renewcommand{\arraystretch}{1.12}
\begin{tabular}{@{}p{0.25\linewidth}p{0.15\linewidth}p{0.54\linewidth}@{}}
\toprule
Method & Base optimizer & Settings \\
\midrule
SGDM~\citep{polyak1964momentum,sutskever2013momentum}, NoiseMuon & Momentum & $\beta=0.9$, no Nesterov acceleration \\
Adam~\citep{kingma2015adam} & Adam & $(\beta_1,\beta_2)=(0.9,0.999)$, $\epsilon=10^{-8}$ \\
ReNO~\citep{eyring2024reno} & Nesterov, $0.9$ & Norm regularizer with weight $0.01$ \\
MPGR~\citep{mpgr} & Nesterov, $0.9$ & Moment orders $\{1,2\}$, frequency blocks of 16, Fourier-magnitude target $0.875$, spectral-loss weight $25$, coefficient $2.0$ on a gradient scaled to the reward-gradient RMS \\
What Is Noise~\citep{chang2026noiseentropy} & Plain SGD & Bethe--Kikuchi regularizer, three pyramid levels, 128 bins, relative gradient weight $460$ \\
GPER~\citep{gper} & Adam & Reward gradient normalized and projected; latent projected after each update \\
PRNO~\citep{tang2024dno} & Adam & Probability regularizer with coefficient $10$, $100$ random permutations per update \\
\bottomrule
\end{tabular}
\end{center}
The momentum controls of Appendix~\ref{app:prior-A3} use the settings of SGDM. For GPER, we leave the initial latent unprojected, so that every method starts from the same latent. PRNO is evaluated only on FLUX.1 for Aesthetic Score, where Table~\ref{tab:aesthetic-points} lists its results.

To compare the methods at the same update sizes, we sweep a fixed update RMS for every method, use the same number of updates per model, and cap the RMS of the reward gradient at $0.03$, the default of GPER's released code, before adding regularizer gradients. Appendix~\ref{app:optimization-settings} tests other coefficients and the update settings reported in the original papers.

\paragraph{NoiseMuon representation and scaling.}
\label{app:muon-implementation}
The table in Appendix~\ref{app:generators} lists the shape of the latent matrix $\mZ$ of Section~\ref{sec:singular-universality} for each generator, following the representation choice studied by Muse~\citep{chang2026muse}. A fixed row-major order connects its entries to the generator's input. The reshaping preserves inner products and RMS, so it does not affect the momentum or the step size. We compute $\mU\mV^\top$ from an exact reduced SVD in \texttt{float32}, without a Newton--Schulz approximation. For rank-deficient momentum, all reduced-SVD directions are retained, including a null-space completion (Appendix~\ref{app:proof-muon}). Exact orthogonalization takes less than $1.5\%$ of the time of a full optimization update on FLUX.1 and less than $0.5\%$ on the other three generators.

For a processed direction $\mD$, we propose $\mZ+\eta\mD/\operatorname{RMS}(\mD)$ with $\operatorname{RMS}(\mD)=\|\mD\|_F/\sqrt L$, so $\eta$ is the RMS of the proposed update, which a projection of the latent can change afterwards. In Algorithm~\ref{alg:muon-sgdm}, this means $h=\eta\sqrt{L/s}$ with $s=\min(m,n)$. A zero direction gives a zero update.

\FloatBarrier
\subsection{Results on Additional Generators}
\label{app:additional-generators}

\begin{figure}[p]
\centering
\begingroup
\setlength{\tabcolsep}{0pt}
\newlength{\transferPanelWidth}
\setlength{\transferPanelWidth}{\dimexpr(\linewidth-34pt)/3\relax}
\newlength{\transferPanelHeight}
\setlength{\transferPanelHeight}{\dimexpr\transferPanelWidth*4877/9000\relax}

\begin{ntfullwidth}{F22-1}
\begin{tabular}{@{}c@{\hspace{4pt}}c@{\hspace{2pt}}c@{\hspace{2pt}}c@{}}
&\multicolumn{3}{c@{}}{\includegraphics[width=\dimexpr3\transferPanelWidth+4pt\relax]{figures/f08_reward_quality/assets/p01_legend_1x8_spacing70.pdf}} \\
&\multicolumn{3}{c@{}}{\small\textbf{Z-Image-Turbo}} \\[1pt]
\makebox[26pt][c]{\raisebox{\dimexpr(\transferPanelHeight-\totalheight)/2+\depth+4pt\relax}{\rotatebox[origin=c]{90}{\normalsize\makecell{\textbf{Aesthetic}\\\textbf{Generation}}}}} &
\includegraphics[width=\transferPanelWidth]{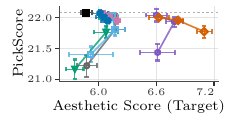} &
\includegraphics[width=\transferPanelWidth]{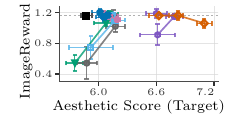} &
\includegraphics[width=\transferPanelWidth]{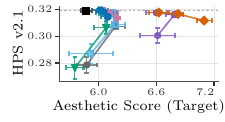} \\
\noalign{\vskip-5pt}\midrule
\makebox[26pt][c]{\raisebox{\dimexpr(\transferPanelHeight-\totalheight)/2+\depth+4pt\relax}{\rotatebox[origin=c]{90}{\normalsize\makecell{\textbf{Text-Aligned}\\\textbf{Generation}}}}} &
\includegraphics[width=\transferPanelWidth]{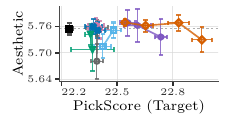} &
\includegraphics[width=\transferPanelWidth]{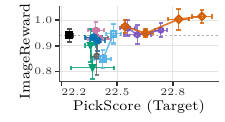} &
\includegraphics[width=\transferPanelWidth]{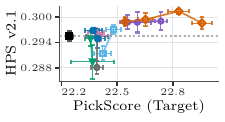} \\
\noalign{\vskip15pt}\midrule\noalign{\vskip15pt}
&\multicolumn{3}{c@{}}{\small\textbf{FLUX.2-klein-4B}} \\[1pt]
\makebox[26pt][c]{\raisebox{\dimexpr(\transferPanelHeight-\totalheight)/2+\depth+4pt\relax}{\rotatebox[origin=c]{90}{\normalsize\makecell{\textbf{Aesthetic}\\\textbf{Generation}}}}} &
\includegraphics[width=\transferPanelWidth]{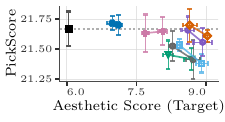} &
\includegraphics[width=\transferPanelWidth]{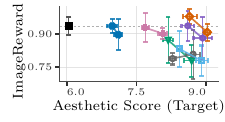} &
\includegraphics[width=\transferPanelWidth]{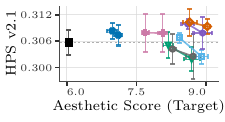} \\
\noalign{\vskip-5pt}\midrule
\makebox[26pt][c]{\raisebox{\dimexpr(\transferPanelHeight-\totalheight)/2+\depth+4pt\relax}{\rotatebox[origin=c]{90}{\normalsize\makecell{\textbf{Text-Aligned}\\\textbf{Generation}}}}} &
\includegraphics[width=\transferPanelWidth]{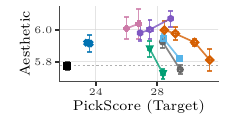} &
\includegraphics[width=\transferPanelWidth]{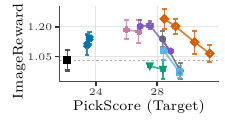} &
\includegraphics[width=\transferPanelWidth]{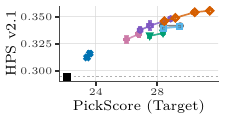} \\
\noalign{\vskip15pt}\midrule\noalign{\vskip15pt}
&\multicolumn{3}{c@{}}{\small\textbf{Qwen-Image-2.1-Turbo}} \\[1pt]
\makebox[26pt][c]{\raisebox{\dimexpr(\transferPanelHeight-\totalheight)/2+\depth+4pt\relax}{\rotatebox[origin=c]{90}{\normalsize\makecell{\textbf{Aesthetic}\\\textbf{Generation}}}}} &
\includegraphics[width=\transferPanelWidth]{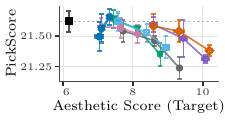} &
\includegraphics[width=\transferPanelWidth]{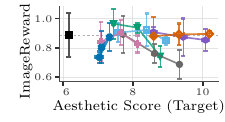} &
\includegraphics[width=\transferPanelWidth]{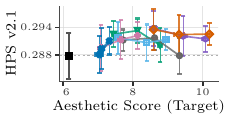} \\
\noalign{\vskip-5pt}\midrule
\makebox[26pt][c]{\raisebox{\dimexpr(\transferPanelHeight-\totalheight)/2+\depth+4pt\relax}{\rotatebox[origin=c]{90}{\normalsize\makecell{\textbf{Text-Aligned}\\\textbf{Generation}}}}} &
\includegraphics[width=\transferPanelWidth]{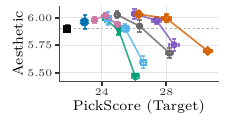} &
\includegraphics[width=\transferPanelWidth]{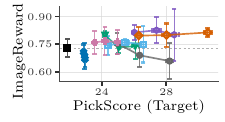} &
\includegraphics[width=\transferPanelWidth]{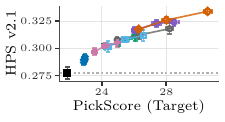} \\
\end{tabular}%
\end{ntfullwidth}
\endgroup
\captionsetup{skip=25pt}
\caption{Target and held-out rewards on three more generators, optimized for
Aesthetic Score (upper row of each model) and PickScore (lower row). Lines
connect step sizes; bars show SD across seeds; dashed lines mark Base. Values are
in Tables~\ref{tab:zimage-aesthetic-points}--\ref{tab:qwen-pickscore-points}.}
\label{fig:generator-transfer-pareto}
\label{fig:generator-transfer-pickscore}
\label{fig:qwen-optimizer-pareto}
\end{figure}

Figure~\ref{fig:generator-transfer-pareto} compares Z-Image-Turbo, FLUX.2-klein-4B, and Qwen-Image-2.1-Turbo on Aesthetic Score and PickScore. The prompts, scorers, and numbers of updates are those of Appendix~\ref{app:protocol-overview}. NoiseMuon reaches the highest target mean in all six comparisons. At smaller steps the strongest baseline, most often GPER or Adam, reaches similar gains.

\paragraph{Z-Image-Turbo.}
On PickScore, NoiseMuon passes every baseline while all three held-out means are still above Base. On Aesthetic Score, its lead over GPER is clear and that over the other baselines is large, while the held-out scores decline as the optimization becomes stronger.

\paragraph{FLUX.2-klein-4B.}
On PickScore, NoiseMuon gains far more than any baseline, with all three held-out means above Base even at its largest step size. At moderate gains, GPER keeps a higher held-out Aesthetic Score. On Aesthetic Score, the methods are closer, and NoiseMuon finishes slightly ahead of GPER, the strongest baseline.

\paragraph{Qwen-Image-2.1-Turbo.}
\label{app:qwen-optimizer-results}
On PickScore, NoiseMuon again extends well beyond the baselines. All three held-out means stay above Base up to its middle setting, and the Aesthetic Score drops below Base at the strongest one. On Aesthetic Score, NoiseMuon and GPER are close, and both lower at least one held-out mean in every setting shown.

\subsection{Sensitivity to Optimization Settings}
\label{app:optimization-settings}
\label{app:regularization-coefficients}

\paragraph{Regularization coefficients.}
We vary the coefficients of MPGR and What Is Noise on FLUX.1-schnell over a $100$-fold range around their default values, while the step size, the prompts, and the number of updates stay the same in all runs.

\begin{figure}[!htbp]
\centering
\begingroup
\setlength{\tabcolsep}{0pt}
\newlength{\coefficientPanelWidth}
\setlength{\coefficientPanelWidth}{\dimexpr(\linewidth-34pt)/3\relax}
\newlength{\coefficientPanelHeight}
\setlength{\coefficientPanelHeight}{\dimexpr\coefficientPanelWidth*197/225\relax}
\begin{tabular}{@{}c@{\hspace{4pt}}c@{\hspace{2pt}}c@{\hspace{2pt}}c@{}}
&\multicolumn{3}{c@{}}{\includegraphics[width=\dimexpr3\coefficientPanelWidth+4pt\relax]{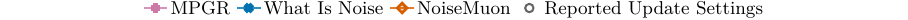}} \\
\makebox[26pt][c]{\raisebox{\dimexpr(\coefficientPanelHeight-\totalheight)/2+\depth+4pt\relax}{%
  \rotatebox[origin=c]{90}{\normalsize\makecell{\textbf{FLUX.1}\\\textbf{Aesthetic}}}}} &
\includegraphics[width=\coefficientPanelWidth]{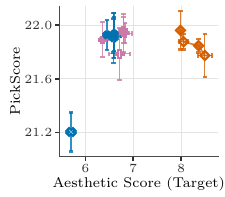} &
\includegraphics[width=\coefficientPanelWidth]{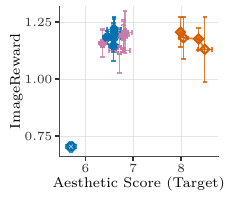} &
\includegraphics[width=\coefficientPanelWidth]{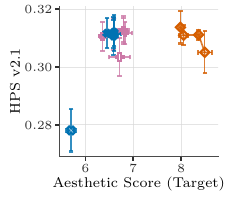} \\
\midrule
\makebox[26pt][c]{\raisebox{\dimexpr(\coefficientPanelHeight-\totalheight)/2+\depth+4pt\relax}{%
  \rotatebox[origin=c]{90}{\normalsize\makecell{\textbf{FLUX.1}\\\textbf{PickScore}}}}} &
\includegraphics[width=\coefficientPanelWidth]{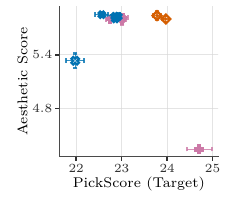} &
\includegraphics[width=\coefficientPanelWidth]{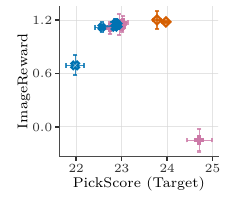} &
\includegraphics[width=\coefficientPanelWidth]{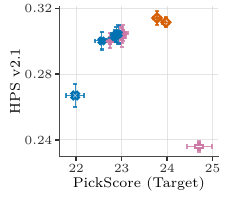}
\end{tabular}
\endgroup
\caption{\textbf{Sensitivity to optimization settings on FLUX.1-schnell},
for Aesthetic Score (top) and PickScore (bottom); upper right is better. Lines
connect regularization coefficients for MPGR and What Is Noise and step sizes for
NoiseMuon; bars show SD across seeds. Open markers show MPGR and
What Is Noise with their reported update settings
(Table~\ref{tab:published-update-controls}).}
\label{fig:regularization-coefficients}
\end{figure}

As Figure~\ref{fig:regularization-coefficients} shows, no coefficient closes the gap. At comparable held-out scores, the largest target gains of both methods stay at about half of those of NoiseMuon or less. Tables~\ref{tab:regularization-coefficients-aesthetic} and~\ref{tab:regularization-coefficients-pickscore} list all four scores for every coefficient that we tested.

\begin{table}[!ht]
\centering
\caption{\textbf{Regularization coefficients on FLUX.1-schnell, Aesthetic reward.} Mean $\pm$ SD across seeds; $\dagger$ marks the coefficient of the main experiments.}
\label{tab:regularization-coefficients-aesthetic}
\footnotesize
\setlength{\tabcolsep}{2.5pt}
\resizebox{\linewidth}{!}{%
\begin{tabular}{@{}lrrrrrr@{}}
\toprule
Method & Coeff. & RMS & Aesthetic (target) & PickScore & ImageReward & HPSv2.1 \\
\midrule
MPGR & 0.2 & 0.0005 & $6.829 \pm 0.151$ & $21.941 \pm 0.075$ & $1.206 \pm 0.093$ & $0.3118 \pm 0.0039$ \\
 & 0.6 & 0.0005 & $6.794 \pm 0.082$ & $21.963 \pm 0.097$ & $1.188 \pm 0.051$ & $0.3128 \pm 0.0050$ \\
 & $2^{\dagger}$ & 0.0005 & $6.791 \pm 0.110$ & $21.944 \pm 0.143$ & $1.193 \pm 0.064$ & $0.3127 \pm 0.0041$ \\
 & 6 & 0.0005 & $6.584 \pm 0.084$ & $21.904 \pm 0.151$ & $1.182 \pm 0.054$ & $0.3113 \pm 0.0054$ \\
 & 20 & 0.0005 & $6.358 \pm 0.054$ & $21.892 \pm 0.130$ & $1.158 \pm 0.061$ & $0.3106 \pm 0.0050$ \\
\midrule
What Is Noise & 46 & 0.0005 & $6.588 \pm 0.097$ & $21.906 \pm 0.185$ & $1.146 \pm 0.067$ & $0.3107 \pm 0.0066$ \\
 & 150 & 0.0005 & $6.599 \pm 0.138$ & $21.926 \pm 0.169$ & $1.217 \pm 0.056$ & $0.3119 \pm 0.0062$ \\
 & $460^{\dagger}$ & 0.0005 & $6.593 \pm 0.143$ & $21.920 \pm 0.123$ & $1.182 \pm 0.063$ & $0.3114 \pm 0.0049$ \\
 & 1500 & 0.0005 & $6.599 \pm 0.129$ & $21.935 \pm 0.128$ & $1.201 \pm 0.065$ & $0.3120 \pm 0.0049$ \\
 & 4600 & 0.0005 & $6.452 \pm 0.079$ & $21.928 \pm 0.111$ & $1.184 \pm 0.028$ & $0.3117 \pm 0.0052$ \\
\midrule
NoiseMuon & -- & 0.005 & $7.986 \pm 0.033$ & $21.963 \pm 0.143$ & $1.207 \pm 0.066$ & $0.3137 \pm 0.0056$ \\
 & -- & 0.0075 & $8.051 \pm 0.094$ & $21.877 \pm 0.058$ & $1.181 \pm 0.092$ & $0.3110 \pm 0.0035$ \\
 & -- & 0.01 & $8.364 \pm 0.032$ & $21.848 \pm 0.051$ & $1.176 \pm 0.048$ & $0.3111 \pm 0.0018$ \\
 & -- & 0.0125 & $8.495 \pm 0.142$ & $21.775 \pm 0.162$ & $1.131 \pm 0.144$ & $0.3051 \pm 0.0072$ \\
\bottomrule
\end{tabular}}
\end{table}

\begin{table}[!ht]
\centering
\caption{\textbf{Regularization coefficients on FLUX.1-schnell, PickScore reward.} Mean $\pm$ SD across seeds; $\dagger$ marks the coefficient of the main experiments.}
\label{tab:regularization-coefficients-pickscore}
\footnotesize
\setlength{\tabcolsep}{2.5pt}
\resizebox{\linewidth}{!}{%
\begin{tabular}{@{}lrrrrrr@{}}
\toprule
Method & Coeff. & RMS & PickScore (target) & Aesthetic & ImageReward & HPSv2.1 \\
\midrule
MPGR & 0.2 & 0.001 & $23.011 \pm 0.043$ & $5.784 \pm 0.046$ & $1.121 \pm 0.050$ & $0.3035 \pm 0.0045$ \\
 & 0.6 & 0.001 & $23.003 \pm 0.089$ & $5.791 \pm 0.038$ & $1.160 \pm 0.028$ & $0.3026 \pm 0.0063$ \\
 & $2^{\dagger}$ & 0.001 & $23.027 \pm 0.103$ & $5.813 \pm 0.023$ & $1.171 \pm 0.073$ & $0.3050 \pm 0.0049$ \\
 & 6 & 0.001 & $22.946 \pm 0.125$ & $5.815 \pm 0.020$ & $1.150 \pm 0.118$ & $0.3038 \pm 0.0053$ \\
 & 20 & 0.001 & $22.744 \pm 0.098$ & $5.796 \pm 0.009$ & $1.114 \pm 0.067$ & $0.3004 \pm 0.0045$ \\
\midrule
What Is Noise & 46 & 0.001 & $22.880 \pm 0.113$ & $5.820 \pm 0.010$ & $1.167 \pm 0.044$ & $0.3041 \pm 0.0044$ \\
 & 150 & 0.001 & $22.861 \pm 0.075$ & $5.800 \pm 0.013$ & $1.163 \pm 0.048$ & $0.3031 \pm 0.0037$ \\
 & $460^{\dagger}$ & 0.001 & $22.850 \pm 0.083$ & $5.830 \pm 0.019$ & $1.118 \pm 0.011$ & $0.3028 \pm 0.0032$ \\
 & 1500 & 0.001 & $22.925 \pm 0.123$ & $5.827 \pm 0.042$ & $1.144 \pm 0.039$ & $0.3044 \pm 0.0058$ \\
 & 4600 & 0.001 & $22.563 \pm 0.145$ & $5.848 \pm 0.030$ & $1.120 \pm 0.059$ & $0.3002 \pm 0.0052$ \\
\midrule
NoiseMuon & -- & 0.004 & $23.777 \pm 0.094$ & $5.837 \pm 0.050$ & $1.202 \pm 0.099$ & $0.3142 \pm 0.0042$ \\
 & -- & 0.008 & $23.973 \pm 0.075$ & $5.799 \pm 0.034$ & $1.179 \pm 0.014$ & $0.3116 \pm 0.0030$ \\
\bottomrule
\end{tabular}}
\end{table}

\paragraph{Reported update settings.}
We also run MPGR~\citep{mpgr} and What Is Noise~\citep{chang2026noiseentropy} with the learning rates, momentum, and gradient clipping that they report, instead of our fixed step size. MPGR clips the RMS of the combined reward and regularizer gradient at $0.01$. What Is Noise does not specify its clipping norm, so we clip the L2 norm of the combined gradient at $0.5$.

Table~\ref{tab:published-update-controls} and the open markers in Figure~\ref{fig:regularization-coefficients} show the results. MPGR reaches a higher PickScore than the NoiseMuon reference, but all three of its held-out scores collapse. In the other three cases, both the target and the held-out means are lower than NoiseMuon's. NoiseMuon thus keeps the better trade-off between the two under the reported settings as well.

\begin{table}[!ht]
\centering
\caption{\textbf{MPGR and What Is Noise with their reported update settings on FLUX.1-schnell.} NoiseMuon is included for comparison. Mean $\pm$ SD across seeds.}
\label{tab:published-update-controls}
\footnotesize
\setlength{\tabcolsep}{3pt}
\resizebox{\linewidth}{!}{%
\begin{tabular}{@{}llrrrr@{}}
\toprule
Method & Step size & Aesthetic & PickScore & ImageReward & HPSv2.1 \\
\midrule
\multicolumn{6}{l}{\textbf{Aesthetic optimization}} \\
\midrule
MPGR & LR 0.1 & $6.715 \pm 0.214$ & $21.787 \pm 0.196$ & $1.126 \pm 0.098$ & $0.3034 \pm 0.0066$ \\
What Is Noise & LR 5 & $5.701 \pm 0.099$ & $21.204 \pm 0.145$ & $0.704 \pm 0.021$ & $0.2781 \pm 0.0073$ \\
NoiseMuon & RMS 0.005 & $7.986 \pm 0.033$ & $21.963 \pm 0.143$ & $1.207 \pm 0.066$ & $0.3137 \pm 0.0056$ \\
\midrule
\multicolumn{6}{l}{\textbf{PickScore optimization}} \\
\midrule
MPGR & LR 1 & $4.343 \pm 0.025$ & $24.703 \pm 0.276$ & $-0.149 \pm 0.128$ & $0.2360 \pm 0.0031$ \\
What Is Noise & LR 5 & $5.332 \pm 0.081$ & $21.978 \pm 0.195$ & $0.690 \pm 0.112$ & $0.2670 \pm 0.0069$ \\
NoiseMuon & RMS 0.004 & $5.837 \pm 0.050$ & $23.777 \pm 0.094$ & $1.202 \pm 0.099$ & $0.3142 \pm 0.0042$ \\
\bottomrule
\end{tabular}}
\end{table}

\subsection{Compositional Evaluation on T2I-CompBench++}
\label{app:compbench-evaluation}

The scores used so far rate an image as a whole. We also evaluate the PickScore-optimized FLUX.1-schnell images with the eight compositional metrics of T2I-CompBench++~\citep{huang2025t2icompbenchpp}, which take no part in the optimization. The 100 prompts cover all eight categories.

\begin{figure}[!htbp]
\centering
\begingroup
\setlength{\tabcolsep}{0pt}
\begin{tabular}{@{}c@{\hspace{2pt}}c@{\hspace{2pt}}c@{\hspace{2pt}}c@{}}
\multicolumn{4}{c}{\includegraphics[width=\linewidth]{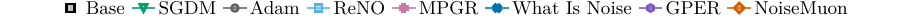}} \\
\includegraphics[width=\dimexpr(\linewidth-6pt)/4\relax]{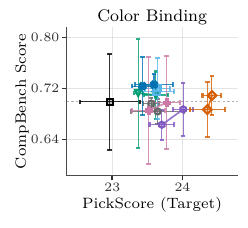} &
\includegraphics[width=\dimexpr(\linewidth-6pt)/4\relax]{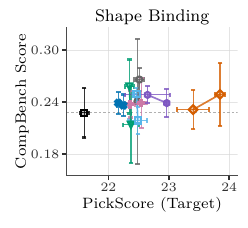} &
\includegraphics[width=\dimexpr(\linewidth-6pt)/4\relax]{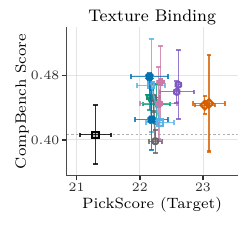} &
\includegraphics[width=\dimexpr(\linewidth-6pt)/4\relax]{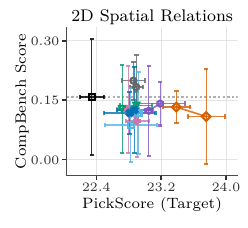} \\[3pt]
\includegraphics[width=\dimexpr(\linewidth-6pt)/4\relax]{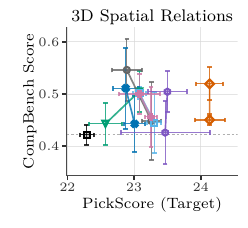} &
\includegraphics[width=\dimexpr(\linewidth-6pt)/4\relax]{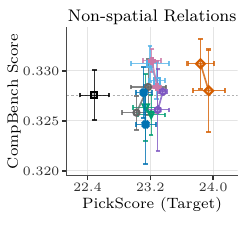} &
\includegraphics[width=\dimexpr(\linewidth-6pt)/4\relax]{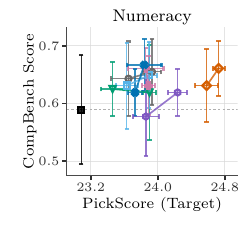} &
\includegraphics[width=\dimexpr(\linewidth-6pt)/4\relax]{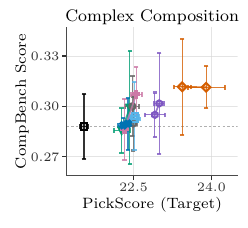}
\end{tabular}
\endgroup
\caption{\textbf{PickScore and T2I-CompBench++ on FLUX.1-schnell.} Both axes use the
prompts of the category. Lines connect step sizes; bars show SD across seeds;
dashed lines mark Base.}
\label{fig:compbench-flux1}
\end{figure}

As Figure~\ref{fig:compbench-flux1} shows, most category means exceed Base at both NoiseMuon settings, while the score for 2D spatial relations decreases. Other optimizers show decreases in some categories as well. These numbers reflect the limited correlation between reward models. PickScore is trained on overall human preference, and optimizing it does not have to raise a metric that checks one specific relation. A target reward that measures the relation of interest would be the natural choice when composition is the goal.

\subsection{Perceptual Diversity after Noise Optimization}
\label{app:optimized-diversity}

Optimization could also pull different initial latents toward the same image. Table~\ref{tab:optimized-diversity} measures how different the images of one prompt remain after PickScore optimization, with DreamSim~\citep{fu2023dreamsim}, LPIPS~\citep{zhang2018perceptual}, and the Vendi score~\citep{friedman2023vendi} as in Table~\ref{tab:diversity}. Each prompt has three images here, so the largest possible Vendi score is $3$.

All four measures exceed Base at both NoiseMuon settings on all three generators. Optimization with NoiseMuon therefore does not collapse the outputs of a prompt toward one image.

\begin{table}[!ht]
\centering
\caption{\textbf{Perceptual diversity after PickScore optimization.} Higher values indicate greater within-prompt diversity. Base denotes generation from the initial latent before optimization.}
\label{tab:optimized-diversity}
\footnotesize
\setlength{\tabcolsep}{4pt}
\renewcommand{\arraystretch}{0.94}
\begin{tabular}{@{}clrrrrr@{}}
\toprule
 & & & \multicolumn{2}{c}{Mean pairwise distance} & \multicolumn{2}{c}{Vendi score} \\
\cmidrule(lr){4-5}\cmidrule(lr){6-7}
Generator & Method & RMS & DreamSim & LPIPS & DreamSim & LPIPS \\
\midrule
\multirow{15}{*}{\rotatebox{90}{FLUX.1-schnell}} & Base & -- & $0.2568$ & $0.6203$ & $1.7624$ & $2.5963$ \\
 & SGDM & 0.00025 & $0.2520$ & $0.6350$ & $1.7457$ & $2.6227$ \\
 &  & 0.001 & $0.3253$ & $0.7136$ & $1.9294$ & $2.7497$ \\
 & Adam & 0.00025 & $0.2524$ & $0.6354$ & $1.7493$ & $2.6211$ \\
 &  & 0.001 & $0.3259$ & $0.7179$ & $1.9355$ & $2.7578$ \\
 & ReNO & 0.00025 & $0.2485$ & $0.6269$ & $1.7419$ & $2.6107$ \\
 &  & 0.001 & $0.3202$ & $0.7005$ & $1.9176$ & $2.7302$ \\
 & MPGR & 0.00025 & $0.2516$ & $0.6273$ & $1.7483$ & $2.6106$ \\
 &  & 0.001 & $0.2624$ & $0.6520$ & $1.7746$ & $2.6515$ \\
 & What Is Noise & 0.00025 & $0.2520$ & $0.6239$ & $1.7504$ & $2.6032$ \\
 &  & 0.001 & $0.2737$ & $0.6475$ & $1.8014$ & $2.6427$ \\
 & GPER & 0.002 & $0.2734$ & $0.6765$ & $1.8068$ & $2.6940$ \\
 &  & 0.004 & $0.3553$ & $0.7358$ & $2.0060$ & $2.7874$ \\
 & NoiseMuon & 0.004 & $0.2688$ & $0.6680$ & $1.7931$ & $2.6838$ \\
 &  & 0.008 & $0.3004$ & $0.7000$ & $1.8743$ & $2.7308$ \\
\midrule
\multirow{15}{*}{\rotatebox{90}{Z-Image-Turbo}} & Base & -- & $0.1872$ & $0.5489$ & $1.5699$ & $2.4554$ \\
 & SGDM & 0.001 & $0.2169$ & $0.6148$ & $1.6486$ & $2.5774$ \\
 &  & 0.0025 & $0.2736$ & $0.6628$ & $1.7930$ & $2.6687$ \\
 & Adam & 0.001 & $0.2065$ & $0.5986$ & $1.6206$ & $2.5514$ \\
 &  & 0.0025 & $0.2766$ & $0.6731$ & $1.7945$ & $2.6710$ \\
 & ReNO & 0.001 & $0.2179$ & $0.6038$ & $1.6517$ & $2.5581$ \\
 &  & 0.0025 & $0.2597$ & $0.6458$ & $1.7606$ & $2.6330$ \\
 & MPGR & 0.001 & $0.2032$ & $0.5751$ & $1.6104$ & $2.5059$ \\
 &  & 0.0025 & $0.2109$ & $0.6014$ & $1.6318$ & $2.5546$ \\
 & What Is Noise & 0.001 & $0.1905$ & $0.5683$ & $1.5791$ & $2.4972$ \\
 &  & 0.0025 & $0.2213$ & $0.6093$ & $1.6577$ & $2.5740$ \\
 & GPER & 0.0025 & $0.2283$ & $0.6162$ & $1.6806$ & $2.5860$ \\
 &  & 0.005 & $0.2474$ & $0.6387$ & $1.7292$ & $2.6282$ \\
 & NoiseMuon & 0.005 & $0.2163$ & $0.6109$ & $1.6511$ & $2.5769$ \\
 &  & 0.01 & $0.2624$ & $0.6562$ & $1.7660$ & $2.6587$ \\
\midrule
\multirow{15}{*}{\rotatebox{90}{FLUX.2-klein-4B}} & Base & -- & $0.2285$ & $0.5954$ & $1.6903$ & $2.5407$ \\
 & SGDM & 0.03 & $0.3416$ & $0.8083$ & $1.9892$ & $2.8847$ \\
 &  & 0.04 & $0.3360$ & $0.8177$ & $1.9763$ & $2.8941$ \\
 & Adam & 0.03 & $0.3412$ & $0.8212$ & $1.9885$ & $2.8989$ \\
 &  & 0.04 & $0.3389$ & $0.8264$ & $1.9832$ & $2.9079$ \\
 & ReNO & 0.03 & $0.3386$ & $0.8020$ & $1.9819$ & $2.8758$ \\
 &  & 0.04 & $0.3457$ & $0.8063$ & $1.9988$ & $2.8816$ \\
 & MPGR & 0.03 & $0.3303$ & $0.7669$ & $1.9542$ & $2.8264$ \\
 &  & 0.04 & $0.3359$ & $0.7723$ & $1.9713$ & $2.8328$ \\
 & What Is Noise & 0.03 & $0.3317$ & $0.7344$ & $1.9533$ & $2.7757$ \\
 &  & 0.04 & $0.3357$ & $0.7475$ & $1.9681$ & $2.7967$ \\
 & GPER & 0.04 & $0.2777$ & $0.7206$ & $1.8224$ & $2.7787$ \\
 &  & 0.08 & $0.2810$ & $0.7160$ & $1.8324$ & $2.7780$ \\
 & NoiseMuon & 0.06 & $0.3038$ & $0.7792$ & $1.8903$ & $2.8528$ \\
 &  & 0.08 & $0.2960$ & $0.7763$ & $1.8730$ & $2.8523$ \\
\bottomrule
\end{tabular}
\end{table}

\subsection{Qualitative Examples}
\label{app:qualitative-examples}

Figure~\ref{fig:appendix-qualitative} extends the comparison of Figure~\ref{fig:optimization-qualitative} to three generators and both target rewards. Within each row, all methods share the prompt and the initial latent.

\begin{figure}[p]
\centering
\begingroup
\setlength{\tabcolsep}{0pt}
\setlength{\fboxsep}{0pt}
\setlength{\fboxrule}{0.25pt}
\renewcommand{\arraystretch}{0.9}
\newlength{\appendixQualCellWidth}
\setlength{\appendixQualCellWidth}{\dimexpr(\linewidth-12pt)/7\relax}
\newcommand{\appendixqualimg}[2]{\fbox{\includegraphics[width=\dimexpr\appendixQualCellWidth-2\fboxrule\relax]{figures/f37_additional_qualitative/assets/#1/#2_1.jpg}}}

\centering
\footnotesize
\begin{tabular}{@{}*{6}{c@{\hspace{2pt}}}c@{}}
\toprule
SGDM & Adam & ReNO & MPGR & What Is Noise & GPER & NoiseMuon \\
\midrule
\multicolumn{7}{@{}l@{}}{%
  \parbox{\linewidth}{\textbf{FLUX.1-schnell (Aesthetic)}\hfill\emph{bear}\strut}%
} \\[1pt]
\appendixqualimg{flux1_aesthetic}{SGDM} &
\appendixqualimg{flux1_aesthetic}{Adam} &
\appendixqualimg{flux1_aesthetic}{ReNO} &
\appendixqualimg{flux1_aesthetic}{MPGR} &
\appendixqualimg{flux1_aesthetic}{What_is_Noise} &
\appendixqualimg{flux1_aesthetic}{GPER} &
\appendixqualimg{flux1_aesthetic}{Muon} \\
4.98 & 6.05 & 5.97 & 6.45 & 6.55 & 8.16 & 8.74 \\
\scriptsize 0.005 & \scriptsize 0.0025 & \scriptsize 0.005 & \scriptsize 0.005 & \scriptsize 0.005 & \scriptsize 0.001 & \scriptsize 0.005 \\
\midrule
\multicolumn{7}{@{}l@{}}{%
  \parbox{\linewidth}{\textbf{FLUX.2-klein-4B (Aesthetic)}\hfill\emph{wolf}\strut}%
} \\[1pt]
\appendixqualimg{flux2_aesthetic}{SGDM} &
\appendixqualimg{flux2_aesthetic}{Adam} &
\appendixqualimg{flux2_aesthetic}{ReNO} &
\appendixqualimg{flux2_aesthetic}{MPGR} &
\appendixqualimg{flux2_aesthetic}{What_is_Noise} &
\appendixqualimg{flux2_aesthetic}{GPER} &
\appendixqualimg{flux2_aesthetic}{Muon} \\
9.01 & 10.23 & 10.23 & 8.63 & 6.58 & 9.57 & 10.97 \\
\scriptsize 0.005 & \scriptsize 0.0075 & \scriptsize 0.0075 & \scriptsize 0.0075 & \scriptsize 0.0075 & \scriptsize 0.0075 & \scriptsize 0.0075 \\
\midrule
\multicolumn{7}{@{}l@{}}{%
  \parbox{\linewidth}{\textbf{Z-Image-Turbo (Aesthetic)}\hfill\emph{turtle}\strut}%
} \\[1pt]
\appendixqualimg{zimage_aesthetic}{SGDM} &
\appendixqualimg{zimage_aesthetic}{Adam} &
\appendixqualimg{zimage_aesthetic}{ReNO} &
\appendixqualimg{zimage_aesthetic}{MPGR} &
\appendixqualimg{zimage_aesthetic}{What_is_Noise} &
\appendixqualimg{zimage_aesthetic}{GPER} &
\appendixqualimg{zimage_aesthetic}{Muon} \\
4.20 & 5.59 & 5.20 & 5.65 & 5.86 & 5.99 & 6.40 \\
\scriptsize 0.005 & \scriptsize 0.005 & \scriptsize 0.005 & \scriptsize 0.001 & \scriptsize 0.005 & \scriptsize 0.01 & \scriptsize 0.01 \\
\midrule[0.7pt]
\multicolumn{7}{@{}l@{}}{%
  \parbox{\linewidth}{\textbf{FLUX.1-schnell (PickScore)}\hfill\emph{four candles and four butterflies}\strut}%
} \\[1pt]
\appendixqualimg{flux1_pickscore}{SGDM} &
\appendixqualimg{flux1_pickscore}{Adam} &
\appendixqualimg{flux1_pickscore}{ReNO} &
\appendixqualimg{flux1_pickscore}{MPGR} &
\appendixqualimg{flux1_pickscore}{What_is_Noise} &
\appendixqualimg{flux1_pickscore}{GPER} &
\appendixqualimg{flux1_pickscore}{Muon} \\
24.39 & 22.81 & 24.32 & 24.37 & 24.23 & 24.55 & 24.77 \\
\scriptsize 0.00025 & \scriptsize 0.001 & \scriptsize 0.00025 & \scriptsize 0.00025 & \scriptsize 0.00025 & \scriptsize 0.001 & \scriptsize 0.004 \\
\midrule
\multicolumn{7}{@{}l@{}}{%
  \parbox{\linewidth}{\textbf{FLUX.2-klein-4B (PickScore)}\\[-1pt]\emph{The smooth cube was nestled between the spherical sapphire and the angular ruby.}\strut}%
} \\[1pt]
\appendixqualimg{flux2_pickscore}{SGDM} &
\appendixqualimg{flux2_pickscore}{Adam} &
\appendixqualimg{flux2_pickscore}{ReNO} &
\appendixqualimg{flux2_pickscore}{MPGR} &
\appendixqualimg{flux2_pickscore}{What_is_Noise} &
\appendixqualimg{flux2_pickscore}{GPER} &
\appendixqualimg{flux2_pickscore}{Muon} \\
29.75 & 28.91 & 29.80 & 26.76 & 23.72 & 25.02 & 28.80 \\
\scriptsize 0.04 & \scriptsize 0.03 & \scriptsize 0.04 & \scriptsize 0.04 & \scriptsize 0.04 & \scriptsize 0.04 & \scriptsize 0.03 \\
\midrule
\multicolumn{7}{@{}l@{}}{%
  \parbox{\linewidth}{\textbf{Z-Image-Turbo (PickScore)}\\[-1pt]\emph{The blue cylinder was balanced on the edge of the yellow hexagon and the green diamond.}\strut}%
} \\[1pt]
\appendixqualimg{zimage_pickscore}{SGDM} &
\appendixqualimg{zimage_pickscore}{Adam} &
\appendixqualimg{zimage_pickscore}{ReNO} &
\appendixqualimg{zimage_pickscore}{MPGR} &
\appendixqualimg{zimage_pickscore}{What_is_Noise} &
\appendixqualimg{zimage_pickscore}{GPER} &
\appendixqualimg{zimage_pickscore}{Muon} \\
21.52 & 21.57 & 21.76 & 21.75 & 21.69 & 21.77 & 21.87 \\
\scriptsize 0.0025 & \scriptsize 0.001 & \scriptsize 0.001 & \scriptsize 0.0025 & \scriptsize 0.0025 & \scriptsize 0.0025 & \scriptsize 0.005 \\
\bottomrule
\end{tabular}
\caption{\textbf{Qualitative examples on three generators and two target rewards.}
Prompts appear above each row; target rewards and step sizes appear below each
image. FLUX.1 images are shown after 100 updates, Z-Image after 50, and FLUX.2
after 50 for Aesthetic Score and 30 for PickScore.}
\label{fig:appendix-qualitative}

\endgroup
\end{figure}

\subsection{Full Quantitative Results}
\label{app:points}
\label{app:full-quantitative-results}

Tables~\ref{tab:aesthetic-points} and~\ref{tab:pickscore-points} list all FLUX.1-schnell operating points shown in Figure~\ref{fig:reward-quality}. Tables~\ref{tab:zimage-aesthetic-points} and~\ref{tab:zimage-pickscore-points} provide the Z-Image-Turbo results, Tables~\ref{tab:flux2-aesthetic-points} and~\ref{tab:flux2-pickscore-points} provide the FLUX.2-klein-4B results, and Tables~\ref{tab:qwen-aesthetic-points} and~\ref{tab:qwen-pickscore-points} provide the Qwen-Image-2.1-Turbo results shown in Figure~\ref{fig:generator-transfer-pareto}. Each table also includes the shared scores at step 0.
\begin{table*}[!htbp]
\centering
\caption{FLUX.1-schnell, optimized for Aesthetic Score (100 updates). Mean~$\pm$~SD across seeds.}
\label{tab:aesthetic-points}
\footnotesize
\setlength{\tabcolsep}{3pt}
\begin{ntfullwidth}{T11-1}
\begin{tabular*}{\linewidth}{@{\extracolsep{\fill}}llrrrr@{}}
\toprule
Method & RMS & Aesthetic (target) & PickScore & ImageReward & HPSv2.1 \\
\midrule
Step 0 & -- & $6.043 \pm 0.049$ & $21.861 \pm 0.133$ & $1.152 \pm 0.036$ & $0.3098 \pm 0.0048$ \\
\midrule
SGDM & 0.00025 & $6.664 \pm 0.068$ & $21.958 \pm 0.114$ & $1.163 \pm 0.068$ & $0.3123 \pm 0.0045$ \\
 & 0.0005 & $6.651 \pm 0.103$ & $21.939 \pm 0.166$ & $1.149 \pm 0.066$ & $0.3098 \pm 0.0081$ \\
 & 0.001 & $6.509 \pm 0.063$ & $21.750 \pm 0.104$ & $1.047 \pm 0.093$ & $0.3031 \pm 0.0049$ \\
 & 0.0015 & $6.406 \pm 0.234$ & $21.448 \pm 0.226$ & $0.809 \pm 0.145$ & $0.2896 \pm 0.0074$ \\
 & 0.0025 & $6.197 \pm 0.196$ & $20.900 \pm 0.263$ & $0.435 \pm 0.264$ & $0.2697 \pm 0.0135$ \\
 & 0.005 & $6.031 \pm 0.063$ & $19.741 \pm 0.152$ & $-0.648 \pm 0.164$ & $0.2213 \pm 0.0062$ \\
\midrule
Adam & 0.00025 & $6.767 \pm 0.119$ & $21.935 \pm 0.070$ & $1.204 \pm 0.055$ & $0.3127 \pm 0.0023$ \\
 & 0.0005 & $6.699 \pm 0.058$ & $21.901 \pm 0.111$ & $1.169 \pm 0.015$ & $0.3097 \pm 0.0034$ \\
 & 0.001 & $6.601 \pm 0.095$ & $21.765 \pm 0.081$ & $1.101 \pm 0.061$ & $0.3050 \pm 0.0031$ \\
 & 0.0015 & $6.489 \pm 0.084$ & $21.468 \pm 0.126$ & $0.921 \pm 0.082$ & $0.2922 \pm 0.0037$ \\
 & 0.0025 & $6.135 \pm 0.108$ & $20.890 \pm 0.167$ & $0.452 \pm 0.241$ & $0.2687 \pm 0.0102$ \\
 & 0.005 & $6.341 \pm 0.258$ & $20.301 \pm 0.238$ & $-0.111 \pm 0.121$ & $0.2439 \pm 0.0077$ \\
\midrule
ReNO & 0.00025 & $6.787 \pm 0.174$ & $21.931 \pm 0.116$ & $1.162 \pm 0.095$ & $0.3110 \pm 0.0061$ \\
 & 0.0005 & $6.817 \pm 0.116$ & $21.937 \pm 0.074$ & $1.173 \pm 0.043$ & $0.3123 \pm 0.0034$ \\
 & 0.001 & $6.794 \pm 0.088$ & $21.883 \pm 0.092$ & $1.139 \pm 0.107$ & $0.3068 \pm 0.0039$ \\
 & 0.0015 & $6.588 \pm 0.184$ & $21.651 \pm 0.199$ & $1.061 \pm 0.110$ & $0.2989 \pm 0.0073$ \\
 & 0.0025 & $6.470 \pm 0.090$ & $21.034 \pm 0.016$ & $0.518 \pm 0.088$ & $0.2713 \pm 0.0025$ \\
 & 0.005 & $6.364 \pm 0.209$ & $20.265 \pm 0.189$ & $-0.193 \pm 0.160$ & $0.2416 \pm 0.0073$ \\
\midrule
PRNO & 0.00025 & $6.786 \pm 0.110$ & $21.943 \pm 0.098$ & $1.183 \pm 0.041$ & $0.3122 \pm 0.0036$ \\
 & 0.0005 & $6.754 \pm 0.028$ & $21.887 \pm 0.104$ & $1.162 \pm 0.056$ & $0.3097 \pm 0.0044$ \\
 & 0.001 & $6.547 \pm 0.030$ & $21.660 \pm 0.221$ & $1.048 \pm 0.173$ & $0.3011 \pm 0.0101$ \\
 & 0.0015 & $6.428 \pm 0.121$ & $21.531 \pm 0.139$ & $0.932 \pm 0.140$ & $0.2921 \pm 0.0057$ \\
\midrule
MPGR & 0.00025 & $6.667 \pm 0.114$ & $21.922 \pm 0.117$ & $1.179 \pm 0.040$ & $0.3116 \pm 0.0043$ \\
 & 0.0005 & $6.791 \pm 0.110$ & $21.944 \pm 0.143$ & $1.193 \pm 0.064$ & $0.3127 \pm 0.0041$ \\
 & 0.001 & $6.779 \pm 0.077$ & $21.941 \pm 0.104$ & $1.191 \pm 0.031$ & $0.3110 \pm 0.0047$ \\
 & 0.0015 & $6.719 \pm 0.069$ & $21.956 \pm 0.057$ & $1.170 \pm 0.058$ & $0.3106 \pm 0.0052$ \\
 & 0.0025 & $6.709 \pm 0.027$ & $21.802 \pm 0.102$ & $1.112 \pm 0.110$ & $0.3059 \pm 0.0051$ \\
 & 0.005 & $6.446 \pm 0.121$ & $21.158 \pm 0.068$ & $0.651 \pm 0.136$ & $0.2810 \pm 0.0059$ \\
\midrule
What is Noise & 0.00025 & $6.552 \pm 0.116$ & $21.911 \pm 0.146$ & $1.188 \pm 0.035$ & $0.3113 \pm 0.0050$ \\
 & 0.0005 & $6.593 \pm 0.143$ & $21.920 \pm 0.123$ & $1.182 \pm 0.063$ & $0.3114 \pm 0.0049$ \\
 & 0.001 & $6.552 \pm 0.064$ & $21.947 \pm 0.073$ & $1.156 \pm 0.073$ & $0.3117 \pm 0.0045$ \\
 & 0.0015 & $6.532 \pm 0.078$ & $21.928 \pm 0.143$ & $1.122 \pm 0.094$ & $0.3105 \pm 0.0060$ \\
 & 0.0025 & $6.482 \pm 0.045$ & $21.942 \pm 0.113$ & $1.150 \pm 0.056$ & $0.3104 \pm 0.0050$ \\
 & 0.005 & $6.121 \pm 0.156$ & $21.659 \pm 0.175$ & $0.998 \pm 0.079$ & $0.2988 \pm 0.0079$ \\
\midrule
GPER & 0.001 & $7.359 \pm 0.061$ & $21.987 \pm 0.061$ & $1.208 \pm 0.051$ & $0.3145 \pm 0.0031$ \\
 & 0.0025 & $7.468 \pm 0.059$ & $21.980 \pm 0.061$ & $1.175 \pm 0.108$ & $0.3134 \pm 0.0034$ \\
 & 0.005 & $7.278 \pm 0.155$ & $21.601 \pm 0.172$ & $0.998 \pm 0.128$ & $0.3005 \pm 0.0061$ \\
 & 0.0075 & $6.866 \pm 0.162$ & $20.913 \pm 0.109$ & $0.475 \pm 0.107$ & $0.2762 \pm 0.0061$ \\
\midrule
NoiseMuon & 0.001 & $7.523 \pm 0.209$ & $21.975 \pm 0.092$ & $1.186 \pm 0.055$ & $0.3121 \pm 0.0046$ \\
 & 0.005 & $7.986 \pm 0.033$ & $21.963 \pm 0.143$ & $1.207 \pm 0.066$ & $0.3137 \pm 0.0056$ \\
 & 0.0075 & $8.051 \pm 0.094$ & $21.877 \pm 0.058$ & $1.181 \pm 0.092$ & $0.3110 \pm 0.0035$ \\
 & 0.01 & $8.364 \pm 0.032$ & $21.848 \pm 0.051$ & $1.176 \pm 0.048$ & $0.3111 \pm 0.0018$ \\
 & 0.0125 & $8.495 \pm 0.142$ & $21.775 \pm 0.162$ & $1.131 \pm 0.144$ & $0.3051 \pm 0.0072$ \\
\bottomrule
\end{tabular*}%
\end{ntfullwidth}
\end{table*}

\begin{table*}[!htbp]
\centering
\caption{FLUX.1-schnell, optimized for PickScore (100 updates). Mean~$\pm$~SD across seeds.}
\label{tab:pickscore-points}
\footnotesize
\setlength{\tabcolsep}{3pt}
\begin{ntfullwidth}{T12-1}
\begin{tabular*}{\linewidth}{@{\extracolsep{\fill}}llrrrr@{}}
\toprule
Method & RMS & PickScore (target) & Aesthetic & ImageReward & HPSv2.1 \\
\midrule
Step 0 & -- & $22.163 \pm 0.121$ & $5.767 \pm 0.005$ & $1.029 \pm 0.131$ & $0.2924 \pm 0.0053$ \\
\midrule
SGDM & 0.00025 & $22.923 \pm 0.061$ & $5.802 \pm 0.021$ & $1.156 \pm 0.022$ & $0.3045 \pm 0.0035$ \\
 & 0.001 & $22.772 \pm 0.083$ & $5.696 \pm 0.010$ & $1.060 \pm 0.088$ & $0.2964 \pm 0.0051$ \\
\midrule
Adam & 0.00025 & $22.990 \pm 0.101$ & $5.823 \pm 0.036$ & $1.164 \pm 0.031$ & $0.3053 \pm 0.0037$ \\
 & 0.001 & $22.882 \pm 0.012$ & $5.711 \pm 0.021$ & $1.120 \pm 0.082$ & $0.2984 \pm 0.0050$ \\
\midrule
ReNO & 0.00025 & $23.009 \pm 0.126$ & $5.823 \pm 0.025$ & $1.150 \pm 0.060$ & $0.3048 \pm 0.0052$ \\
 & 0.001 & $22.936 \pm 0.036$ & $5.732 \pm 0.030$ & $1.140 \pm 0.105$ & $0.2999 \pm 0.0043$ \\
\midrule
MPGR & 0.00025 & $22.925 \pm 0.067$ & $5.806 \pm 0.010$ & $1.125 \pm 0.072$ & $0.3031 \pm 0.0047$ \\
 & 0.001 & $23.027 \pm 0.103$ & $5.813 \pm 0.023$ & $1.171 \pm 0.073$ & $0.3050 \pm 0.0049$ \\
\midrule
What is Noise & 0.00025 & $22.842 \pm 0.104$ & $5.813 \pm 0.030$ & $1.133 \pm 0.048$ & $0.3026 \pm 0.0050$ \\
 & 0.001 & $22.850 \pm 0.083$ & $5.830 \pm 0.019$ & $1.118 \pm 0.011$ & $0.3028 \pm 0.0032$ \\
\midrule
GPER & 0.00025 & $23.271 \pm 0.082$ & $5.806 \pm 0.039$ & $1.161 \pm 0.029$ & $0.3076 \pm 0.0049$ \\
 & 0.001 & $23.373 \pm 0.102$ & $5.831 \pm 0.002$ & $1.212 \pm 0.035$ & $0.3114 \pm 0.0032$ \\
 & 0.002 & $23.348 \pm 0.084$ & $5.819 \pm 0.049$ & $1.190 \pm 0.053$ & $0.3096 \pm 0.0048$ \\
 & 0.004 & $23.177 \pm 0.118$ & $5.708 \pm 0.038$ & $1.069 \pm 0.040$ & $0.3004 \pm 0.0040$ \\
\midrule
NoiseMuon & 0.00025 & $23.260 \pm 0.079$ & $5.805 \pm 0.002$ & $1.141 \pm 0.072$ & $0.3061 \pm 0.0047$ \\
 & 0.001 & $23.507 \pm 0.101$ & $5.855 \pm 0.034$ & $1.159 \pm 0.058$ & $0.3102 \pm 0.0054$ \\
 & 0.004 & $23.777 \pm 0.094$ & $5.837 \pm 0.050$ & $1.202 \pm 0.099$ & $0.3142 \pm 0.0042$ \\
 & 0.008 & $23.973 \pm 0.075$ & $5.799 \pm 0.034$ & $1.179 \pm 0.014$ & $0.3116 \pm 0.0030$ \\
\bottomrule
\end{tabular*}%
\end{ntfullwidth}
\end{table*}

\begin{table*}[!htbp]
\centering
\caption{Z-Image-Turbo, optimized for Aesthetic Score (50 updates). Mean~$\pm$~SD across seeds.}
\label{tab:zimage-aesthetic-points}
\footnotesize
\setlength{\tabcolsep}{3pt}
\begin{ntfullwidth}{T13-1}
\begin{tabular*}{\linewidth}{@{\extracolsep{\fill}}llrrrr@{}}
\toprule
Method & RMS & Aesthetic (target) & PickScore & ImageReward & HPSv2.1 \\
\midrule
Step 0 & -- & $5.874 \pm 0.056$ & $22.079 \pm 0.028$ & $1.162 \pm 0.017$ & $0.3189 \pm 0.0017$ \\
\midrule
Adam & 0.001 & $6.153 \pm 0.041$ & $22.034 \pm 0.033$ & $1.159 \pm 0.077$ & $0.3176 \pm 0.0008$ \\
 & 0.0025 & $6.175 \pm 0.098$ & $21.812 \pm 0.039$ & $1.024 \pm 0.073$ & $0.3075 \pm 0.0010$ \\
 & 0.005 & $5.879 \pm 0.103$ & $21.223 \pm 0.179$ & $0.545 \pm 0.205$ & $0.2788 \pm 0.0060$ \\
\midrule
SGDM & 0.001 & $6.108 \pm 0.099$ & $22.002 \pm 0.003$ & $1.180 \pm 0.043$ & $0.3168 \pm 0.0006$ \\
 & 0.0025 & $6.078 \pm 0.127$ & $21.765 \pm 0.093$ & $1.066 \pm 0.040$ & $0.3064 \pm 0.0049$ \\
 & 0.005 & $5.756 \pm 0.089$ & $21.167 \pm 0.156$ & $0.545 \pm 0.099$ & $0.2767 \pm 0.0083$ \\
\midrule
ReNO & 0.001 & $6.141 \pm 0.061$ & $22.028 \pm 0.032$ & $1.155 \pm 0.053$ & $0.3177 \pm 0.0013$ \\
 & 0.0025 & $6.172 \pm 0.099$ & $21.804 \pm 0.093$ & $1.103 \pm 0.051$ & $0.3087 \pm 0.0014$ \\
 & 0.005 & $5.921 \pm 0.228$ & $21.405 \pm 0.127$ & $0.746 \pm 0.149$ & $0.2872 \pm 0.0074$ \\
\midrule
MPGR & 0.001 & $6.055 \pm 0.051$ & $22.063 \pm 0.023$ & $1.192 \pm 0.024$ & $0.3188 \pm 0.0014$ \\
 & 0.0025 & $6.113 \pm 0.084$ & $22.022 \pm 0.056$ & $1.152 \pm 0.058$ & $0.3178 \pm 0.0003$ \\
 & 0.005 & $6.194 \pm 0.033$ & $21.952 \pm 0.061$ & $1.109 \pm 0.064$ & $0.3136 \pm 0.0034$ \\
\midrule
What is Noise & 0.001 & $6.018 \pm 0.082$ & $22.072 \pm 0.051$ & $1.200 \pm 0.052$ & $0.3196 \pm 0.0004$ \\
 & 0.0025 & $6.059 \pm 0.086$ & $22.008 \pm 0.075$ & $1.143 \pm 0.057$ & $0.3179 \pm 0.0014$ \\
 & 0.005 & $6.096 \pm 0.067$ & $21.951 \pm 0.006$ & $1.169 \pm 0.033$ & $0.3146 \pm 0.0021$ \\
\midrule
GPER & 0.0025 & $6.601 \pm 0.106$ & $22.042 \pm 0.104$ & $1.189 \pm 0.053$ & $0.3176 \pm 0.0015$ \\
 & 0.005 & $6.788 \pm 0.088$ & $21.935 \pm 0.083$ & $1.152 \pm 0.030$ & $0.3161 \pm 0.0019$ \\
 & 0.01 & $6.613 \pm 0.180$ & $21.437 \pm 0.130$ & $0.912 \pm 0.136$ & $0.3006 \pm 0.0058$ \\
\midrule
NoiseMuon & 0.0025 & $6.626 \pm 0.105$ & $22.002 \pm 0.035$ & $1.162 \pm 0.032$ & $0.3177 \pm 0.0015$ \\
 & 0.005 & $6.825 \pm 0.047$ & $21.956 \pm 0.021$ & $1.164 \pm 0.059$ & $0.3166 \pm 0.0007$ \\
 & 0.01 & $7.096 \pm 0.077$ & $21.774 \pm 0.096$ & $1.062 \pm 0.054$ & $0.3117 \pm 0.0013$ \\
\bottomrule
\end{tabular*}%
\end{ntfullwidth}
\end{table*}

\begin{table*}[!htbp]
\centering
\caption{Z-Image-Turbo, optimized for PickScore (50 updates). Mean~$\pm$~SD across seeds.}
\label{tab:zimage-pickscore-points}
\footnotesize
\setlength{\tabcolsep}{3pt}
\begin{ntfullwidth}{T14-1}
\begin{tabular*}{\linewidth}{@{\extracolsep{\fill}}llrrrr@{}}
\toprule
Method & RMS & PickScore (target) & Aesthetic & ImageReward & HPSv2.1 \\
\midrule
Step 0 & -- & $22.243 \pm 0.017$ & $5.755 \pm 0.013$ & $0.941 \pm 0.025$ & $0.2955 \pm 0.0012$ \\
\midrule
Adam & 0.001 & $22.392 \pm 0.061$ & $5.757 \pm 0.018$ & $0.931 \pm 0.010$ & $0.2955 \pm 0.0009$ \\
 & 0.0025 & $22.391 \pm 0.033$ & $5.681 \pm 0.040$ & $0.859 \pm 0.073$ & $0.2881 \pm 0.0015$ \\
\midrule
SGDM & 0.001 & $22.357 \pm 0.027$ & $5.742 \pm 0.024$ & $0.901 \pm 0.065$ & $0.2948 \pm 0.0018$ \\
 & 0.0025 & $22.367 \pm 0.114$ & $5.707 \pm 0.048$ & $0.814 \pm 0.043$ & $0.2894 \pm 0.0040$ \\
\midrule
ReNO & 0.001 & $22.481 \pm 0.040$ & $5.752 \pm 0.017$ & $0.946 \pm 0.037$ & $0.2970 \pm 0.0010$ \\
 & 0.0025 & $22.423 \pm 0.046$ & $5.715 \pm 0.027$ & $0.849 \pm 0.035$ & $0.2914 \pm 0.0017$ \\
\midrule
MPGR & 0.001 & $22.386 \pm 0.042$ & $5.762 \pm 0.016$ & $0.960 \pm 0.033$ & $0.2964 \pm 0.0010$ \\
 & 0.0025 & $22.407 \pm 0.062$ & $5.753 \pm 0.020$ & $0.926 \pm 0.009$ & $0.2957 \pm 0.0013$ \\
\midrule
What is Noise & 0.001 & $22.372 \pm 0.045$ & $5.760 \pm 0.016$ & $0.933 \pm 0.025$ & $0.2968 \pm 0.0006$ \\
 & 0.0025 & $22.396 \pm 0.041$ & $5.751 \pm 0.018$ & $0.920 \pm 0.039$ & $0.2949 \pm 0.0022$ \\
\midrule
GPER & 0.001 & $22.557 \pm 0.042$ & $5.768 \pm 0.030$ & $0.968 \pm 0.031$ & $0.2988 \pm 0.0017$ \\
 & 0.0025 & $22.609 \pm 0.073$ & $5.763 \pm 0.038$ & $0.943 \pm 0.038$ & $0.2988 \pm 0.0024$ \\
 & 0.005 & $22.736 \pm 0.033$ & $5.736 \pm 0.040$ & $0.961 \pm 0.026$ & $0.2990 \pm 0.0022$ \\
\midrule
NoiseMuon & 0.001 & $22.542 \pm 0.018$ & $5.769 \pm 0.007$ & $0.975 \pm 0.027$ & $0.2989 \pm 0.0011$ \\
 & 0.0025 & $22.653 \pm 0.042$ & $5.762 \pm 0.014$ & $0.949 \pm 0.016$ & $0.2994 \pm 0.0016$ \\
 & 0.005 & $22.832 \pm 0.057$ & $5.768 \pm 0.019$ & $1.003 \pm 0.041$ & $0.3014 \pm 0.0006$ \\
 & 0.01 & $22.957 \pm 0.053$ & $5.729 \pm 0.029$ & $1.014 \pm 0.024$ & $0.2986 \pm 0.0013$ \\
\bottomrule
\end{tabular*}%
\end{ntfullwidth}
\end{table*}

\begin{table*}[!htbp]
\centering
\caption{FLUX.2-klein-4B, optimized for Aesthetic Score (30 updates). Mean~$\pm$~SD across seeds.}
\label{tab:flux2-aesthetic-points}
\footnotesize
\setlength{\tabcolsep}{3pt}
\begin{ntfullwidth}{T15-1}
\begin{tabular*}{\linewidth}{@{\extracolsep{\fill}}llrrrr@{}}
\toprule
Method & RMS & Aesthetic (target) & PickScore & ImageReward & HPSv2.1 \\
\midrule
Step 0 & -- & $6.042 \pm 0.052$ & $21.669 \pm 0.146$ & $0.935 \pm 0.041$ & $0.3057 \pm 0.0028$ \\
\midrule
Adam & 0.005 & $8.280 \pm 0.073$ & $21.527 \pm 0.129$ & $0.788 \pm 0.027$ & $0.3042 \pm 0.0034$ \\
 & 0.0075 & $8.721 \pm 0.156$ & $21.413 \pm 0.160$ & $0.808 \pm 0.112$ & $0.3026 \pm 0.0051$ \\
\midrule
SGDM & 0.005 & $8.185 \pm 0.103$ & $21.453 \pm 0.120$ & $0.872 \pm 0.103$ & $0.3051 \pm 0.0030$ \\
 & 0.0075 & $8.690 \pm 0.171$ & $21.416 \pm 0.094$ & $0.778 \pm 0.072$ & $0.3019 \pm 0.0028$ \\
\midrule
ReNO & 0.005 & $8.424 \pm 0.041$ & $21.536 \pm 0.051$ & $0.832 \pm 0.083$ & $0.3068 \pm 0.0012$ \\
 & 0.0075 & $8.906 \pm 0.128$ & $21.382 \pm 0.076$ & $0.778 \pm 0.069$ & $0.3025 \pm 0.0016$ \\
\midrule
MPGR & 0.005 & $7.690 \pm 0.073$ & $21.634 \pm 0.156$ & $0.928 \pm 0.065$ & $0.3079 \pm 0.0043$ \\
 & 0.0075 & $8.066 \pm 0.100$ & $21.650 \pm 0.117$ & $0.901 \pm 0.024$ & $0.3079 \pm 0.0043$ \\
\midrule
What is Noise & 0.005 & $7.108 \pm 0.083$ & $21.703 \pm 0.087$ & $0.896 \pm 0.070$ & $0.3074 \pm 0.0023$ \\
 & 0.0075 & $6.980 \pm 0.109$ & $21.718 \pm 0.058$ & $0.936 \pm 0.033$ & $0.3084 \pm 0.0018$ \\
\midrule
GPER & 0.005 & $8.607 \pm 0.135$ & $21.660 \pm 0.114$ & $0.937 \pm 0.069$ & $0.3099 \pm 0.0011$ \\
 & 0.0075 & $8.926 \pm 0.195$ & $21.558 \pm 0.117$ & $0.881 \pm 0.094$ & $0.3079 \pm 0.0037$ \\
\midrule
NoiseMuon & 0.005 & $8.646 \pm 0.151$ & $21.701 \pm 0.138$ & $0.979 \pm 0.036$ & $0.3103 \pm 0.0031$ \\
 & 0.0075 & $9.027 \pm 0.060$ & $21.612 \pm 0.049$ & $0.907 \pm 0.040$ & $0.3094 \pm 0.0018$ \\
\bottomrule
\end{tabular*}%
\end{ntfullwidth}
\end{table*}

\begin{table*}[!htbp]
\centering
\caption{FLUX.2-klein-4B, optimized for PickScore (30 updates). Mean~$\pm$~SD across seeds.}
\label{tab:flux2-pickscore-points}
\footnotesize
\setlength{\tabcolsep}{3pt}
\begin{ntfullwidth}{T16-1}
\begin{tabular*}{\linewidth}{@{\extracolsep{\fill}}llrrrr@{}}
\toprule
Method & RMS & PickScore (target) & Aesthetic & ImageReward & HPSv2.1 \\
\midrule
Step 0 & -- & $22.155 \pm 0.073$ & $5.775 \pm 0.024$ & $1.032 \pm 0.052$ & $0.2947 \pm 0.0022$ \\
\midrule
Adam & 0.03 & $28.344 \pm 0.096$ & $5.925 \pm 0.037$ & $1.139 \pm 0.042$ & $0.3419 \pm 0.0024$ \\
 & 0.04 & $29.495 \pm 0.137$ & $5.752 \pm 0.030$ & $0.978 \pm 0.041$ & $0.3417 \pm 0.0007$ \\
\midrule
SGDM & 0.03 & $27.512 \pm 0.092$ & $5.881 \pm 0.051$ & $1.002 \pm 0.004$ & $0.3323 \pm 0.0017$ \\
 & 0.04 & $28.378 \pm 0.119$ & $5.726 \pm 0.032$ & $0.984 \pm 0.047$ & $0.3349 \pm 0.0012$ \\
\midrule
ReNO & 0.03 & $28.417 \pm 0.110$ & $5.943 \pm 0.033$ & $1.080 \pm 0.047$ & $0.3394 \pm 0.0012$ \\
 & 0.04 & $29.440 \pm 0.076$ & $5.822 \pm 0.011$ & $0.971 \pm 0.032$ & $0.3409 \pm 0.0011$ \\
\midrule
MPGR & 0.03 & $26.002 \pm 0.118$ & $6.008 \pm 0.069$ & $1.185 \pm 0.048$ & $0.3290 \pm 0.0033$ \\
 & 0.04 & $26.795 \pm 0.060$ & $6.037 \pm 0.094$ & $1.177 \pm 0.059$ & $0.3340 \pm 0.0015$ \\
\midrule
What is Noise & 0.03 & $23.428 \pm 0.052$ & $5.919 \pm 0.015$ & $1.109 \pm 0.053$ & $0.3123 \pm 0.0010$ \\
 & 0.04 & $23.605 \pm 0.050$ & $5.914 \pm 0.051$ & $1.142 \pm 0.031$ & $0.3159 \pm 0.0021$ \\
\midrule
GPER & 0.03 & $26.890 \pm 0.087$ & $5.980 \pm 0.047$ & $1.203 \pm 0.034$ & $0.3377 \pm 0.0032$ \\
 & 0.04 & $27.515 \pm 0.201$ & $6.001 \pm 0.057$ & $1.208 \pm 0.020$ & $0.3417 \pm 0.0040$ \\
 & 0.08 & $28.873 \pm 0.104$ & $6.069 \pm 0.050$ & $1.078 \pm 0.004$ & $0.3482 \pm 0.0015$ \\
\midrule
NoiseMuon & 0.03 & $28.464 \pm 0.087$ & $5.997 \pm 0.059$ & $1.240 \pm 0.052$ & $0.3460 \pm 0.0023$ \\
 & 0.04 & $29.181 \pm 0.145$ & $5.976 \pm 0.040$ & $1.203 \pm 0.037$ & $0.3491 \pm 0.0018$ \\
 & 0.06 & $30.437 \pm 0.146$ & $5.921 \pm 0.023$ & $1.123 \pm 0.058$ & $0.3543 \pm 0.0016$ \\
 & 0.08 & $31.416 \pm 0.123$ & $5.812 \pm 0.066$ & $1.065 \pm 0.045$ & $0.3557 \pm 0.0019$ \\
\bottomrule
\end{tabular*}%
\end{ntfullwidth}
\end{table*}

\begin{table*}[!htbp]
\centering
\caption{Qwen-Image-2.1-Turbo, optimized for Aesthetic Score (50 updates). Mean~$\pm$~SD across seeds.}
\label{tab:qwen-aesthetic-points}
\footnotesize
\setlength{\tabcolsep}{3pt}
\begin{ntfullwidth}{T17-1}
\begin{tabular*}{\linewidth}{@{\extracolsep{\fill}}llrrrr@{}}
\toprule
Method & RMS & Aesthetic (target) & PickScore & ImageReward & HPSv2.1 \\
\midrule
Step 0 & -- & $6.171 \pm 0.074$ & $21.622 \pm 0.086$ & $0.887 \pm 0.149$ & $0.2878 \pm 0.0051$ \\
\midrule
Adam & 0.001 & $7.722 \pm 0.019$ & $21.544 \pm 0.092$ & $0.893 \pm 0.127$ & $0.2912 \pm 0.0023$ \\
 & 0.0025 & $8.623 \pm 0.046$ & $21.463 \pm 0.041$ & $0.762 \pm 0.064$ & $0.2917 \pm 0.0027$ \\
 & 0.005 & $9.336 \pm 0.012$ & $21.238 \pm 0.089$ & $0.688 \pm 0.099$ & $0.2878 \pm 0.0039$ \\
\midrule
SGDM & 0.001 & $7.449 \pm 0.054$ & $21.642 \pm 0.072$ & $0.965 \pm 0.102$ & $0.2925 \pm 0.0029$ \\
 & 0.0025 & $8.132 \pm 0.035$ & $21.560 \pm 0.026$ & $0.938 \pm 0.035$ & $0.2933 \pm 0.0027$ \\
 & 0.005 & $8.783 \pm 0.048$ & $21.352 \pm 0.094$ & $0.744 \pm 0.071$ & $0.2901 \pm 0.0037$ \\
\midrule
ReNO & 0.001 & $7.575 \pm 0.032$ & $21.622 \pm 0.075$ & $0.905 \pm 0.065$ & $0.2917 \pm 0.0035$ \\
 & 0.0025 & $8.401 \pm 0.071$ & $21.529 \pm 0.073$ & $0.923 \pm 0.112$ & $0.2906 \pm 0.0040$ \\
 & 0.005 & $8.948 \pm 0.034$ & $21.410 \pm 0.089$ & $0.850 \pm 0.027$ & $0.2914 \pm 0.0024$ \\
\midrule
MPGR & 0.001 & $7.087 \pm 0.029$ & $21.580 \pm 0.072$ & $0.843 \pm 0.132$ & $0.2895 \pm 0.0051$ \\
 & 0.0025 & $7.658 \pm 0.067$ & $21.569 \pm 0.081$ & $0.903 \pm 0.085$ & $0.2913 \pm 0.0043$ \\
 & 0.005 & $8.132 \pm 0.047$ & $21.519 \pm 0.076$ & $0.827 \pm 0.058$ & $0.2922 \pm 0.0029$ \\
\midrule
What is Noise & 0.001 & $7.103 \pm 0.083$ & $21.566 \pm 0.118$ & $0.804 \pm 0.109$ & $0.2893 \pm 0.0045$ \\
 & 0.0025 & $7.331 \pm 0.046$ & $21.659 \pm 0.069$ & $0.873 \pm 0.095$ & $0.2910 \pm 0.0030$ \\
 & 0.005 & $7.045 \pm 0.114$ & $21.497 \pm 0.117$ & $0.737 \pm 0.039$ & $0.2881 \pm 0.0041$ \\
\midrule
GPER & 0.0025 & $8.590 \pm 0.099$ & $21.597 \pm 0.059$ & $0.908 \pm 0.033$ & $0.2938 \pm 0.0039$ \\
 & 0.005 & $9.442 \pm 0.095$ & $21.482 \pm 0.155$ & $0.874 \pm 0.127$ & $0.2921 \pm 0.0044$ \\
 & 0.01 & $10.081 \pm 0.094$ & $21.313 \pm 0.030$ & $0.854 \pm 0.074$ & $0.2915 \pm 0.0028$ \\
\midrule
NoiseMuon & 0.0025 & $8.595 \pm 0.023$ & $21.583 \pm 0.100$ & $0.880 \pm 0.129$ & $0.2935 \pm 0.0046$ \\
 & 0.005 & $9.322 \pm 0.134$ & $21.542 \pm 0.089$ & $0.892 \pm 0.074$ & $0.2924 \pm 0.0043$ \\
 & 0.01 & $10.191 \pm 0.066$ & $21.381 \pm 0.047$ & $0.896 \pm 0.017$ & $0.2926 \pm 0.0025$ \\
\bottomrule
\end{tabular*}%
\end{ntfullwidth}
\end{table*}

\begin{table*}[!htbp]
\centering
\caption{Qwen-Image-2.1-Turbo, optimized for PickScore (50 updates). Mean~$\pm$~SD across seeds.}
\label{tab:qwen-pickscore-points}
\footnotesize
\setlength{\tabcolsep}{3pt}
\begin{ntfullwidth}{T18-1}
\begin{tabular*}{\linewidth}{@{\extracolsep{\fill}}llrrrr@{}}
\toprule
Method & RMS & PickScore (target) & Aesthetic & ImageReward & HPSv2.1 \\
\midrule
Step 0 & -- & $21.856 \pm 0.063$ & $5.901 \pm 0.032$ & $0.729 \pm 0.050$ & $0.2774 \pm 0.0054$ \\
\midrule
Adam & 0.005 & $24.950 \pm 0.158$ & $6.026 \pm 0.032$ & $0.755 \pm 0.056$ & $0.3077 \pm 0.0025$ \\
 & 0.01 & $26.344 \pm 0.063$ & $5.924 \pm 0.055$ & $0.690 \pm 0.061$ & $0.3123 \pm 0.0033$ \\
 & 0.02 & $28.205 \pm 0.231$ & $5.678 \pm 0.047$ & $0.659 \pm 0.096$ & $0.3181 \pm 0.0052$ \\
\midrule
SGDM & 0.005 & $24.197 \pm 0.138$ & $5.990 \pm 0.006$ & $0.798 \pm 0.021$ & $0.3017 \pm 0.0018$ \\
 & 0.01 & $25.044 \pm 0.057$ & $5.885 \pm 0.038$ & $0.733 \pm 0.030$ & $0.3052 \pm 0.0029$ \\
 & 0.02 & $26.077 \pm 0.217$ & $5.465 \pm 0.021$ & $0.740 \pm 0.070$ & $0.3102 \pm 0.0031$ \\
\midrule
ReNO & 0.005 & $24.377 \pm 0.155$ & $5.993 \pm 0.055$ & $0.743 \pm 0.052$ & $0.3017 \pm 0.0047$ \\
 & 0.01 & $25.434 \pm 0.225$ & $5.904 \pm 0.036$ & $0.761 \pm 0.016$ & $0.3084 \pm 0.0021$ \\
 & 0.02 & $26.564 \pm 0.195$ & $5.596 \pm 0.052$ & $0.749 \pm 0.098$ & $0.3117 \pm 0.0050$ \\
\midrule
MPGR & 0.005 & $23.557 \pm 0.084$ & $5.980 \pm 0.026$ & $0.760 \pm 0.064$ & $0.2969 \pm 0.0032$ \\
 & 0.01 & $24.189 \pm 0.039$ & $6.020 \pm 0.010$ & $0.768 \pm 0.077$ & $0.3024 \pm 0.0022$ \\
 & 0.02 & $24.967 \pm 0.163$ & $5.937 \pm 0.028$ & $0.762 \pm 0.064$ & $0.3054 \pm 0.0037$ \\
\midrule
What is Noise & 0.005 & $22.930 \pm 0.136$ & $5.964 \pm 0.019$ & $0.686 \pm 0.071$ & $0.2898 \pm 0.0038$ \\
 & 0.01 & $22.867 \pm 0.118$ & $5.961 \pm 0.017$ & $0.708 \pm 0.041$ & $0.2883 \pm 0.0036$ \\
 & 0.02 & $22.956 \pm 0.064$ & $5.961 \pm 0.067$ & $0.670 \pm 0.044$ & $0.2913 \pm 0.0034$ \\
\midrule
GPER & 0.01 & $26.015 \pm 0.046$ & $6.035 \pm 0.047$ & $0.814 \pm 0.042$ & $0.3166 \pm 0.0033$ \\
 & 0.02 & $27.391 \pm 0.247$ & $5.975 \pm 0.029$ & $0.826 \pm 0.070$ & $0.3230 \pm 0.0033$ \\
 & 0.04 & $28.488 \pm 0.294$ & $5.753 \pm 0.054$ & $0.801 \pm 0.141$ & $0.3241 \pm 0.0031$ \\
\midrule
NoiseMuon & 0.01 & $26.289 \pm 0.081$ & $6.031 \pm 0.029$ & $0.797 \pm 0.048$ & $0.3175 \pm 0.0025$ \\
 & 0.02 & $28.012 \pm 0.274$ & $5.994 \pm 0.036$ & $0.800 \pm 0.063$ & $0.3260 \pm 0.0027$ \\
 & 0.04 & $30.572 \pm 0.243$ & $5.697 \pm 0.004$ & $0.814 \pm 0.024$ & $0.3340 \pm 0.0025$ \\
\bottomrule
\end{tabular*}%
\end{ntfullwidth}
\end{table*}

\end{document}